\documentclass[10pt,twocolumn]{article}
\usepackage[utf8]{inputenc}
\usepackage[T1]{fontenc}
\usepackage{lmodern}
\usepackage[letterpaper,hmargin=0.8125in,vmargin=1in,columnsep=0.3125in]{geometry}
\usepackage{amsmath,amssymb}
\usepackage{booktabs}
\usepackage{longtable}
\usepackage{array}
\usepackage{graphicx}
\usepackage{xcolor}
\usepackage{microtype}
\usepackage{etoolbox}
\makeatletter
\patchcmd{\section}{\bfseries}{\bfseries\raggedright\hyphenpenalty=10000 \exhyphenpenalty=10000 }{}{}
\patchcmd{\subsection}{\bfseries}{\bfseries\raggedright\hyphenpenalty=10000 \exhyphenpenalty=10000 }{}{}
\makeatother
\AddToHook{env/table*/begin}{\setlength{\belowcaptionskip}{6pt}}
\usepackage{tikz}
\usetikzlibrary{positioning,decorations.pathreplacing}
\definecolor{cSteps}{HTML}{2A78D6}
\definecolor{cCache}{HTML}{EB6834}
\definecolor{cBranches}{HTML}{1BAF7A}
\definecolor{cTokens}{HTML}{EDA100}
\definecolor{cHard}{HTML}{E87BA4}
\usepackage[numbers,sort&compress]{natbib}
\PassOptionsToPackage{hyphens}{url}
\usepackage[colorlinks=true,linkcolor=blue!50!black,citecolor=blue!50!black,urlcolor=blue!50!black]{hyperref}

\newcommand{\x}[1]{#1$\times$}
\newcommand{\dO}{\Delta O}
\newcommand{\model}{Qwen-Image-Edit-2511}
\newcommand{\flux}{FLUX.2-klein-base-9B}
\newcommand{\qtwo}{Qwen-Image-2.1}
\newcommand{\fthree}{FLUX.3}
\newcommand{\NQwenDev}{89}
\newcommand{\NQwenConfirm}{30}
\newcommand{\NFluxDev}{51}
\newcommand{\NFluxConfirm}{33}
\newcommand{\QwenNControlOnly}{2}
\newcommand{\QwenCtrlMaxPct}{3.6}
\newcommand{\QwenPlainEqSteps}{10}
\newcommand{\QwenPlainEqSpeed}{3.97}
\newcommand{\QwenVsPlainAllN}{17}
\newcommand{\QwenVsPlainAllZero}{13}
\newcommand{\QwenVsPlainAllPos}{3}
\newcommand{\QwenVsPlainAllNeg}{1}
\newcommand{\QwenVsPlainFreshN}{17}
\newcommand{\QwenVsPlainFreshZero}{14}
\newcommand{\QwenVsPlainFreshPos}{1}
\newcommand{\QwenVsPlainFreshNeg}{2}
\newcommand{\FluxNControlOnly}{8}
\newcommand{\FluxCtrlMaxPct}{4.7}
\newcommand{\FluxPlainEqSteps}{12}
\newcommand{\FluxPlainEqSpeed}{4.12}
\newcommand{\FluxVsPlainAllN}{20}
\newcommand{\FluxVsPlainAllZero}{13}
\newcommand{\FluxVsPlainAllPos}{5}
\newcommand{\FluxVsPlainAllNeg}{2}
\newcommand{\FluxVsPlainFreshZero}{17}
\newcommand{\FluxVsPlainFreshPos}{2}
\newcommand{\FluxVsPlainFreshNeg}{1}
\newcommand{\QwenDistilledSpeed}{18.4}
\newcommand{\QwenDistilledPsnr}{21.8}
\newcommand{\FluxDistilledSpeed}{22.5}
\newcommand{\FluxDistilledPsnr}{18.7}
\newcommand{\FluxDistilledDelta}{+0.46}
\newcommand{\PhotoWiden}{13}
\newcommand{\PhotoVerdictChanged}{5}
\newcommand{\PhotoVerdictTotal}{60}

\newcommand{\SeedConfigsWord}{eleven}
\newcommand{\SeedPlainWord}{five}
\newcommand{\SeedMethodsWord}{six}
\newcommand{\SeedPlainChangedWord}{four}
\newcommand{\SeedVsPlainPooledAboveWord}{three}
\newcommand{\SeedVsPlainPooledMaxAbove}{+0.09}

\newcommand{\FluxDiffusersCachesAboveAll}{3}
\newcommand{\FluxRtCacheGapMax}{3.0}
\newcommand{\FluxRtCacheGapMin}{-0.1}
\newcommand{\FluxRtCachesAboveAll}{3}
\newcommand{\FluxRuntimeGainConfirm}{1.13}
\newcommand{\FluxStackFastPsnr}{28.9}
\newcommand{\FluxStackFastSpeed}{7.15}
\newcommand{\FluxStackFastSteps}{16}
\newcommand{\FluxStackSlowPsnr}{30.0}
\newcommand{\FluxStackSlowSpeed}{5.83}
\newcommand{\QwenBranchParallelConfirm}{2.08}
\newcommand{\QwenBranchParallelConfirmPsnr}{37.4}
\newcommand{\QwenRtCacheGapMax}{4.2}
\newcommand{\QwenRtCacheGapMin}{0.7}
\newcommand{\QwenRuntimeGainConfirm}{1.04}
\newcommand{\QwenStackFastPsnr}{26.2}
\newcommand{\QwenStackFastSpeed}{7.80}
\newcommand{\QwenStackFastSteps}{12}
\newcommand{\QwenStackSlowPsnr}{30.8}
\newcommand{\QwenStackSlowSpeed}{4.77}

\newcommand{\FthreeGuidanceTenDiff}{-0.128}
\newcommand{\FthreeMethodsN}{9}
\newcommand{\FthreePsnrCacheMax}{3.7}
\newcommand{\FthreePsnrCacheMin}{2.7}
\newcommand{\FthreePsnrGuidanceTen}{4.9}
\newcommand{\FthreePsnrSolverMax}{0.9}
\newcommand{\FthreePsnrSolverMin}{0.4}
\newcommand{\FthreeSeconds}{33.04}
\newcommand{\FthreeSecondsTotal}{43.81}
\newcommand{\FthreeStepsEightLow}{-0.191}
\newcommand{\FthreeStepsEightSpeed}{5.91}
\newcommand{\FthreeStepsEightTotal}{2.67}
\newcommand{\FthreeStepsFiveDelta}{-0.304}
\newcommand{\FthreeStepsSixDelta}{-0.207}
\newcommand{\FthreeStepsSixSpeed}{7.71}
\newcommand{\FthreeStepsTwelveSpeed}{4.01}
\newcommand{\FthreeStepsTwelveTotal}{2.30}
\newcommand{\FthreeUnipcEightDiff}{-0.049}
\newcommand{\FthreeUnipcSixDiff}{+0.017}
\newcommand{\QnewDevSettings}{33}
\newcommand{\QnewFiveDeltaBest}{-0.117}
\newcommand{\QnewFiveDeltaWorst}{-0.131}
\newcommand{\QnewFiveDiffMax}{+0.201}
\newcommand{\QnewFiveDiffMin}{+0.186}
\newcommand{\QnewFourSpeedMax}{4.17}
\newcommand{\QnewFourSpeedMin}{4.01}
\newcommand{\QnewFreezePubDelta}{-0.184}
\newcommand{\QnewFreezePubSpeed}{5.03}
\newcommand{\QnewIdentityBest}{-0.007}
\newcommand{\QnewIdentityN}{5}
\newcommand{\QnewIdentityWorst}{-0.029}
\newcommand{\QnewRealFiveDelta}{-0.117}
\newcommand{\QnewRealFiveDevDelta}{-0.056}
\newcommand{\QnewRealFiveDevSpeed}{4.96}
\newcommand{\QnewStepsEightDelta}{-0.151}
\newcommand{\QnewStepsEightSpeed}{4.15}
\newcommand{\QnewStepsSixDelta}{-0.317}
\newcommand{\QnewStepsTenSpeed}{3.44}
\newcommand{\QtwoCtrlMaxPct}{10}
\newcommand{\SameAllN}{61}
\newcommand{\SameFlatFluxMaxSpeed}{2.27}
\newcommand{\SameFlatN}{27}
\newcommand{\SameFlatPosMax}{+0.07}
\newcommand{\SameFlatPosMin}{+0.06}
\newcommand{\SameFlatQwenMaxSpeed}{2.90}
\newcommand{\SameFlatZero}{23}
\newcommand{\SameLossFluxN}{9}
\newcommand{\SameLossFluxPos}{4}
\newcommand{\SameLossFthreeN}{6}
\newcommand{\SameLossN}{34}
\newcommand{\SameLossNeg}{4}
\newcommand{\SameLossPos}{13}
\newcommand{\SameLossQnewN}{15}
\newcommand{\SameLossQnewPos}{7}
\newcommand{\SameLossQwenN}{4}
\newcommand{\SameLossQwenPos}{2}
\newcommand{\SameLossZero}{17}

\newcommand{\FluxStackLimitSeedTwoSpeed}{9.36}
\newcommand{\FluxStackLimitSpeed}{9.48}
\newcommand{\FthreeCompileSpeed}{7.22}
\newcommand{\FthreeExpansionSeconds}{10.8}
\newcommand{\FthreeStackOneCI}{$-0.098$ [$-0.182$, $-0.015$]}
\newcommand{\FthreeStackOneSpeed}{7.32}
\newcommand{\FthreeStackOneTotal}{2.86}
\newcommand{\FthreeStackTwoCI}{$-0.135$ [$-0.236$, $-0.041$]}
\newcommand{\FthreeStackTwoSpeed}{13.46}
\newcommand{\FthreeStackTwoTotal}{3.30}
\newcommand{\QnewTenCompileSpeed}{3.93}
\newcommand{\QnewTurboCompileCI}{$-0.024$ [$-0.103$, $+0.058$]}
\newcommand{\QnewTurboCompileSeconds}{3.71}
\newcommand{\QnewTurboCompileSpeed}{4.65}
\newcommand{\QnewUnipcCompileSpeed}{4.69}
\newcommand{\QwenStackLimitSpeed}{9.14}
\newcommand{\QwenStepsTwelveCI}{$-0.067$ [$-0.143$, $+0.005$]}
\newcommand{\QwenStepsTwelveSpeed}{3.30}

\newcommand{\OmniDevN}{68}
\newcommand{\OmniConfirmN}{23}
\newcommand{\OmniTwoSeedN}{18}
\newcommand{\OmniStackSpeedA}{9.63}
\newcommand{\OmniStackSpeedB}{9.71}
\newcommand{\OmniStackSpeedLo}{9.6}
\newcommand{\OmniStackSpeedHi}{9.7}
\newcommand{\OmniStackCIA}{$-0.029$ [$-0.111$, $+0.054$]}
\newcommand{\OmniStackCIB}{$-0.017$ [$-0.093$, $+0.058$]}
\newcommand{\OmniStackPsnrA}{27.0}
\newcommand{\OmniStackPsnrB}{26.8}
\newcommand{\OmniFortySeconds}{52.1}
\newcommand{\OmniExecSpeed}{1.54}
\newcommand{\OmniFourCatA}{6.30}
\newcommand{\OmniFourCatB}{6.31}
\newcommand{\OmniStepsFourteenSpeed}{4.34}
\newcommand{\OmniStepsTwelveSpeedA}{5.05}
\newcommand{\OmniStepsTwelveSpeedB}{5.12}
\newcommand{\OmniStepsTenSpeed}{6.05}
\newcommand{\OmniStepsTwelvePsnr}{26.0}
\newcommand{\OmniStepsTenPsnr}{23.7}
\newcommand{\OmniMultErrMin}{$-2.0$}
\newcommand{\OmniMultErrMax}{$+3.9$}
\newcommand{\OmniMultN}{5}
\newcommand{\OmniAddOK}{9}
\newcommand{\OmniAddN}{10}

\newcommand{\OmniReusePvcMin}{$-0.105$}
\newcommand{\OmniRegionEdO}{$-0.019$ [$-0.057$, $+0.018$]}
\newcommand{\OmniRegionEPvc}{$-0.011$ [$-0.042$, $+0.022$]}
\newcommand{\OmniStackFastSpeedA}{10.57}
\newcommand{\OmniStackFastSpeedB}{10.75}
\newcommand{\OmniStackFastLo}{10.6}
\newcommand{\OmniStackFastHi}{10.7}
\newcommand{\OmniStackFastDiff}{$-0.022$ [$-0.065$, $+0.020$]}
\newcommand{\OmniSessionStack}{9.65}
\newcommand{\OmniSessionStackFast}{10.81}
\newcommand{\OmniGpuRatio}{0.992}
\newcommand{\OmniIdentityN}{44}
\newcommand{\QwenOrigSeconds}{80}
\newcommand{\OmniStackSeconds}{8.3}
\newcommand{\OmniFourCat}{6.3}
\newcommand{\PlainEqSpeedRound}{4}
\newcommand{\JudgeFailPFLo}{7.6}
\newcommand{\JudgeFailPFHi}{9.0}
\newcommand{\OmniSessionTolPct}{1}
\newcommand{\OmniBuildStepsGain}{2.49}
\newcommand{\OmniBuildGuidGain}{1.31}
\newcommand{\OmniBuildCacheGain}{1.41}
\newcommand{\OmniBuildReuseGain}{1.15}
\newcommand{\OmniBuildRegionGain}{1.19}
\newcommand{\OmniPassAfterTwo}{24}
\newcommand{\OmniPassFull}{8.0}
\newcommand{\OmniPassSkip}{7.2}
\newcommand{\OmniPassReuse}{3.0}
\newcommand{\OmniPassRegion}{5.8}
\newcommand{\OmniStackPooledPvc}{$-0.032$ [$-0.081$, $+0.019$]}
\newcommand{\OmniBasePooledPvc}{$+0.049$ [$+0.003$, $+0.097$]}
\newcommand{\OmniStackTotalA}{9.44}
\newcommand{\OmniStackTotalB}{9.56}
\newcommand{\OmniStackOutsideDevCI}{$-0.010$ [$-0.109$, $+0.089$]}
\newcommand{\OmniDevStepsCI}{$-0.134$ [$-0.291$, $-0.010$]}
\newcommand{\OmniStepsSixteenSpeedA}{3.81}
\newcommand{\OmniStepsSixteenSpeedB}{3.84}
\newcommand{\OmniStepsSixteenCIA}{$+0.008$ [$-0.054$, $+0.073$]}
\newcommand{\OmniStepsSixteenCIB}{$+0.038$ [$-0.016$, $+0.095$]}
\newcommand{\OmniStepsSixteenPsnrA}{28.2}
\newcommand{\OmniStepsSixteenPsnrB}{28.4}
\newcommand{\OmniPriceStepsA}{$+0.010$ [$-0.035$, $+0.050$]}
\newcommand{\OmniPriceStepsB}{$-0.038$ [$-0.081$, $+0.003$]}
\newcommand{\OmniPriceStepsCPvc}{$-0.067$ [$-0.102$, $-0.033$]}
\newcommand{\OmniPriceStepsCGain}{1.05}
\newcommand{\OmniPriceUniformTen}{$-0.086$ [$-0.138$, $-0.035$]}
\newcommand{\OmniPriceGuidFourteen}{$-0.036$ [$-0.119$, $+0.044$]}
\newcommand{\OmniPriceGuidSixteen}{$+0.103$ [$+0.023$, $+0.199$]}
\newcommand{\OmniConfirmGuidSixteen}{$-0.045$ [$-0.105$, $+0.008$]}
\newcommand{\OmniConfirmGuidSixteenPq}{$-0.038$ [$-0.105$, $+0.016$]}
\newcommand{\OmniConfirmGuidSixteenPvc}{$-0.024$ [$-0.048$, $-0.001$]}
\newcommand{\OmniConfirmGuidSixteenPvcA}{$-0.009$ [$-0.039$, $+0.020$]}
\newcommand{\OmniConfirmGuidSixteenPvcB}{$-0.039$ [$-0.075$, $-0.002$]}
\newcommand{\OmniConfirmCacheSixteen}{$+0.007$ [$-0.027$, $+0.039$]}
\newcommand{\OmniConfirmCacheSixteenPvc}{$+0.074$ [$+0.045$, $+0.101$]}
\newcommand{\OmniConfirmCacheSixteenPqA}{$+0.055$ [$+0.005$, $+0.107$]}
\newcommand{\OmniPriceGuidDeepPq}{$-0.123$ [$-0.257$, $-0.018$]}
\newcommand{\OmniPriceCache}{$+0.009$ [$-0.071$, $+0.091$]}
\newcommand{\OmniPriceCachePvc}{$+0.125$ [$+0.057$, $+0.193$]}
\newcommand{\OmniPriceCacheVsPlainPvc}{$+0.064$ [$+0.030$, $+0.098$]}
\newcommand{\OmniPriceCacheDense}{$-0.332$ [$-0.565$, $-0.133$]}
\newcommand{\OmniReuseOMin}{$-0.020$}
\newcommand{\OmniReuseOMax}{$+0.005$}
\newcommand{\OmniReuseGainMin}{1.08}
\newcommand{\OmniReuseGainMax}{1.23}
\newcommand{\OmniRegionGain}{1.30}
\newcommand{\OmniPriceRegionOnReuse}{$-0.001$ [$-0.040$, $+0.035$]}
\newcommand{\OmniPriceRegionOnReusePvc}{$+0.001$ [$-0.027$, $+0.031$]}
\newcommand{\OmniStackMinusBase}{$-0.008$ [$-0.051$, $+0.034$]}
\newcommand{\OmniStackMinusBasePvc}{$-0.081$ [$-0.122$, $-0.044$]}
\newcommand{\OmniReuseVsStepsCI}{$+0.031$ [$-0.009$, $+0.075$]}
\newcommand{\OmniReuseVsStepsPvc}{$-0.081$ [$-0.122$, $-0.041$]}
\newcommand{\OmniReuseVsStepsSpeedA}{8.1}
\newcommand{\OmniReuseVsStepsSpeedB}{7.9}
\newcommand{\OmniSizeN}{14}
\newcommand{\OmniSizeTopImages}{196}
\newcommand{\OmniSizeSpeedLo}{9.1}
\newcommand{\OmniSizeSpeedHi}{10.1}
\newcommand{\OmniSizeSpeedAllLo}{8.4}
\newcommand{\OmniSizeSpeedAllHi}{10.4}
\newcommand{\OmniSeedFlipConfigs}{18}
\newcommand{\OmniSeedFlipN}{5}
\newcommand{\OmniSeedFlipExpLo}{5.8}
\newcommand{\OmniSeedFlipExpHi}{6.3}
\newcommand{\OmniTokenSameEtaErr}{3.5}
\newcommand{\OmniTokenSameEtaGain}{1.09}
\newcommand{\OmniTokenSameEtaAlone}{1.13}
\newcommand{\OmniTokenApproxDev}{6.6}
\newcommand{\OmniTokenApproxLo}{8.4}
\newcommand{\OmniTokenApproxHi}{8.7}
\newcommand{\OmniExceptionResidual}{$-0.186$ [$-0.349$, $-0.048$]}
\newcommand{\OmniEtaEightCI}{$-0.198$ [$-0.402$, $-0.035$]}
\newcommand{\OmniEtaEightSpeed}{10.00}
\newcommand{\OmniStackResidual}{$+0.018$ [$-0.019$, $+0.058$]}
\newcommand{\OmniCacheShareTwenty}{40}
\newcommand{\OmniCacheShareSixteen}{30}
\newcommand{\OmniCacheShareTwelve}{22}
\newcommand{\OmniPassBothN}{12}
\newcommand{\OmniPassOneN}{5}
\newcommand{\OmniScreenMissN}{three}
\newcommand{\OmniStackPvcHiB}{$+0.002$}
\newcommand{\OmniStackFastPqB}{$-0.087$ [$-0.154$, $-0.025$]}
\newcommand{\OmniStackFastDiffPq}{$-0.007$ [$-0.042$, $+0.029$]}
\newcommand{\OmniStackFastDiffPvc}{$+0.013$ [$-0.019$, $+0.044$]}
\newcommand{\OmniReplicate}{0.43}
\newcommand{\OmniFlatConfigs}{11}
\newcommand{\OmniFlatResults}{21}
\newcommand{\OmniFlatEquivalent}{20}
\newcommand{\OmniFlatNoWarning}{14}
\newcommand{\OmniFailN}{9}
\newcommand{\OmniFailWarnN}{8}
\newcommand{\OmniStepsFourteenPsnr}{27.2}
\newcommand{\OmniStepsEightSpeed}{7.64}
\newcommand{\OmniStepsEightCI}{$-0.280$ [$-0.590$, $-0.046$]}
\newcommand{\OmniStackVsTen}{$+0.061$ [$-0.028$, $+0.151$]}
\newcommand{\OmniStackVsTenRatio}{1.6}
\newcommand{\OmniControlSteps}{6}
\newcommand{\OmniRealVsTwelve}{$+0.017$ [$-0.035$, $+0.068$]}
\newcommand{\OmniRealSpeedA}{5.50}
\newcommand{\OmniRealSpeedB}{5.46}
\newcommand{\OmniShiftLow}{$-0.129$ [$-0.263$, $-0.020$]}
\newcommand{\OmniShiftHigh}{$-0.059$ [$-0.189$, $+0.049$]}
\newcommand{\OmniCfgCachePq}{$-0.434$ [$-0.639$, $-0.248$]}
\newcommand{\OmniCfgCacheSpeed}{8.43}
\newcommand{\OmniCfgCacheBaseSpeed}{8.52}
\newcommand{\OmniRealStackSpeed}{8.70}
\newcommand{\OmniRealStackCI}{$-0.155$ [$-0.321$, $-0.006$]}
\newcommand{\OmniRealStackPrice}{$-0.031$ [$-0.173$, $+0.087$]}
\newcommand{\OmniStackDevSpeed}{9.69}
\newcommand{\OmniTeaCachePq}{$-0.395$ [$-0.757$, $-0.111$]}
\newcommand{\OmniPlainCacheCI}{$-0.139$ [$-0.272$, $-0.021$]}
\newcommand{\OmniFourteenSpeed}{11.38}
\newcommand{\OmniFourteenCI}{$-0.049$ [$-0.157$, $+0.063$]}
\newcommand{\OmniFourteenVsStack}{$+0.026$ [$-0.091$, $+0.162$]}
\newcommand{\OmniFourteenEarlyCI}{$-0.149$ [$-0.314$, $+0.006$]}
\newcommand{\OmniFourCatDev}{6.26}
\newcommand{\OmniSessionOrigSeconds}{80.4}
\newcommand{\OmniEarlierStack}{9.69}
\newcommand{\OmniEarlierStackFast}{10.75}
\newcommand{\OmniOrigSecondsA}{79.65}
\newcommand{\OmniOrigSecondsB}{80.19}
\newcommand{\OmniRhoDefault}{0.22}
\newcommand{\OmniRhoStack}{0.36}
\newcommand{\OmniCosNear}{0.53}
\newcommand{\OmniCosFar}{0.11}

\newcommand{\OmniCtrlOwnA}{$-0.410$ [$-0.553$, $-0.265$]}
\newcommand{\OmniCtrlSecondsA}{8.07}

\newcommand{\OmniCtrlDiffA}{$+0.382$ [$+0.234$, $+0.534$]}
\newcommand{\OmniCtrlDiffPfA}{$+0.072$ [$-0.027$, $+0.165$]}
\newcommand{\OmniCtrlDiffPqA}{$+0.563$ [$+0.378$, $+0.757$]}
\newcommand{\OmniCtrlPsnrA}{7.5}

\newcommand{\OmniCtrlOwnB}{$-0.494$ [$-0.676$, $-0.325$]}
\newcommand{\OmniCtrlSecondsB}{8.00}

\newcommand{\OmniCtrlDiffB}{$+0.476$ [$+0.312$, $+0.653$]}
\newcommand{\OmniCtrlDiffPfB}{$+0.145$ [$+0.019$, $+0.275$]}
\newcommand{\OmniCtrlDiffPqB}{$+0.595$ [$+0.376$, $+0.831$]}
\newcommand{\OmniCtrlPsnrB}{7.3}

\newcommand{\OmniCtrlDiffPooled}{$+0.429$ [$+0.284$, $+0.582$]}
\newcommand{\OmniCtrlNoDevA}{$+0.405$ [$+0.238$, $+0.579$]}
\newcommand{\OmniCtrlNoDevB}{$+0.452$ [$+0.249$, $+0.660$]}
\newcommand{\OmniCtrlHeldA}{$+0.416$ [$+0.220$, $+0.626$]}
\newcommand{\OmniCtrlHeldB}{$+0.381$ [$+0.150$, $+0.633$]}
\newcommand{\OmniCtrlBackend}{$+0.053$ [$-0.051$, $+0.164$]}
\newcommand{\OmniCtrlBackendPsnrNew}{20.6}
\newcommand{\OmniCtrlBackendPsnrOld}{20.5}
\newcommand{\OmniCtrlRepeatNew}{79.42}
\newcommand{\OmniCtrlRepeatOld}{79.44}



\title{Rethinking Inference Acceleration for Instruction-Based Image Editing:\\
Disentangling Quality, Fidelity, and Computational Cost}
\author{Aman Mussa$^{1}$ \quad Yuan Gao$^{2}$ \quad Jiawen Wu$^{3}$ \quad Pengfei Zhang$^{3}$\\
Bo Xin$^{3}$ \quad Madina Mansurova$^{4}$ \quad Yanwei Fu$^{1}$\thanks{Corresponding author.}\\[3pt]
{\normalsize$^{1}$School of Data Science, Fudan University, Shanghai, China}\\
{\normalsize$^{2}$Wuhan University, Wuhan, China}\\
{\normalsize$^{3}$C2Flow (Shanghai Guochuang Yusuan Artificial Intelligence Technology Co., Ltd.), Shanghai, China}\\
{\normalsize$^{4}$Al-Farabi Kazakh National University, Almaty, Kazakhstan}\\[3pt]
{\small\texttt{amussa26@m.fudan.edu.cn}, \texttt{ethan.y.gao@gmail.com}, \texttt{jiawen.wu@c2flow.cn},}\\
{\small\texttt{pengfei.zhang@c2flow.cn}, \texttt{bo.xin@c2flow.cn}, \texttt{madina.mansurova@kaznu.edu.kz}, \texttt{yanweifu@fudan.edu.cn}}}
\date{}

\begin{document}
\maketitle

\begin{abstract}
Editing a photo from a written instruction with \model{} takes about \QwenOrigSeconds\,s on one A800
GPU.
Four families of training-free methods reduce this computation: fewer steps, caching, fewer
guidance branches and fewer tokens. A speedup over the full sampler alone, however, does not show whether a method improves on simply taking fewer steps at the same latency.
We compare these methods with the original sampler at fewer steps and similar measured latency on \model{} and \flux{}. We repeat a subset of the comparisons on \qtwo{} and FLUX~3 Image Klein.
On the two main models, retaining about a quarter of the steps gives a roughly \x{\PlainEqSpeedRound} speedup. The overall score of the automatic judge EditScore still meets the prespecified equivalence criterion, despite warnings on secondary quality measures.
For most individual settings, the paired interval for the overall score difference from the latency-matched control includes zero.
On \model{}, several methods improve peak signal-to-noise ratio by up to 6.3\,dB over their controls when measured against the full-step output.
On \flux{}, this advantage shrinks or reverses.
Combining all four families with compilation and INT8 quantization on one A800 accelerates \model{} by \x{\OmniStackSpeedLo} relative to the uncompiled full-step model. Relative to the full-step model with the same compilation and quantization, the speedup is about \x{\OmniFourCat}. The stack meets the equivalence criterion without warnings on both sampling seeds. At the stack's latency, step reduction keeps \OmniControlSteps{} of the 40 steps and scores lower on both seeds.
Both EditScore and a pairwise preference judge miss visible failures on individual edits.
Distillation replaces the weights and is faster, but returns different images.
We release the toolkit and all per-image results at \url{https://github.com/aman-mussa/EditPace}.
\end{abstract}

\begin{figure*}[t]
\centering
\includegraphics[width=\textwidth]{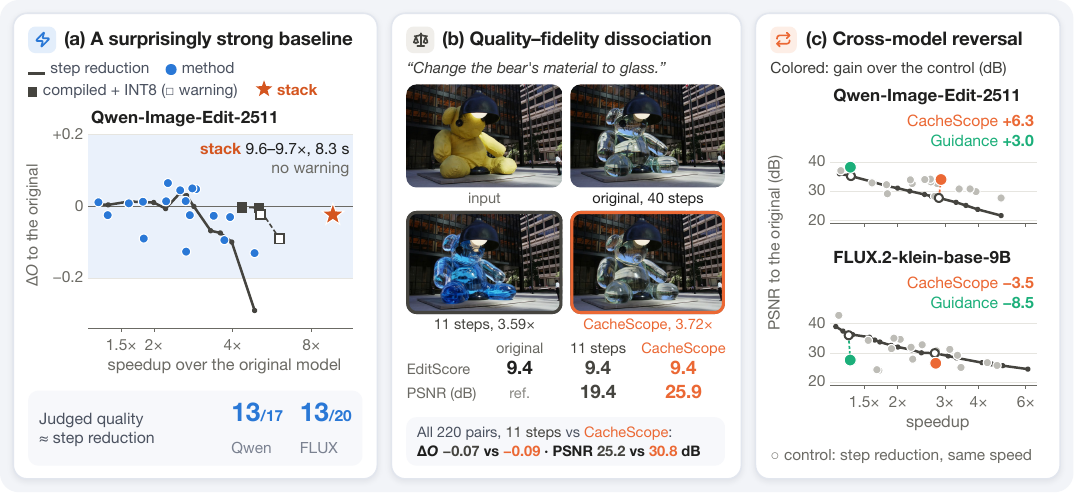}
\caption{\textbf{Three findings on \model{} and \flux{}.} (a)~Change in overall EditScore against speedup on
\model{} for the 220 confirmation images. The shaded band marks the equivalence margin. The line denotes step
reduction and the dots the \QwenVsPlainAllN{} configurations of Table~\ref{tab:confirmplain}. Squares show step
reduction to 14, 12 and 10 steps with compilation and INT8 quantization, and an open square denotes a warning. The star shows the stack
of the four families under the same execution settings (Section~\ref{sec:onegpustack}); its two sampling seeds
coincide at this scale and are drawn as one star at their mean. Its same-speed control is listed in Table~\ref{tab:stackcontrol}. The box counts the configurations that are
indistinguishable from step reduction at the same speed on each model. (b)~One edit by the original model, by
step reduction to 11 steps, and by CacheScope with a quarter of the passes. EditScore gives all three outputs
the same score, although step reduction returns a blue bear. CacheScope stays closer to the original output
(higher PSNR). The lower box gives the means over all 220 images. This example, a development image, was
selected during inspection. (c)~PSNR to the output of the original model against speedup on both main models.
Dashed lines join two configurations to their controls: CacheScope with a third of the passes, and guidance in
the first half of the steps. Both gain PSNR over the control on \model{} and lose PSNR on \flux{}
(Table~\ref{tab:transfer}). Gray dots show the other configurations.}
\label{fig:teaser}
\end{figure*}

\section{Introduction}
\label{sec:intro}

On one NVIDIA A800 GPU, an edit with \model{} takes about \QwenOrigSeconds{} seconds. An instruction-based image editor must change the requested content while leaving the rest of the photograph intact. Faster inference is valuable only if the resulting edit remains acceptable, yet a similar speedup can often be obtained by running the unmodified sampler for fewer steps. What, then, does an acceleration method add at the same inference time? The answer can differ depending on whether we ask about judged edit quality, fidelity to the full-step output, or preservation outside the intended edit. This report develops a controlled comparison around that question and uses its findings to examine which techniques can be combined on one GPU.

Modern instruction-based editors build on diffusion and flow-matching transformers, which underpin many open image generators~\cite{dit,flowmatching,rectifiedflow,sd3}. Given a photograph and a written instruction, an editor returns a modified image~\cite{ip2p,editsurvey} (Figure~\ref{fig:qualqwen}); recent open models~\cite{kontext,step1xedit,qwenimage} follow free-form requests.

One edit takes a long time, because the model is applied many times: sampling runs tens of
denoising steps, each step evaluates a large transformer twice to apply classifier-free
guidance~\cite{cfg}, and each evaluation processes a long sequence of text tokens, noisy image
tokens and the tokens of the input photo. \model{}~\cite{qwenimage} runs 80 forward passes in 40
steps. The time of one
edit is approximately
\begin{equation}
T \;\approx\; \frac{N_{\text{steps}} \times N_{\text{branches}} \times
C_{\text{forward}}}{\text{hardware throughput}} \; + \; T_{\text{other}} ,
\label{eq:cost}
\end{equation}
where $N_{\text{branches}}$ is two with classifier-free guidance and one without, the cost of one forward
pass $C_{\text{forward}}$ depends on the number of tokens and on the numerical precision, and
$T_{\text{other}}$ is the time outside the denoising steps.

Acceleration methods act on the factors of this formula at three levels
(Figure~\ref{fig:taxonomy}). Four \emph{computation-reducing} families, all training-free, compute
less and leave the weights unchanged: fewer steps, caching, which skips forward passes or parts of
them, fewer guidance branches, and fewer tokens per forward pass, as in region-aware computation.
The \emph{execution and precision level} runs the same computation faster, through compilation
and additional GPUs, or at lower numerical precision, through INT8 quantization. Distillation
replaces the weights, so a distilled model is a different model, which we measure but do not count
among the methods.

A speedup relative to the full-step model alone does not establish that a method makes better use of a latency budget: the unmodified sampler may retain similar quality when run for fewer steps. The relevant question is therefore whether the method improves the quality--latency trade-off available from step reduction alone. Few works compare acceleration methods with step reduction on an editing model at the same
measured speed. Comparative studies concern image or video
generation~\cite{tors,onestepbench,goldenpath,practicalguide}. For editing models, only some method
papers include rows with fewer
steps~\cite{regione,freezeplan,specedit,avits,freqca,idealcache,tide}. This report therefore examines what an acceleration method for
image editing adds, at the same inference time, over running fewer sampling steps, and how far
methods from different families go when they are stacked on one GPU.

We reproduce published acceleration methods in one toolkit and compare them on two open-weight
editing models, \model{} and \flux{}~\cite{fluxklein}, both in their undistilled form, on the
images and instructions of GEdit-Bench~\cite{step1xedit} and on one type of GPU. We call one method
with one setting, for example a cache with a given threshold, a \emph{configuration}. We test
\NQwenDev{} configurations on \model{} and \NFluxDev{} on \flux{} on a development set of 44 images
and report the main results for \NQwenConfirm{} and \NFluxConfirm{} configurations on a
confirmation set of 220 images. We then repeat the central measurements, step reduction and a part
of the methods, on two newer models with a different cost structure: \qtwo{}~\cite{qwenimage21},
which samples without a guidance branch, and FLUX~3 Image Klein~\cite{flux3} (\fthree{}), which first expands the
instruction with a separate model.

Each configuration is measured by its speedup and by two measures of quality with different
objectives, each computed against the output of the original model for the same photo, instruction
and seed. \emph{Judged quality} estimates whether the edit is done well: it is the score from 0
to 10 that the judge model EditScore~\cite{editscore} gives to the edit, reported as the difference
$\dO$ to the original model. \emph{Fidelity} describes whether the accelerated model returns the
image that the original model would have returned: it is the peak signal-to-noise ratio (PSNR) between the two outputs, so its
reference is the output of the original model and not the input photo, and a higher PSNR does not
by itself mean a better edit.

A configuration is \emph{equivalent} to the original model when the 90\% interval of $\dO$,
computed by resampling photos, lies within a margin of $\pm0.2$ fixed in advance. This criterion
rests on automatic judges~\cite{editscore,geditbenchv2} and has not been validated by human ratings
of our outputs (Sections~\ref{sec:protocol} and~\ref{sec:discussion}). A \emph{warning} is attached
when the interval of a sub-score of the judge, prompt following or perceptual quality, or of the
net preference of a second, pairwise judge lies entirely below zero, and a configuration to which
none is attached is \emph{without warnings}.

We compare individual-method configurations with \emph{step reduction}, the original sampler run with fewer steps,
at similar  measured speed, and call this the \emph{same-speed comparison}. The matched run, the
\emph{control}, follows from the cost formula: a configuration that is $s$ times faster is compared
with the original model at about $N/s$ of its $N$ default steps, for example at
$40/3.38 \approx 12$ steps for a speedup of \x{3.38} on \model{} (measured: \x{3.30}). This
control needs one additional run, which makes the question testable for any method. A configuration
is \emph{above} or \emph{below} its control when the 90\% interval of their paired difference
excludes zero, and \emph{indistinguishable} from it otherwise.

Two execution settings are used (Section~\ref{sec:execution}): \emph{reference execution}, with
uncompiled BF16 models, and \emph{deployment-grade execution}, with compilation and INT8
quantization on \model{} only; unless stated otherwise, speedups are ratios of measured wall-clock times, relative to the original
model in reference execution. The stacking study follows a \emph{per-seed rule} fixed before its
confirmation runs: equivalent, with no warning on perceptual quality or on preference, on each of
two sampling seeds (Section~\ref{sec:stackstudy}).
Our main findings are the following; the first three come from reference execution, the fourth
from deployment-grade execution, and the fifth concerns the judges.
\begin{itemize}
\item \textbf{Step reduction is a strong baseline.} With about a quarter of its default steps, the
original sampler is about \x{\PlainEqSpeedRound} faster on both main models and still meets the
equivalence criterion, but with warnings. At the same speed, \QwenVsPlainAllZero{} of \QwenVsPlainAllN{}
configurations on \model{} and \FluxVsPlainAllZero{} of \FluxVsPlainAllN{} on \flux{} are
indistinguishable from their control in judged quality (Figure~\ref{fig:vsplain}), and 23 of these 26 are
equivalent to it under the same margin, an analysis chosen after the results were known.
\item \textbf{Edit quality and fidelity to the original output are different objectives.} On
\model{}, twelve of the \QwenVsPlainAllN{} configurations are 2.6 to 6.3\,dB closer to the original
output than their controls, and most of the twelve are indistinguishable from them in judged
quality (Table~\ref{tab:confirmplain}, Figure~\ref{fig:teaser}(b)). Their value is acceleration that preserves the image the
model returns. In a post hoc analysis of 143 local edits on \model{}, the unedited region's PSNR to the input was more than 3\,dB below that of the full-step output on 61 edits at 10 steps, versus 13 with the adaptive sampler ReAL~\cite{real} at a similar speed. The change was mostly an overall color shift, illustrating source preservation as a third objective (Section~\ref{sec:discussion}).
\item \textbf{The gain depends on the model, and the fidelity advantage does not always transfer.} The
advantage of ReAL shrinks from 5--6\,dB on \model{} to less than
1\,dB on \flux{}, where that of CacheScope~\cite{cachescope} and RegionE~\cite{regione} reverses:
both are further from the original output than their controls (Table~\ref{tab:transfer},
Figure~\ref{fig:psnr}). The two newer models repeat the contrast.
\item \textbf{Stacking reduces latency on one GPU.} On \model{}, the stack of all four families is \OmniStackSpeedLo--\x{\OmniStackSpeedHi} faster,
about \OmniStackSeconds\,s per edit instead of about \QwenOrigSeconds\,s, and equivalent
without warnings on two seeds (Figure~\ref{fig:teaser}(a), Section~\ref{sec:onegpustack}). About \x{\OmniFourCat} of
this comes from the four families and \x{\OmniExecSpeed} from compilation and INT8 quantization,
whereas step reduction in the same execution draws warnings at about \x{5} and above. At the speed of the stack, step reduction has \OmniControlSteps{} steps and is worse than the original model. The stack is above this control on both seeds.
\item \textbf{The automatic judges do not recognize some failures that matter.} EditScore gave
failed edits \JudgeFailPFLo{} to \JudgeFailPFHi{} of 10 for prompt following. It found no obvious
artifacts in an output with a headless animal, which the pairwise judge preferred to the original
output in four of four judgments (Figure~\ref{fig:giraffe}, Section~\ref{sec:judges}). Equivalent therefore means that the difference in EditScore
lies within the margin, not that the edit is correct, and we interpret only intervals of
paired differences over many photos, never single scores.
\end{itemize}

Implementation and evaluation settings can change an outcome while the method stays the same.
Some caches released with an inference runtime keep one state for both guidance branches, and on the
development images of both models, settings that are worse as released are equivalent with one
state per branch (Sections~\ref{sec:caching} and~\ref{sec:fluxdev}). On 44 images, step
reduction to 10 steps is worse on \model{} and equivalent on \flux{}, and on 220 images both
outcomes are reversed. A credible comparison has to control measured latency, implementation
correctness, judge noise and the dependence between samples.

For deployment (Section~\ref{sec:guide}, Table~\ref{tab:guide}), the choice depends on what the
application accepts. Where the integration cost has to stay low, step reduction and the speedups of
the execution and precision level come first; the stack is faster but integrates four methods. Where
the accelerated model has to return nearly the original output, caches and adaptive methods serve,
if they are closer to it than their control on the target model. If a different image is
acceptable, the distilled counterparts of the two main models are \x{\QwenDistilledSpeed} and
\x{\FluxDistilledSpeed} faster on one GPU. In judged quality, the counterpart of \model{} is equivalent to
its original model, and that of \flux{} scores higher.

In summary, our contributions are:
\begin{itemize}
\item a same-speed comparison of published acceleration methods on two open-weight editing models,
and partly on two newer ones, with step reduction at about $N/s$ steps as the control for a speedup
of $s$ and with judged quality and fidelity reported separately;
\item a stack of the four computation-reducing families that makes \model{}
\OmniStackSpeedLo--\x{\OmniStackSpeedHi} faster on one GPU within the per-seed rule, with a same-speed control and the cost
of each family measured by paired comparisons;
\item an evaluation protocol and a checklist for acceleration papers
(Section~\ref{sec:checklist}), a decision guide (Table~\ref{tab:guide}), the toolkit EditPace,
which runs and scores every method through one interface, and the per-image results behind every
table and figure, both available at \url{https://github.com/aman-mussa/EditPace}.
\end{itemize}
The report first sets out the evaluation protocol and method adaptations. It then examines individual methods, their combinations and a one-GPU stack, before testing the findings on other editors. The full development-set results and reproduction details precede a synthesis of the findings, limitations and conclusions.

\section{Related Work}
\label{sec:background}
\label{sec:related}

Papers on acceleration usually compare a method with the original model and with other methods. Some also
include a few rows with fewer steps, but not always at the same speed. We compare every method with step reduction, that is, the original model run with fewer steps, at the
same measured speed. Surveys organize acceleration methods by mechanism, into training-free and
training-based methods, or into algorithm and system level~\cite{diffsurveyyang,effsurveyma,effsurveyshen,accelsurveygao}.
We instead organize prior work by the factor of Eq.~\eqref{eq:cost} that it reduces, following the
levels of Section~\ref{sec:taxonomy} (Figure~\ref{fig:taxonomy}), and then discuss work on editing
and on evaluation. The editing models that we consider descend from
InstructPix2Pix~\cite{ip2p,editsurvey}. They are flow-matching
transformers~\cite{flowmatching,rectifiedflow,dit,sd3} that attend jointly over text tokens, noisy
target tokens and input-image tokens~\cite{kontext,step1xedit,qwenimage} and, with classifier-free
guidance~\cite{cfg}, run two forward passes per step.

\paragraph{Fewer steps and distillation.}
Without training, better solvers and schedules reach a given quality in fewer
steps~\cite{ddim,dpmsolver,dpmsolverpp,unipc,oss,tors}, and the adaptive sampler ReAL~\cite{real} decides during
sampling how far to advance. Step distillation compresses the trajectory into a few
steps~\cite{progdistill,consistency,lcm,dmd,adddistill,ladd}, guidance distillation merges the two
branches into one~\cite{guidancedistill}, and few-step editing models have
followed~\cite{kontext,qwenimageflash,mageflow,npedit}. \citet{defaultshift} show that a
few-step replacement can shift attributes that the prompt leaves open while each image remains
plausible. We do not train any model. Step reduction serves as the control for all other methods,
and the released distilled models are evaluated on both quality measures, judged quality and
fidelity to the original output.

\paragraph{Caching.}
Caching methods keep the step count and replace forward passes, or parts of them, by estimates from
earlier steps. They differ in what is reused~\cite{deepcache,fora,deltadit,l2c,toca}, when reuse is
allowed~\cite{teacache,magcache,dicache}, whether skipped features are copied or
forecast~\cite{taylorseer,freqca,speckcast}, and how a budget of full passes is
placed~\cite{cachescope,budcache,goldenpath,cachesurvey}. Reusing the whole output of a step is
equivalent to removing the step~\cite{tors}, so step reduction is the limiting case of caching, and
comparing caching with it is not new. DeepCache reports results comparable to, or marginally better
than, DDIM or PLMS at equal throughput~\cite{deepcache}. \citet{attnreuse} find that attention map
reuse preserves higher output fidelity than few-step sampling at comparable latency. TaylorSeer,
SpecKCast, RA-CFGCache and ReAL include reduced-step
rows~\cite{taylorseer,speckcast,racfgcache,real}. None of these rows has a paired interval.

The papers also differ in their target. SpecKCast and FreezePlan aim to reproduce the original
output~\cite{speckcast,freezeplan}, whereas IdealCache regards the full-step trajectory as an
arbitrary target and optimizes for the result~\cite{idealcache}. These two targets correspond to our
two quality measures. We also test the caches of a runtime as
released, after an identity check (Section~\ref{sec:passthrough}).

\paragraph{Guidance branches.}
Guidance can be restricted to a part of the trajectory~\cite{guidanceinterval,stepag}, stopped once
the two predictions agree, which its authors also compare with fewer steps~\cite{adaptiveguidance},
scheduled by search~\cite{rstr}, or cached~\cite{fastercache,racfgcache}. For
editing, \citet{rethinkingcfg} replace part of the unconditional prediction in the early steps by an
analytic no-edit flow, in order to preserve the source rather than to save computation. The speedup
from skipping the second pass cannot exceed \x{2}. We compare it with step reduction below that limit and
determine in which steps the second pass is needed (Section~\ref{sec:branches}).

\paragraph{Tokens, execution and precision.}
Token merging~\cite{tomesd,toma}, region-adaptive sampling~\cite{ras} and partial low-resolution
sampling~\cite{bottleneck,mrflow} shorten the token sequence of a forward pass.
Quantization~\cite{qdiffusion,viditq,svdquant} and multi-GPU
inference~\cite{distrifusion,pipefusion,xdit} make each step faster without removing any, and inference
runtimes such as vLLM-Omni~\cite{vllmomni} offer options of both kinds. Their speedup depends on the
hardware, so we report the GPU generation as a factor that affects the conclusion
(Section~\ref{sec:hardware}).

\paragraph{Acceleration methods for editing.}
Editing leaves most of the image unchanged, which earlier mask-based and inversion-based methods
exploited~\cite{lazydiffusion,eedit}. For in-context editing models, one group of methods computes
the target only where the edit acts~\cite{regione,spotedit,freezeplan,tide} or refines selected tokens of
a low-resolution draft~\cite{specedit,avits}. Another group prunes~\cite{topi},
reuses~\cite{refadapt} or, after fine-tuning, precomputes~\cite{anchorcache} the reference tokens.
The papers use different editing models, benchmarks and judges, and only FreezePlan and TIDE report
paired comparisons with confidence intervals~\cite{freezeplan,tide}.

Several papers contain our main observation as a secondary result. Four papers also test Qwen-Image-Edit
with 10 steps instead of 50: it runs about \x{4.9} faster and loses at most 0.10 points on
GEdit-Bench~\cite{specedit,avits,freqca,idealcache}. In TIDE, fewer steps also lose fewer edits than
TaylorSeer and RegionE on five of six benchmarks~\cite{tide}. In Table~1 of RegionE, a
step-skipping row is within 0.16 points (on a ten-point scale) of the GPT-4o overall score of
RegionE on all three editing models, while RegionE is 2.7 to 5.9\,dB closer to the original output
(this row is slower than RegionE and has no interval)~\cite{regione}. FreezePlan reports that step
reduction to six steps loses only 0.23 judge points, although its method scores 0.17 points higher and is
7.4\,dB closer to the original output~\cite{freezeplan}. We turn this secondary result into a systematic test for every
family, on 220 images with photo-level intervals and on two models, and repeat its central part on
two newer ones.

\paragraph{Empirical studies.}
Evaluating a family of methods again under one protocol has changed conclusions
before~\cite{lucic2018gans,realisticssl,metricreality,pruningstate,exposingflaws}. The
studies closest to ours concern text-to-image, class-conditional or video generation. \citet{tors} vary
five components of training-free samplers at a fixed number of computed steps. They find that the
schedule dominates, that caching helps on FLUX.1-dev but not on Stable Diffusion~3.5, and that early
steps matter most, which agrees with our results on the placement of guided steps
(Section~\ref{sec:branches}). Other studies benchmark one-step generators~\cite{onestepbench},
distillation recipes~\cite{practicalguide} and cache schedules~\cite{goldenpath}. \citet{cfgreeval}
find no guidance variant that consistently improves on classifier-free guidance, and
\citet{diffusionbench} find that rankings on ImageNet do not carry over to text-to-image generation.
None of these studies compares all factors at the same measured speed, and editing appears only in a
transfer table~\cite{tors}. Our results on a second model and on two newer ones
(Sections~\ref{sec:flux} and~\ref{sec:newer}) agree with the
last two studies: a result does not necessarily carry over to another model.

\paragraph{Judges and statistics for editing.}
Editing benchmarks~\cite{magicbrush,piebench,imgedit,step1xedit,i2ebench2,geditbenchv2} compare
different models, not accelerated variants of one model, and most rely on multimodal
judges~\cite{viescore,editscore,editreward}. Several limitations of such judges are known. The
authors of VIEScore report that it has difficulties on editing~\cite{viescore}. Pairwise comparison
agrees better with people than absolute scores do~\cite{mllmjudge,geditbenchv2}, but swapping the
two candidates reverses up to 60.9\% of pairwise decisions~\cite{editjudgebias}. On edits with exact
ground truth, the VIEScore template reaches 69.0\% AUROC with GPT-4o~\cite{editjudgebench}. We
therefore check our judges against human experts~\cite{geditbenchv2,editscore,mmrb2}, average four judge seeds
and require both presentation orders to agree (Section~\ref{sec:judges}), resample by
photo~\cite{errorbars}, declare equivalence only within a margin fixed in advance~\cite{equivalencetesting},
and report a distance to the original output in addition to the score~\cite{accuracynotall}.
Section~\ref{sec:protocol} defines this protocol.

\section{Evaluation Protocol}
\label{sec:protocol}

This section describes the setting shared by all experiments: the models and hardware, the data, the
two quality measures and their judges, the decision rule, the same-speed comparison, the check of
each implementation, and the setup of the stacking study. Further details are given in
Section~\ref{app:setup}. The two main models
are covered in full, and two newer models repeat the central measurements.

The comparisons use two reference points. The full-step run anchors the quality and fidelity measurements, while a step-reduced run at similar measured latency tests what a method adds beyond simply taking fewer steps. Judged edit quality, fidelity to the full-step output, and preservation outside the intended edit answer different questions; they should not be treated as interchangeable. The third is examined only post hoc (Section~\ref{sec:discussion}). The stacking comparison adds a full-step run and a same-speed step-reduction run in the same execution setting (Table~\ref{tab:stackcontrol}).

\subsection{Models, hardware and timing}
\label{sec:models}
\begin{table*}[tp]
\centering
\caption{The four models. \emph{Passes}: forward passes of the transformer per edit at the default
step count (two per step with a guidance branch). \emph{Built in}: a factor of the cost that the
default of the model already removes. \emph{Time}: median seconds per edit of the original model on
the 220 confirmation images on one A800 GPU; for \fthree{} without the expansion of the
instruction, which raises the time of one edit to \FthreeSecondsTotal\,s. \emph{Limit}: the fewest steps at
which step reduction is still equivalent to the default of the same model on these images, with
its speedup (Sections~\ref{sec:steps}, \ref{sec:fluxbase} and~\ref{sec:newersteps}); on
\fthree{} this is \x{\FthreeStepsEightTotal} end to end.}
\label{tab:fourmodels}
\footnotesize
\setlength{\tabcolsep}{4.5pt}
\begin{tabular}{@{}lrlrlrl@{}}
\toprule
Model & Steps & Guidance (scale) & Passes & Built in & Time (s) & Limit of step reduction \\
\midrule
\model{} & 40 & two branches (4.0) & 80 & --- & 79.65 & 10 steps (\x{\QwenPlainEqSpeed}) \\
\flux{} & 50 & two branches (4.0) & 100 & --- & 51.41 & 12 steps (\x{\FluxPlainEqSpeed}) \\
\qtwo{} & 40 & none & 40 & key-value cache; no guidance & 17.24 & 10 steps (\x{\QnewStepsTenSpeed}) \\
\fthree{} & 50 & two branches (3.5) & 100 & --- & \FthreeSeconds & 8 steps (\x{\FthreeStepsEightSpeed}) \\
\bottomrule
\end{tabular}
\end{table*}

\begin{table*}[tp]
\centering
\caption{Cost of the two original models on one A800 GPU (Diffusers, BF16; medians per image). The
runtime reference is the same model in the vLLM-Omni runtime with no acceleration enabled; its PSNR
to the output of the original model in Diffusers defines the runtime noise floor. Profiling details
are given in Section~\ref{app:timing}.}
\label{tab:models}
\small
\setlength{\tabcolsep}{4pt}
\begin{tabular}{@{}p{5.6cm}p{4.3cm}p{4.3cm}@{}}
\toprule
 & \model{} & \flux{} \\
\midrule
Steps $\times$ guidance branches (scale) & 40 $\times$ 2 (4.0) & 50 $\times$ 2 (4.0) \\
Forward passes per image & 80 & 100 \\
Time per forward pass & $\approx$1.0\,s & $\approx$0.53\,s \\
Original model, development set (44 samples) & 80.23\,s & 52.65\,s \\
Original model, confirmation set (220 samples) & 79.65\,s & 51.41\,s \\
Runtime reference, development set & 77.73\,s (\x{1.03}), 37.25\,dB & 46.51\,s (\x{1.13}), 42.17\,dB \\
\midrule
Distilled counterpart, 4 steps & Lightning adapter & FLUX.2-klein-9B \\
\quad forward passes; development set & 4; 4.34\,s (\x{18.47}) & 4; 2.35\,s (\x{22.41}) \\
\bottomrule
\end{tabular}
\end{table*}

\paragraph{Models.}
\model{}~\cite{qwenimage} runs 40 denoising steps with classifier-free guidance~\cite{cfg} at scale
4. Each step evaluates the transformer once with the instruction and once with a negative prompt,
which gives 80 forward passes per image. \flux{}~\cite{fluxklein} runs 50 steps with guidance at
scale 4 and an empty negative prompt, as in the example of its model card, which gives 100 forward
passes. Table~\ref{tab:models} lists the factors of Eq.~\eqref{eq:cost} for both models. Since all
factors are present in both, every family of methods can be applied to either model. Each model also
has a distilled few-step counterpart from the same family: the Lightning adapter for
\model{}~\cite{qwenlightning} and FLUX.2-klein-9B for \flux{}~\cite{fluxklein}. The distilled models
remove the guidance branch as well as most steps, and we evaluate them as additional configurations.
We say that a result \emph{transfers} when the same configuration, or its closest counterpart,
receives the same outcome on both models.

\paragraph{Two newer models.}
Two more recent models show which results carry over to other architectures
(Section~\ref{sec:newer}, Table~\ref{tab:fourmodels}). \qtwo{}~\cite{qwenimage21} runs 40 steps
without a guidance branch, so that each step is one forward pass, and it caches the keys and values
of the text and reference tokens after the first step. Its default therefore already removes two
factors of Eq.~\eqref{eq:cost}, and one edit takes 17.24\,s. \fthree{}, the base checkpoint of
FLUX~3 Image Klein~\cite{flux3}, runs 50 steps with guidance at scale 3.5, that is, 100 forward
passes in \FthreeSeconds\,s. Before sampling, it expands the instruction with a separate language
model, as its model card recommends. This expansion takes about \FthreeExpansionSeconds\,s,
raises the time of one edit to \FthreeSecondsTotal\,s, and is not shortened by any setting that we study.

We computed the expansion once per sample and reused the expanded instruction in every
configuration of \fthree{}, so that all configurations receive the same text. Speedups on this
model refer to the sampling pipeline, and we state the end-to-end speedup, which includes the
expansion, next to them. Both newer models run in their Diffusers pipelines (Diffusers~0.43) on the
same GPUs, on the 220 confirmation images of Section~\ref{sec:data}, with the same judge seeds,
intervals and decision rule. Every difference is relative to the default of the model itself, so
the quality of two models is never compared. Their distilled counterparts are the Turbo weights of
\qtwo{}, which we measured, and the step-distilled checkpoint of \fthree{}, which we did not.

\paragraph{Hardware and reference models.}
All runs use NVIDIA A800-SXM4 GPUs (80\,GB, Ampere architecture, without native FP8 arithmetic),
batch size one and outputs of about one megapixel. The weights are in BF16, except where quantization
is tested or belongs to deployment-grade execution (defined below). Each run uses one GPU, except for
the multi-GPU settings. The software is PyTorch~2.11, Diffusers~0.38 (0.43 for the two newer models)~\cite{diffusers} and
vLLM-Omni~0.26~\cite{vllmomni}. The reference of every comparison is the \emph{original model}, that
is, the unmodified model in its Diffusers pipeline. Methods run either in this pipeline or in the
vLLM-Omni runtime (Table~\ref{tab:taxonomy}). The \emph{runtime reference} is the unmodified model in
the runtime. It executes the same algorithm, but its outputs differ slightly from those of the
Diffusers pipeline (Table~\ref{tab:models}). We call this difference the \emph{runtime noise floor}:
a method at this level has changed the image no more than a change of runtime does.

\paragraph{Execution settings.}
\label{sec:execution}
Two execution settings are used. The comparison of methods on the four models uses \emph{reference
execution}: uncompiled BF16 models in the Diffusers pipeline or, for the caches released with an
inference runtime, in vLLM-Omni, with compilation and quantization tested as methods of their own.
The stacking study (Section~\ref{sec:stackstudy}) uses \emph{deployment-grade execution} on \model{}
only: vLLM-Omni~0.26 with compilation and INT8 quantization on one A800. Unless stated otherwise, speedups are
ratios of measured wall-clock times, relative to the original model in reference execution.

\paragraph{Timing and seeds.}
We report the median wall-clock time per image after warm-up. The speedup is the median time of the
original model divided by that of the method. For multi-GPU settings, the cost in GPU-seconds is the median time times the number of GPUs.
For \model{}, the reference time is the development-set median on every set, which overstates
confirmation-set speedups by 0.7\% for methods and controls alike (Section~\ref{app:timing}). The stacking study instead uses the median time of the original model on the same images and seed (Section~\ref{sec:onegpustack}). Both choices apply the same reference to a configuration and to its control, so same-speed comparisons do not depend on them. Every
photo has one fixed seed, which is shared by its two samples, by the original model and by all
configurations, and each sample is generated once. Differences from the original model are
therefore not caused by different initial noise. To measure the variation between seeds, we
generated \SeedConfigsWord{} configurations and both original models again on all 220 images with
two further seeds (Section~\ref{sec:discussion}, Table~\ref{tab:seeds}). All other numbers in the
report are from the first seed, unless another seed is named, as in the stacking study
(Section~\ref{sec:stackstudy}).

\subsection{Data and evaluation sets}
\label{sec:data}

GEdit-Bench~\cite{step1xedit} provides 1{,}212 editing samples in 11 edit types. A \emph{sample} is a
source photo with one instruction, and ``220 images'' means 220 samples. Each photo has a Chinese and an English instruction, so its two
samples share the input image and, in our runs, the seed. We drew the evaluation sets with a seeded
procedure within each edit type. No image was chosen by hand, every edit type has the same weight,
and the two samples of a photo always fall into the same subset. Table~\ref{tab:ladder} summarizes
the sets, and we state for every result the set on which it was obtained.

\begin{table*}[tp]
\centering
\caption{The evaluation sets. Every photo contributes a Chinese and an English sample to the same
set. The held-out part is the confirmation set without the development set and without the 44
samples of a separate test (Section~\ref{app:qwentest}).}
\label{tab:ladder}
\footnotesize
\setlength{\tabcolsep}{3.5pt}
\begin{tabular}{@{}p{2.4cm}ccp{5.0cm}p{4.4cm}@{}}
\toprule
Set & Samples (photos) & Per type & Evaluated on it & Used for tuning or validation \\
\midrule
Development set & 44 (22) & 4 & \NQwenDev{} configurations on \model{}, \NFluxDev{}
on \flux{}; screening of the settings of the newer models & yes: thresholds and variants of most methods \\
Confirmation set & 220 (110) & 20 & main configurations and reduced step counts: \NQwenConfirm{} on
\model{}, \NFluxConfirm{} on \flux{}; main results of the newer models & contains the development set \\
\quad held-out part & 132 (66) & 12 & the same runs, reported separately & 11 samples (9 photos)
(Section~\ref{app:tuning}) \\
\bottomrule
\end{tabular}
\end{table*}

We used the \emph{development set} to screen configurations and tune most methods. Its results are
therefore optimistic for the methods, whereas step reduction has no parameter to tune. The
\emph{confirmation set} is evaluated on both models with the same samples, seeds, judges and
decision rule, against outputs of the original model that were generated again on all 220 samples.
It contains the development set and 44 further samples on which five methods on \model{} had been
tested earlier, under analysis plans fixed in advance (the \emph{separate test set},
Section~\ref{app:qwentest}). Its remaining 132 samples form the \emph{held-out} part, and we
always report results on the full set and on the held-out part side by side. A few calibrations used
confirmation images, based on speed and PSNR only and never on judge scores
(Section~\ref{app:tuning}). This affects ReAL on both models, for
which Sections~\ref{app:qwensteps} and~\ref{app:fluxconfirm} also report held-out results without the
calibration photos, and the corrected MagCache on \flux{}, whose held-out outcomes do not change
without them.

\paragraph{Reason for the larger set.} A configuration can be classified as equivalent only if its
interval fits inside the margin (Section~\ref{sec:rule}). On the development set, 14 of the
\NQwenDev{} configurations of \model{} have an interval half-width above the margin and could not be
classified as equivalent whatever their mean. On the confirmation set this holds for none of the
\NQwenConfirm{} configurations (median half-width 0.06, compared with 0.09 on the development set),
and on \flux{} only for the distilled model, whose interval lies above zero. We therefore use the
development set for screening and tuning, and the confirmation set, together with its held-out
part, for the conclusions.

\subsection{Quality measures}
\label{sec:axes}

Two distinct questions arise when acceleration changes an edit: is the edit worse, and how much does it differ from the full-step output? A different image is not necessarily a worse edit. The first question matters when assessing the edit; the second matters when reproducing or replacing a deployed model. We measure the two separately and do not combine them into one score.

\paragraph{Judged quality.} A local judge, Qwen3-VL-8B~\cite{qwen3vl} with the EditScore adapter~\cite{editscore},
scores prompt following (PF), consistency with the input (C) and perceptual quality (PQ, the smaller
of a naturalness and an artifact score) on a scale from 0 to 10, and the overall score is
$O=\sqrt{\min(\mathrm{PF},\mathrm{C})\cdot\mathrm{PQ}}$, as in the official implementation
(Section~\ref{app:judgenoise}). A
single judge pass is noisy (the standard deviation between two passes over the same image is 1.27),
so each output is scored with four judge seeds and the scores are averaged. We report the paired
difference
\[
\dO \;=\; \frac{1}{n}\sum_{i=1}^{n}\bigl(O_i^{\text{method}} - O_i^{\text{orig}}\bigr)
\]
over the same samples, with the same input, instruction and seed for the method and for the original
model.

A pairwise judge, PVC-Judge of GEditBench~v2~\cite{geditbenchv2} (PVC: pairwise visual
consistency), decides which of two outputs
is more consistent with the input. It is run in both presentation orders and with two seeds, and a
preference counts only when both orders agree. The \emph{net preference} is the mean of $+1$ (method
preferred), $-1$ (original model preferred) and $0$ (tie). This judge can prefer an output that
edits less: a run without guidance is preferred in 39.8\% of the development-set judgments and the
original model in 11.4\%. We therefore interpret it only together with prompt following.

\paragraph{Fidelity to the full-step output.} PSNR, LPIPS~\cite{lpips}, SSIM~\cite{ssim} and
DISTS~\cite{dists} between the output of a method and the output of the original model for the same
sample measure how much the method changed the image, not whether the edit is good. The main tables
report PSNR; outputs that are byte-identical to the original are marked and excluded from the
average. This measure involves no judge, and the runtime noise floor serves as its reference level.

\subsection{Reliability of the judges}
\label{sec:judges}
We checked both judges against the choices of human experts (Table~\ref{tab:judges} in
Section~\ref{app:judgenoise}). On visual consistency, a single PVC judgment agrees with them on
0.80--0.82 of 3{,}506 pairs~\cite{geditbenchv2}. The consistency sub-score of EditScore agrees on
only 0.61, which is barely above always choosing the first image (0.56).
Conclusions about consistency are therefore drawn from PVC together with prompt following, and not
from that sub-score. On overall quality, EditScore agrees on 0.73 of 1{,}238 pairs~\cite{editscore} and on
0.64 of 822 pairs~\cite{mmrb2}. A single score can be wrong, so we use averages over many samples.

The noise of the judges determines the smallest difference that can be interpreted. Three runs whose
outputs are byte-identical to those of the original model (the identity-check runs on both models,
and ReAL on \flux{} with published thresholds that never trigger) are scored within about $\pm0.05$
of the original model, a quarter of the margin, although the third of them receives a
prompt-following warning. Repeating the judging can also change a result close to the margin: the
same 44 outputs of the 8-step distilled model on \model{}, byte-identical in both runs, gave
$\dO=-0.09$ (uncertain) in one judging run and $-0.04$ (equivalent) in another, and 3 of 26 such
outcomes changed (Section~\ref{app:judgenoise}).

\begin{figure}[tb]
\centering
\includegraphics[width=\columnwidth]{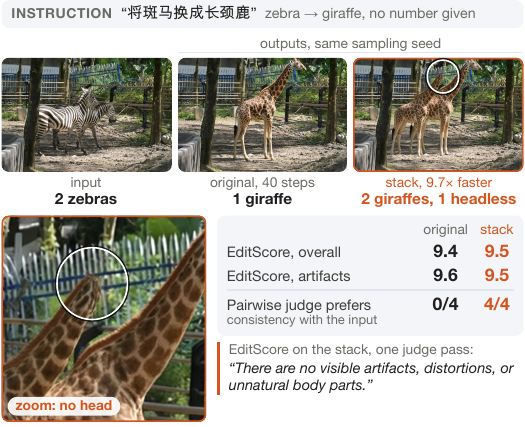}
\caption{\textbf{EditScore accepts an accelerated output with a missing head.} \model{}, second sampling
seed. The input shows two zebras. The original model returns one giraffe. The stack returns two, one of them
without a head (circle). EditScore rates both outputs alike. The pairwise judge, which rates consistency with
the input, prefers the stack output. This example was selected during inspection.}
\label{fig:giraffe}
\end{figure}

The protocol measures whether an accelerated model is worse than the original model, not whether
the edit is correct: when the original model fails an edit, an accelerated model that fails in the
same way is equivalent. Both automatic judges also err on single images. EditScore gave
\JudgeFailPFLo{} to \JudgeFailPFHi{} of 10 for prompt following to outputs that fail the edit,
in which the requested word is pasted onto the picture instead of replacing the text hidden in it.
It found no obvious artifacts in an accelerated output with a headless animal, and wrote that
``only the style has changed'' where the content had changed as well. The pairwise judge preferred
the headless output in four of four judgments (Figure~\ref{fig:giraffe}), and between two outputs that fail alike its choice
mostly depends on their order. We therefore interpret only intervals of paired differences,
and Section~\ref{sec:discussion} separates the judge errors that cancel in a paired difference from
those that do not.

\subsection{Decision rule}
\label{sec:rule}

\paragraph{Interval.} Outside the separate test set, each $\dO$ has a 90\% percentile bootstrap interval from 2{,}000
resamples. The resampling unit is the photo, because the two samples of a photo share the input and
the seed. We
adopted the photo as the unit after the runs had been completed. It widens most confirmation-set
intervals of \model{}, by a median of \PhotoWiden\%, and Section~\ref{app:unit} quantifies its
effect on the outcomes.

\paragraph{Outcome.} Let $[L,U]$ be the interval of $\dO$. A configuration is classified as
\begin{itemize}
\item \textbf{equivalent} to the original model if $-0.2 \le L$ and $U \le +0.2$ (this condition is
checked first);
\item \textbf{worse} if otherwise $U<0$ and $\dO<-0.1$;
\item \textbf{uncertain} in all other cases.
\end{itemize}
No other outcomes are used in this report. The rule is an equivalence test (two one-sided tests at
the 5\% level~\cite{schuirmann,equivalencetesting}), so \emph{equivalent} is a positive finding that requires
enough data, and not merely the absence of a significant difference. Three consequences follow.
First, an interval can exclude zero and still be classified as equivalent, which indicates a small
but real difference. Second, a configuration that is clearly \emph{better} than the original model is
classified as uncertain if its interval extends above $+0.2$, because the margin is two-sided. Third, the outcome depends on the number
of samples. The margin of $\pm0.2$ on the 0--10 scale was fixed when the judges were calibrated,
before any method was scored. It is not a perceptual threshold, and Section~\ref{app:margin}
applies the rule with other margins.

\paragraph{Warnings.} A \emph{warning}, shown as a superscript in the tables, is attached when the
interval of the PF difference, of the PQ difference or of the PVC net preference lies entirely below
zero. Warnings never change an outcome. They can also occur at the noise floor, so a warning counts as
confirmed only if the held-out part shows it as well. Only the
stacking study uses warnings in a rule of its own (Section~\ref{sec:stackstudy}).

\subsection{The same-speed comparison}
\label{sec:control}

The outcome shows whether quality was lost, but not whether the method is the reason that it was
preserved: if a model tolerates fewer steps, any method that computes less appears equivalent. We
therefore add a second comparison for every method.

\paragraph{Definition.} Let $N$ be the default number of steps of the model and $s$ the measured
speedup of a method. The \emph{control} of the method is the original model at about the same speed.
It is obtained, and used, as follows.
\begin{enumerate}
\item \emph{Step count.} Set $n = \operatorname{round}(N/s)$.
\item \emph{Run.} Run the original sampler with $n$ steps and nothing else changed, which we call
\emph{step reduction}, on the same images, with the same seeds and on the same hardware, and measure
its speedup $s_n$.
\item \emph{Check.} Use this run as the control if $s/s_n$ lies between 0.8 and 1.25. A method for
which no step count satisfies this condition has no control.
\item \emph{Compare.} Compute, image by image over the $m$ images,
\[
\dO_{\text{ctrl}} \;=\; \frac{1}{m}\sum_{i=1}^{m}\bigl(O_i^{\text{method}} - O_i^{\text{control}}\bigr)
\]
with its photo-level interval, and report the PSNR of the method and of its control side by side.
\end{enumerate}
A method is \emph{above} its control on a quality measure if the interval of the paired difference lies above
zero, \emph{below}
it if the interval lies below zero, and \emph{indistinguishable} from it otherwise.
Indistinguishable means only that the interval includes zero: no difference was shown, but equality
was not shown either, because this comparison has no margin. The same script applies the procedure
to every configuration of both models.

\paragraph{Why the control has $N/s$ steps.} Nearly all of the time of an edit is spent in the
denoising steps (98.6\% on \model{}, Section~\ref{app:timing}), so Eq.~\eqref{eq:cost} predicts
that step reduction to $n$ of $N$ steps is $N/n$ times faster. A method with speedup $s$ therefore
corresponds to $N/s$ steps; for example, a speedup of \x{3.38} on \model{} corresponds to
$40/3.38 \approx 12$ steps. Two effects limit the accuracy of this match. First, rounding changes
the step count by at most one half and thus the speed of the control by at most about $1/(2n)$,
which is 5\% at 10 steps and 2.5\% at 20 steps. Second, the fixed cost $T_{\text{other}}$ makes step
reduction slightly slower than $N/n$. On the 220 confirmation images, the measured speedups are within 3\% of
the prediction on both models. Step~3 of the definition checks the result of both
effects. The procedure requires one additional run per method and no sweep over step counts.

\paragraph{Speed matching in our experiments.} On the confirmation set, the main evaluation includes
step reduction at eleven step counts on \model{} (8 to 30) and at ten on \flux{} (8 to 40). For the
methods whose step count $\operatorname{round}(N/s)$ is not among these, we ran it in addition
(\QwenNControlOnly{} step counts on \model{} and \FluxNControlOnly{} on \flux{}). These runs serve
only as controls: their results are listed in Table~\ref{tab:controlsteps}
(Section~\ref{app:control}), and they are not among the \NQwenConfirm{} and \NFluxConfirm{}
configurations that the following sections count. Every counted comparison therefore uses exactly
$\operatorname{round}(N/s)$ steps, and a method and its control differ in speed by at most
\QwenCtrlMaxPct\% on \model{} and \FluxCtrlMaxPct\% on \flux{} (Tables~\ref{tab:confirmplain}
and~\ref{tab:fluxbconfirmplain}).

On the two newer models, fewer step counts were run, so the control of a method is the measured
step count nearest in speed, which is at most \QtwoCtrlMaxPct\% faster or slower than the method
on \qtwo{} (Tables~\ref{tab:q21same} and~\ref{tab:newmodels}). There, the rule
$\operatorname{round}(N/s)$ would also choose too many steps, because about 5\% of the default time
of \qtwo{} does not scale with the step count (Section~\ref{sec:newersteps}).

The distilled models have no control. For those of the two main models, $\operatorname{round}(N/s)$ is
2 or 4 steps, far below the 8 steps at which step reduction is already worse than the original
model. We compare all distilled models with the original model only. The comparisons on \flux{} also exclude cache-dit as released,
whose implementation is defective (Section~\ref{sec:fluxdev}), and the two-GPU setting, which can be
combined with any step count. Three groups of comparisons use the reduced step count of closest
measured speed instead, because fewer step counts were run for them: those on the development sets,
the comparison over three seeds of CacheScope with 26 forward passes on \model{}
(Table~\ref{tab:seeds}), and the controls in the runtime (Table~\ref{tab:rtcontrol}).

\paragraph{Why this control is necessary.} A comparison with the original model alone cannot show
that a method is useful, because the original model tolerates a large reduction of its steps: on
both main models, step reduction alone remains equivalent up to about \x{4}
(Sections~\ref{sec:steps} and~\ref{sec:fluxbase}), and on the two newer models up to
\x{\QnewStepsTenSpeed} and \x{\FthreeStepsEightSpeed} (Section~\ref{sec:newersteps}). Step reduction is also the cheapest alternative
available to a practitioner: it is an argument of the original pipeline and requires no code,
calibration or training. It acts on the factor that most methods act on, the number of forward
passes in Eq.~\eqref{eq:cost}, and therefore separates what a method gains by choosing \emph{which}
passes to skip from what any reduction gives. Finally, the control is determined by the speedup of
the method itself, which leaves no choice of baseline to the authors of a method.

Comparing with fewer steps is not new. Several method papers include reduced-step rows
(Section~\ref{sec:related}), and matched budgets are the premise of two studies of image
generators~\cite{tors,onestepbench}. Our protocol turns this into a defined procedure that is
applied to every family: the same measured speed, paired photo-level intervals on both quality
measures, two main models and two newer ones.

\paragraph{Matched quantity.} We match wall-clock time and not the number of forward passes, because
methods have overheads that a count does not show (probe blocks, partial passes) and because users
care about seconds. A control that is slower than its method has an advantage, and a faster one a
disadvantage, so the tables give both speedups. The controls of single methods run in Diffusers, whereas a method
implemented in the runtime also benefits from the speed of the runtime itself: on the development
set, step reduction to 20 steps gives \x{2.09} in the runtime and \x{1.99} in Diffusers on \model{},
and \x{2.81} and \x{2.47} on \flux{}. This favors such methods on both quality measures, noticeably
on \flux{}. We therefore also ran reduced step counts in the runtime (18 and 22 steps on \model{};
16, 20 and 25 steps on \flux{}) and repeated the comparison for the runtime methods with these
controls (Table~\ref{tab:rtcontrol}, Section~\ref{sec:fluxbase}). The main tables use the Diffusers
controls for all single methods.

\subsection{Identity check}
\label{sec:passthrough}
An implementation can change the output for reasons unrelated to the method. Each method that we
implemented or adapted is therefore also run with its acceleration disabled, so that every forward
pass is computed and every token is kept. In this mode it must reproduce its reference byte for byte:
the original model in the Diffusers pipeline, or the runtime reference in the runtime. We call this
the \emph{identity check}. Every method passes it on all 44 development samples
(Table~\ref{tab:passthrough}); for several methods the check was completed in separate runs after
the main experiments. The identity check cannot detect an error that appears only when the method is active. For example, the
runtime caches that share one state between the two guidance branches
(Sections~\ref{sec:caching} and~\ref{sec:fluxdev}) pass the check although they are incorrect. For
every cache used with guidance, we therefore also verify in the code, and in the log where the
runtime records it, that each branch keeps its own state, and we report both the released and the
corrected versions.

\subsection{Stacking study}
\label{sec:stackstudy}
The stacking study measures how far methods from different families go when they are combined on
one GPU. It runs on \model{} in deployment-grade execution (Section~\ref{sec:execution}), with the
data, the judges and the decision rule of this section, and its results are reported in
Section~\ref{sec:onegpustack}. The stacking study screened \OmniDevN{} configurations on
the development images and ran \OmniConfirmN{} on the confirmation images, \OmniTwoSeedN{} of them
with two sampling seeds, under a \emph{per-seed rule} fixed before these runs: equivalent, with no
warning on perceptual quality or on preference, on each seed.
The same-speed control of the stack is not counted among these configurations. It is step reduction
to \OmniControlSteps{} steps in deployment-grade execution, run with both seeds.

Every method that we added to the runtime, attached but switched off, reproduces the images of the
configuration without it byte for byte on all \OmniIdentityN{} development images, which extends
the identity check of Section~\ref{sec:passthrough} to the methods of the stack. The speedups of
the two fastest configurations of this study, timed again in one session with the original model,
agree with the earlier measurements within \OmniSessionTolPct\%.

The next section lists the methods that are evaluated under this protocol, grouped by the factor of
Eq.~\eqref{eq:cost} that they reduce.
\begin{figure*}[tp]
\centering
\footnotesize
\colorlet{cDist}{black!45}%
\begin{tikzpicture}[x=1cm, y=1cm, font=\footnotesize, >=stealth,
  io/.style={draw=black!50, rounded corners=2pt, align=center, inner sep=4pt, minimum height=0.95cm,
             minimum width=1.9cm, fill=black!3},
  stp/.style={draw=cSteps, fill=cSteps!20, minimum size=0.40cm, inner sep=0pt, rounded corners=1pt},
  note/.style={font=\scriptsize, align=center, inner sep=1pt},
  title/.style={font=\bfseries\footnotesize, align=center, text width=3.1cm, inner sep=0pt},
  saves/.style={font=\scriptsize\itshape, align=center, text width=3.0cm, inner sep=0pt, text=black!70},
  meth/.style={anchor=north, align=center, text width=3.15cm, inner sep=0pt}]
\node[io] (in) at (1.6,0) {photo +\\instruction};
\foreach \i in {0,...,8} \node[stp] (s\i) at (4.55+\i*0.56,0) {};
\node at (9.62,0) {$\cdots$};
\node[stp] (s9) at (10.2,0) {};
\node[io] (out) at (15.7,0) {edited\\image};
\draw[->, black!60] (in) -- (s0);
\draw[->, black!60] (s9) -- (out);
\node[note, text=cSteps, anchor=south] at (7.4,0.32)
  {\textbf{denoising steps}\quad $N_{\text{steps}} = 40 \mid 50$};
\draw[cSteps, line width=0.8pt] (s2.south west) rectangle (s2.north east);
\draw[black!35, densely dashed] (s2.south west) -- (2.0,-0.95);
\draw[black!35, densely dashed] (s2.south east) -- (15.3,-0.95);
\draw[black!35, rounded corners=2pt, fill=white] (2.0,-0.95) rectangle (15.3,-2.8);
\foreach \y/\lab in {-1.42/with the instruction, -2.02/without (for guidance)} {
  \node[note, anchor=east, text=black!80] at (8.05,\y) {\lab};
  \foreach \j in {0,...,17}
    \draw[cTokens!85!black, fill=cTokens!30, line width=0.3pt] (8.2+\j*0.27,\y-0.15) rectangle ++(0.27,0.30);
}
\draw[cBranches, line width=0.9pt, decorate, decoration={brace, amplitude=3pt, mirror}]
  (5.0,-1.22) -- (5.0,-2.22);
\node[note, text=cBranches, anchor=east] at (4.85,-1.72) {\textbf{2 guidance}\\\textbf{branches}};
\node[note, text=cTokens!70!black, anchor=north] at (8.65,-2.3)
  {each bar: \textbf{one forward pass} of the transformer over all \textbf{tokens} (text, noisy image, input photo)};
\node[note, text=cHard!80!black, anchor=west] at (13.3,-1.72) {\textbf{run on}\\\textbf{the GPU}};
\node[anchor=north, font=\small] at (8.65,-3.05) {$\displaystyle
  T \;\approx\;
  \textcolor{cCache}{\overbrace{\textcolor{black}{
    \textcolor{cSteps}{\underbrace{N_{\text{steps}}}_{40\;\mid\;50}} \times
    \textcolor{cBranches}{\underbrace{N_{\text{branches}}}_{2\;\mid\;2}}}}^{\text{forward passes: } 80\;\mid\;100}}
  \times
  \textcolor{cTokens!70!black}{\underbrace{C_{\text{forward}}(\text{tokens},\ \text{precision})}_{\approx 1.0\,\text{s}\;\mid\;\approx 0.5\,\text{s}}}
  \;\big/\; \textcolor{cHard!80!black}{\text{hardware}}$};
\fill[black!7, rounded corners=2pt] (0,-5.1) rectangle (17.3,-5.55);
\node[anchor=west, font=\footnotesize, inner sep=0pt] at (0.15,-5.325)
  {\textbf{1.\ Compute less (training-free)}\quad{\scriptsize\itshape four families, each reducing one
  factor of the formula; the weights are unchanged}};
\foreach \i/\c/\h/\s/\b in {
  0/cSteps/{Fewer steps}/{same sampler, fewer denoising steps}/{\textbf{step reduction}$^{\dagger}$\\\textit{(the control)}\\ReAL$^{\dagger}$ \textit{(adaptive)}},
  1/cCache/{Skipped passes (caching)}/{some passes, or parts of them, taken from a cache}/{TeaCache$^{\dagger}$, cache-dit$^{\dagger}$,\\TaylorSeer$^{\dagger}$, MagCache$^{\dagger}$,\\SpecKCast, CacheScope$^{\dagger}$},
  2/cBranches/{Fewer guidance branches}/{one branch instead of two in some steps}/{truncation$^{\dagger}$, interval$^{\dagger}$,\\adaptive$^{\dagger}$, early-step skip$^{*}$,\\RA-CFGCache},
  3/cTokens/{Fewer tokens per pass}/{fewer tokens in some forward passes}/{RegionE$^{\dagger}$, SpotEdit,\\SpecEdit, FreezePlan,\\RefAdapt-DiT, MrFlow,\\text length limit$^{\ddagger}$}}
{
  \pgfmathsetmacro{\xa}{\i*4.375}
  \draw[\c!70, rounded corners=3pt, line width=0.6pt, fill=white] (\xa,-5.68) rectangle ++(4.175,-3.05);
  \begin{scope}
    \clip[rounded corners=3pt] (\xa,-5.68) rectangle ++(4.175,-3.05);
    \fill[\c!22] (\xa,-5.68) rectangle ++(4.175,-0.5);
    \fill[\c] (\xa,-5.68) rectangle ++(4.175,-0.09);
  \end{scope}
  \node[title, text width=4.0cm] at (\xa+2.0875,-5.95) {\h};
  \node[saves, anchor=north, text width=3.9cm] at (\xa+2.0875,-6.3) {\s};
  \draw[\c!45, line width=0.4pt] (\xa+0.35,-7.02) -- ++(3.475,0);
  \node[meth, text width=4.0cm] at (\xa+2.0875,-7.14) {\b};
}
\foreach \xa/\w/\c/\h/\b in {
  0/12.925/cHard/{2.\ Execution and precision\quad{\normalfont\scriptsize\itshape the same computation, executed faster or at lower precision}}/{\textit{faster:} compilation$^{\dagger}$, attention kernel$^{\dagger}$, one GPU per guidance branch$^{\dagger}$, sequence parallel\\\textit{lower precision:} INT8$^{\dagger}$ and FP8$^{\dagger}$ quantization},
  13.125/4.175/cDist/{3.\ Different weights}/{distilled models$^{\dagger}$\\{\scriptsize\itshape measured, not counted}}}
{
  \draw[\c!70, rounded corners=3pt, line width=0.6pt, fill=white] (\xa,-8.9) rectangle ++(\w,-1.45);
  \begin{scope}
    \clip[rounded corners=3pt] (\xa,-8.9) rectangle ++(\w,-1.45);
    \fill[\c!22] (\xa,-8.9) rectangle ++(\w,-0.5);
    \fill[\c] (\xa,-8.9) rectangle ++(\w,-0.09);
  \end{scope}
  \node[title, text width=\w cm-0.2cm] at (\xa+\w/2,-9.17) {\h};
  \node[meth, text width=\w cm-0.2cm] at (\xa+\w/2,-9.52) {\b};
}
\end{tikzpicture}
\caption{Where the time of one edit goes, and the methods under study, grouped in three levels by
how they act on the cost formula. \emph{Top:} the model runs $N_{\text{steps}}$ denoising steps;
each step evaluates the transformer once per guidance branch, over all tokens. \emph{Middle:} the
main term of the cost formula (Eq.~\eqref{eq:cost}); under the braces, the value of each factor for the original
\model{} $\mid$ \flux{} (Table~\ref{tab:models}). \emph{Bottom:} (1) four training-free families
compute less, each by reducing one factor, and each is shown in the color used for it in the
speed--quality figures; (2) execution and precision run the same computation faster or at lower
precision; (3) the distilled models have different weights, which remove guidance branches as well
as steps, and are measured but not counted among the methods. All methods except the text length
limit were measured on \model{}; $\dagger$ marks those also measured on \flux{}, $\ddagger$ the one
measured on \flux{} only, and $*$ our own variant (skipping guidance in the first steps). Step reduction is the control of the
same-speed comparison (Section~\ref{sec:control}).}
\label{fig:taxonomy}
\end{figure*}

\begin{table*}[tp]
\centering
\caption{Methods under study, by level and, within the first level, by the cost factor they reduce
(described in Table~\ref{tab:taxonomyfull}). \emph{Source}: S option of the original pipeline;
W released weights; O adapted from the authors' code; P implemented from the paper; V our own variant;
R included in the runtime; R$^{+}$ runtime implementation with our per-branch correction (MagCache
on both models, the other three caches on \flux{} only).
\emph{In}: D Diffusers pipeline, R vLLM-Omni runtime. \emph{Evaluated on}: the evaluation sets on
which the method was run on \model{} (Qwen) and \flux{} (FLUX); D development set, C confirmation
set, -- not run. CacheScope, RA-CFGCache, RegionE, FreezePlan and MrFlow were also run on a separate
test set on \model{} (Section~\ref{app:qwentest}).}
\label{tab:taxonomy}
\footnotesize
\setlength{\tabcolsep}{5pt}
\begin{tabular}{@{}lllcll@{}}
\toprule
  & & & & \multicolumn{2}{c}{Evaluated on} \\
\cmidrule(l){5-6}
Family & Method & Source & In & Qwen & FLUX \\
\midrule
\multicolumn{6}{@{}l}{\emph{1. Compute less (training-free)}} \\
Steps & Step reduction (the control) & S & D & D\,C & D\,C \\
 & ReAL~\cite{real} & P & D & D\,C & D\,C \\
\cmidrule(l){2-6}
Caching & TeaCache~\cite{teacache} & R, R$^{+}$ & R & D\,C & D\,C \\
  & cache-dit~\cite{cachedit} & R, R$^{+}$ & R & D\,C & D\,C \\
 & TaylorSeer~\cite{taylorseer} & R, R$^{+}$ & R & D\,C & D\,C \\
 & MagCache~\cite{magcache} & R, R$^{+}$ & R & D & D\,C \\
 & SpecKCast~\cite{speckcast} & P & D & D & -- \\
 & CacheScope~\cite{cachescope} & P & D & D\,C & D\,C \\
\cmidrule(l){2-6}
Guidance & Guidance truncation~\cite{stepag} & P & D & D\,C & D\,C \\
branches & Guidance interval, placement~\cite{guidanceinterval} & P & D & D & D \\
 & Adaptive guidance~\cite{adaptiveguidance} & P & D & D\,C & D\,C \\
 & Skipping guidance in the first steps (our variant) & V & D & D & -- \\
 & RA-CFGCache~\cite{racfgcache} & O & D & D\,C & -- \\
\cmidrule(l){2-6}
Tokens & RegionE~\cite{regione} & O & D & D\,C & D\,C \\
 & SpotEdit~\cite{spotedit} & P, O & R & D\,C & -- \\
 & SpecEdit~\cite{specedit} & P & R & D & -- \\
 & FreezePlan~\cite{freezeplan} & P & D & D\,C & -- \\
 & RefAdapt-DiT~\cite{refadapt} & P & D & D & -- \\
 & MrFlow~\cite{mrflow} & O & D & D & -- \\
 & Text length limit & S & R & -- & D \\
\midrule
\multicolumn{6}{@{}l}{\emph{2. Execution and precision}} \\
Execution & Compilation & R & R & D\,C & D\,C \\
 & Attention kernel & R & R & D & D \\
 & Branch parallel (two GPUs) & R & R & D\,C & D\,C \\
 & Sequence parallel~\cite{xdit} & R & R & D & -- \\
\cmidrule(l){2-6}
Precision & FP8, INT8 & R & R & D & D (INT8: D\,C) \\
\midrule
\multicolumn{6}{@{}l}{\emph{3. Different weights}} \\
Distillation & Distilled model~\cite{qwenlightning,fluxklein} & W & D & D\,C & D\,C \\
\bottomrule
\end{tabular}
\end{table*}

\section{Methods under Study}
\label{sec:taxonomy}

We apply the protocol of Section~\ref{sec:protocol} to published methods at the three levels of
Section~\ref{sec:intro} (Figure~\ref{fig:taxonomy}, Table~\ref{tab:taxonomy}). The first level
consists of four training-free families that compute less and leave the weights unchanged, one for
each factor of Eq.~\eqref{eq:cost} that they reduce: fewer steps, caching, fewer guidance branches
and fewer tokens per forward pass. The second level, execution and precision, runs the same
computation faster or at lower numerical precision. The third level, distillation, replaces the
weights, so a distilled model is another model, which we measure but do not count among the
methods. Step reduction, the first entry, is evaluated as a method in its own right and also serves
as the control of Section~\ref{sec:control}. Because the factors multiply, methods that reduce
different factors can be combined, and the second level applies on top of any of them
(Sections~\ref{sec:combination} and~\ref{sec:onegpustack}). This decomposition motivates combinations, but interactions in execution cost and edit quality must be measured rather than inferred from standalone speedups.

\paragraph{Relation to surveys.} Surveys of efficient diffusion models do not share one
classification~\cite{diffsurveyyang,effsurveyma,effsurveyshen,videoeffsurvey,accelsurveygao}. Our
first level is split by cost factor, much as \citet{accelsurveygao} separate sampling steps,
sparse computation and caching. Its first family, fewer steps, corresponds to the training-free
samplers of \citet{diffsurveyyang} and \citet{effsurveyma}. The second level joins quantization, which
surveys file under compression, with system optimization~\cite{effsurveyshen,accelsurveygao}. The reason is that INT8
quantization keeps the computation graph and, like compilation, can be combined with any setting. The
third level is the training-based step distillation, which surveys place under sampling or treat as
a category of its own~\cite{diffsurveyyang,videoeffsurvey}. Existing surveys have no category
for reducing guidance branches: they count the extra classifier-free-guidance pass inside the
number of function evaluations and file the methods that remove it under step
distillation~\cite{guidancedistill} or caching~\cite{fastercache}, or mention guidance-free
training only as future work~\cite{effsurveyshen}; training-free methods that only shorten or
skip guidance~\cite{adaptiveguidance,guidanceinterval} are not covered. Our cost formula keeps the
number of branches as a separate factor, so these methods form a category of their own.

\paragraph{Scope.} The list is not exhaustive. It contains the reduced step counts and the released
distilled weights of each model, every acceleration option of the runtime, published methods that we
implemented from the paper or adapted from the authors' code, and one variant of our own. All of
them are run through one toolkit with the same samples, seeds, timing and evaluators. On \flux{} we
measured the built-in options, the settings and caches of the runtime, the guidance schedules, and
one adapted method from each family that needs its own controller: ReAL, CacheScope and RegionE. The
confirmation set contains the main configurations of every factor on both models. Implementation
notes are given in Section~\ref{app:methods}, and the main points follow.

\paragraph{Steps.} Step reduction changes one argument of the original pipeline. ReAL has no
public code. We implemented it from its paper as a wrapper around the scheduler step and the forward
pass, and also ran it with its published thresholds. On the newer models, this family also
includes three second-order samplers (paragraph ``Methods on the newer models'' below).

\paragraph{Caching.} These methods keep the step count and replace some forward passes by estimates
computed from earlier passes. They differ in the signal that triggers a full pass and in whether the
skipped output is copied or extrapolated. TeaCache, cache-dit, TaylorSeer and MagCache are included
in the runtime. With guidance, a cache needs a separate state for each branch. On \model{}, the
runtime keeps separate states for the first three caches but not for MagCache. On \flux{} it does so
for none of the four, and its MagCache for \flux{} also discards the cached residual on skipped
calls. We measured the caches as released and with a correction that gives each branch its own state
(R$^{+}$). The correction is loaded as an extension and does not modify the runtime, and the
corrected MagCache was re-calibrated for each branch. SpecKCast and CacheScope have no public code
and were implemented from their papers, CacheScope on top of the official code of
DiCache~\cite{dicache}.

\paragraph{Guidance branches.} Guidance truncation, guidance intervals and adaptive guidance share
one controller that decides at every step whether the negative branch is computed. Skipping guidance
in the first steps is our own variant of the same controller. In the
early steps, it replaces the output of the negative branch by the analytic velocity back to the
source latent, so that the second forward pass is not computed. This variant degrades the output
severely ($\dO$ of $-1.95$ and $-5.07$ at \x{1.07} and \x{1.16} on the development set;
Table~\ref{tab:all}). RA-CFGCache was adapted from its official code.

\paragraph{Tokens.} RegionE and MrFlow were adapted from their official code. The code of RegionE
supports an earlier model version at 28 steps, so we re-fitted its decay factors for 40 and 50
steps. The code of MrFlow covers text-to-image generation only, so the handling of the reference
image is ours. SpotEdit is implemented as a runtime plug-in that follows its paper and the authors'
reference code. SpecEdit, FreezePlan and RefAdapt-DiT have no public code and were implemented from
their papers. The SpecEdit paper leaves several operators unspecified, so our implementation should
not be regarded as a reproduction of the authors' system.

\paragraph{Execution and precision.} Compilation, the attention kernel, two forms of multi-GPU
parallelism, and FP8 and INT8 quantization are options of the runtime~\cite{vllmomni}. They leave
the algorithm unchanged and can be combined with any step count. On the A800, which has no native
FP8 arithmetic, the runtime falls back to weight-only FP8.

\paragraph{Distilled models.} The released distilled models (Section~\ref{sec:models}) are the
only entries that involve training, which was done by their authors, and they also remove the
guidance branch. We treat them as other models, without a same-speed control
(Section~\ref{sec:control}).

\paragraph{Thresholds and correctness.} Where a paper publishes thresholds, we report the published
setting whenever it runs on the model and, separately, a setting re-calibrated on the images listed
in Section~\ref{app:tuning}; the tables indicate which setting is used. Every method passes the
identity check (Section~\ref{sec:passthrough}) on all 44 development samples
(Table~\ref{tab:passthrough}). Where the source code was available, we also compared our
implementations with it (Section~\ref{app:repro}). Each method marked O, P or V in the four families
of the first level is implemented as a \emph{controller}, that is, a wrapper around the forward pass of the
transformer that decides which passes are computed. A controller assumes that it is the only one, so
in the comparison of methods only one of them is active at a time (Section~\ref{sec:combination});
the stacking study runs several under a joint design (Section~\ref{sec:stackbuild}).

\paragraph{Methods on the newer models.} Table~\ref{tab:taxonomy} covers the two main models, and
part of the list was adapted to the newer ones. On \qtwo{}, we measured step reduction, the two
built-in settings and the distilled Turbo weights, and adapted seven training-free methods: the
second-order samplers UniPC~\cite{unipc}, DPM-Solver++(2M)~\cite{dpmsolverpp} and Heun's
method~\cite{edm}, which change only the update rule on the step grid of the model, ReAL, the
FirstBlockCache and TaylorSeer caches of the Diffusers library, and FreezePlan. Of
\QnewDevSettings{} settings screened on the 44 development images, 15 between \x{3.4} and \x{5.2}
were run on the confirmation set. On \fthree{}, we adapted UniPC, FirstBlockCache with one state
per guidance branch, and guidance in the first 25 or 10 of the 50 steps, nine settings in all.
RegionE was not adapted to \fthree{}, whose transformer first processes each kind of token in
separate blocks and would need a new forward path for region-aware computation. The identity
settings of the adapted methods reproduce their reference output byte for byte on the 44
development images (Section~\ref{app:newerchecks}).

Section~\ref{sec:analysis} first compares the individual factors on \model{} with step reduction at similar measured latency. The following sections test combinations and a one-GPU stack. Section~\ref{sec:fluxbase} then examines which individual findings transfer to \flux{}; Section~\ref{sec:newer} repeats a subset of the comparisons on the two newer models.
\section{Protocol and Method Details}
\label{app:setup}

This section provides details for Sections~\ref{sec:protocol} and~\ref{sec:taxonomy}: timing and
reference models, the images used for calibration, the agreement and noise of the judges, the speed
matching of the same-speed comparison, the coverage of the identity check, the configurations
that failed or were not run, and a description of each
method and its implementation. The LPIPS values on the development set are listed in
Table~\ref{tab:all}.

\subsection{Timing, reference models and profiling}
\label{app:timing}

A profiler run on one image of \model{} (gedit-0031) attributes 98.6\% of the time of the original
model to the transformer. Each of the 80 forward passes takes about 1.0\,s and processes 4{,}100
target tokens, 4{,}100 reference tokens and about 185 text tokens. \flux{} was not profiled; its
time per forward pass in Table~\ref{tab:models} is the median time of the original model divided by
100. In addition to the PSNR in Table~\ref{tab:models}, the runtime reference differs from the
original model by an LPIPS of 0.022 (SSIM 0.974) on \model{} and by an LPIPS of 0.004 on \flux{}.

For \model{}, the reference time is the median time of the original model on the
development set (80.23\,s). The stacking study
(Section~\ref{sec:onegpustack}) instead uses the median time of the original model on the same images and seed. The original model, run again on the 220 confirmation samples, has a
median of 79.65\,s, which is 0.7\% lower. The other speedups of \model{} on this set are therefore
overstated by this amount for methods and controls alike, which leaves their ratio unchanged. For
\flux{}, the reference time is the median of the original model on the same set (52.65\,s and
51.41\,s). Because the server is shared, long runs measure the original model again on eight
development images to detect drift. The two stored repetitions (28 October and 14 November, on two
other GPUs) reproduce the eight images byte for byte, and their median times differ by $+0.9$\% and
$-0.4$\% from that of the same eight samples in the reference run. The identity-check runs of four
Diffusers controllers (Section~\ref{app:passthrough}), made on three GPUs four weeks after the
reference run, reproduce all 44 images and have median times of 80.27 to 81.01\,s.

\subsection{Images used for calibration}
\label{app:tuning}

Thresholds and variants were chosen on the development set, with the following exceptions. All
exceptions used speed and PSNR only, and no judge score. The thresholds of ReAL were chosen on eight
samples of the confirmation set on both models (six held-out samples and two from the test set). The
corrected MagCache was calibrated on four confirmation samples (gedit-0041, 0123, 0529 and 1046; two
held-out and two from the test set), on \flux{} for the confirmation runs and on \model{} for the
development-set runs. These are the English samples of four photos whose Chinese samples are among
the eight samples of ReAL. The calibration images of CacheScope, RegionE and RA-CFGCache lie outside
the confirmation set on both models. RefAdapt-DiT and SpecKCast, two methods that are reported on
the development set of \model{} only, also took calibration images from the confirmation set. In
total, 11 held-out samples (9 photos) and 5 test samples (3 photos) were used to calibrate a method or to check a calibration,
and none of them by one of the five methods of Table~\ref{tab:test}. The held-out part is therefore
unaffected for every configuration in the confirmation tables except ReAL on both models and the
corrected MagCache on \flux{}.

For ReAL, the held-out results without the photos of its calibration samples are given in
Sections~\ref{app:qwensteps} and~\ref{app:fluxconfirm}. For the corrected MagCache on \flux{}, we
removed both samples of the two held-out calibration photos, which leaves 128 held-out samples (64
photos), and recomputed $\dO$ on the held-out images with the photo-level bootstrap of
Section~\ref{sec:rule}. The result is $-0.01$ [$-0.09$, $+0.06$] with 46 forward passes and $+0.05$
[$-0.03$, $+0.14$] with 36, both equivalent, as on all 132 held-out samples ($-0.02$ [$-0.10$,
$+0.05$] and $+0.05$ [$-0.03$, $+0.13$]).

\subsection{Judge agreement and noise}
\label{app:judgenoise}

\paragraph{Scoring of EditScore.} EditScore answers two prompts with two numbers each on a scale
from 0 to 25, which are divided by 2.5: prompt following and consistency for the edit, and
naturalness and the absence of artifacts for the output image alone. As in the official
implementation, perceptual quality is the smaller of the last two, and the overall score combines it
with the smaller of the first two (Section~\ref{sec:axes}). The judge writes its reasoning before
the numbers, and we keep the full answers of every judge pass.

\paragraph{Agreement with expert labels.} Table~\ref{tab:judges} gives the agreement of both judges with expert labels. The 3{,}506 pairs of the
VCReward-Bench~\cite{geditbenchv2} are labeled for visual consistency only. On these pairs, a single PVC judgment agrees with the experts on 0.80--0.82 of the pairs. When
both presentation orders are required to agree, the judge reaches a decision on about 80\% of the
pairs and agrees with the experts on 0.88 of those. Counted over all pairs, with ties as errors, the
agreement is 0.70--0.72. Combining the two seeds, so that a pair has a verdict when the two orders
agree in at least one seed and the seeds do not conflict, gives a verdict on 90\% of the pairs and
an agreement of 0.78 over all pairs.

For overall quality, we use two other sets: the 1{,}238 overall pairs of
EditScore's EditReward-Bench~\cite{editscore} and the 822 editing pairs of MMRB2~\cite{mmrb2} with one input
image. EditScore agrees with the experts on 0.73 and 0.64 of them. Some inputs of EditReward-Bench
are also in GEdit-Bench; without them, 490 pairs remain and the agreement is 0.78 [0.71, 0.84].
None of these sets contains pairs as similar as an original and an accelerated output.

\begin{table*}[tp]
\centering
\caption{Agreement of the two local judges with expert labels, with 95\%
intervals where recorded. Unless stated otherwise, agreement is counted over all pairs, and a pair
without a verdict counts as an error.}
\label{tab:judges}
\small
\begin{tabular}{@{}lc@{}}
\toprule
Check & Agreement \\
\midrule
\multicolumn{2}{@{}l}{\emph{Labels of visual consistency: VCReward-Bench, 3{,}506 pairs}} \\
PVC, single judgment (seed 42 / seed 1042) & 0.82 [0.81, 0.83] / 0.80 [0.78, 0.81] \\
PVC, both orders agree, counted over all pairs (seed 42 / seed 1042) & 0.72 [0.70, 0.73] / 0.70 [0.68, 0.71] \\
PVC, both orders agree, among pairs with an outcome ($\approx$80\%) & 0.88 \\
PVC, both orders agree, verdicts of the two seeds combined (see text) & 0.78 [0.76, 0.79] \\
EditScore overall $O$ (4 seeds, higher wins) & 0.67 [0.65, 0.68] \\
EditScore consistency sub-score (4 seeds) & 0.61 [0.60, 0.63] \\
Always choosing the first image & 0.56 \\
\midrule
\multicolumn{2}{@{}l}{\emph{Labels of overall quality}} \\
EditScore overall $O$, EditReward-Bench, 1{,}238 pairs (4 seeds) & 0.73 [0.69, 0.77] \\
EditScore overall $O$, MMRB2, 822 pairs (4 seeds) & 0.64 [0.60, 0.67] \\
\bottomrule
\end{tabular}
\end{table*}

The judges are not bit-reproducible. For images that are byte-identical to those of the original
model, the per-sample difference between two scorings with four seeds each has a standard deviation
of 0.13 to 0.14. The 44 development samples were generated again in the confirmation runs as
byte-identical images and judged again. Their configuration means differ from the development-set
means by $+0.009$ on average (standard deviation 0.032, largest difference 0.068, over 26
configurations of \model{}), and the outcome differs for 3 of them (the 8-step distilled model,
FreezePlan and SpotEdit). Re-scoring one configuration (step reduction to 20 steps on the
development set, 44 samples and four seeds) with identical inputs and seeds changed 68 of the 176
individual EditScore outputs, while its mean overall score moved by only 0.026 (8.615 to 8.589).

Three runs whose outputs are byte-identical to those of the original model, and which were judged
independently on the development set, show the size of this noise for a whole configuration: an
identity-check run on \model{} ($\dO=+0.01$ [$-0.02$, $+0.05$]), an identity-check run on \flux{}
($+0.02$ [$-0.01$, $+0.05$]), and ReAL on \flux{} with its published thresholds, which never trigger
on that model ($0.00$ [$-0.03$, $+0.02$], with a prompt-following warning, $-0.04$ [$-0.08$,
$-0.005$]). Likewise, the runtime reference is equivalent on both models ($\dO=-0.04$ [$-0.12$,
$+0.03$] on \model{} and $-0.01$ [$-0.07$, $+0.05$] on \flux{}) and has a perceptual-quality warning
on \model{}. The 44 test samples of CacheScope with 20 forward passes on \model{} were judged in two
separate evaluations of byte-identical images (all 44 candidates and references are identical). They
gave $\dO=-0.10$ [$-0.21$, $-0.001$] (resampling samples) and
$-0.17$ [$-0.31$, $-0.06$] (resampling photos), both worse. The difference of 0.07 in the mean is
therefore caused by the judge.

\subsection{Speed matching of the same-speed comparison}
\label{app:control}

The control of a configuration with speedup $s$ is step reduction with $\operatorname{round}(N/s)$
steps (Section~\ref{sec:control}). Tables~\ref{tab:confirmplain} and~\ref{tab:fluxbconfirmplain}
list every pair with both speedups. For the distilled models, $\operatorname{round}(N/s)$ is 2 or 4
steps, which we did not run (on \model{}, Lightning at 4 and 8 steps is \x{3.8} and \x{2.0} faster
than step reduction to 8 steps; on \flux{}, the 4-step model is \x{3.7} faster). On \model{}, the
two comparisons with the largest difference in speed are CacheScope with 20 forward passes against 11
steps (ratio 1.04) and SpotEdit against 15 steps (1.03). On \flux{}, they are ReAL with 22 forward
passes against 12 steps and RegionE at 28 steps against 11 steps (both 1.05).

Table~\ref{tab:controlsteps} gives the results of the step counts that were run only as controls.
On \model{}, step reduction to 11 steps (\x{3.59}) is equivalent on all images, with a
perceptual-quality warning.
On \flux{}, step reduction to 11 steps (\x{4.48}) is worse on all images and equivalent on the
held-out images, which is consistent with the limit of 12 steps, and the other seven step counts are
equivalent. These runs are not among the configurations that the report counts or summarizes.
If the control were instead the step count of closest measured speed among those of the main
evaluation, a method and its control would differ in speed by up to 9\%. Twelve controls would
change (2 on \model{} and 10 on \flux{}), and one comparison would be classified differently:
compilation on \flux{} is below step reduction to 40 steps ($-0.06$ [$-0.11$, $-0.004$]) but
indistinguishable from step reduction to 42 steps.

\begin{table*}[tp]
\centering
\caption{Step counts that were run only as controls (confirmation set, 220 images), with columns as
in Table~\ref{tab:confirm}. Each is $\operatorname{round}(N/s)$ for at least one method of
Tables~\ref{tab:confirmplain} and~\ref{tab:fluxbconfirmplain}.}
\label{tab:controlsteps}
\scriptsize
\setlength{\tabcolsep}{3.5pt}
\begin{tabular}{@{}lrrlrl@{\hspace{3pt}}ll@{}}
\toprule
 & & & \multicolumn{3}{c}{All 220 images} & \multicolumn{2}{c}{Held-out (132 images)} \\
Configuration & Speedup & PSNR (dB) & $\dO$ [90\% CI] & PVC & Outcome & $\dO$ [90\% CI] & Outcome \\
\midrule
\emph{\model{}} &&&&&&& \\
\quad Step reduction, 11 steps & \x{3.59} & 25.2 & $-0.07$ [$-0.15$, $+0.01$] & $-0.07$ & equivalent\textsuperscript{PQ} & $-0.04$ [$-0.12$, $+0.05$] & equivalent\textsuperscript{PVC} \\
\quad Step reduction, 33 steps & \x{1.21} & 36.0 & $+0.01$ [$-0.04$, $+0.06$] & $0.00$ & equivalent & $+0.03$ [$-0.01$, $+0.08$] & equivalent \\
\midrule

\emph{\flux{}} &&&&&&& \\
\quad Step reduction, 11 steps & \x{4.48} & 26.3 & $-0.15$ [$-0.24$, $-0.06$] & $-0.02$ & worse\textsuperscript{PQ} & $-0.08$ [$-0.19$, $+0.02$] & equivalent\textsuperscript{PQ} \\
\quad Step reduction, 22 steps & \x{2.25} & 31.1 & $-0.02$ [$-0.08$, $+0.05$] & $-0.02$ & equivalent\textsuperscript{PQ} & $+0.01$ [$-0.08$, $+0.10$] & equivalent \\
\quad Step reduction, 26 steps & \x{1.89} & 32.6 & $-0.01$ [$-0.09$, $+0.07$] & $-0.02$ & equivalent & $+0.04$ [$-0.05$, $+0.16$] & equivalent \\
\quad Step reduction, 29 steps & \x{1.71} & 33.8 & $-0.02$ [$-0.08$, $+0.05$] & $-0.02$ & equivalent & $+0.01$ [$-0.07$, $+0.09$] & equivalent \\
\quad Step reduction, 32 steps & \x{1.57} & 35.4 & $-0.01$ [$-0.06$, $+0.05$] & $+0.02$ & equivalent & $0.00$ [$-0.07$, $+0.07$] & equivalent \\
\quad Step reduction, 37 steps & \x{1.36} & 36.3 & $+0.01$ [$-0.05$, $+0.07$] & $+0.01$ & equivalent & $+0.01$ [$-0.07$, $+0.10$] & equivalent \\
\quad Step reduction, 38 steps & \x{1.31} & 36.1 & $+0.04$ [$-0.02$, $+0.11$] & $-0.01$ & equivalent & $+0.03$ [$-0.06$, $+0.14$] & equivalent \\
\quad Step reduction, 42 steps & \x{1.17} & 39.0 & $0.00$ [$-0.06$, $+0.05$] & $0.00$ & equivalent & $+0.05$ [$-0.03$, $+0.14$] & equivalent \\
\bottomrule

\end{tabular}
\end{table*}

At 20 steps, the runtime is faster than Diffusers by a factor of 1.05 on \model{} (\x{2.09} compared
with \x{1.99}) and 1.14 on \flux{} (\x{2.81} compared with \x{2.47}). Table~\ref{tab:runtimectrl}
estimates the effect of this gain on the fidelity comparison for the five settings of the
corrected runtime caches on \flux{}. We assume that the factor of 1.14 holds at every step count. A step-reduction run in the
runtime at the speed of the method then corresponds to a Diffusers run at $1/1.14$ of that speed,
and we interpolate its PSNR linearly in log-speed on the step-reduction curve of the confirmation
set. This is an estimate and not a measurement. The measured comparison with step reduction in the
runtime is given in Table~\ref{tab:rtcontrol} in Section~\ref{sec:fluxbase}.

\begin{table*}[tp]
\centering
\caption{Estimated effect of the speed gain of the runtime on the fidelity advantage of the
corrected runtime caches on \flux{} (confirmation set, PSNR to the original model in dB). ``Gain''
is the estimated amount by which a runtime control of the same speed would be closer to the original
model than the Diffusers control (see text). The step-reduction curve includes the step counts of Table~\ref{tab:controlsteps}, and the three columns are rounded separately.}
\label{tab:runtimectrl}
\small
\begin{tabular}{@{}lccccc@{}}
\toprule
Method & Speedup & PSNR & Diffusers control (PSNR) & Advantage & Gain; advantage after \\
\midrule
TeaCache, corrected & \x{2.04} & 34.7 & 25 steps (32.0) & $+2.6$ & 1.2; $+1.4$ \\
cache-dit, corrected & \x{2.24} & 32.0 & 22 steps (31.1) & $+0.9$ & 1.1; $-0.3$ \\
TaylorSeer, corrected & \x{1.93} & 35.1 & 26 steps (32.6) & $+2.4$ & 1.3; $+1.1$ \\
MagCache, corr., 46 passes & \x{2.46} & 32.8 & 20 steps (30.1) & $+2.7$ & 1.4; $+1.4$ \\
MagCache, corr., 36 passes & \x{3.12} & 31.2 & 16 steps (29.0) & $+2.3$ & 1.0; $+1.3$ \\
\bottomrule
\end{tabular}
\end{table*}

\subsection{Coverage of the identity check}
\label{app:passthrough}

Table~\ref{tab:passthrough} lists, for each method that we implemented or adapted, the number of
development samples for which the run with acceleration disabled is recorded as byte-identical to
its reference (the original model in Diffusers, or the runtime reference in the runtime). Every entry
covers all 44 samples. A method is disabled by its own switch, by a threshold that never triggers,
or, for SpotEdit and SpecEdit, by a mode in which the plugin is loaded and every token is computed.
The entries marked with $^{*}$ were completed in separate runs after the main experiments and are
compared with the reference images of the main experiments. Where a method records its forward
passes, these runs computed all of them (80 per sample on \model{} and 100 on \flux{}). Runtime
settings that we did not implement are not covered, with the exception of the two-GPU guidance
setting.

\begin{table*}[tp]
\centering
\caption{Coverage of the identity check (development set, 44 samples). $^{*}$: completed after the
main experiments.}
\label{tab:passthrough}
\footnotesize
\setlength{\tabcolsep}{4pt}
\begin{tabular}{@{}llp{7.6cm}@{}}
\toprule
Model & Method & Byte-identical samples on record \\
\midrule
\model{} & Guidance controller & 44 of 44 (shared by truncation, interval, adaptive guidance and the
early-step skip) \\
 & ReAL, FreezePlan, SpecKCast & 44 of 44 \\
 & RefAdapt-DiT & 44 of 44, against its base, the 8-step Lightning model \\
 & RegionE, MrFlow, RA-CFGCache, CacheScope & 44 of 44$^{*}$ \\
 & SpotEdit, SpecEdit & 44 of 44$^{*}$, against the runtime reference, with every token computed \\
 & MagCache, corrected & 44 of 44$^{*}$, against the runtime reference, with a threshold that never
triggers \\
 & Two-GPU guidance (runtime) & 44 of 44, against the runtime reference \\
\midrule
\flux{} & ReAL, CacheScope, RegionE & 44 of 44 \\
 & TeaCache, corrected & 44 of 44 with a threshold of 0.10, which never triggers \\
 & MagCache, cache-dit and TaylorSeer, corrected & 44 of 44$^{*}$, against the runtime reference, with
a threshold that never triggers \\
 & Adaptive guidance, guidance interval & 44 of 44$^{*}$, with a threshold that never triggers \\
 & Guidance truncation & 44 of 44$^{*}$, with guidance kept in all 50 steps \\
 & Two-GPU guidance (runtime) & 44 of 44, against the runtime reference \\
\bottomrule
\end{tabular}
\end{table*}

\subsection{Configurations that failed or were not run}
\label{app:notrun}

Table~\ref{tab:notrun} lists the configurations of the toolkit that have no measurement on the A800,
with the reason on record. All of them are options of the runtime. Further methods and settings were
measured only in part. On \model{}, the settings listed at the start of Section~\ref{app:qwendev}
were evaluated on the development set only, and MrFlow and SpecKCast on the
development set and the separate test set only; the corrected MagCache, SpecKCast and
RefAdapt-DiT were not run on the confirmation set because their calibration images are part of it
(Section~\ref{app:tuning}). On \flux{}, RegionE is the only region-aware method that we adapted;
SpotEdit, SpecEdit, FreezePlan, RefAdapt-DiT, MrFlow, RA-CFGCache, SpecKCast, skipping guidance in the
first steps (our variant) and sequence parallelism were not run. In reference execution,
combinations of two controllers were not measured on either model (Section~\ref{sec:combination}),
and only the two-GPU stack was run on 220 images. The stacking study on \model{} runs controllers
of three families together in deployment-grade execution (Section~\ref{sec:onegpustack}), and
Table~\ref{tab:stacktried} lists its settings that were stopped on the development images.

\begin{table*}[tp]
\centering
\caption{Runtime configurations without a measurement on the A800. \emph{Failed}: the run was
started and ended with an error. \emph{Not run}: the run was not started.}
\label{tab:notrun}
\footnotesize
\setlength{\tabcolsep}{4pt}
\begin{tabular}{@{}lp{5.4cm}lp{6.6cm}@{}}
\toprule
Model & Configuration & Status & Reason on record \\
\midrule
\model{} & Attention kernels other than cuDNN (FlashAttention, FlashInfer, SageAttention,
SageAttention~3 and two kernels downloaded from a hub) & not run & only the cuDNN kernel was
measured on this GPU \\
 & Compilation with static shapes & not run & only compilation with dynamic shapes was measured \\
\midrule
\flux{} & FP8, quantized per component & failed & error when the model is loaded (the runtime
reports linear layers without support for the quantization method); FP8 of the whole transformer was
measured instead \\
\midrule
FLUX.2-klein-9B & SageAttention kernel & failed & not available on this GPU; SageAttention~3 runs,
but falls back to the default kernel \\
(4 steps) & FlashInfer kernel & failed & does not compile (the CUDA~12 headers are missing) \\
 & Two attention kernels downloaded from a hub & not run & they execute downloaded code, which we
did not enable \\
 & FP8, quantized per component & failed & error at initialization; FP8 of the whole transformer was
measured instead \\
 & MagCache & not run & the implementation in the runtime returned noise in an earlier test \\
\bottomrule
\end{tabular}
\end{table*}

\begin{table*}[tp]
\centering
\caption{Description of each method. The source, the backend and the evaluation sets are given in
Table~\ref{tab:taxonomy}.}
\label{tab:taxonomyfull}
\footnotesize
\setlength{\tabcolsep}{4pt}
\begin{tabular}{@{}llp{8.6cm}@{}}
\toprule
Family & Method & What it does \\
\midrule
\multicolumn{3}{@{}l}{\emph{1. Compute less (training-free)}} \\
Steps & Step reduction & fewer steps of the original sampler; the control \\
 & ReAL~\cite{real} & adaptive sampler; one look-ahead evaluation decides how many steps to advance \\
\cmidrule(l){2-3}
Caching & TeaCache~\cite{teacache} & skips a step when the timestep-modulated input has changed little \\
  & cache-dit~\cite{cachedit} & first block as a probe; reuses the other blocks when it barely changes \\
 & TaylorSeer~\cite{taylorseer} & extrapolates cached features instead of copying them \\
 & MagCache~\cite{magcache} & skips steps by a calibrated magnitude ratio of residuals \\
 & SpecKCast~\cite{speckcast} & Kalman forecast of the guided velocity in frequency bands \\
 & CacheScope~\cite{cachescope} & full pass only when a probe signal, normalized by the input movement, accumulates \\
\cmidrule(l){2-3}
Guidance & Guidance truncation~\cite{stepag} & negative branch only in the first $K$ steps \\
branches & Guidance interval, placement~\cite{guidanceinterval} & negative branch only in a window of steps \\
 & Adaptive guidance~\cite{adaptiveguidance} & drops the negative branch once the two predictions agree \\
 & Skipping guidance in the first steps & our variant: analytic velocity back to the source latent in place of the negative branch in the early steps \\
 & RA-CFGCache~\cite{racfgcache} & per-branch residual cache with one joint refresh decision \\
\cmidrule(l){2-3}
Tokens & RegionE~\cite{regione} & after an early stage, computes the edited region only, with cached keys and values for the rest \\
 & SpotEdit~\cite{spotedit} & skips target tokens that have stabilized \\
 & SpecEdit~\cite{specedit} & low-resolution draft, full resolution only where needed \\
 & FreezePlan~\cite{freezeplan} & freezes settled tokens to a one-step estimate, caches the rest conservatively \\
 & RefAdapt-DiT~\cite{refadapt} & reuses reference-image keys and values across steps \\
 & MrFlow~\cite{mrflow} & edits at half resolution, super-resolves, refines in one step \\
 & Text length limit & shorter padded text sequence \\
\midrule
\multicolumn{3}{@{}l}{\emph{2. Execution and precision}} \\
Execution & Compilation & same computation, compiled \\
 & Attention kernel & alternative attention implementation \\
 & Branch parallel & the two guidance branches on two GPUs \\
 & Sequence parallel~\cite{xdit} & token sequence split over two or four GPUs \\
\cmidrule(l){2-3}
Precision & FP8, INT8 & weight (and activation) quantization \\
\midrule
\multicolumn{3}{@{}l}{\emph{3. Different weights}} \\
Distillation & Distilled model~\cite{qwenlightning,fluxklein} & few-step weights of the same family, no guidance branch \\
\bottomrule
\end{tabular}
\end{table*}

\subsection{Methods and their implementation}
\label{app:methods}

Table~\ref{tab:taxonomyfull} describes each entry of Table~\ref{tab:taxonomy}, and the notes below
complete Section~\ref{sec:taxonomy}.

\paragraph{Steps.} ReAL was implemented from its paper as a
wrapper around the scheduler step and the forward pass of the transformer, and then adapted to
\flux{}. Its published thresholds were also run on both models.

\paragraph{Caching.} TaylorSeer in the runtime is an extrapolator on top of the block cache of
cache-dit. The shared-state defect of the runtime caches affects MagCache on \model{} and all four
caches on \flux{}, where MagCache also discards the cached residual on skipped calls because of a
shape mismatch. Our correction gives each branch its own state and, for MagCache on \flux{}, keeps
the residual. The corrected TeaCache, cache-dit and TaylorSeer keep the released thresholds, whereas
the corrected MagCache was re-calibrated for each branch on the images listed in
Section~\ref{app:tuning}. CacheScope uses the probe and the reconstruction of the official code of
DiCache~\cite{dicache}.

\paragraph{Guidance branches.} The variant that skips guidance in the first steps replaces the
output of the negative branch by the velocity $(x_t - z_{\text{src}})/\sigma_t$, which leads
straight back to the source latent. We use it to skip the second forward pass. \citet{rethinkingcfg}
use the same velocity to preserve the source and still compute both passes, so our results do not apply
to their method. The severe degradation of our variant is consistent with their ablation (their Figure~6).

\paragraph{Tokens.} RegionE was adapted line by line from its official code, which supports an
earlier model version and 28 steps. In addition to re-fitting its decay factors for 40 and 50 steps,
we reuse keys and values in the single-stream blocks on \flux{}. SpotEdit follows the behavior of
the authors' reference code by default. RefAdapt-DiT was measured both on top of the 8-step
Lightning model and on the 40-step model with guidance.

\paragraph{Distilled models.} The distilled models are the weights released for each model family:
the Lightning adapter for \model{} and FLUX.2-klein-9B for \flux{}.

\begin{table*}[tp]
\centering
\caption{Results on the confirmation set of \model{} (220 images, 110 photos), sorted by speed. Each
row is one configuration. \emph{Speedup} is relative to the original model. \emph{PSNR} (dB) is
measured against the output of the original model; higher means closer. $\dO$ is the difference in
judge score to the original model, with its 90\% photo-level interval. \emph{PVC} is the net
preference of the pairwise judge; positive values mean that the accelerated image is preferred.
\emph{Outcome} is the classification of Section~\ref{sec:rule}. A superscript on the outcome is a
warning: the 90\% interval of that secondary score (PF prompt following, PQ perceptual quality, PVC
pairwise preference) lies below zero. The two right-hand columns repeat $\dO$ and the outcome on
the 132 held-out images (66 photos; Section~\ref{sec:data}). The rows
``Step reduction'' include the controls of Table~\ref{tab:confirmplain}; two further controls, 11 and
33 steps, are listed in Table~\ref{tab:controlsteps}.}
\label{tab:confirm}
\scriptsize
\setlength{\tabcolsep}{3.5pt}
\begin{tabular}{@{}lrrlrl@{\hspace{3pt}}ll@{}}
\toprule
 & & & \multicolumn{3}{c}{All 220 images} & \multicolumn{2}{c}{Held-out 132 images} \\
\cmidrule(lr){4-6}\cmidrule(l){7-8}
Configuration & Speedup & PSNR (dB) & $\dO$ [90\% CI] & PVC & Outcome & $\dO$ [90\% CI] & Outcome \\
\midrule
Lightning, 4 steps & \x{18.43} & 21.8 & $-0.02$ [$-0.12$, $+0.08$] & $+0.08$ & equivalent & $-0.07$ [$-0.22$, $+0.08$] & uncertain \\
Lightning, 8 steps & \x{9.73} & 22.6 & $-0.10$ [$-0.22$, $+0.01$] & $+0.09$ & uncertain\textsuperscript{PF} & $-0.21$ [$-0.40$, $-0.04$] & worse\textsuperscript{PF,PQ} \\
Step reduction, 8 steps & \x{4.85} & 21.7 & $-0.29$ [$-0.41$, $-0.17$] & $-0.25$ & worse\textsuperscript{PF,PQ,PVC} & $-0.27$ [$-0.42$, $-0.13$] & worse\textsuperscript{PF,PQ,PVC} \\
FreezePlan, second & \x{4.85} & 27.7 & $-0.13$ [$-0.29$, $+0.02$] & $+0.02$ & uncertain & $-0.23$ [$-0.49$, $-0.02$] & worse\textsuperscript{PQ} \\
Step reduction, 10 steps & \x{3.97} & 23.8 & $-0.10$ [$-0.18$, $-0.02$] & $-0.11$ & equivalent\textsuperscript{PQ,PVC} & $-0.06$ [$-0.13$, $+0.02$] & equivalent \\
ReAL, re-calibrated & \x{3.91} & 29.9 & $-0.03$ [$-0.09$, $+0.04$] & $-0.05$ & equivalent\textsuperscript{PQ,PVC} & $-0.03$ [$-0.13$, $+0.07$] & equivalent\textsuperscript{PQ} \\
CacheScope, 20 passes & \x{3.72} & 30.8 & $-0.09$ [$-0.16$, $-0.03$] & $-0.06$ & equivalent\textsuperscript{PQ,PVC} & $-0.05$ [$-0.14$, $+0.03$] & equivalent\textsuperscript{PVC} \\
RegionE, 6-step warm-up & \x{3.38} & 30.8 & $-0.03$ [$-0.11$, $+0.05$] & $0.00$ & equivalent & $-0.03$ [$-0.14$, $+0.09$] & equivalent\textsuperscript{PQ} \\
Step reduction, 12 steps & \x{3.30} & 26.2 & $-0.07$ [$-0.14$, $0.00$] & $+0.01$ & equivalent & $-0.07$ [$-0.17$, $+0.03$] & equivalent \\
CacheScope, 26 passes & \x{2.90} & 34.0 & $+0.05$ [$0.00$, $+0.10$] & $0.00$ & equivalent & $+0.04$ [$-0.04$, $+0.12$] & equivalent \\
Step reduction, 14 steps & \x{2.84} & 27.7 & $0.00$ [$-0.07$, $+0.07$] & $0.00$ & equivalent & $+0.02$ [$-0.06$, $+0.11$] & equivalent \\
RegionE, paper & \x{2.80} & 32.7 & $+0.05$ [$-0.01$, $+0.12$] & $+0.04$ & equivalent & $+0.04$ [$-0.03$, $+0.10$] & equivalent \\
SpotEdit & \x{2.74} & 28.3 & $-0.02$ [$-0.09$, $+0.05$] & $+0.07$ & equivalent & $-0.06$ [$-0.15$, $+0.03$] & equivalent \\
Step reduction, 15 steps & \x{2.67} & 28.3 & $+0.03$ [$-0.03$, $+0.09$] & $-0.03$ & equivalent & $+0.03$ [$-0.05$, $+0.11$] & equivalent \\
RA-CFGCache, default & \x{2.65} & 33.2 & $-0.13$ [$-0.21$, $-0.05$] & $-0.16$ & worse\textsuperscript{PQ,PVC} & $-0.13$ [$-0.27$, $-0.02$] & worse\textsuperscript{PQ,PVC} \\
RA-CFGCache, branch & \x{2.64} & 34.2 & $+0.02$ [$-0.04$, $+0.07$] & $-0.08$ & equivalent\textsuperscript{PVC} & $+0.02$ [$-0.05$, $+0.10$] & equivalent\textsuperscript{PQ,PVC} \\
ReAL, half thresh. & \x{2.52} & 34.0 & $+0.05$ [$0.00$, $+0.10$] & $-0.03$ & equivalent & $+0.08$ [$+0.01$, $+0.15$] & equivalent \\
Step reduction, 16 steps & \x{2.51} & 28.9 & $+0.04$ [$-0.02$, $+0.10$] & $-0.02$ & equivalent & $+0.05$ [$-0.02$, $+0.12$] & equivalent \\
cache-dit & \x{2.26} & 32.7 & $+0.07$ [$+0.02$, $+0.11$] & $+0.07$ & equivalent & $+0.07$ [$+0.01$, $+0.13$] & equivalent \\
TaylorSeer & \x{2.23} & 33.9 & $+0.01$ [$-0.04$, $+0.07$] & $+0.04$ & equivalent & $+0.05$ [$-0.03$, $+0.13$] & equivalent \\
Step reduction, 18 steps & \x{2.22} & 30.1 & $-0.01$ [$-0.06$, $+0.05$] & $-0.05$ & equivalent & $-0.02$ [$-0.10$, $+0.06$] & equivalent \\
Step reduction, 20 steps & \x{2.00} & 31.1 & $+0.01$ [$-0.04$, $+0.06$] & $-0.01$ & equivalent & $+0.02$ [$-0.06$, $+0.09$] & equivalent \\
Step reduction, 22 steps & \x{1.83} & 31.8 & $+0.01$ [$-0.04$, $+0.06$] & $-0.06$ & equivalent\textsuperscript{PVC} & $-0.01$ [$-0.08$, $+0.07$] & equivalent \\
Adaptive guidance & \x{1.83} & 29.2 & $-0.09$ [$-0.27$, $+0.06$] & $+0.12$ & uncertain & $-0.20$ [$-0.47$, $+0.02$] & uncertain \\
TeaCache & \x{1.81} & 32.3 & $+0.01$ [$-0.03$, $+0.06$] & $-0.01$ & equivalent & $+0.04$ [$-0.02$, $+0.10$] & equivalent \\
Step reduction, 25 steps & \x{1.61} & 33.2 & $+0.01$ [$-0.04$, $+0.07$] & $-0.03$ & equivalent & $+0.01$ [$-0.06$, $+0.08$] & equivalent \\
Guidance, first 10 & \x{1.60} & 32.9 & $+0.01$ [$-0.07$, $+0.09$] & $+0.07$ & equivalent & $+0.01$ [$-0.12$, $+0.13$] & equivalent \\
Step reduction, 30 steps & \x{1.34} & 35.2 & $0.00$ [$-0.03$, $+0.04$] & $-0.02$ & equivalent & $+0.02$ [$-0.03$, $+0.07$] & equivalent \\
Guidance, first 20 & \x{1.33} & 38.2 & $-0.02$ [$-0.10$, $+0.05$] & $+0.02$ & equivalent\textsuperscript{PQ} & $-0.04$ [$-0.15$, $+0.07$] & equivalent \\
Compilation & \x{1.23} & 37.1 & $+0.01$ [$-0.03$, $+0.06$] & $+0.02$ & equivalent & $+0.02$ [$-0.05$, $+0.08$] & equivalent \\
\bottomrule

\end{tabular}
\end{table*}

\begin{figure*}[tp]
\centering
\includegraphics[width=\linewidth]{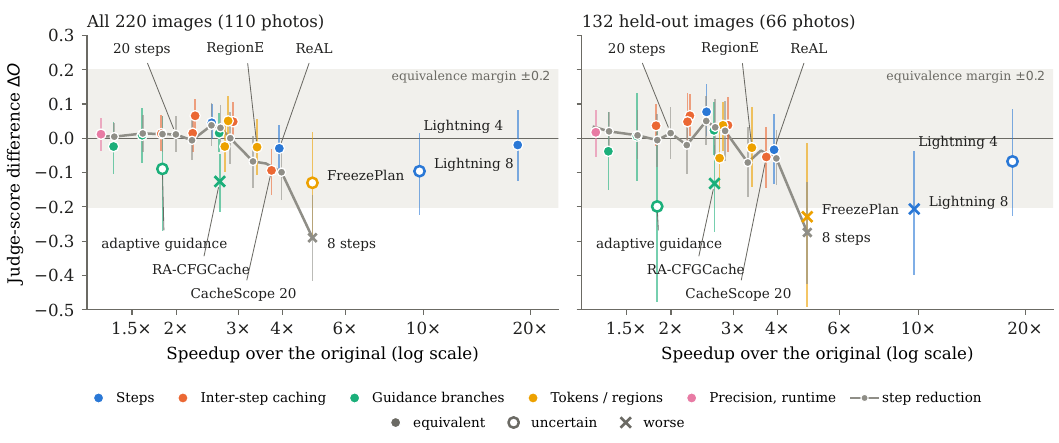}
\caption{Speedup and difference in judge score on the confirmation set of \model{}, with 90\%
photo-level intervals. Left: all 220 images. Right: the 132 held-out images. The shaded band is the
equivalence margin of $\pm0.2$. The gray curve is step reduction (33 to 8 steps; it passes through
the two step counts run as controls, Table~\ref{tab:controlsteps}, which are not marked); a method is better
than step reduction in judged quality only where it lies above this curve at the same speed. The
color indicates the family of the method (distilled models: steps) and the marker its outcome (filled: equivalent, open:
uncertain, cross: worse). The numbers are given in Table~\ref{tab:confirm}.}
\label{fig:pareto}
\end{figure*}

\section{Results on \model{}}
\label{sec:analysis}

This section evaluates every accelerated configuration of \model{} in reference execution. Each configuration is first
classified as equivalent, uncertain or worse relative to the original model
(Section~\ref{sec:rule}) and then compared, image by image, with its control
(Section~\ref{sec:control}): it is \emph{above} its control if the interval of the paired difference
lies above zero, \emph{indistinguishable} from it if the interval includes zero, and \emph{below} it
otherwise. Judged quality ($\dO$ and the pairwise preference PVC) and fidelity to the original
output (PSNR) are reported separately. An interval including zero indicates that this analysis does not resolve a difference from the matched control; it is not an equivalence claim.

Section~\ref{sec:confirm} gives an overview on the 220-image confirmation set; in the rest of this
section, ``220 images'' and ``all images'' refer to this set and ``held-out images'' to its 132
held-out samples. Sections~\ref{sec:steps} to~\ref{sec:hardware} then discuss the factors of
Eq.~\eqref{eq:cost} one by one, using for each configuration the largest set on which it was
evaluated, and Section~\ref{sec:test} examines which conclusions 44 images would have supported.
Development-set tables and ablations are given in Section~\ref{app:qwen}.

\subsection{Overview on the confirmation set}
\label{sec:confirm}

This overview determines which configurations are equivalent to the original model, and which are
better than step reduction at the same speed on either quality measure.

\paragraph{Setup.} We ran \NQwenConfirm{} configurations on the 220-image confirmation set with the
same seeds, judges and decision rule as on the development set (Section~\ref{sec:data}); 26 of them
are among the \NQwenDev{} configurations of the development set (Section~\ref{app:qwendev}). The
median time of the original model on this set is 79.65\,s. These configurations cover every factor and include eleven reduced
step counts from 30 to 8. The control of every method except the distilled models is step reduction
with $\operatorname{round}(N/s)$ steps (Section~\ref{sec:control}), and a method and its control
differ in speed by at most \QwenCtrlMaxPct\%.

One asymmetry remains after the matching. TeaCache, cache-dit, TaylorSeer, SpotEdit and compilation
run in the vLLM-Omni runtime, whereas their controls run in Diffusers, and the runtime alone is
\x{\QwenRuntimeGainConfirm} faster on this set at the same step count. We therefore repeated the
comparison for the runtime caches with step reduction in the runtime as the control
(Table~\ref{tab:rtcontrol} in Section~\ref{sec:fluxbase}). The three caches remain
\QwenRtCacheGapMin{} to \QwenRtCacheGapMax\,dB closer to the original output than these controls,
and none of them is above its control in judged quality.

\begin{table*}[tp]
\centering
\caption{The same-speed comparison on the confirmation set of \model{}. Each method is compared with
its control, step reduction with $\operatorname{round}(N/s)$ steps (Section~\ref{sec:control}). The left columns give the speedup and
the PSNR (dB, to the output of the original model) of the method and of its control. The right
columns give $\dO$ of the method minus that of its control, paired by image, with 90\% photo-level
intervals, on all 220 images and on the 132 held-out images. Bold intervals exclude zero before rounding.}
\label{tab:confirmplain}
\footnotesize
\setlength{\tabcolsep}{2.5pt}
\begin{tabular}{@{}lrrlrrll@{}}
\toprule
 & & & \multicolumn{3}{c}{Control (step reduction)} & \multicolumn{2}{c}{Method minus control, $\dO$ [90\% CI]} \\
\cmidrule(lr){4-6}\cmidrule(l){7-8}
Method & Speedup & PSNR & Steps & Speedup & PSNR & All 220 & Held-out 132 \\
\midrule
FreezePlan, second & \x{4.85} & 27.7 & 8 steps & \x{4.85} & 21.7 & {\bfseries\boldmath $+0.16$ [$0.00$, $+0.32$]} & $+0.05$ [$-0.19$, $+0.26$] \\
ReAL, re-calibrated & \x{3.91} & 29.9 & 10 steps & \x{3.97} & 23.8 & {\bfseries\boldmath $+0.07$ [$+0.01$, $+0.14$]} & $+0.03$ [$-0.05$, $+0.10$] \\
CacheScope, 20 passes & \x{3.72} & 30.8 & 11 steps & \x{3.59} & 25.2 & $-0.02$ [$-0.09$, $+0.06$] & $-0.02$ [$-0.10$, $+0.06$] \\
RegionE, 6-step warm-up & \x{3.38} & 30.8 & 12 steps & \x{3.30} & 26.2 & $+0.04$ [$-0.03$, $+0.12$] & $+0.04$ [$-0.05$, $+0.14$] \\
CacheScope, 26 passes & \x{2.90} & 34.0 & 14 steps & \x{2.84} & 27.7 & $+0.05$ [$-0.02$, $+0.12$] & $+0.02$ [$-0.06$, $+0.10$] \\
RegionE, paper & \x{2.80} & 32.7 & 14 steps & \x{2.84} & 27.7 & $+0.05$ [$-0.02$, $+0.12$] & $+0.02$ [$-0.08$, $+0.11$] \\
SpotEdit & \x{2.74} & 28.3 & 15 steps & \x{2.67} & 28.3 & $-0.05$ [$-0.12$, $+0.02$] & $-0.09$ [$-0.18$, $0.00$] \\
RA-CFGCache, default & \x{2.65} & 33.2 & 15 steps & \x{2.67} & 28.3 & {\bfseries\boldmath $-0.16$ [$-0.26$, $-0.07$]} & {\bfseries\boldmath $-0.16$ [$-0.30$, $-0.05$]} \\
RA-CFGCache, branch & \x{2.64} & 34.2 & 15 steps & \x{2.67} & 28.3 & $-0.02$ [$-0.06$, $+0.03$] & $-0.01$ [$-0.07$, $+0.06$] \\
ReAL, half thresh. & \x{2.52} & 34.0 & 16 steps & \x{2.51} & 28.9 & $+0.01$ [$-0.04$, $+0.06$] & $+0.03$ [$-0.03$, $+0.08$] \\
cache-dit & \x{2.26} & 32.7 & 18 steps & \x{2.22} & 30.1 & {\bfseries\boldmath $+0.07$ [$+0.01$, $+0.13$]} & {\bfseries\boldmath $+0.09$ [$0.00$, $+0.17$]} \\
TaylorSeer & \x{2.23} & 33.9 & 18 steps & \x{2.22} & 30.1 & $+0.02$ [$-0.03$, $+0.07$] & $+0.07$ [$-0.01$, $+0.14$] \\
Adaptive guidance & \x{1.83} & 29.2 & 22 steps & \x{1.83} & 31.8 & $-0.10$ [$-0.25$, $+0.02$] & {\bfseries\boldmath $-0.19$ [$-0.42$, $-0.02$]} \\
TeaCache & \x{1.81} & 32.3 & 22 steps & \x{1.83} & 31.8 & $0.00$ [$-0.04$, $+0.05$] & $+0.04$ [$-0.02$, $+0.11$] \\
Guidance, first 10 & \x{1.60} & 32.9 & 25 steps & \x{1.61} & 33.2 & $-0.01$ [$-0.07$, $+0.06$] & $0.00$ [$-0.10$, $+0.09$] \\
Guidance, first 20 & \x{1.33} & 38.2 & 30 steps & \x{1.34} & 35.2 & $-0.03$ [$-0.10$, $+0.04$] & $-0.06$ [$-0.17$, $+0.05$] \\
Compilation & \x{1.23} & 37.1 & 33 steps & \x{1.21} & 36.0 & $0.00$ [$-0.05$, $+0.07$] & $-0.02$ [$-0.09$, $+0.05$] \\
\bottomrule

\end{tabular}
\end{table*}

\paragraph{Comparison with the original model.} Up to \x{\QwenPlainEqSpeed}, every single-GPU
configuration that requires no training is equivalent on all 220 images, including step reduction
down to \QwenPlainEqSteps{} steps. The two exceptions are adaptive guidance, which is uncertain, and
RA-CFGCache in its default setting, which is worse (Table~\ref{tab:confirm}, Figure~\ref{fig:pareto}). An equivalent outcome does not mean that nothing
was lost: six of these configurations have a warning, in every case for perceptual quality or for
the pairwise judge. Beyond \x{\QwenPlainEqSpeed}, step reduction to 8 steps is worse, FreezePlan and
the 8-step distilled model are uncertain, and the 4-step distilled model is equivalent at
\x{\QwenDistilledSpeed}. On the held-out images, three outcomes differ: FreezePlan and the 8-step
distilled model are worse, and the 4-step distilled model is uncertain.

\paragraph{Comparison with step reduction at the same speed.} On all 220 images,
\QwenVsPlainAllZero{} of the \QwenVsPlainAllN{} configurations are indistinguishable from their control
(Table~\ref{tab:confirmplain}; top left panel of Figure~\ref{fig:vsplain} in
Section~\ref{sec:newermethods}). With the margin of $\pm0.2$ applied to this difference, an analysis
chosen after the results were known, 12 of these 13 are equivalent to their control; the exception is
adaptive guidance, whose interval reaches $-0.25$. The \QwenVsPlainAllPos{} configurations above their control,
the fastest setting of ReAL, FreezePlan and cache-dit, differ from it by at most $+0.16$ on average,
inside the margin, and the first two are paired with the two fastest reduced step counts, which are equivalent
only with warnings (10 steps) or worse than the original model (8 steps). RA-CFGCache in its default
setting is the only one below its control. On the held-out images, \QwenVsPlainFreshZero{} of the
\QwenVsPlainFreshN{} configurations are indistinguishable from their control, cache-dit remains above it,
and \QwenVsPlainFreshNeg{} are below it, namely RA-CFGCache again and adaptive guidance.

\begin{figure*}[t]
\centering
\includegraphics[width=\linewidth,height=0.86\textheight,keepaspectratio]{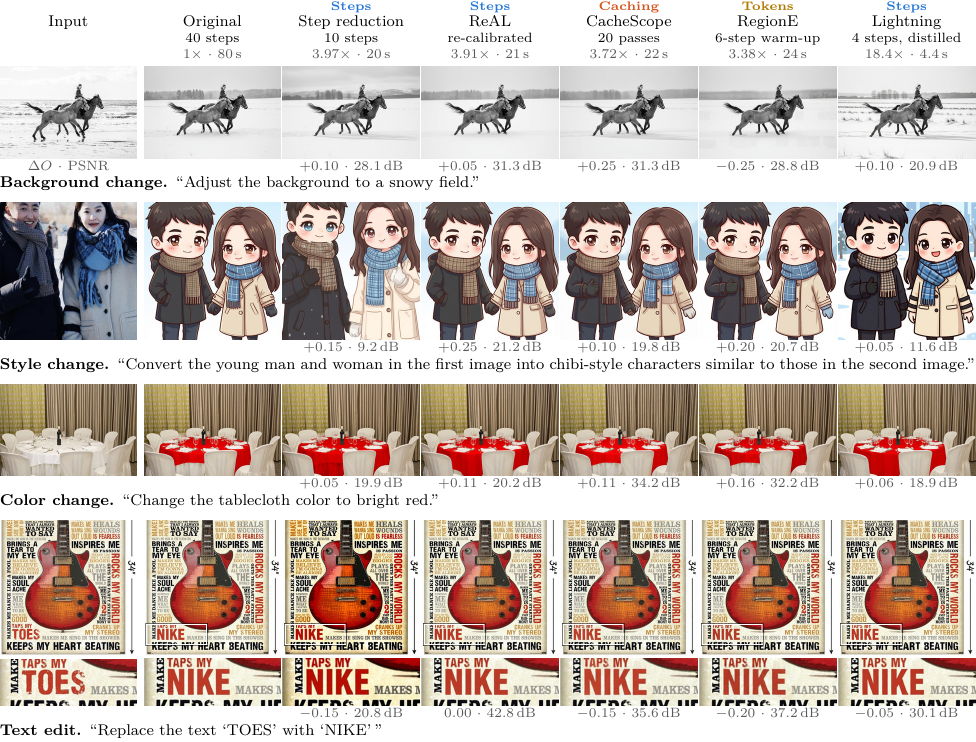}
\caption{Outputs of configurations of similar speed on \model{} (confirmation set).
Columns: input, original (40 steps), step reduction to 10 steps (\x{3.97}), the adaptive sampler ReAL (\x{3.91}), the feature cache CacheScope (\x{3.72}), the region-aware method RegionE (\x{3.38}; its control, 12 steps, is \x{3.30}) and the much faster distilled Lightning adapter (\x{\QwenDistilledSpeed}). Above each column: the family of the method in its color of Figure~\ref{fig:taxonomy} (distilled models: steps), the name and setting of the method, and its speedup and median time per image (one A800, confirmation set). Below each output: the difference in judge score to the original output ($\dO$, mean of four judge seeds) and the PSNR to that output. Scores of single images are noisy. ReAL, CacheScope and RegionE stay close to the original output, with a mean PSNR of 29.9, 30.8 and 30.8\,dB over 220 images. Step reduction to 10 steps (23.8\,dB) changes color, sky or texture without a clearly lower judge score. The distilled adapter returns a different image (\QwenDistilledPsnr\,dB). The samples were selected by a fixed rule on the score tables,
not by inspecting the outputs (Section~\ref{app:qual}); the other seven edit types are shown in
Figure~\ref{fig:qualqwenmore}. Portrait panels are cropped to a square with the same window in every
column, and the strip magnifies the outlined region.}
\label{fig:qualqwen}
\end{figure*}

\paragraph{Fidelity.} The methods differ from step reduction on fidelity to the full-step output (PSNR
columns of Table~\ref{tab:confirmplain}; first panel of Figure~\ref{fig:psnr} in
Section~\ref{sec:newerfidelity}). Twelve of the \QwenVsPlainAllN{} configurations have 2.6 to 6.3\,dB higher PSNR relative to
the original output than their control: all caching, region-aware and adaptive-sampler
configurations (except TeaCache and SpotEdit), both variants of RA-CFGCache, and guidance in the first
20 steps. All twelve also have a lower LPIPS~\cite{lpips} than their control, by 0.019 to 0.084. To return an image equally close to the full-step output, step reduction must run at about half to
three quarters of the speed of most of these methods. Compilation is slightly closer than its control;
TeaCache, SpotEdit and guidance in the first 10 steps are about as close as theirs; and adaptive
guidance is further from the original output. Figure~\ref{fig:qualqwen} shows example outputs at
similar speeds.

\paragraph{Agreement of the two judges.} The pairwise judge separates more configurations from the
original model than EditScore does. Of the 19 configurations other than step reduction, its interval
excludes zero for 11, whereas that of $\dO$ excludes zero for 3 (Table~\ref{tab:confirm},
Section~\ref{app:qwenbranches}). The pairwise preference
is negative wherever the interval of $\dO$ lies below zero. It is positive for seven configurations,
among them adaptive guidance, guidance in the first 10 steps and both distilled models. Since a
positive value can indicate either better preservation of the input or a weaker edit, we do not
count it as a gain (Section~\ref{app:qwenbranches}).

\paragraph{Takeaway.} \textbf{In judged quality, the analysis does not resolve a difference between most methods and step
reduction at the same speed; the advantage of most caching and region-aware methods and of ReAL is
higher fidelity to the full-step output: their PSNR is 2.6 to 6.3\,dB higher than that of step reduction.}

\begin{table*}[tp]
\centering
\caption{Step reduction on \model{}, on the development set (22 photos) and on the confirmation set
(110 photos). Speedup and PSNR (dB) are taken from the confirmation runs, or from the development
runs where marked with $^{*}$. Superscripts are warnings as in Table~\ref{tab:confirm}, and a dash
marks a step count that was not run on that set.}
\label{tab:steps}
\footnotesize
\setlength{\tabcolsep}{3pt}
\begin{tabular}{@{}rrrllll@{}}
\toprule
 & & & \multicolumn{2}{c}{Development set, 44 images} & \multicolumn{2}{c}{Confirmation set, 220 images} \\
\cmidrule(lr){4-5}\cmidrule(l){6-7}
Steps & Speedup & PSNR & $\dO$ [90\% CI] & Outcome & $\dO$ [90\% CI] & Outcome \\
\midrule
30 & \x{1.34} & 35.2 & -- & -- & $0.00$ [$-0.03$, $+0.04$] & equivalent \\
27 & \x{1.47}$^{*}$ & 34.9$^{*}$ & $+0.05$ [$-0.04$, $+0.15$] & equivalent & -- & -- \\
25 & \x{1.61} & 33.2 & -- & -- & $+0.01$ [$-0.04$, $+0.07$] & equivalent \\
24 & \x{1.67}$^{*}$ & 33.5$^{*}$ & $+0.03$ [$-0.02$, $+0.08$] & equivalent & -- & -- \\
22 & \x{1.83} & 31.8 & -- & -- & $+0.01$ [$-0.04$, $+0.06$] & equivalent\textsuperscript{PVC} \\
20 & \x{2.00} & 31.1 & $+0.04$ [$-0.05$, $+0.16$] & equivalent\textsuperscript{PF} & $+0.01$ [$-0.04$, $+0.06$] & equivalent \\
18 & \x{2.22} & 30.1 & -- & -- & $-0.01$ [$-0.06$, $+0.05$] & equivalent \\
16 & \x{2.51} & 28.9 & $-0.04$ [$-0.14$, $+0.06$] & equivalent\textsuperscript{PF} & $+0.04$ [$-0.02$, $+0.10$] & equivalent \\
15 & \x{2.67} & 28.3 & $-0.04$ [$-0.12$, $+0.03$] & equivalent & $+0.03$ [$-0.03$, $+0.09$] & equivalent \\
14 & \x{2.84} & 27.7 & $-0.14$ [$-0.37$, $+0.03$] & uncertain\textsuperscript{PQ} & $0.00$ [$-0.07$, $+0.07$] & equivalent \\
12 & \x{3.30} & 26.2 & $-0.12$ [$-0.27$, $-0.01$] & worse\textsuperscript{PF,PQ} & $-0.07$ [$-0.14$, $0.00$] & equivalent \\
10 & \x{3.97} & 23.8 & $-0.26$ [$-0.51$, $-0.08$] & worse\textsuperscript{PQ} & $-0.10$ [$-0.18$, $-0.02$] & equivalent\textsuperscript{PQ,PVC} \\
8 & \x{4.85} & 21.7 & $-0.38$ [$-0.73$, $-0.11$] & worse\textsuperscript{PF,PQ,PVC} & $-0.29$ [$-0.41$, $-0.17$] & worse\textsuperscript{PF,PQ,PVC} \\
6 & \x{6.42}$^{*}$ & 20.5$^{*}$ & $-0.46$ [$-0.82$, $-0.15$] & worse\textsuperscript{PF,PQ,PVC} & -- & -- \\
\bottomrule
\end{tabular}
\end{table*}

\subsection{Steps}
\label{sec:steps}
This subsection measures how far the 40 steps can be reduced by running the original sampler with
fewer of them, and how an adaptive sampler and a distilled model compare with it.

\paragraph{Setup.} We evaluate reduced step counts from 30 to 6 on the development set and on the
confirmation set (Table~\ref{tab:steps}). The adaptive sampler ReAL is run with the thresholds
published for the model of its paper and with two settings re-calibrated on eight confirmation
images (six of them held-out), using speed and PSNR only. The distilled Lightning
adapter is run at 4 and 8 steps.

\paragraph{Step reduction.} On 220 images, step reduction is equivalent from 30 down to
\QwenPlainEqSteps{} steps (\x{\QwenPlainEqSpeed}; Table~\ref{tab:steps}). At this limit it meets
the equivalence criterion with two warnings on all images: the difference in perceptual quality is
$-0.116$ [$-0.234$, $-0.010$], and the net preference of the pairwise judge is $-0.107$
[$-0.186$, $-0.030$]. With the first sampling seed, the fastest step count without any warning is 12 (\x{\QwenStepsTwelveSpeed},
$\dO$ of \QwenStepsTwelveCI; Table~\ref{tab:controlsteps} adds 11 steps, which has a
perceptual-quality warning). At 8
steps it is worse on all images and on the held-out images, and only at this step count does prompt
following degrade. On each set, fidelity decreases with every reduction, so a reduced step count that is judged equivalent
still returns a different image. Section~\ref{sec:discussion} adds a post hoc observation of this
kind at 10 steps, a shift of the colors in regions that the edit should leave unchanged.

Step reduction is also the option whose effect is easiest to anticipate. It changes one setting and
leaves every remaining step as the full computation of the original model, so the saving is known
before the run ($N/n$, within 3\% on 220 images; Section~\ref{sec:control}), is the same fraction for every image
and needs no calibrated threshold. Its loss follows one curve over the step count (the gray curve in
Figure~\ref{fig:pareto}), and Figure~\ref{fig:types} shows on which edit types it falls.

\paragraph{Difference between the development and confirmation sets.} On the 44 development images,
the same rule places the limit at 15 steps and classifies 12 and 10 steps as worse. The difference
is due to the images rather than to the judging run: judged again within the confirmation run, the
same 44 images still lose much more at 10 steps than the 132 held-out images, and two
background-change samples account for more than half of their loss (Section~\ref{app:qwensteps}).
This matters for the comparison: when step reduction appears weak on 44 images, a method
compared with it can appear stronger (Section~\ref{sec:test}).

\paragraph{Adaptive sampler.} With the thresholds published for the model of its paper, ReAL reaches
only \x{1.53} on the development set, whereas its paper reports \x{4.58} for editing on
Step1X-Edit at the thresholds that we used, and up to \x{5.22}~\cite{real}. After re-calibration it reaches \x{3.91} and is equivalent on all images
and on each subset, with small losses in perceptual quality and pairwise preference. It is slightly
above step reduction to 10 steps on all images and indistinguishable from it on the held-out images,
and it is 6.1\,dB closer to the original output, as close as step reduction to 18 steps. With the
thresholds halved, ReAL is indistinguishable from its control and also closer to the original output
(Table~\ref{tab:confirmplain}). Leaving out the photos of the six held-out calibration images changes no outcome
(Section~\ref{app:qwensteps}).

\paragraph{Distillation.} In reference execution, the distilled adapter is the only single-GPU
configuration beyond \x{5} that is classified as equivalent. At 4 steps (\x{\QwenDistilledSpeed}) it is equivalent on all 220 images and
uncertain on the held-out images; at 8 steps it is uncertain on all images and worse on the held-out
images (Table~\ref{tab:confirm}). No reduced step count has the same speed. Step reduction to 8
steps, almost four times slower, scores clearly below the 4-step model (Section~\ref{app:qwensteps}),
although both are equally far from the original output. They receive opposite outcomes, which is
why we report fidelity and judged quality separately.

\paragraph{Takeaway.} \textbf{The original sampler remains equivalent down to \QwenPlainEqSteps{} of
40 steps (\x{\QwenPlainEqSpeed}); re-calibrated ReAL matches this in judged quality and is 6.1\,dB
closer to the original output, and in reference execution only the distilled model is faster, at the
cost of a different image.}

\subsection{Caching}
\label{sec:caching}
Caching keeps the 40 steps and skips some forward passes. We measure how many passes can be skipped
and whether the result differs from running fewer steps.

\paragraph{Setup.} We evaluate six caching methods on the development set. They range from generic
caches (TeaCache, cache-dit) to recent methods that forecast features (TaylorSeer, SpecKCast) or
decide where exact computation is spent (MagCache, CacheScope). TeaCache, cache-dit, TaylorSeer and
CacheScope at two budgets (26 and 20 of the 80 forward passes) are also evaluated on 220 images.

\paragraph{Judged quality.} All five configurations are equivalent to the original model, on all
images and on the held-out images, at speedups from \x{1.8} to \x{3.7} (Table~\ref{tab:confirm});
only the fastest setting of CacheScope has warnings, for perceptual quality and pairwise preference.
Four of them are indistinguishable from their control. Cache-dit scores slightly above the original
model and above step reduction to 18 steps, on all images and, barely, on the held-out images
(Table~\ref{tab:confirmplain}), but not when the control runs in the same runtime
(Table~\ref{tab:rtcontrol}).

\paragraph{Fidelity.} Above \x{2}, the advantage of a correct cache is fidelity: TaylorSeer,
cache-dit and CacheScope at both budgets have 2.6 to 6.3\,dB higher PSNR relative to the original output than their
controls (Table~\ref{tab:confirmplain}). At the same speed, forecasting features (TaylorSeer) stays
closer to the original output than copying blocks (cache-dit), and their judge scores are
indistinguishable.
Below \x{2}, TeaCache is indistinguishable from step reduction to 22 steps in judged quality and
about as close to the original output, so at its speed the measurements show no clear advantage over fewer steps.
Where the exact steps are placed also matters: at the same budget, CacheScope is closer to the
original output than a variant that uses the raw change signal (Section~\ref{app:qwentest}).

\paragraph{An implementation defect.} The MagCache implementation included in the runtime keeps one
cache state for both guidance branches, so a skipped step reuses a residual that was computed for
the other branch. On the development set, this defect matters more than the choice of method. At the
same threshold, the released implementation is worse than the original model and only as close to
the original output as step reduction to 16 steps, whereas the version with one state per branch is
equivalent. Even at a threshold at which it is faster than the released version, the corrected
cache is 2.7\,dB closer to the original output, about four times the spread among three correct
caching designs (Table~\ref{tab:magcache}, Section~\ref{app:qwencaching}). The identity check cannot detect this
defect, because it appears only when steps are skipped.

\paragraph{Takeaway.} \textbf{Between \x{1.8} and \x{3.7}, correct caches are equivalent to the
original model and at most slightly above step reduction in judged quality, and above \x{2} they are
2.6 to 6.3\,dB closer to the original output; a cache that shares one state between the two guidance
branches loses both.}

\subsection{Guidance branches}
\label{sec:branches}
Every step requires two forward passes. We measure in which steps the second pass is needed, and
whether removing it is better than removing steps.

\paragraph{Setup.} On the development set, we apply guidance only in the first $K$ steps, only in
the last 20 steps, in an interval, and adaptively, and we also skip guidance in the first steps (our
variant). We further evaluate RA-CFGCache, which caches the two branches under a joint refresh rule,
together with a variant that decides separately for each branch, with its threshold set to give the same number of forward passes. Guidance in
the first 20 and in the first 10 steps, adaptive guidance and both RA-CFGCache variants are also
evaluated on 220 images.

\paragraph{Truncation.} Removing guidance after the first half of the trajectory costs little on
either quality measure. Guidance in the first 20 steps (\x{1.33}) is equivalent on all images, with
a small loss in perceptual quality, and on the held-out images; it is indistinguishable from step
reduction to 30 steps at the same speed and 3.0\,dB closer to the original output
(Table~\ref{tab:confirmplain}). Guidance in the first 10 steps is also equivalent, but it is
indistinguishable from its control on both measures. This factor has an upper limit: even without
the negative branch in any step, the speedup cannot exceed \x{2}, and step reduction to 20 steps is
equivalent at that speed as well. Guidance is needed in the early steps: on the development set,
moving the guided steps to the end of the trajectory costs much fidelity, and skipping guidance in
the first steps costs judged quality (Table~\ref{tab:placement}, Section~\ref{app:qwenbranches}).

\paragraph{Adaptive guidance.} Adaptive guidance stops the negative branch once the two predictions
agree. It is not shown to be equivalent: it is uncertain on all images and on the held-out images,
although it was equivalent on the development set. Compared with step reduction at the same speed,
it is indistinguishable on all images, below on the held-out images, and further from the original
output (Table~\ref{tab:confirmplain}). Its paper presents it as better than naive step reduction at
reproducing the guided output~\cite{adaptiveguidance}. In our measurements, it is indistinguishable
from or below step reduction at the same speed in judged quality on both models, and further from
the original output in every case. Its loss on \model{} is concentrated in a few samples, most of them
held-out (Section~\ref{app:qwenbranches};
Figure~\ref{fig:failures}(d)).

\paragraph{Joint caching of the two branches.} RA-CFGCache in its default setting is the only method
that is below step reduction at the same speed on all images and on the held-out images, although it
is closer to the original output (Table~\ref{tab:confirmplain}). It is also worse than the original
model on the development set, on 220 images and on the held-out images. The loss comes with the joint rule.
When each branch decides separately, with the same number of forward passes, the method is equivalent on every
subset and indistinguishable from its control on all images and on the held-out images, and the joint variant scores below it on the same
images (Section~\ref{app:qwenbranches}). On the separate test set, the joint rule is also further
from the original output than the per-branch variant (Section~\ref{app:qwentest}).

\paragraph{Takeaway.} \textbf{Guidance can be removed in the second half of the trajectory with
judged quality indistinguishable from step reduction at the same speed and 3.0\,dB higher fidelity
(\x{1.33}); adaptive guidance is not shown to be equivalent, and caching the two branches under a
joint rule is below step reduction.}

\subsection{Tokens and regions}
\label{sec:tokens}
Where step reduction removes entire iterations, token- and region-aware methods save work within an iteration. Half of the tokens belong to the reference image, and a large part of the target image often does
not change. We test whether skipping this computation is better than running fewer steps.

\paragraph{Setup.} On the development set, we evaluate four region-aware methods (RegionE, SpotEdit,
SpecEdit and FreezePlan), a method that reuses the attention of the reference image (RefAdapt-DiT)
and a method that lowers the resolution (MrFlow). RegionE in the setting of its paper and with a 6-step warm-up
(Section~\ref{app:repro}), SpotEdit, and the second setting of FreezePlan are also evaluated on 220 images, and RegionE,
FreezePlan and MrFlow on the separate test set (Section~\ref{app:qwentest}).

\paragraph{RegionE.} RegionE is equivalent on 220 images and on the held-out images at both
settings, \x{2.80} and \x{3.38}, which resolves the disagreement between the development set and the
separate test set (Section~\ref{app:qwentest}). Its paper reports \x{2.06} at 31.1\,dB on the earlier Qwen-Image-Edit, relative
to that model at 28 steps~\cite{regione}; on this model with 40 steps we measure a higher speedup and a
higher PSNR, which is consistent with the published fidelity. Both settings are indistinguishable from their
controls in judged quality and several decibels closer to the original output
(Table~\ref{tab:confirmplain}).

\paragraph{SpotEdit and FreezePlan.} SpotEdit is equivalent, but it has no advantage over its
control: it is indistinguishable from step reduction to 15 steps on all images and on the held-out
images and has the same PSNR, and RegionE at the same speed scores above it
(Section~\ref{app:qwentokens}). The second setting of FreezePlan (\x{4.85}) is uncertain on all
images and worse on the held-out images. It is above step reduction to 8 steps on all images and as
close to the original output as step reduction to 14 steps, which is much slower. However, step
reduction to 8 steps is itself worse than the original model, and on the held-out images FreezePlan
is indistinguishable from it. The faster primary setting of FreezePlan is worse on the development
set and on the separate test set.

\paragraph{Methods measured on 44 images only.} Three methods were not run on 220 images: SpecEdit and
MrFlow because the development set already showed no advantage (SpecEdit is slower than a step
reduction that is equivalent, and MrFlow is worse), and RefAdapt-DiT because its calibration images
are part of the confirmation set (Section~\ref{app:tuning}). SpecEdit is uncertain, with a negative
mean and a low PSNR (Table~\ref{tab:dev}). RefAdapt-DiT gives \x{1.41} with one reference image,
compared with the \x{2.58} that its paper reports for multi-reference editing~\cite{refadapt}. MrFlow
is worse on the development set and on the separate test set, where the 8-step distilled model of
the same speed is better. In these tests, MrFlow does not improve the quality--speed trade-off over the same-speed distilled model
(Section~\ref{app:qwentokens}).

\paragraph{Takeaway.} \textbf{RegionE is equivalent up to \x{3.4}, indistinguishable from step
reduction in judged quality and 4.6 to 4.9\,dB closer to the original output; SpotEdit has no
advantage over step reduction, and FreezePlan is ahead only at a speed where neither is equivalent.}

\subsection{Execution and precision}
\label{sec:hardware}
Rather than skipping steps, branches, or regions, execution-level choices change how the computation is carried out. We measure their latency gains and whether they affect the output.

\paragraph{Setup.} On one GPU, we evaluate compilation, a different attention kernel, and INT8 and
FP8 quantization. With several GPUs, we run the two guidance branches in parallel, use sequence
parallelism, and combine the two. Compilation and the two-GPU setting are also evaluated on 220
images; the other settings have development-set results only.

\paragraph{Results.} Compilation gives \x{1.23} on 220 images. It is equivalent on all images and on
the held-out images, indistinguishable from its control, and at the runtime noise floor in fidelity
(Table~\ref{tab:confirmplain}). On the development set, INT8 is equivalent at \x{1.29}, and the
attention kernel gives almost no gain (Table~\ref{tab:dev}, Section~\ref{app:all}). FP8 is
\emph{slower} than the original model on the A800, which lacks native FP8 support.

Two GPUs with parallel branches give \x{\QwenBranchParallelConfirm} on 220 images and are equivalent
on all images and on the held-out images, at the runtime noise floor (this setting was run together
with the stack of Section~\ref{sec:combination} and is not a row of Table~\ref{tab:confirm}). On the
development set, four GPUs with branch and sequence parallelism give \x{3.30}, and all multi-GPU
settings are equivalent at the noise floor (Section~\ref{app:qwendev}). These settings reduce
latency; the GPU-seconds stay about the same with two GPUs and grow with four. One GPU with a reduced step count of the same latency is also
equivalent on 220 images, but it returns a different image, whereas the parallel settings reproduce
the original output up to runtime noise.

\paragraph{Takeaway.} \textbf{Compilation and multi-GPU execution reproduce the original output up
to runtime noise (37\,dB) and are equivalent wherever they were measured, but on one GPU the gain is
only \x{1.2} to \x{1.3}.}

\subsection{Stability of the outcomes on 44 images}
\label{sec:test}
This subsection examines which of the outcomes above would have been obtained with 44 images.

\paragraph{Setup.} The confirmation run contains two disjoint subsets of 44 images (22 photos each),
the development images and the images of the separate test set, and it provides per-image scores.
An outcome can therefore be recomputed on each subset and with any single photo left out.

\paragraph{Results.} Within the confirmation run, the 90\% intervals on each subset of 44 images are
typically one and a half to two times as wide as on all 220 images, for a margin of $\pm0.2$, and the two
subsets disagree on 13 of the \NQwenConfirm{} outcomes. Leaving out a single photo changes 16
outcomes on the second subset, but only four on all 220 images (Section~\ref{app:qwentest}). In the
separate test of five methods, four of the nine outcomes differ from those on the
development set (three with the scoring of the rest of the report), each with an interval that ends
near the margin or near zero.

Five configurations change their outcome between the development set and the 220 images, among them
the control itself: step reduction to 14, 12 and 10 steps becomes equivalent. Methods appear further
above their controls on the development images than on the held-out images, because step reduction
scores lower on the development images, not because the methods score higher. The gap is within the
noise of 22 photos, so the data do not attribute it to the tuning of thresholds
(Section~\ref{app:qwentest}).

\paragraph{Takeaway.} \textbf{Forty-four images are sufficient to detect large failures, but not to
determine an outcome near the margin, including that of the control; the main conclusions of this section
are therefore based on the 220 images.}

\medskip
Every image in this section was generated once. Three methods and two reduced step counts were also run
with two further sampling seeds (Section~\ref{sec:discussion}, Table~\ref{tab:seeds}). The outcomes of the three
methods on all 220 images do not change, and that of step reduction to 10 steps changes in one seed.
The next section gives detailed results and sensitivity checks for \model{}. Section~\ref{sec:combination} tests whether the factors multiply as Eq.~\eqref{eq:cost} suggests,
Section~\ref{sec:onegpustack} stacks the four computation-reducing families on one GPU,
and Section~\ref{sec:flux} repeats the measurements on a second model to test how the findings depend on the model. A further comparison examines two newer editors with different cost structures.
\section{Detailed Results on \model{}}
\label{app:qwen}

This section contains the development-set tables and the details for Section~\ref{sec:analysis}, in
the order of its subsections. Outcomes and intervals follow Section~\ref{sec:rule}, and ``above''
and ``indistinguishable from'' refer to the control of Section~\ref{sec:control}. Numbers that we
recomputed from the per-image scores, rather than read from a table, are marked as such.

\subsection{Results on the development set}
\label{app:qwendev}

\begin{figure*}[tp]
\centering
\includegraphics[width=\linewidth]{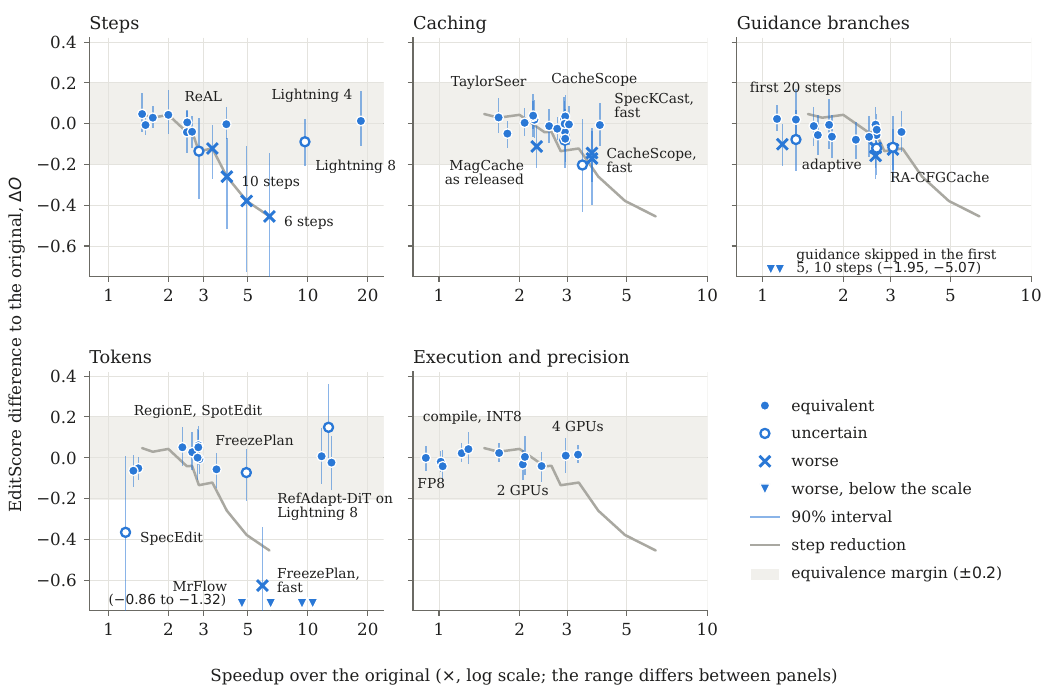}
\caption{Results on the development set of \model{} (44 images): speedup and difference in judge
score, with one panel per family (\NQwenDev{} configurations). The marker gives the outcome of
Section~\ref{sec:rule}, and vertical lines are 90\% intervals. The gray curve, repeated in every
panel, is step reduction (27 to 6 steps). On these 44 images, step reduction is no longer equivalent
below 15 steps (\x{2.62}), whereas on 220 images it remains equivalent up to \x{\QwenPlainEqSpeed}
(Figure~\ref{fig:pareto}). The distance of a method from the curve is therefore smaller on 220
images than it appears here. Configurations far below the plotted range are drawn at the bottom
edge.}
\label{fig:scatter}
\end{figure*}

Table~\ref{tab:dev} gives the main configurations among the \NQwenDev{} configurations
evaluated on the development set (44 images, 22 photos). Figure~\ref{fig:scatter} shows all of them,
and Section~\ref{app:all} lists them. On these 44 images, the median 90\% interval is about 0.2
wide, which is half the width of the margin within which it must lie; this is why we draw
conclusions from the 220 images. The following settings were measured on the development set only:
the corrected MagCache, the placement of guidance, SpecEdit, RefAdapt-DiT, INT8, FP8, the
attention kernel, sequence parallelism and the four-GPU setting; MrFlow and SpecKCast were measured on the
development and test sets. Sequence parallelism gives
\x{1.67} on two GPUs and \x{2.97} on four. Compared with step reduction at the same latency on this
set, two GPUs with parallel branches score $-0.08$ [$-0.18$, $+0.02$] (relative to step reduction to
20 steps), and four GPUs with branch and sequence parallelism score $+0.14$ [$+0.04$, $+0.28$]
(relative to step reduction to 12 steps). In the latter case, the reduced step count is worse on
this set and equivalent on 220 images.

\begin{table*}[tp]
\centering
\caption{Main results on the development set of \model{} (44 images, 22 photos).
Speedup is relative to the original model (80.23\,s), and PSNR is measured against the
output of the original model; the runtime noise floor is 37.25\,dB. $\dO$ is given with its 90\%
photo-level interval. Warnings: PF prompt following, PQ perceptual quality, PVC pairwise preference.
For rows that were also run on 220 images, the final result is given in Table~\ref{tab:confirm};
three outcomes differ there (step reduction to 10 steps and CacheScope with 20 forward passes
become equivalent, and adaptive guidance becomes uncertain).}
\label{tab:dev}
\footnotesize
\setlength{\tabcolsep}{3.5pt}
\begin{tabular}{@{}llrrlll@{}}
\toprule
Group & Method & Speedup & PSNR & $\dO$ [90\% CI] & Outcome & Warn. \\
\midrule
Steps & Step reduction, 16 steps & \x{2.47} & 30.0 & $-0.04$ [$-0.14$, $+0.06$] & equivalent & PF \\
 & Step reduction, 10 steps & \x{3.92} & 24.9 & $-0.26$ [$-0.51$, $-0.08$] & worse & PQ \\
 & ReAL, fast setting & \x{3.90} & 31.3 & $0.00$ [$-0.07$, $+0.08$] & equivalent & PQ \\
\midrule
Caching & TeaCache & \x{1.80} & 32.8 & $-0.05$ [$-0.12$, $+0.01$] & equivalent & PQ \\
 & cache-dit & \x{2.27} & 32.9 & $+0.02$ [$-0.07$, $+0.11$] & equivalent & -- \\
 & TaylorSeer & \x{2.24} & 34.2 & $+0.04$ [$-0.02$, $+0.10$] & equivalent & -- \\
 & MagCache (corrected) & \x{2.09} & 35.2 & $0.00$ [$-0.06$, $+0.07$] & equivalent & PQ \\
 & SpecKCast & \x{2.94} & 33.7 & $0.00$ [$-0.05$, $+0.06$] & equivalent & -- \\
 & CacheScope, 26 forwards & \x{2.92} & 33.9 & $+0.02$ [$-0.06$, $+0.13$] & equivalent & -- \\
 & CacheScope, 20 forwards & \x{3.72} & 30.9 & $-0.14$ [$-0.28$, $-0.02$] & worse & PQ \\
\midrule
Branches & Guidance in first 20 steps & \x{1.33} & 37.9 & $+0.02$ [$-0.09$, $+0.17$] & equivalent & PQ \\
 & Adaptive guidance & \x{1.81} & 30.1 & $-0.06$ [$-0.17$, $+0.04$] & equivalent & PF \\
  & RA-CFGCache & \x{2.63} & 33.4 & $-0.16$ [$-0.27$, $-0.06$] & worse & PF, PQ, PVC \\
\midrule
Tokens & RegionE & \x{2.82} & 32.5 & $+0.05$ [$-0.03$, $+0.15$] & equivalent & -- \\
 & SpotEdit & \x{2.80} & 28.6 & $0.00$ [$-0.11$, $+0.14$] & equivalent & PQ \\
 & SpecEdit & \x{1.22} & 18.0 & $-0.37$ [$-0.81$, $0.00$] & uncertain & PF, PVC \\
 & RefAdapt-DiT on Lightning 8 & \x{13.14} & 23.3 & $-0.02$ [$-0.16$, $+0.10$] & equivalent & -- \\
  & MrFlow & \x{9.42} & 19.6 & $-0.93$ [$-1.37$, $-0.52$] & worse & PF, PQ, PVC \\
\midrule
Execution, & Compilation & \x{1.21} & 37.0 & $+0.02$ [$-0.02$, $+0.07$] & equivalent & -- \\
precision & INT8 & \x{1.29} & 34.6 & $+0.04$ [$-0.03$, $+0.12$] & equivalent & -- \\
 & FP8 & \x{0.89} & 34.9 & $0.00$ [$-0.06$, $+0.06$] & equiv., slower & -- \\
 & Branch parallel, 2 GPUs & \x{2.05} & 37.3 & $-0.03$ [$-0.10$, $+0.03$] & equivalent & PQ \\
 & Branch $\times$ sequence, 4 GPUs & \x{3.30} & 36.9 & $+0.01$ [$-0.02$, $+0.06$] & equivalent & -- \\
\midrule
Distillation & Lightning, 4 steps & \x{18.47} & 22.8 & $+0.01$ [$-0.11$, $+0.15$] & equivalent & -- \\
\bottomrule
\end{tabular}
\end{table*}

\subsection{Steps}
\label{app:qwensteps}

\paragraph{Step reduction on the development images.} At 10 steps, the summed difference over the 44
development images in the confirmation run is $-10.32$ points, of which two background-change
samples account for $-3.71$ and $-1.84$. At 14 steps, the same two samples ($-3.15$ and $-1.49$)
account for almost the whole loss ($-4.84$). By edit type, the loss of step reduction is largest
for background changes (Figure~\ref{fig:types}), and at 10 steps three of the 20 background-change
samples account for more than nine tenths of the loss of that type. We regard this as a pattern that
should be inspected (Figure~\ref{fig:failures}), and not as an outcome for each edit type. On all
220 images, the interval of prompt following excludes zero only at 8 steps, whereas perceptual
quality has warnings from 11 steps downward. The pairwise judge has warnings at 22, 10 and 8 steps.

\paragraph{ReAL.} At \x{3.91} on 220 images, the difference in perceptual quality is $-0.10$
[$-0.17$, $-0.03$] and the pairwise preference is $-0.05$ [$-0.10$, $-0.01$]. On the development
set, the comparison with step reduction to 10 steps had given $+0.26$ [$+0.08$, $+0.50$], because
step reduction to 10 steps scored low on that set. Without the six photos that contain the six held-out
calibration images, the held-out results are $-0.03$ (\x{3.91}) and $+0.06$ (\x{2.52}), both
equivalent, and the differences to their controls, $+0.04$ and $+0.02$, have intervals that include
zero (recomputed from the per-image
scores with the photo-level bootstrap).

\paragraph{Distillation.} Step reduction to 8 steps scores $0.27$ [$0.15$, $0.39$] below the 4-step
model on all images. The 4-step model is uncertain on the held-out images, where the upper end
of its perceptual-quality interval is at zero ($+0.002$). The 8-step model has a prompt-following warning on all
images and scores below the 4-step model ($-0.08$ [$-0.15$, $-0.01$]).

\subsection{Caching}
\label{app:qwencaching}

Table~\ref{tab:magcache} compares the MagCache implementation included in the runtime, which
registers a single cache context for both guidance branches, with our per-branch correction. As
released, it is worse, with warnings for prompt following and perceptual quality, at 30.5\,dB. With
one state per branch, the same threshold is equivalent at 36.1\,dB. A threshold four times higher is
faster than the released implementation (\x{2.76} compared with \x{2.31}), 2.7\,dB higher in PSNR against the
original output, and equivalent. Near \x{2.9}, three correct designs are within 0.7\,dB of each
other and are all equivalent: forecasting (SpecKCast, 33.7\,dB), allocation by a probe-normalized
signal (CacheScope, 33.9\,dB) and copying under a magnitude ratio (MagCache at \x{2.76}, 33.2\,dB).
On this set, the corrected MagCache at \x{2.09} (35.2\,dB) is indistinguishable from step reduction at
the same speed. SpecKCast at \x{2.94} is above it ($+0.13$ [$+0.002$, $+0.35$]). The useful range of the family ends near
\x{3.7} to \x{4}. SpecKCast at \x{3.98} keeps the overall score, but its PSNR falls to 28.3\,dB and
it has a perceptual-quality warning, and CacheScope with 20 forward passes has a negative mean on
every subset of the confirmation set ($-0.05$ to $-0.17$). On the development set, TeaCache
(\x{1.80}, 32.8\,dB) lies on the step-reduction curve between 24 and 20 steps, in agreement with its
comparison with step reduction to 22 steps on 220 images.

\begin{table*}[tp]
\centering
\caption{MagCache on \model{} with one shared cache state (as released with the runtime) and with
one state per guidance branch (corrected), on the development set (44 images). The first two rows
use the same threshold. The last two columns give the comparison with the control on this set: the
paired difference of the method to the reduced step count of closest speed, and that step count with
its PSNR. Superscripts are warnings as in Table~\ref{tab:confirm}.}
\label{tab:magcache}
\footnotesize
\setlength{\tabcolsep}{3pt}
\begin{tabular}{@{}lrrlllr@{}}
\toprule
State, threshold & Speedup & PSNR & $\dO$ [90\% CI] & Outcome & Method minus control & Control \\
\midrule
Shared, 0.06 & \x{2.31} & 30.5 & $-0.11$ [$-0.21$, $-0.01$] & worse\textsuperscript{PF,PQ} & $-0.07$ [$-0.20$, $+0.05$] & 16 steps, 30.0\,dB \\
Per branch, 0.06 & \x{1.67} & 36.1 & $+0.03$ [$-0.04$, $+0.12$] & equivalent & $0.00$ [$-0.07$, $+0.09$] & 24 steps, 33.5\,dB \\
Per branch, 0.12 & \x{2.09} & 35.2 & $0.00$ [$-0.06$, $+0.07$] & equivalent\textsuperscript{PQ} & $-0.04$ [$-0.14$, $+0.06$] & 20 steps, 31.7\,dB \\
Per branch, 0.24 & \x{2.76} & 33.2 & $-0.02$ [$-0.08$, $+0.03$] & equivalent\textsuperscript{PF} & $+0.11$ [$-0.05$, $+0.34$] & 14 steps, 29.4\,dB \\
\bottomrule
\end{tabular}
\end{table*}

\subsection{Guidance branches}
\label{app:qwenbranches}

\paragraph{Placement.} Table~\ref{tab:placement} varies the placement of the guided steps on the
development set. With the same 60 forward passes and the same speed, guidance in the first 20 steps
leaves the image at the noise floor (37.9\,dB), whereas guidance in the last 20 steps lowers the
PSNR to 24.9\,dB, the value of step reduction to 10 steps. The judge scores separate the two
placements less clearly: the first is equivalent and the second uncertain, with overlapping
intervals. In this comparison, the evidence that guidance is needed in the early steps is therefore in
fidelity, and the second model provides it in judged quality (Section~\ref{sec:fluxdev}). Skipping
guidance in the first 5 or 10 steps (our variant, in which the unconditional pass is not computed in
those steps) gives \x{1.07} and \x{1.16} and loses 1.95 and 5.07 points ($-1.95$ [$-2.77$, $-1.18$]
and $-5.07$ [$-5.94$, $-4.18$], at 13.8 and 9.4\,dB). Guidance in the first 10 steps and in the
first 5 steps is equivalent, at 33.1 and 30.1\,dB, and adding the last step to the first 10 changes
neither the PSNR nor the outcome.

\begin{table*}[tp]
\centering
\caption{Placement of the guided steps on the development set of \model{} (44 images, 40 steps; the
conditional branch runs in every step). PVC is the net preference of the pairwise judge for the
truncated output, with its 90\% interval. Superscripts are warnings as in Table~\ref{tab:confirm}.}
\label{tab:placement}
\footnotesize
\setlength{\tabcolsep}{3pt}
\begin{tabular}{@{}lrrrlll@{}}
\toprule
Guided steps & Fwd. & Speedup & PSNR & $\dO$ [90\% CI] & Outcome & PVC [90\% CI] \\
\midrule
first 20 & 60 & \x{1.33} & 37.9 & $+0.02$ [$-0.09$, $+0.17$] & equivalent\textsuperscript{PQ} & $+0.05$ [$-0.03$, $+0.14$] \\
last 20 & 60 & \x{1.33} & 24.9 & $-0.08$ [$-0.23$, $+0.06$] & uncertain & $+0.26$ [$+0.10$, $+0.42$] \\
first 10 and the last & 51 & \x{1.55} & 33.1 & $-0.01$ [$-0.10$, $+0.08$] & equivalent\textsuperscript{PQ} & $+0.14$ [$+0.06$, $+0.23$] \\
first 10 & 50 & \x{1.60} & 33.1 & $-0.06$ [$-0.15$, $+0.04$] & equivalent\textsuperscript{PQ} & $+0.15$ [$+0.07$, $+0.25$] \\
first 5 & 45 & \x{1.77} & 30.1 & $-0.01$ [$-0.12$, $+0.12$] & equivalent & $+0.14$ [$+0.03$, $+0.25$] \\
\bottomrule
\end{tabular}
\end{table*}

\paragraph{The pairwise judge and guidance.} The pairwise judge prefers outputs that were produced
with less guidance. On the development set, its net preference has an interval above zero for every
truncated setting of Table~\ref{tab:placement} except guidance in the first 20 steps ($+0.14$ to
$+0.26$). On 220 images, it is $+0.07$ [$+0.02$, $+0.11$] for guidance in the first 10 steps and
$+0.12$ [$+0.07$, $+0.19$] for adaptive guidance, whose mean $\dO$ is negative. This preference is
not specific to guidance: on 220 images, the judge also prefers the outputs of cache-dit,
TaylorSeer, SpotEdit and both distilled models (Table~\ref{tab:confirm}). The judge is asked which
output is more consistent with the input, and an output produced with less guidance changes the
input less.

\paragraph{Adaptive guidance.} The loss of adaptive guidance on 220 images is concentrated in a few
samples. Thirteen of the 220 samples lose more than one point; their sum ($-41.3$) exceeds the total
over all samples ($-19.6$), and 11 of the 13 are held-out images, which explains why the loss did
not appear on the development set. Three samples, namely the two instructions of one
human-retouching photo and one text edit, lose 7.5 to 9.0 points, almost entirely in prompt
following (7.6 to 8.8 points). Whether these outputs are weaker edits or missing edits would have to
be checked by a person. Compared with step reduction to 22 steps, adaptive guidance is also below in
prompt following on all images ($-0.12$ [$-0.25$, $-0.03$]).

\paragraph{RA-CFGCache.} On 220 images, the joint variant scores $0.14$ [$0.07$, $0.23$] below the
variant with one rule per branch. In our runs, the joint refresh rule uses its refreshes early and reuses
features over long stretches of the middle and late steps. We believe that this is the pattern that
fails, but no table in this report isolates it.

\subsection{Tokens and regions}
\label{app:qwentokens}

RegionE in the setting of its paper scores $+0.08$ [$+0.01$, $+0.14$] above SpotEdit, which has about
the same speed, on the same 220 images. The mean of SpotEdit is lowest for tone changes and background changes ($-0.37$ and $-0.35$,
computed by edit type as in Figure~\ref{fig:types}, which does not show this row), which are edits
that change the whole image. Its control, step reduction to 15 steps, is also lowest on background
changes ($-0.11$) and scores $-0.08$ on tone changes. With 20 samples per
type, we do not attribute the difference to the skipping of regions. SpecEdit (\x{1.22}) is
uncertain on the development set ($-0.37$ [$-0.81$, $0.00$]), with warnings for prompt following and
pairwise preference, whereas step reduction to 27 steps is faster and equivalent. RefAdapt-DiT,
applied on top of the 8-step distilled model, gives a further \x{1.36} (\x{13.14} in total) and is
equivalent on the development set, on which its base model is uncertain. On the
test set, the second setting of FreezePlan is 8.78\,dB higher in PSNR against the original output than
TaylorSeer at the same speed, and MrFlow is worse than the 8-step distilled model of the same speed
by 0.74 [0.54, 0.96] (sample-level intervals).

\subsection{Test set and stability of the outcomes}
\label{app:qwentest}

Five methods on \model{} (CacheScope, RegionE, RA-CFGCache, FreezePlan and MrFlow) were evaluated on
a separate \emph{test set} of 44 samples (22 photos, 4 samples per edit type) under
analysis plans that were fixed before the test images were generated
(Section~\ref{app:contracts}). The test set was drawn from the confirmation set, outside
the development set. As specified in the plans, the unit of the test-set analyses is the sample and not the
photo, and those of FreezePlan use 95\% intervals (Section~\ref{app:contracts}). The comparison with the control
(Section~\ref{sec:control}) was not part of the plans, and no such test was run on \flux{}.

\begin{table*}[tp]
\centering
\caption{Test set of \model{} (44 images). Intervals are 90\% sample-level intervals unless marked
otherwise. \emph{Uncertain (positive)}: the mean is above zero. The last column gives the
photo-level outcome on the development set.}
\label{tab:test}
\footnotesize
\setlength{\tabcolsep}{3pt}
\begin{tabular}{@{}llrlll@{}}
\toprule
Method & Configuration & Speedup & $\dO$ [CI] & Outcome & On development set \\
\midrule
CacheScope & 26 forwards & \x{2.92} & $+0.05$ [$-0.05$, $+0.15$] & equivalent & equivalent \\
CacheScope & 20 forwards & \x{3.73} & $-0.09$ [$-0.20$, $0.00$] & uncertain & worse \\
RegionE & paper setting & \x{2.83} & $+0.10$ [$-0.06$, $+0.29$] & uncertain (positive) & equivalent \\
RegionE & 6-step warm-up & \x{3.43} & $+0.02$ [$-0.12$, $+0.16$] & equivalent & equivalent \\
RA-CFGCache & default & \x{2.62} & $-0.02$ [$-0.12$, $+0.08$] & equivalent & worse \\
RA-CFGCache & fast & \x{3.05} & $-0.23$ [$-0.41$, $-0.08$] & worse & uncertain \\
FreezePlan & primary & \x{5.89} & $-0.61$ [$-1.08$, $-0.13$] (95\%) & worse & worse \\
FreezePlan & second & \x{4.88} & $+0.14$ [$-0.06$, $+0.34$] (95\%) & uncertain (positive) & uncertain \\
MrFlow & 12 steps & \x{9.44} & $-0.56$ [$-0.73$, $-0.39$] & worse & worse \\
\bottomrule
\end{tabular}
\end{table*}

\paragraph{Development set and test set.} Five of the nine outcomes on the test set agree with the
development set (Table~\ref{tab:test}): CacheScope at \x{2.92} and RegionE with a 6-step warm-up are
equivalent on both sets, MrFlow and the primary setting of FreezePlan are worse on both, and the
second setting of FreezePlan is uncertain on both. The other four change: CacheScope at \x{3.73}
(from worse to uncertain), RegionE in the setting of its paper (from equivalent to uncertain, with a
positive mean), and RA-CFGCache in its default setting (from worse to equivalent) and in its fast
setting (from uncertain to worse). In the comparisons between methods at the same
budget on the test set, CacheScope is 1.72\,dB [0.89, 2.53] higher in PSNR than its variant with the raw change signal.
RA-CFGCache is 1.40\,dB [0.63, 2.16] lower in PSNR than its per-branch variant.
In each of the four cases that change, the interval ends near the margin or near zero, and the 220
images settle three of them: CacheScope with 20 forward passes and RegionE are equivalent, and
RA-CFGCache is worse and below its control. The intervals are those of the plans, whose scoring takes the naturalness score
alone as perceptual quality, and the outcomes follow the rule of Section~\ref{sec:rule}. With the scoring used in the rest of the report (Section~\ref{sec:axes}),
eight of the nine outcomes are the same, and CacheScope with 20 forward passes is worse ($-0.10$
[$-0.21$, $-0.001$]), as on the development set.

\paragraph{Subsets of the confirmation run.} On the 44 test images alone, 13 of the \NQwenConfirm{}
configurations of Table~\ref{tab:confirm} are uncertain and 15 are equivalent, whereas 25 are
equivalent on all 220 images. For 11 of the 13, the interval extends above $+0.2$. One test photo
contributes much of this effect: the output of the original model received a low perceptual-quality
score on both of its instructions (2.7 and 4.3 out of 10), and 16 and 18 of the 30 configurations
score more than one point above it on these two samples. Leaving out one photo at a time changes the
outcome of 16 configurations on the test subset, of 7 on the development subset (22 photos each),
and of 4 on all 220 images (110 photos), namely the three uncertain ones and RA-CFGCache in its
default setting (recomputed with the photo-level bootstrap).

\paragraph{Development images and held-out images.} Over the \QwenVsPlainAllN{} configurations with a
control, the mean paired difference is $+0.04$ on the development images and $-0.01$ on the held-out
images (difference $+0.05$ [$-0.03$, $+0.15$]). Over the seven configurations at \x{2.7} and above, it is
$+0.14$ compared with $+0.01$ (difference $+0.14$ [$-0.02$, $+0.34$]). Both intervals were
recomputed by resampling photos within each subset. The differences of the methods to the original
model are about the same on the two subsets ($-0.02$ and $-0.05$ for these seven configurations), whereas
their controls score lower on the development images ($-0.17$ compared with $-0.05$; step reduction
to 10 steps, $-0.23$ compared with $-0.06$; step reduction to 14 steps, $-0.11$ compared with
$+0.02$). This is largely due to the two background-change samples of
Section~\ref{app:qwensteps}.

\paragraph{Two judging runs.} The development images were judged once in the development run and
again in the confirmation run, in which they were generated with the same seeds and settings. For
the 26 configurations that have both, the mean $\dO$ changed by at most 0.07 between the two runs,
and the outcome changed for 3 of them (the 8-step distilled model, FreezePlan and SpotEdit), each
with an interval bound close to the margin or to zero.

These checks qualify the comparisons of individual methods. We next test their combinations, measuring both the realized speedups and their effects on judged quality and fidelity to the full-step output.
\section{Combinations of Methods}
\label{sec:combination}

The product in the cost formula (Eq.~\eqref{eq:cost}) suggests that methods acting on different factors may multiply their speedups. A combination should also be compared with the same control as any single
method, namely step reduction at the same speed. This section examines combinations of two parts in
reference execution on both main models, and Section~\ref{sec:onegpustack} then stacks all four
computation-reducing families on one GPU. Unless stated otherwise, the results in this
section are from the development sets (44 images per model, one seed), the smallest of our
evaluation sets. The product is a prediction, not a guarantee: fixed overheads and interactions can change the realized speedup.

We test whether the speedup of a combination is the product of the speedups of its parts, and
whether the combination is better than its control on judged quality or fidelity to the full-step output.

\begin{figure*}[tp]
\centering
\includegraphics[width=\linewidth]{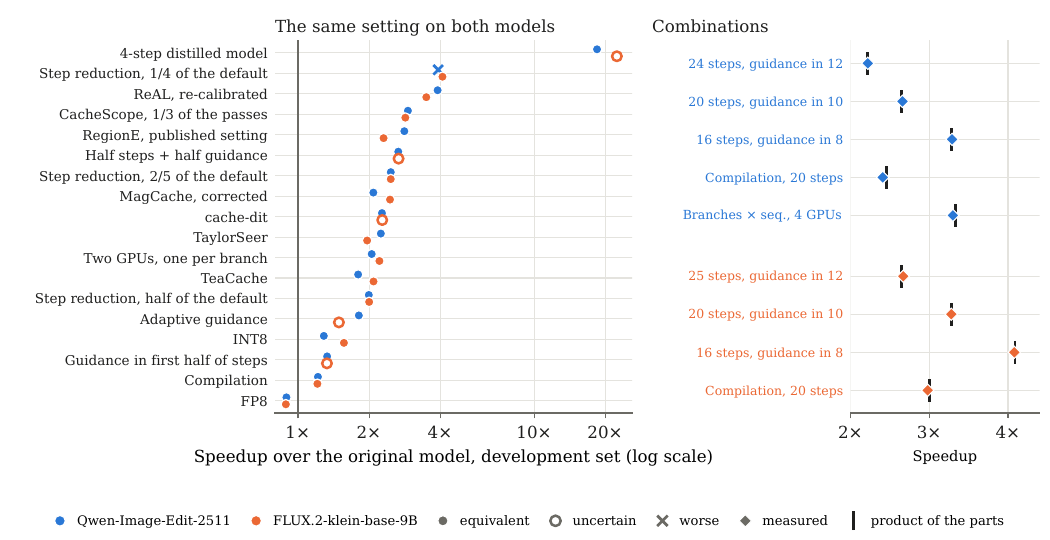}
\caption{Speed of the same settings on both models, and of combinations. Left: speedup of the same
kind of setting on the two development sets (44 images each; Section~\ref{sec:fluxbase}); the
marker gives the outcome there (Table~\ref{tab:transfer} gives it on 220 images), rows pair the
closest available settings, and the caches on \flux{} are the corrected versions. Right: one row per
combination (blue: \model{}, orange: \flux{}; ``guidance in 12'': negative branch only in the first
12 steps); the diamond is the measured speedup and the tick the product of the speedups of the parts,
which agree to within 2\% (Tables~\ref{tab:combo} and~\ref{tab:fluxbcombo}).}
\label{fig:transfer}
\end{figure*}

\paragraph{Setup.} On each model, we combined a reduced step count with guidance in the first half
of its steps (24, 20 and 16 steps on \model{}, with guidance in the first 12, 10 and 8; 25, 20 and 16
steps on \flux{}), and 20 steps with compilation. On \model{} we also ran the guidance branches and
the token sequence in parallel on four GPUs. Each part was also measured alone on the same images,
and the predicted speedup of a combination is the product of the speedups of its parts. For
example, 20 of 40 steps alone give \x{1.99} and guidance in the first half of the steps alone gives
\x{1.33}, so 20 steps with guidance in the first 10 are predicted at \x{2.65}; the measured speedup
is \x{2.66}. Figure~\ref{fig:transfer} (right) compares every combination in this way, and
Tables~\ref{tab:combo} and~\ref{tab:fluxbcombo} in Section~\ref{app:combo} give all numbers.

\paragraph{Speed.} The product rule holds on both models: over the nine combinations, the measured
speedup is within 2\% of the product, and within 0.5\% for the six combinations of steps and
guidance (Figure~\ref{fig:transfer}, right). The rule becomes less accurate when one part has a cost that the
other part does not reduce (Section~\ref{app:combo}).

\paragraph{Combining controllers.} Caching, region-aware computation, the adaptive sampler
and guidance scheduling each replace the forward pass, and each implementation assumes that it alone
decides which passes are computed and on which tokens. For example, the residual stored by a cache
no longer matches the call that it replaces once another controller removes a branch or changes the
step size or the set of tokens. In the comparison of methods, the toolkit therefore runs one
controller at a time, which can be combined with a reduced step count, a distilled adapter,
compilation or several GPUs.

Two controllers can run together only under a joint design that keeps their states consistent, and
such a design is a method of its own. RA-CFGCache, which couples a cache to both guidance branches,
is the only configuration on \model{} that is below its control on all 220 images
(Table~\ref{tab:confirmplain}), whereas caching each branch separately is not. The released caches
that share one state between the branches (Section~\ref{sec:fluxdev}) are an unintended joint design
of this kind. Section~\ref{sec:stackbuild} describes the joint design with which the stacking study
runs controllers of three families in one forward pass, and the check that each of them passes.

\paragraph{Quality.} Judged-quality outcomes depend on the model and control; some combinations reflect trends seen in their parts. On \model{}, the
four single-GPU combinations are indistinguishable from their controls. On \flux{}, the three
combinations of steps and guidance are uncertain, with intervals that extend above the margin, and
two of them are above their controls; compilation with 20 steps is equivalent and indistinguishable
from its control. Guidance in the first 10 steps alone
showed the same tendency on this set and lost it on 220 images (Section~\ref{app:combo}). On
\model{}, the four-GPU setting is above its control, which is itself worse than the original model on
this set (Table~\ref{tab:combo}). In
fidelity, a combination follows the part that costs the most fidelity. On \model{}, each combination
of steps and guidance is closer to the original output than its control; on \flux{} it is further,
because guidance truncation itself changes the image on that model. Compilation increases the speed
without changing the image beyond runtime noise (Section~\ref{app:combo}).

\paragraph{One GPU in reference execution.} In reference execution on one GPU, the fastest
training-free configurations that are equivalent on 220 images are those of
Sections~\ref{sec:steps} and~\ref{sec:fluxbase}: about a quarter
of the steps (\x{\QwenPlainEqSpeed} on \model{}, with two warnings, and \x{\FluxPlainEqSpeed} on
\flux{}, with one) and ReAL (\x{3.91} and \x{4.31}). The settings that execute the same
computation faster were measured alone on this set: compilation gives \x{1.23} and \x{1.20}, and
INT8 gives \x{1.55} on \flux{}, each at equivalent judged quality. A
reduced step count together with compilation was measured on the development sets only, at 20
steps (\x{2.41} and \x{2.98}, both equivalent; Tables~\ref{tab:combo} and~\ref{tab:fluxbcombo}).
On \model{}, Section~\ref{sec:onegpustack} measures step reduction with compilation and INT8
quantization on the confirmation set, down to \OmniControlSteps{} steps, and adds the other three families. On
\flux{}, no such stack was built.

\paragraph{A second GPU.} Where two GPUs are available for one edit, a reduced step count,
compilation and one GPU per guidance branch need no controller. With \QwenStackFastSteps{} steps on
\model{} and \FluxStackFastSteps{} steps on \flux{}, this combination reaches
\x{\QwenStackFastSpeed} and \x{\FluxStackFastSpeed} at equivalent judged quality. Its PSNR is close to that of the same step count on one GPU. Both results rest on one sampling seed
(Table~\ref{tab:stack} in Section~\ref{app:combo}). On \model{}, it is slower than the stack on
one GPU of Section~\ref{sec:onegpustack}.

\paragraph{Takeaway.} \textbf{The measured speedups of the tested combinations were close to the product of the parts on both models. Fidelity to the full-step output followed the part with the greatest fidelity loss. On 220 images in reference execution, the fastest equivalent training-free settings on one GPU remain about a quarter of the steps and ReAL. Both reach about \x{4}. A joint design lets controllers from several families run together.}

The next section builds such a stack of the four computation-reducing families on \model{}.

\begin{table*}[tp]
\centering
\caption{The stack, family by family, on \model{} in deployment-grade execution. Each indented row
adds one setting to the row above it; variant~A is the stack with the region chosen one step
earlier (Section~\ref{sec:stackfrontier}). \emph{Passes}: forward passes of the transformer per
edit, computed in full / with reused or restricted tokens / skipped by the cache (means per edit).
\emph{Set}: D, the 44 development images with one seed; C1 and C2, the 220 confirmation images with
the first and the second seed. \emph{Time}: median seconds per edit; the original model takes
\OmniOrigSecondsB\,s on the second seed. \emph{Gain}: speedup over the row above on the same seed
(\textsuperscript{d}: over the 40-step run, which was timed on the development images and not
judged). $\dO$, the outcome and the net preference of the pairwise judge are relative to the
original model, with
warnings as superscripts as in Table~\ref{tab:confirm}; a configuration passes the per-seed rule
when it is equivalent without a PQ or PVC warning on C1 and on C2. PSNR (dB) is to the original
output.}
\label{tab:stackbuild}
\scriptsize
\setlength{\tabcolsep}{3pt}
\resizebox{\linewidth}{!}{%
\begin{tabular}{@{}llcllllllr@{}}
\toprule
Configuration & Passes & Set & Time (s) & Speedup & Gain & $\dO$ [90\% CI] & Outcome & Net preference [90\% CI] & PSNR \\
\midrule
Original model & 80 / -- / -- & C1 & 79.65 & \x{1.00} & & & & & \\
Compilation and INT8, 40 steps & 80 / -- / -- & D & 52.11 & \x{1.54} & \x{1.54} & \multicolumn{4}{l}{timed only} \\
\addlinespace[2pt]
\quad + 16 of 40 steps & 32 / -- / -- & C1 & 20.89 & \x{3.81} & \x{2.49}\textsuperscript{d} & $+0.008$ [$-0.054$, $+0.073$] & equivalent & $-0.002$ [$-0.064$, $+0.057$] & 28.2 \\
 &  & C2 & 20.91 & \x{3.84} & \x{2.49}\textsuperscript{d} & $+0.038$ [$-0.016$, $+0.095$] & equivalent & $0.000$ [$-0.055$, $+0.057$] & 28.4 \\
\quad + guidance in the first 8 & 24 / -- / -- & C1 & 15.97 & \x{4.99} & \x{1.31} & $-0.027$ [$-0.117$, $+0.065$] & equivalent & $-0.011$ [$-0.073$, $+0.048$] & 28.0 \\
 &  & C2 & 15.68 & \x{5.11} & \x{1.33} & $-0.018$ [$-0.094$, $+0.051$] & equivalent & $-0.039$ [$-0.095$, $+0.018$] & 28.2 \\
\quad + TaylorSeer & 16.8 / -- / 7.2 & C1 & 11.33 & \x{7.03} & \x{1.41} & $-0.002$ [$-0.085$, $+0.078$] & equivalent & $+0.073$ [$+0.011$, $+0.134$] & 27.9 \\
 &  & C2 & 11.40 & \x{7.03} & \x{1.38} & $-0.029$ [$-0.103$, $+0.040$] & equivalent & $+0.025$ [$-0.034$, $+0.084$] & 27.8 \\
\quad + reference reuse & 9.8 / 7.0 / 7.2 & C1 & 9.85 & \x{8.08} & \x{1.15} & $-0.017$ [$-0.094$, $+0.062$] & equivalent & $-0.023$ [$-0.091$, $+0.045$] & 27.4 \\
 &  & C2 & 9.85 & \x{8.14} & \x{1.16} & $-0.027$ [$-0.089$, $+0.035$] & equivalent & $-0.043$ [$-0.107$, $+0.020$] & 27.1 \\
\quad + RegionE: \textbf{the stack} & 8.0 / 8.8 / 7.2 & C1 & 8.27 & \x{9.63} & \x{1.19} & $-0.029$ [$-0.111$, $+0.054$] & equivalent & $-0.009$ [$-0.075$, $+0.059$] & 27.0 \\
 &  & C2 & 8.26 & \x{9.71} & \x{1.19} & $-0.017$ [$-0.093$, $+0.058$] & equivalent & $-0.055$ [$-0.111$, $+0.002$] & 26.8 \\
\addlinespace[2pt]
Variant A & 6.0 / 10.8 / 7.2 & C1 & 7.53 & \x{10.57} & \x{1.10} & $-0.026$ [$-0.099$, $+0.047$] & equivalent & $+0.011$ [$-0.057$, $+0.080$] & 26.4 \\
 &  & C2 & 7.46 & \x{10.75} & \x{1.11} & $-0.065$ [$-0.144$, $+0.009$] & equivalent\textsuperscript{PQ} & $-0.050$ [$-0.111$, $+0.014$] & 26.3 \\
 
\bottomrule
\end{tabular}}
\end{table*}

\section{Stacking the Four Families on One GPU}
\label{sec:onegpustack}

This section measures how far the four computation-reducing families go on \model{} when they are
stacked on one GPU, and what each of them costs. All runs use deployment-grade execution, and
Section~\ref{sec:stackstudy} gives the setup of the study: its scale, the per-seed rule and the
identity checks. A configuration \emph{passes} when it meets the per-seed rule, that is, when it is
equivalent without a warning on perceptual quality or on preference on each seed.

In this section, a speedup divides the median time of the original model in reference execution on
the same images and seed (\OmniOrigSecondsA\,s and \OmniOrigSecondsB\,s on the two confirmation
seeds, 80.23\,s on the development images) by that of the configuration. On the first confirmation
seed, this reference is 0.7\% shorter than the fixed reference time of Section~\ref{sec:models}.
Intervals are given with three decimals, because several of them end close to zero. Section~\ref{sec:stackfrontier} compares the stack with step reduction at the same speed.

\subsection{Construction of the stack}
\label{sec:stackbuild}
We build the stack one family at a time on top of deployment-grade execution and measure every
stage (Table~\ref{tab:stackbuild}).

\paragraph{Setup.} The first three families use settings that Section~\ref{sec:analysis} measured
one at a time in reference execution. The stack runs 16 of the 40 steps, computes the negative
guidance branch only in the first 8 of them (guidance truncation), and applies the TaylorSeer cache
of the runtime~\cite{taylorseer} with one state per branch. The cache skips a forward pass, except
for its first block, when the output of that block has changed by less than a relative
threshold of 0.12 since the last computed pass, and it extrapolates the skipped output. It computes the first four steps in full and
never skips more than two passes in a row.

The fourth family, fewer tokens, enters with two methods that we implemented in the runtime for
this study. \emph{Reference reuse} follows RefAdapt-DiT~\cite{refadapt}: in a reuse pass, the
tokens of the input photo are not recomputed, and the other tokens attend to keys and values of
these tokens that were stored in an earlier pass. A pass reuses them while the noise level has
changed by less than a budget since they were stored, 0.05 while both guidance branches are
computed and 0.20 afterwards.

The second token method is RegionE~\cite{regione}. After the fourth step, it marks as edited the
tokens whose predicted final content has a cosine similarity of at most $\eta$ to the input photo.
In the next ten steps, it computes only these tokens and the text, while the other image tokens
keep their last computed velocity; one full pass in between refreshes them, and the last two steps
are computed in full. We set $\eta$ to 0.9 instead of the published 0.8, which raises the median
share of tokens marked as edited from \OmniRhoDefault{} to \OmniRhoStack{} on the development
images.

\paragraph{Joint design.} These controllers share one forward pass, which
Section~\ref{sec:combination} excludes for controllers that were written independently. Three rules
keep them consistent. Every pass keeps the token sequence at its full length, so that the cache
sees the same shapes whether a pass is computed in full, reuses the tokens of the input photo or
computes the edited region only. The first transformer block, on which the cache bases its
decision, is always computed in full. Each guidance branch has its own cache state and its own
stored keys and values. Attached but switched off, each added method reproduces the configuration
without it byte for byte on the \OmniIdentityN{} development images
(Section~\ref{sec:stackstudy}). With a fixed compilation cache directory, the outputs of a configuration are also reproduced byte for byte. The configuration with reference reuse but without RegionE used a different compilation cache from those with RegionE.

\paragraph{Speed.} Of the 80 forward passes of the original model, \OmniPassAfterTwo{} remain after
the first two families, and the stack computes \OmniPassFull{} of them in full on average. The
cache skips \OmniPassSkip{} passes, \OmniPassReuse{} passes reuse the keys and values of the input photo, and
\OmniPassRegion{} compute only the edited region (Table~\ref{tab:stackbuild}). One edit takes
\OmniStackSeconds\,s instead of about \QwenOrigSeconds\,s, which is \x{\OmniStackSpeedA} and
\x{\OmniStackSpeedB} faster on the two seeds. Compilation and INT8 quantization contribute \x{\OmniExecSpeed},
timed on the development images, and on the first seed the five stages contribute
\x{\OmniBuildStepsGain} (steps), \x{\OmniBuildGuidGain} (guidance), \x{\OmniBuildCacheGain} (cache),
\x{\OmniBuildReuseGain} (reference reuse) and \x{\OmniBuildRegionGain} (RegionE). By the total time
over the 220 images instead of the median, the speedup is \x{\OmniStackTotalA} and
\x{\OmniStackTotalB}.

\paragraph{Judged quality.} All five stages on top of compilation and INT8 were run on the 220
confirmation images with two seeds, and each of them passes on both. For the stack, $\dO$ is
\OmniStackCIA{} and \OmniStackCIB, so both intervals lie within $\pm0.12$. The rule allows a warning
on prompt following alone, and none occurred in the confirmation runs. For 16 steps alone, $\dO$ is
\OmniStepsSixteenCIA{} and \OmniStepsSixteenCIB. On the 44 development images, the same
configuration is classified as worse (\OmniDevStepsCI), so its outcome differs between the two
sets, as it does for step reduction to 14, 12 and 10 steps in reference execution
(Section~\ref{sec:test}).

\paragraph{Takeaway.} \textbf{Sixteen steps, guidance in the first eight, the TaylorSeer cache,
reference reuse and RegionE run together in one forward pass under a joint design; in
deployment-grade execution they make one edit \OmniStackSpeedLo--\x{\OmniStackSpeedHi} faster, and
the stack passes the per-seed rule.}

\begin{table*}[tp]
\centering
\caption{Cost of one setting at a time, and of two settings together, on \model{} in
deployment-grade execution. Part~(a): paired difference between a configuration with the setting
and the same configuration without it, with its gain in speed. In the row marked $\eta$ 0.8 $\to$ 0.9, the RegionE threshold $\eta$ changes as well. \emph{Three families}: the stack
without its two token methods; \emph{reuse}: reference reuse, whose budget is the largest change of
the noise level since the stored pass; \emph{denser TaylorSeer}: threshold 0.24 and up to three
skipped passes in a row; in the caching rows, guidance is computed in the first half of the steps.
Part~(b): for two settings added to the same configuration, the measured
speedup relative to the product of the two gains, and the measured difference minus the sum of the
two single differences; for the stack, the speed is given for each seed, and the test is
\emph{approximate}, because RegionE alone was run with $\eta=0.8$ and the stack has $\eta=0.9$. \emph{Set}: C, the 220
confirmation images with the two seeds pooled; C1, the same images with the first seed; D, the 44
development images; two settings have a row for C and for D. PQ: perceptual quality. Intervals
are 90\% photo-level intervals, and an
interval that excludes zero is in bold.}
\label{tab:stackprice}
\scriptsize
\setlength{\tabcolsep}{4pt}
\resizebox{\linewidth}{!}{%
\begin{tabular}{@{}llllll@{}}
\toprule
Setting & Set & Speed & $\dO$ [90\% CI] & PQ [90\% CI] & Net preference [90\% CI] \\
\midrule
\multicolumn{6}{@{}l}{\emph{(a) One setting changed}} \\
\multicolumn{6}{@{}l}{Fewer steps} \\
\quad three families, 20 $\to$ 16 steps & C & \x{1.06} & $+0.010$ [$-0.035$, $+0.050$] & $-0.029$ [$-0.084$, $+0.018$] & $-0.015$ [$-0.047$, $+0.015$] \\
\quad three families, 16 $\to$ 14 steps & C & \x{1.13} & $-0.038$ [$-0.081$, $+0.003$] & $-0.019$ [$-0.070$, $+0.033$] & $-0.001$ [$-0.035$, $+0.032$] \\
\quad three families, 14 $\to$ 12 steps & C & \x{1.05} & $-0.024$ [$-0.066$, $+0.020$] & $-0.025$ [$-0.066$, $+0.018$] & {\bfseries\boldmath $-0.067$ [$-0.102$, $-0.033$]} \\
\quad step reduction alone, 14 $\to$ 12 steps & C1 & \x{1.16} & $-0.002$ [$-0.055$, $+0.051$] & $+0.010$ [$-0.057$, $+0.076$] & $-0.014$ [$-0.064$, $+0.036$] \\
\quad step reduction alone, 12 $\to$ 10 steps & C1 & \x{1.20} & {\bfseries\boldmath $-0.086$ [$-0.138$, $-0.035$]} & {\bfseries\boldmath $-0.112$ [$-0.179$, $-0.054$]} & {\bfseries\boldmath $-0.070$ [$-0.123$, $-0.023$]} \\
\multicolumn{6}{@{}l}{Fewer guidance branches} \\
\quad guidance in the first 8 of 16 steps & C & \x{1.32} & $-0.045$ [$-0.105$, $+0.008$] & $-0.038$ [$-0.105$, $+0.016$] & {\bfseries\boldmath $-0.024$ [$-0.048$, $-0.001$]} \\
\quad  & D & \x{1.32} & {\bfseries\boldmath $+0.103$ [$+0.023$, $+0.199$]} & $+0.055$ [$-0.027$, $+0.143$] & $-0.011$ [$-0.068$, $+0.045$] \\
\quad guidance in the first 7 of 14 steps & D & \x{1.34} & $-0.036$ [$-0.119$, $+0.044$] & $-0.043$ [$-0.145$, $+0.052$] & $-0.023$ [$-0.102$, $+0.045$] \\
\quad three families, guidance in 3 instead of 8 & D & \x{1.19} & $-0.114$ [$-0.274$, $+0.018$] & {\bfseries\boldmath $-0.123$ [$-0.257$, $-0.018$]} & $+0.045$ [$-0.057$, $+0.148$] \\
\multicolumn{6}{@{}l}{Caching} \\
\quad TaylorSeer added, 16 steps & C & \x{1.39} & $+0.007$ [$-0.027$, $+0.039$] & $+0.030$ [$-0.007$, $+0.069$] & {\bfseries\boldmath $+0.074$ [$+0.045$, $+0.101$]} \\
\quad  & D & \x{1.40} & $+0.009$ [$-0.071$, $+0.091$] & $+0.059$ [$-0.016$, $+0.141$] & {\bfseries\boldmath $+0.125$ [$+0.057$, $+0.193$]} \\
\quad TaylorSeer added, 14 steps & D & \x{1.37} & $+0.022$ [$-0.029$, $+0.076$] & $+0.007$ [$-0.055$, $+0.068$] & $+0.102$ [$-0.023$, $+0.227$] \\
\quad TaylorSeer instead of cache-dit, 20 steps & C & \x{1.00} & $+0.002$ [$-0.036$, $+0.040$] & $+0.037$ [$-0.008$, $+0.083$] & {\bfseries\boldmath $+0.064$ [$+0.030$, $+0.098$]} \\
\quad denser TaylorSeer & D & \x{1.25} & {\bfseries\boldmath $-0.332$ [$-0.565$, $-0.133$]} & {\bfseries\boldmath $-0.400$ [$-0.693$, $-0.175$]} & {\bfseries\boldmath $-0.216$ [$-0.398$, $-0.057$]} \\
\multicolumn{6}{@{}l}{Fewer tokens} \\
\quad reuse added, budget 0.05 & C & \x{1.08} & $+0.005$ [$-0.039$, $+0.046$] & {\bfseries\boldmath $+0.050$ [$+0.010$, $+0.094$]} & {\bfseries\boldmath $-0.085$ [$-0.127$, $-0.044$]} \\
\quad reuse added, budget 0.10 & C & \x{1.13} & $-0.020$ [$-0.059$, $+0.021$] & $+0.009$ [$-0.037$, $+0.061$] & {\bfseries\boldmath $-0.105$ [$-0.147$, $-0.067$]} \\
\quad reuse added, budget 0.05 / 0.20 (the stack) & C & \x{1.15} & $-0.007$ [$-0.042$, $+0.031$] & $+0.010$ [$-0.025$, $+0.049$] & {\bfseries\boldmath $-0.082$ [$-0.124$, $-0.044$]} \\
\quad reuse added, refresh every third step & C & \x{1.23} & $-0.019$ [$-0.059$, $+0.024$] & $+0.009$ [$-0.041$, $+0.066$] & {\bfseries\boldmath $-0.089$ [$-0.131$, $-0.048$]} \\
\quad RegionE added, $\eta=0.8$, no reuse & C & \x{1.30} & $-0.019$ [$-0.057$, $+0.018$] & $+0.004$ [$-0.033$, $+0.043$] & $-0.011$ [$-0.042$, $+0.022$] \\
\quad RegionE added to reuse, $\eta=0.9$ & C & \x{1.19} & $-0.001$ [$-0.040$, $+0.035$] & $-0.018$ [$-0.050$, $+0.015$] & $+0.001$ [$-0.027$, $+0.031$] \\
\quad reuse added to RegionE ($\eta$ 0.8 $\to$ 0.9) & C & \x{1.05} & $+0.011$ [$-0.028$, $+0.056$] & $-0.012$ [$-0.048$, $+0.025$] & {\bfseries\boldmath $-0.069$ [$-0.103$, $-0.039$]} \\
\quad region one step earlier (variant A) & C & \x{1.10} & $-0.022$ [$-0.065$, $+0.020$] & $-0.007$ [$-0.042$, $+0.029$] & $+0.013$ [$-0.019$, $+0.044$] \\
\midrule
\multicolumn{6}{@{}l}{\emph{(b) Two settings together}} \\
\quad guidance in 8 $\times$ TaylorSeer, 16 steps & D & $-$1.7\% & $-0.001$ [$-0.122$, $+0.119$] & $+0.025$ [$-0.066$, $+0.141$] & $-0.011$ [$-0.102$, $+0.080$] \\
\quad guidance in 8 $\times$ cache-dit, 16 steps & D & $-$2.0\% & $-0.188$ [$-0.396$, $+0.011$] & $-0.066$ [$-0.266$, $+0.161$] & $+0.080$ [$-0.023$, $+0.182$] \\
\quad guidance in 8 $\times$ TeaCache, 16 steps & D & $+$3.9\% & $-0.082$ [$-0.220$, $+0.044$] & $-0.139$ [$-0.305$, $0.000$] & $-0.011$ [$-0.125$, $+0.091$] \\
\quad guidance in 10 $\times$ TaylorSeer, 20 steps & D & $+$0.2\% & $-0.025$ [$-0.129$, $+0.070$] & $+0.027$ [$-0.041$, $+0.091$] & $+0.023$ [$-0.102$, $+0.148$] \\
\quad guidance in 10 $\times$ cache-dit, 20 steps & D & $+$0.8\% & $+0.012$ [$-0.055$, $+0.094$] & $+0.052$ [$-0.043$, $+0.164$] & $0.000$ [$-0.125$, $+0.125$] \\
\quad reuse $\times$ RegionE, $\eta=0.8$ & D & $-$3.5\% & {\bfseries\boldmath $-0.186$ [$-0.349$, $-0.048$]} & $-0.032$ [$-0.111$, $+0.041$] & $+0.045$ [$-0.057$, $+0.159$] \\
\quad reuse $\times$ RegionE, the stack (approximate) & C & $-$8.4\% / $-$8.7\% & $+0.018$ [$-0.019$, $+0.058$] & $-0.022$ [$-0.055$, $+0.013$] & $+0.013$ [$-0.023$, $+0.050$] \\
 
\bottomrule
\end{tabular}}
\end{table*}

\subsection{Cost of each family}
\label{sec:stackprice}
This subsection measures what each family costs, by changing one setting at a time and comparing
the two configurations image by image.

\paragraph{Setup.} For two configurations that differ in one setting, we compute the paired
differences in $O$, in perceptual quality and in net preference over the same images, with
photo-level intervals (Table~\ref{tab:stackprice}, part~a). For the pairs on the confirmation
images with two seeds, the seeds are pooled, and the images of one photo from both seeds are
resampled together; the half-width of these intervals is about 0.04. Guidance in the first 8 of 16
steps and TaylorSeer added at 16 steps have a pair on both sets; the other pairs that isolate
guidance truncation and the cache are on the 44 development images only, where the half-width is
about 0.1. We say that a setting has \emph{no measurable cost} when none of the three intervals lies
below zero. This is a statement about the judges at this sample size, not about what people see.

\paragraph{Steps.} With guidance truncation and TaylorSeer in place, going from 20 to 16 steps and
from 16 to 14 steps has no measurable cost ($\dO$ of \OmniPriceStepsA{} and \OmniPriceStepsB).
Going from 14 to 12 steps gains only \x{\OmniPriceStepsCGain}, as the cache then skips a smaller
share of the passes (Section~\ref{sec:stackcompose}), and it lowers the net preference
(\OmniPriceStepsCPvc); the 12-step configuration passes on neither seed. Step reduction alone shows the same pattern at a lower speed: from 14 to 12
steps, nothing is measurable on the first seed, and from 12 to 10 steps all three measures fall
($\dO$ of \OmniPriceUniformTen).

\paragraph{Guidance and caching.} On the development images, computing the negative branch only in the
first half of the steps has no measurable cost at 14 steps (\OmniPriceGuidFourteen). At 16 steps
the difference is positive there (\OmniPriceGuidSixteen), because 16 steps alone score low on
these images (Section~\ref{sec:stackbuild}). On the confirmation images, with the seeds pooled,
the difference at 16 steps is \OmniConfirmGuidSixteen{} in $O$ and \OmniConfirmGuidSixteenPq{} in
perceptual quality, and the difference in net preference is \OmniConfirmGuidSixteenPvc{}
(\OmniConfirmGuidSixteenPvcA{} on the first seed and \OmniConfirmGuidSixteenPvcB{} on the second).
Guidance truncation therefore has a small cost in preference, with an interval that ends just below
zero, and no measurable cost in the judge score. Keeping the negative branch only in the first three
steps lowers perceptual quality (\OmniPriceGuidDeepPq).

TaylorSeer added to 16 steps with truncated guidance has no measurable cost in judged quality on
the development images (\OmniPriceCache), and the pairwise judge prefers its outputs
(\OmniPriceCachePvc). The confirmation images show the same with the seeds pooled: the difference
is \OmniConfirmCacheSixteen{} in $O$ and \OmniConfirmCacheSixteenPvc{} in net preference; on the
first seed, perceptual quality is higher as well (\OmniConfirmCacheSixteenPqA). The pairwise judge
also prefers TaylorSeer to cache-dit without extrapolation on the confirmation images
(\OmniPriceCacheVsPlainPvc). A denser setting of the same cache lowers $O$ (\OmniPriceCacheDense).

\paragraph{Tokens.} RegionE has no measurable cost. Added to the three-family configuration with
$\eta=0.8$, it is \x{\OmniRegionGain} faster at a $\dO$ of \OmniRegionEdO{} and a difference in net
preference of \OmniRegionEPvc, and added on top of reference reuse with $\eta=0.9$ it changes
neither (\OmniPriceRegionOnReuse{} and \OmniPriceRegionOnReusePvc). Reference reuse has no
measurable cost in $O$ (\OmniReuseOMin{} to \OmniReuseOMax{} for four refresh rules), but it lowers
the pooled net preference in all four comparisons that change only this setting ($-0.082$ to
\OmniReusePvcMin), with every interval below zero. This cost does not grow with the amount of reuse, whose gain ranges
from \x{\OmniReuseGainMin} to \x{\OmniReuseGainMax}.

The cost of the two token methods together is therefore a cost in preference. Relative to the
three-family configuration, the stack differs by \OmniStackMinusBase{} in $O$ and by
\OmniStackMinusBasePvc{} in net preference. Against the original model, its net preference is
\OmniStackPooledPvc, compared with \OmniBasePooledPvc{} for the three-family configuration. At the
same speed, reference reuse is not better than fewer steps: the configuration with reuse
(\x{\OmniReuseVsStepsSpeedA}) is indistinguishable in judged quality from the three-family
configuration with 14 steps (\x{\OmniReuseVsStepsSpeedB}; \OmniReuseVsStepsCI) and is preferred
less often (\OmniReuseVsStepsPvc).

\paragraph{Takeaway.} \textbf{Each family has a range of settings without measurable cost in the
judge score: down to 14 steps in the three-family configuration, guidance in the first half of the steps, the sparse
TaylorSeer cache, and RegionE with $\eta=0.9$. The pairwise judge separates more: reference reuse
lowers the net preference in every comparison, guidance truncation at 16 steps lowers it slightly
on the confirmation images, and TaylorSeer raises it. Each stage and the whole stack still pass
against the original model on both seeds, without a warning.}

\subsection{Composition of speedups and costs}
\label{sec:stackcompose}
This subsection tests whether the speedups of two settings multiply and whether their costs add
when both are applied.

\paragraph{Setup.} For two settings that were each added alone to the same configuration, the
predicted speedup of their combination is the product of the two gains, and the predicted cost is
the sum of the two paired differences. We compare both with the measured combination and report the
residual, measured minus predicted, with its photo-level interval (Table~\ref{tab:stackprice},
part~b). The runs provide \OmniAddN{} such tests: five pairs of guidance truncation with a cache on
the development images, and reference reuse with RegionE on the development images (two thresholds), on each
confirmation seed and with the seeds pooled (the pooled test contains the two single-seed tests,
so these three are not independent).

\paragraph{Speed.} Guidance truncation and a cache multiply, because each removes another factor of
Eq.~\eqref{eq:cost}: in the \OmniMultN{} tests of guidance truncation with a cache, the measured
speedup differs from the product by \OmniMultErrMin\% to \OmniMultErrMax\%. Two settings that remove
the same computation do not multiply. RegionE already leaves out the tokens of the input photo in
the steps in which it computes the edited region, so the two token methods overlap: with $\eta=0.8$
on the development images, reference reuse added to RegionE gains \x{\OmniTokenSameEtaGain} instead
of \x{\OmniTokenSameEtaAlone}, \OmniTokenSameEtaErr\% below the product. For the stack, the
prediction uses RegionE alone at $\eta=0.8$ and is therefore approximate; the stack is slower than
predicted by \OmniTokenApproxDev\% on the development images and by \OmniTokenApproxLo\% and
\OmniTokenApproxHi\% on the two seeds, in part because more tokens are marked as edited at
$\eta=0.9$. Likewise, the share of passes that the cache skips falls from \OmniCacheShareTwenty\% at 20 steps to \OmniCacheShareSixteen\% at 16
and \OmniCacheShareTwelve\% at 12 steps, in part because its four warm-up steps are a larger share
of fewer steps.

\paragraph{Costs.} In \OmniAddOK{} of the \OmniAddN{} tests, the interval of the residual in $O$
includes zero, so no interaction is shown. Most of these tests are on the development images, where
the interval has a half-width of about 0.1, and they do not show that costs add exactly. The
exception is reference reuse with RegionE at the published $\eta=0.8$ on the development images:
the residual is \OmniExceptionResidual, and the configuration is worse than the original model
(\OmniEtaEightCI{} at \x{\OmniEtaEightSpeed}). The loss is concentrated on the five edits that lose
most when reference reuse is added to RegionE. The largest losses are on small text edits in which almost no token is marked as edited, so that the new text is not
refined after the fourth step and strokes of the old text remain.

With $\eta=0.9$, the one further setting that the design of the study allowed, more tokens are
marked as edited, and the residual on the confirmation images is \OmniStackResidual{} with the
seeds pooled. Of the five edits, three recover. Two do not: a text edit in which still no token is
marked, and a style edit in which almost every token is
marked. A weakness on small text edits may therefore remain that the average over
220 images does not show.

\paragraph{Takeaway.} \textbf{The speedups of guidance truncation and a cache multiply to within 4\%.
Two settings that remove the same computation gain less than their product. No interaction
of costs is shown in nine of ten tests; the exception, reference reuse with RegionE at its
published threshold on small text edits, does not appear on average with the threshold of the stack.}

\begin{figure*}[tp]
\centering
\includegraphics[width=\linewidth]{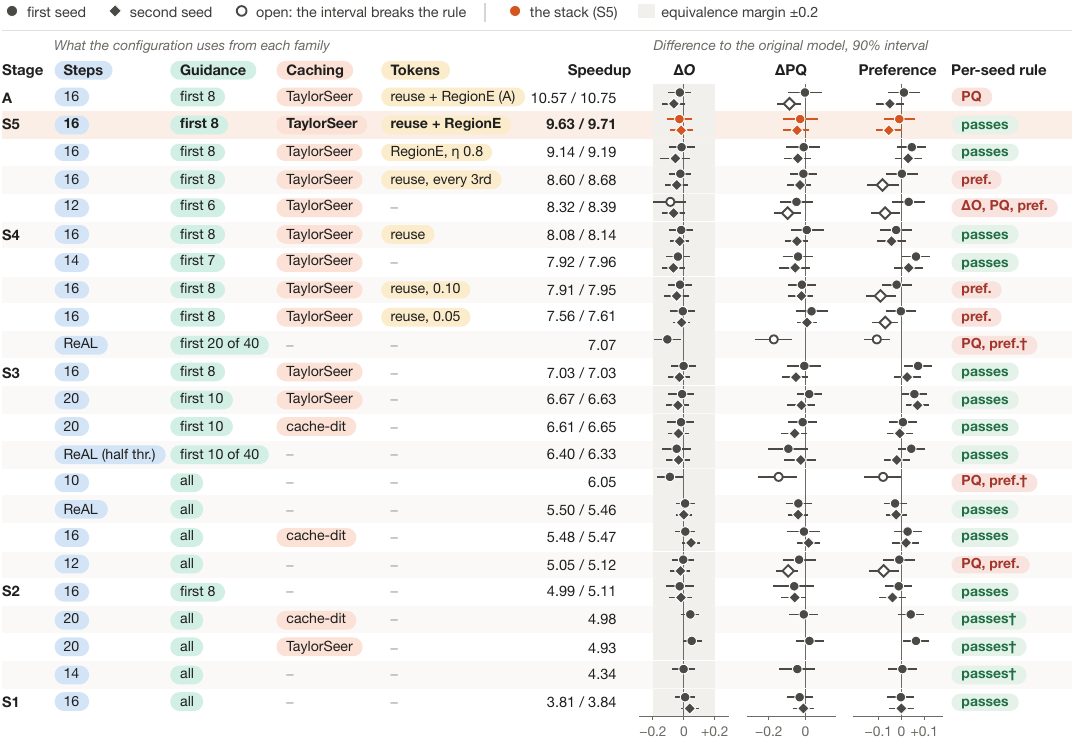}
\caption{\textbf{Above \x{7}, judged quality no longer separates the configurations; warnings on
perceptual quality and on preference do.} The \OmniConfirmN{} configurations of the stacking study
on the 220 confirmation images, fastest first (\model{}, deployment-grade execution; speedups on
the first and the second seed). Left: what each configuration uses from the four families: the
number of steps or the adaptive sampler ReAL, the steps in which the negative guidance branch is
computed, the feature cache, and the token methods (reuse: reference reuse with the budget of the
stack, or with the budget or interval given; A: region chosen one step earlier; half thr.: half of
the re-calibrated thresholds of ReAL, whose guidance steps are counted on its 40-step grid). Right: the three
quantities of the per-seed rule with their 90\% intervals, for the first seed (circle) and the
second seed (diamond): judged quality $\dO$ with the equivalence margin, perceptual quality, and
the net preference of the pairwise judge. A mark is open where its interval breaks the rule, and
the last column names what breaks it ($\dagger$: only the first seed was run). Stage: S1 to S5 are
the five indented configurations of Table~\ref{tab:stackbuild} in order, and A is variant~A. The stack (S5, shaded row) is the fastest
configuration that passes on both seeds. Its same-speed control is listed in Table~\ref{tab:stackcontrol}. Figure~\ref{fig:teaser}(a) shows speed against judged
quality for the stack and for step reduction.}
\label{fig:stackfrontier}
\end{figure*}

\subsection{The fastest configurations}
\label{sec:stackfrontier}
This subsection compares all configurations that were run on the confirmation images under the
per-seed rule, and with step reduction in the same execution (Figure~\ref{fig:stackfrontier}).

\paragraph{Per-seed rule.} Of the \OmniConfirmN{} configurations of the study on the confirmation images,
\OmniTwoSeedN{} were run with both seeds. Of these, \OmniPassBothN{} pass, and the fastest of them
is the stack. A further \OmniPassOneN{} pass on the first seed only, among them variant~A, which chooses the
region after the third instead of the fourth step and is \x{\OmniStackFastSpeedA} and
\x{\OmniStackFastSpeedB} faster than the original model. On the second seed, variant~A is
equivalent with a warning on perceptual quality (\OmniStackFastPqB). The configurations of one seed
share the outputs of the original model for that seed, so their results are not independent, and
all five fail on the second seed.

\paragraph{A band of speeds.} With the seeds pooled, variant~A is indistinguishable from the stack:
the paired differences are \OmniStackFastDiff{} in $O$, \OmniStackFastDiffPq{} in perceptual
quality and \OmniStackFastDiffPvc{} in net preference. Under a normal model of the sampling noise
that takes the pooled estimates as the truth, each of the two would pass on both of two new seeds
with a probability of about \OmniReplicate. The fastest speed is therefore a band rather than a
point: \OmniStackSpeedLo--\x{\OmniStackSpeedHi} under the per-seed rule, and
\OmniStackFastLo--\x{\OmniStackFastHi} when the seeds are pooled, in which case variant~A carries
no warning. We report the stack as the result, because the per-seed rule was fixed before the
confirmation runs.

\begin{table*}[tp]
\centering
\caption{Settings that were stopped on the 44 development images (\model{}, deployment-grade
execution, one seed). Speedup, $\dO$ and outcome are relative to the original model, with warnings
as superscripts as in Table~\ref{tab:confirm}. The last three columns compare each setting, image
by image, with the configuration in the column \emph{Compared with}; an interval that
excludes zero is in bold. The stack with 14 steps keeps guidance in the first half of the steps, and it
chooses and refreshes its region one step earlier than the stack with 16 steps. The 12-step rows have guidance in the first 6 steps and TaylorSeer; UniPC
and the 8 steps that it is compared with have guidance in all steps and no cache; ReAL uses half of
its re-calibrated thresholds and guidance in the first 10 of its 40 grid steps; the rows on
guidance and on caching have 16 steps, except for the row marked 14 steps. Apart from the setting
itself, they have guidance in the first half of the steps and TaylorSeer. \emph{Reused guidance difference}: the negative branch is computed in the
first 3 steps, and the difference between the two branches at the third step is reused up to step
8 of 16 or step 7 of 14. \emph{Denser TaylorSeer}: threshold 0.24 and up to three skipped passes in
a row; \emph{reuse}: reference reuse; PQ: perceptual quality. None of these settings was run on the
confirmation images.}
\label{tab:stacktried}
\scriptsize
\setlength{\tabcolsep}{3pt}
\resizebox{\linewidth}{!}{%
\begin{tabular}{@{}lllllll@{}}
\toprule
 & \multicolumn{3}{c}{Against the original model} & \multicolumn{3}{c}{Against the configuration without the setting} \\
\cmidrule(lr){2-4}\cmidrule(l){5-7}
Setting & Speedup & $\dO$ [90\% CI] & Outcome & Compared with & $\dO$ [90\% CI] & PQ [90\% CI] \\
\midrule
\multicolumn{7}{@{}l}{Fewer steps} \\
\quad 12 steps, time shift 1.5 & \x{7.86} & $-0.251$ [$-0.486$, $-0.067$] & worse\textsuperscript{PF,PQ} & default shift & {\bfseries\boldmath $-0.129$ [$-0.263$, $-0.020$]} & {\bfseries\boldmath $-0.248$ [$-0.509$, $-0.045$]} \\
\quad 12 steps, time shift 3 & \x{8.43} & $-0.181$ [$-0.399$, $+0.006$] & uncertain\textsuperscript{PQ} & default shift & $-0.059$ [$-0.189$, $+0.049$] & $-0.127$ [$-0.352$, $+0.061$] \\
\quad UniPC, 8 evaluations & \x{7.55} & $-0.387$ [$-0.751$, $-0.092$] & worse\textsuperscript{PQ,PVC} & 8 steps & $-0.108$ [$-0.257$, $+0.060$] & $-0.148$ [$-0.318$, $+0.061$] \\
\quad ReAL, guidance in 10 steps, reuse & \x{8.70} & $-0.155$ [$-0.321$, $-0.006$] & worse\textsuperscript{PF} & without reuse & $-0.031$ [$-0.173$, $+0.087$] & $-0.027$ [$-0.255$, $+0.132$] \\
\multicolumn{7}{@{}l}{Fewer guidance branches} \\
\quad guidance in the first 3 steps only & \x{8.52} & $-0.136$ [$-0.309$, $+0.013$] & uncertain\textsuperscript{PF} & first 8 steps & $-0.114$ [$-0.274$, $+0.018$] & {\bfseries\boldmath $-0.123$ [$-0.257$, $-0.018$]} \\
\quad reused guidance difference, 16 steps & \x{8.43} & $-0.373$ [$-0.666$, $-0.093$] & worse\textsuperscript{PQ} & row above & $-0.237$ [$-0.525$, $+0.066$] & {\bfseries\boldmath $-0.434$ [$-0.639$, $-0.248$]} \\
\quad reused guidance difference, 14 steps & \x{9.14} & $-0.367$ [$-0.632$, $-0.115$] & worse\textsuperscript{PQ} & first 7 steps & $-0.260$ [$-0.554$, $+0.017$] & {\bfseries\boldmath $-0.336$ [$-0.682$, $-0.045$]} \\
\multicolumn{7}{@{}l}{Caching} \\
\quad denser TaylorSeer & \x{8.92} & $-0.354$ [$-0.582$, $-0.152$] & worse\textsuperscript{PF,PQ} & sparse setting & {\bfseries\boldmath $-0.332$ [$-0.565$, $-0.133$]} & {\bfseries\boldmath $-0.400$ [$-0.693$, $-0.175$]} \\
\quad TeaCache in place of TaylorSeer & \x{7.46} & $-0.234$ [$-0.524$, $+0.005$] & uncertain\textsuperscript{PQ} & no cache & $-0.202$ [$-0.461$, $+0.005$] & {\bfseries\boldmath $-0.395$ [$-0.757$, $-0.111$]} \\
\quad cache-dit in place of TaylorSeer & \x{7.07} & $-0.170$ [$-0.359$, $+0.002$] & uncertain\textsuperscript{PF,PQ} & no cache & {\bfseries\boldmath $-0.139$ [$-0.272$, $-0.021$]} & $-0.093$ [$-0.239$, $+0.032$] \\
\multicolumn{7}{@{}l}{Fewer tokens} \\
\quad the stack with $\eta=0.8$ & \x{10.00} & $-0.198$ [$-0.402$, $-0.035$] & worse\textsuperscript{PF} & the stack & $-0.123$ [$-0.285$, $+0.005$] & $+0.011$ [$-0.039$, $+0.064$] \\
\quad the stack with 14 steps & \x{11.38} & $-0.049$ [$-0.157$, $+0.063$] & equivalent\textsuperscript{PQ} & the stack & $+0.026$ [$-0.091$, $+0.162$] & $-0.002$ [$-0.095$, $+0.116$] \\
\quad the same, region one step earlier & \x{11.38} & $-0.149$ [$-0.314$, $+0.006$] & uncertain\textsuperscript{PQ} & row above & $-0.100$ [$-0.258$, $+0.028$] & {\bfseries\boldmath $-0.195$ [$-0.377$, $-0.043$]} \\
 
\bottomrule
\end{tabular}}
\end{table*}

\paragraph{What separates the configurations.} Judged quality does not order the fast
configurations. Between \x{7.0} and \x{10.7}, \OmniFlatEquivalent{} of the \OmniFlatResults{}
single-seed results of \OmniFlatConfigs{} configurations of the study are equivalent, and \OmniFlatNoWarning{}
of them carry no warning on perceptual quality or on preference; the one result that is not
equivalent is the 12-step configuration with TaylorSeer on the first seed, whose interval ends at $-0.2005$. Of the \OmniFailN{}
single-seed results of the study that do not pass, \OmniFailWarnN{} are equivalent and carry a
warning on perceptual quality or on preference. These warnings test for any difference, without a
margin, and they change between the two seeds about as often as sampling noise predicts: for the
\OmniSeedFlipConfigs{} configurations with two seeds, a normal model expects \OmniSeedFlipExpLo{} to
\OmniSeedFlipExpHi{} changes of the outcome, and \OmniSeedFlipN{} occurred. The order of the
fastest configurations therefore rests on intervals that end close to zero.

\paragraph{Step reduction in the same execution.} Step reduction alone passes at 16 steps on both
seeds (\x{\OmniStepsSixteenSpeedA} and \x{\OmniStepsSixteenSpeedB}), at 14 steps
(\x{\OmniStepsFourteenSpeed}, first seed only) and at 12 steps on the first seed
(\x{\OmniStepsTwelveSpeedA}). It draws warnings on perceptual quality and on preference at 12 steps
on the second seed (\x{\OmniStepsTwelveSpeedB}) and at 10 steps (\x{\OmniStepsTenSpeed}, first seed
only). Step reduction alone thus draws warnings at speeds well below those at which the stack
passes. In fidelity, the stack (\OmniStackPsnrA{} and \OmniStackPsnrB\,dB) is further from the
original output than 16 steps (\OmniStepsSixteenPsnrA{} and \OmniStepsSixteenPsnrB\,dB), about as
close to it as 14 steps (\OmniStepsFourteenPsnr\,dB) and closer than 12 steps
(\OmniStepsTwelvePsnr\,dB) or 10 steps (\OmniStepsTenPsnr\,dB).

\begin{table*}[tp]
\centering
\caption{The stack and step reduction at the same speed (\model{}, deployment-grade execution, 220
confirmation images). The control keeps \OmniControlSteps{} of the 40 steps, with the same compilation and INT8
quantization. (a)~The columns of the stack and of its control give differences to
the original model on the same seed, with outcomes and warnings as in Table~\ref{tab:confirm}. The last column gives the paired
differences between the two. PSNR and LPIPS are to the original output, and a lower LPIPS is closer.
(b)~The paired difference in $O$ between the stack and its control on three image sets, for each seed and with the seeds
pooled. Intervals are 90\% photo-level intervals. A difference between the stack and its control whose interval excludes zero is in bold.}
\label{tab:stackcontrol}
\scriptsize
\setlength{\tabcolsep}{8pt}
\begin{tabular}{@{}llll@{}}
\toprule
\multicolumn{4}{@{}l}{\emph{(a) All 220 images}} \\
 & The stack & Control, \OmniControlSteps{} steps & Stack $-$ control \\
\midrule
\multicolumn{4}{@{}l}{\emph{First seed}} \\
\quad Time (s) & 8.27 & 8.07 &  \\
\quad Speedup & \x{9.63} & \x{9.87} &  \\
\quad $\dO$ & $-0.029$ [$-0.111$, $+0.054$] & $-0.410$ [$-0.553$, $-0.265$] & {\bfseries\boldmath $+0.382$ [$+0.234$, $+0.534$]} \\
\quad Outcome & equivalent & worse\textsuperscript{PF,PQ,PVC} &  \\
\quad Prompt following & $-0.029$ [$-0.099$, $+0.035$] & $-0.101$ [$-0.172$, $-0.030$] & $+0.072$ [$-0.027$, $+0.165$] \\
\quad Perceptual quality & $-0.029$ [$-0.124$, $+0.067$] & $-0.592$ [$-0.795$, $-0.400$] & {\bfseries\boldmath $+0.563$ [$+0.378$, $+0.757$]} \\
\quad Net preference & $-0.009$ [$-0.075$, $+0.059$] & $-0.416$ [$-0.495$, $-0.332$] & {\bfseries\boldmath $+0.407$ [$+0.325$, $+0.493$]} \\
\quad PSNR (dB) & 27.0 & 19.5 & $+7.5$ \\
\quad LPIPS & 0.096 & 0.207 & $-0.110$ \\
\midrule
\multicolumn{4}{@{}l}{\emph{Second seed}} \\
\quad Time (s) & 8.26 & 8.00 &  \\
\quad Speedup & \x{9.71} & \x{10.02} &  \\
\quad $\dO$ & $-0.017$ [$-0.093$, $+0.058$] & $-0.494$ [$-0.676$, $-0.325$] & {\bfseries\boldmath $+0.476$ [$+0.312$, $+0.653$]} \\
\quad Outcome & equivalent & worse\textsuperscript{PQ,PVC} &  \\
\quad Prompt following & $+0.012$ [$-0.059$, $+0.091$] & $-0.133$ [$-0.271$, $+0.010$] & {\bfseries\boldmath $+0.145$ [$+0.019$, $+0.275$]} \\
\quad Perceptual quality & $-0.045$ [$-0.120$, $+0.021$] & $-0.640$ [$-0.872$, $-0.435$] & {\bfseries\boldmath $+0.595$ [$+0.376$, $+0.831$]} \\
\quad Net preference & $-0.055$ [$-0.111$, $+0.002$] & $-0.409$ [$-0.484$, $-0.327$] & {\bfseries\boldmath $+0.355$ [$+0.273$, $+0.439$]} \\
\quad PSNR (dB) & 26.8 & 19.5 & $+7.3$ \\
\quad LPIPS & 0.095 & 0.202 & $-0.107$ \\
 
\bottomrule
\end{tabular}

\vspace{6pt}
\begin{tabular}{@{}llll@{}}
\toprule
\multicolumn{4}{@{}l}{\emph{(b) Difference in $O$, stack $-$ control}} \\
Images & First seed & Second seed & Both seeds \\
\midrule
All 220 images & {\bfseries\boldmath $+0.382$ [$+0.234$, $+0.534$]} & {\bfseries\boldmath $+0.476$ [$+0.312$, $+0.653$]} & {\bfseries\boldmath $+0.429$ [$+0.284$, $+0.582$]} \\
The 176 images outside the development set & {\bfseries\boldmath $+0.405$ [$+0.238$, $+0.579$]} & {\bfseries\boldmath $+0.452$ [$+0.249$, $+0.660$]} & {\bfseries\boldmath $+0.429$ [$+0.262$, $+0.607$]} \\
The 132 held-out images & {\bfseries\boldmath $+0.416$ [$+0.220$, $+0.626$]} & {\bfseries\boldmath $+0.381$ [$+0.150$, $+0.633$]} & {\bfseries\boldmath $+0.399$ [$+0.199$, $+0.609$]} \\
 
\bottomrule
\end{tabular}
\end{table*}

\paragraph{Step reduction at the speed of the stack.} The control of the stack is step reduction in
the same execution. Relative to the original 40 steps in this execution, the stack is \x{\OmniFourCat} faster
(Section~\ref{sec:stacktiming}), so by the rule of Section~\ref{sec:control} the control has
$\operatorname{round}(40/\OmniFourCat)=\OmniControlSteps$ steps. We ran it on the 220 confirmation images with both seeds
(Table~\ref{tab:stackcontrol}). One edit takes \OmniCtrlSecondsA{} and \OmniCtrlSecondsB\,s, about
3\% less than with the stack. The step count, the images and the criteria were fixed before the run.
At that time, earlier results already favored the stack. Step reduction to 8 steps was worse than the original
model, both in this execution (\OmniStepsEightCI{} at \x{\OmniStepsEightSpeed} on the development images) and in
reference execution (Table~\ref{tab:confirm}). On the development images, the stack was also above 6 steps in Diffusers.

The stack is above this control on both seeds: the paired difference in $O$ is \OmniCtrlDiffA{} and
\OmniCtrlDiffB, and \OmniCtrlDiffPooled{} with the seeds pooled. Most of it comes from perceptual
quality (\OmniCtrlDiffPqA{} and \OmniCtrlDiffPqB). The difference in prompt following is smaller, and
its interval includes zero on the first seed (\OmniCtrlDiffPfA{} and \OmniCtrlDiffPfB). The settings
of the stack were chosen on the development images. Without these images, the difference in $O$ is
\OmniCtrlNoDevA{} and \OmniCtrlNoDevB, and on the held-out images it is \OmniCtrlHeldA{} and
\OmniCtrlHeldB. On all 220 images, the stack is also \OmniCtrlPsnrA{} and \OmniCtrlPsnrB\,dB closer to the original
output. The control is worse than the original model on both seeds (\OmniCtrlOwnA{} and
\OmniCtrlOwnB), with warnings on perceptual quality and on preference.

Two checks support this comparison. The stack and its control were run on different days, so we ran
eight images of the original model again with the control. They are byte-identical to the earlier
ones and take \OmniCtrlRepeatNew\,s in the median, against \OmniCtrlRepeatOld\,s before. On the
development images, the control differs by \OmniCtrlBackend{} in $O$ from 6 steps in Diffusers, and the
PSNR to the original output is \OmniCtrlBackendPsnrNew{} and \OmniCtrlBackendPsnrOld\,dB. On these images, we thus see no difference in $O$ between the two ways of running 6 steps.

The comparison covers the stack as a whole at one speed. It does not show that each method in the
stack is above fewer steps. Compared with 10 steps, which are \OmniStackVsTenRatio{} times slower, the
stack differs by \OmniStackVsTen{} on the first seed. Where step reduction is equivalent, a method
is again indistinguishable from it: ReAL (\x{\OmniRealSpeedA} and \x{\OmniRealSpeedB}) differs from
12 steps by \OmniRealVsTwelve.

\paragraph{Takeaway.} \textbf{Under the per-seed rule, the fastest training-free configuration that passes is the
stack at \OmniStackSpeedLo--\x{\OmniStackSpeedHi}, and a \OmniStackFastLo--\x{\OmniStackFastHi}
variant is indistinguishable from it when the seeds are pooled. Step reduction alone draws warnings
at about \x{5} and above in the same execution and is worse than the original model at 8 steps
(\x{\OmniStepsEightSpeed}). At the speed of the stack, it has \OmniControlSteps{} steps, and the stack is above it
in judged quality and closer to the original output on both seeds.}

\subsection{Settings that did not pass}
\label{sec:stacktried}
This subsection reports the settings that were stopped on the development images, on which the
study screened \OmniDevN{} configurations (Table~\ref{tab:stacktried}).

\paragraph{Steps and guidance.} Changing the time shift of the noise schedule, which moves the same
number of steps to other noise levels, did not help at 12 steps: a shift of 1.5 is below the
default (\OmniShiftLow), and a shift of 3 is indistinguishable from it (\OmniShiftHigh); other step
counts were not tested. UniPC~\cite{unipc} gave no gain at an equal number of evaluations. Reusing
the guidance difference of the third step in the next five steps, a simplified form of the CFG
cache of FasterCache~\cite{fastercache}, lowers perceptual quality (\OmniCfgCachePq) against
omitting guidance in these steps, at the same speed (\x{\OmniCfgCacheSpeed} against
\x{\OmniCfgCacheBaseSpeed}). The direction of this difference turns quickly: its cosine to the
difference of the third step is \OmniCosNear{} one step later and \OmniCosFar{} five steps later
(medians over 16 images on the 40-step grid of reference execution).

\paragraph{ReAL as the step family.} ReAL~\cite{real} replaces the fixed steps by adaptive ones. We
did not combine it with a cache, because most of its evaluations decide the size of the next step.
With guidance in its first ten grid steps and reference reuse, it reaches \x{\OmniRealStackSpeed}
on the development images and is worse than the original model there (\OmniRealStackCI); the stack
reaches \x{\OmniStackDevSpeed} on the same images. We stopped this combination by a criterion fixed before
the run. The result does not show that reference reuse harms ReAL: the paired difference to the
same configuration without reuse is \OmniRealStackPrice, and that configuration, which passes on
both confirmation seeds, is itself uncertain on the development images.

\paragraph{Caching and tokens.} Skipping more passes has a cost: TaylorSeer with a threshold of
0.24 and up to three skipped passes in a row lowers $O$ (\OmniPriceCacheDense). In place of TaylorSeer,
TeaCache~\cite{teacache} lowers perceptual quality (\OmniTeaCachePq) and cache-dit without
extrapolation lowers $O$ (\OmniPlainCacheCI), each against the same configuration without a cache. For the tokens, the stack with 14 steps reaches \x{\OmniFourteenSpeed} and is
equivalent (\OmniFourteenCI) with a warning on perceptual quality; with the region chosen one step
earlier still, it is uncertain (\OmniFourteenEarlyCI). The difference of the 14-step stack to the
stack is not measurable on 44 images (\OmniFourteenVsStack). Screening on 44 images is coarse:
 \OmniScreenMissN{} configurations that pass on both confirmation seeds were
uncertain on the development images, and 16 steps alone was classified as worse there
(Section~\ref{sec:stackbuild}), so a setting of this table might pass on 220 images.

\paragraph{Takeaway.} \textbf{On the development images, the settings that go beyond those of the
stack did not pass: a shifted schedule, a reused guidance difference, a denser cache, the published
threshold of RegionE together with reference reuse, fewer than 16 steps under the full stack, and
ReAL with reference reuse. None of them was run on the confirmation images.}

\subsection{Share of execution and precision, and timing}
\label{sec:stacktiming}
This subsection separates the speedup of the stack into the part of the four families and the part
of compilation and INT8 quantization, and reports the check of the timing.

\paragraph{Share of the four families.} Deployment-grade execution at the default 40 steps, with no
family applied, takes \OmniFortySeconds\,s per edit on the 44 development images, against
\OmniSessionOrigSeconds\,s for the original model in the same session, so compilation and INT8
quantization together give \x{\OmniExecSpeed}. Relative to this run, the stack is
\x{\OmniFourCatDev} faster on the same images in the same session, and \x{\OmniFourCatA} and
\x{\OmniFourCatB} faster with its times on the 220 confirmation images. About \x{\OmniFourCat} of
the \OmniStackSpeedLo--\x{\OmniStackSpeedHi} thus comes from the four families and
\x{\OmniExecSpeed} from compilation and INT8 quantization. The 40-step run was timed and not judged; compilation
and INT8 quantization were judged alone in Section~\ref{sec:hardware}.

\paragraph{Timing check.} The original model, the stack and variant~A were timed again in one
session on the 44 development images, each on its own GPU. The speedups are \x{\OmniSessionStack}
and \x{\OmniSessionStackFast}, against \x{\OmniEarlierStack} and \x{\OmniEarlierStackFast} in the
earlier runs on the same images, a difference within \OmniSessionTolPct\%. Eight images of the
original model repeated on the GPU of variant~A take \OmniGpuRatio{} times as long in the median,
so that GPU and the GPU of the original model differ by less than 1\%; the GPUs of the stack and of the 40-step run were not
compared. The images of this session are byte-identical to those of the
earlier runs for both configurations (\OmniIdentityN{} of \OmniIdentityN). The speedup of the stack
depends on the image size: it lies between \x{\OmniSizeSpeedLo} and \x{\OmniSizeSpeedHi} for the
six most frequent sizes (\OmniSizeTopImages{} of the 220 images) and between \x{\OmniSizeSpeedAllLo}
and \x{\OmniSizeSpeedAllHi} for all \OmniSizeN{} sizes.

\paragraph{Limitations.} The results of this section rest on the two automatic judges. Neither the
margin nor the warnings have been related to what people see, so \emph{passes} means only that
these judges register no difference beyond what the rule allows. In one output of the stack on the second seed, both judges overlook a
missing head (Figure~\ref{fig:giraffe}, Section~\ref{sec:judges}). The cost of reference reuse
appears only in the pairwise judge, and whether it is visible is likewise untested. The study
covers one model, one benchmark, one type of GPU and one version of the runtime, and the gain of
RegionE depends on the share of local edits in the benchmark.

Three properties of the design also limit the conclusions. The development images are part of the
confirmation set; on its other 176 images, the stack has a $\dO$ of \OmniStackOutsideDevCI{} on the
first seed and no warning. The stack passes the rule narrowly (on the second seed, the interval of
its net preference ends at \OmniStackPvcHiB), and variant~A, which does not pass, is
indistinguishable from it. Finally, the stack is compared with step reduction at one speed only. The stack as a whole is above its control, and this does not test any single method.

\paragraph{Takeaway.} \textbf{Of the \OmniStackSpeedLo--\x{\OmniStackSpeedHi}, about
\x{\OmniFourCat} comes from the four families and \x{\OmniExecSpeed} from compilation and INT8
quantization; the timing is reproduced within \OmniSessionTolPct\% in one session. The result holds
for one model on one type of GPU and for two automatic judges.}

\medskip
The next section returns to reference execution and examines whether the results of
Sections~\ref{sec:analysis} and~\ref{sec:combination} also hold on a second model.

\section{Results on a Second Model}
\label{sec:flux}

The results of Section~\ref{sec:analysis} could be specific to \model{}. This section tests which of
them hold on a second undistilled editing model with the same cost structure. According to its model
card, \flux{} uses 50 steps with classifier-free guidance at scale 4, that is, 100 forward passes
per image compared with 80 for \model{}, and it takes 52.65\,s per image on the same A800 (median
over the development images). We say that a result \emph{transfers} when the same setting, or the
closest setting that the model allows, receives the same outcome (Section~\ref{sec:rule}) on both
models. The two quality measures are again reported separately. An outcome in judged quality can
transfer although a fidelity advantage over step reduction does not, and this happens for several
methods.

\paragraph{Setup.} The images, seeds, judges, decision rule and controls are the same as for
\model{}, and all differences are computed relative to the original 50-step \flux{} model. From each
family we ran the methods that are applicable to this model; the list, the implementations, the
identity checks and the calibration are described in Section~\ref{app:fluxsetup}. The caches of the
runtime had to be corrected first (Section~\ref{sec:fluxdev}), and thresholds were fitted on
forward-pass counts and PSNR, never on judge scores. We use two evaluation sets for this model: the
development set (44 images, \NFluxDev{} configurations) for screening, and the
confirmation set (220 images, \NFluxConfirm{} configurations), whose 132 held-out images provide the
strongest evidence. As in Section~\ref{sec:analysis}, ``220 images'' and ``all images'' refer to the
confirmation set.

\subsection{Results on the confirmation set}
\label{sec:fluxbase}

\begin{figure*}[t]
\centering
\includegraphics[width=\linewidth,height=0.86\textheight,keepaspectratio]{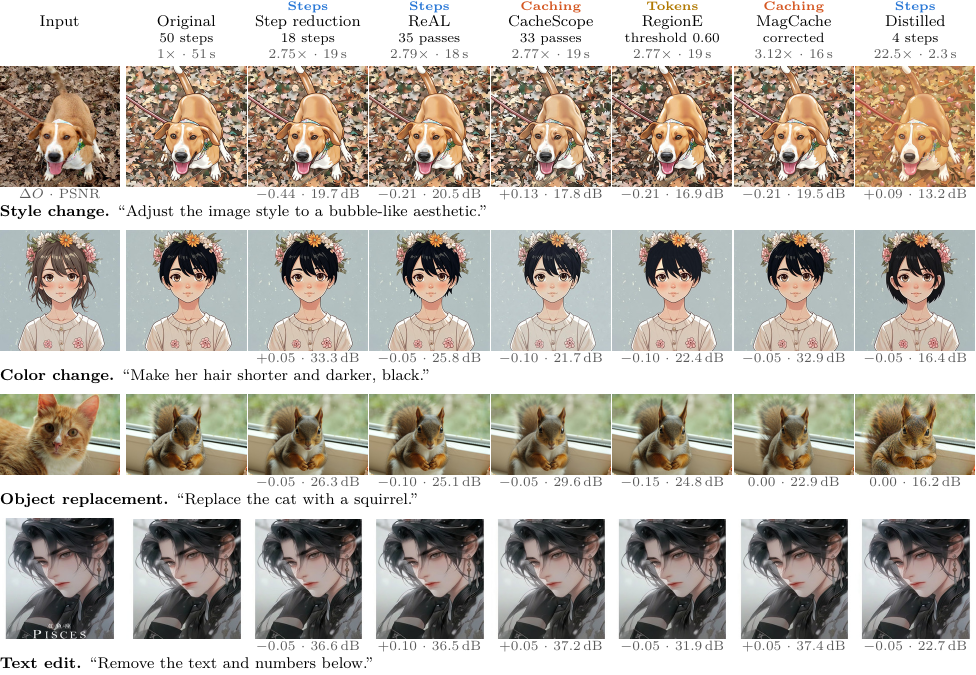}
\caption{Outputs of configurations of similar speed on \flux{} (confirmation set).
Columns: input, original (50 steps), step reduction to 18 steps (\x{2.75}), the adaptive sampler ReAL (\x{2.79}), the feature cache CacheScope (\x{2.77}), the region-aware method RegionE with threshold 0.60 (\x{2.77}), the runtime's MagCache with our correction (\x{3.12}; its control, 16 steps, is \x{3.08}) and the much faster 4-step distilled model (\x{\FluxDistilledSpeed}). Above each column: the family of the method in its color of Figure~\ref{fig:taxonomy} (distilled models: steps), the name and setting of the method, and its speedup and median time per image (one A800, confirmation set). Below each output: the difference in judge score to the original output ($\dO$, mean of four judge seeds) and the PSNR to that output. Scores of single images are noisy. Unlike on \model{}, step reduction (30.0\,dB mean PSNR) is about as close to the original output as ReAL (30.7\,dB). It is closer than CacheScope (26.5\,dB) and RegionE (25.7\,dB). The corrected MagCache is closer than its own control (31.2 against 29.0\,dB). The distilled model returns a different image (\FluxDistilledPsnr\,dB). The samples were selected by a fixed rule on the score tables,
not by inspecting the outputs (Section~\ref{app:qual}); the other seven edit types are shown in
Figure~\ref{fig:qualfluxmore}. Portrait panels are cropped to a square with the same window in every
column.}
\label{fig:qualflux}
\end{figure*}

For each family, we test whether the outcome that a setting received on \model{}
(Section~\ref{sec:confirm}) is obtained again on \flux{}, relative to the original model and
relative to step reduction at the same speed, and whether its fidelity is similar as well.

\begin{figure*}[tp]
\centering
\includegraphics[width=\linewidth]{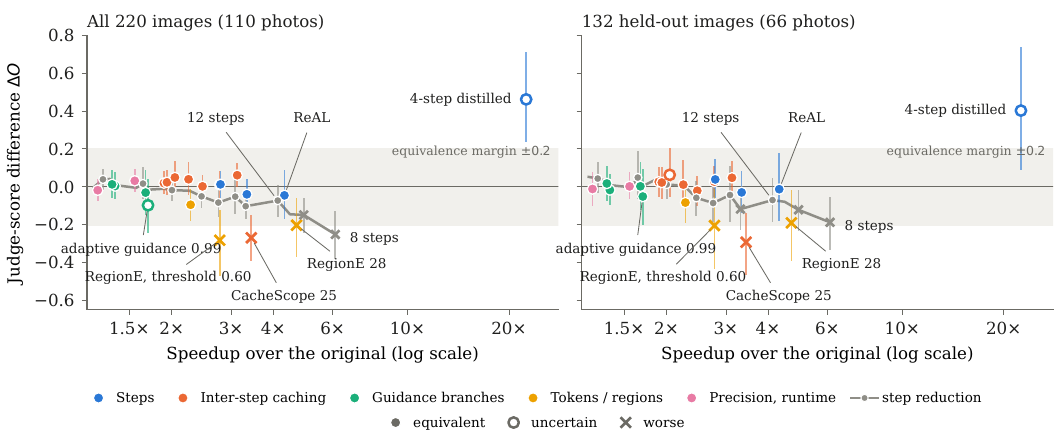}
\caption{\flux{} on the confirmation set: speedup and difference in judge score with 90\% intervals,
as in Figure~\ref{fig:pareto}. The gray curve is step reduction (42 to 8 steps; it passes through the step
counts run as controls, which are not marked). The numbers are given in
Tables~\ref{tab:fluxbconfirm} and~\ref{tab:controlsteps}. The two-GPU setting and cache-dit as released are not shown.}
\label{fig:fluxbpareto}
\end{figure*}

\paragraph{Setup.} We generated the outputs of the original 50-step model again on the 220 images
(median 51.41\,s) and ran reduced step counts from 40 to 8, and eight further step counts as
controls (Table~\ref{tab:controlsteps}), so that every method except the distilled model has a
control with $\operatorname{round}(N/s)$ steps (Section~\ref{sec:control}). Table~\ref{tab:fluxbconfirm} and
Figure~\ref{fig:fluxbpareto} compare each configuration with the original model, and
Table~\ref{tab:fluxbconfirmplain} compares it with its control. Table~\ref{tab:transfer} places the
two models side by side for each family, Figure~\ref{fig:transfer} (left, in Section~\ref{sec:combination}) compares the speedups of
the same settings on the two development sets, and Figure~\ref{fig:qualflux} shows example outputs
at about \x{2.8}.

\begin{table*}[tp]
\centering
\caption{The same settings on both models: speedup and outcome on all 220 confirmation images, or on
the development set where marked with $\dagger$. $\Delta$PSNR is the PSNR of the setting minus that
of its control (Tables~\ref{tab:confirmplain} and~\ref{tab:fluxbconfirmplain}) in dB, computed before rounding; positive
values are closer to the original output. A dash indicates that there is no control (step reduction
itself, the distilled model and the entries marked with $\dagger$). Each row pairs the closest available settings, and the
runtime caches on \flux{} are the corrected ones. RegionE with the 6-step warm-up runs 40 steps on \model{} and 28 on \flux{}. The control of the two-GPU setting on \model{} is step
reduction to 20 steps (31.1\,dB, Table~\ref{tab:confirm}); the setting itself has \QwenBranchParallelConfirmPsnr\,dB. The four runtime caches, compilation, INT8 and the two-GPU setting run in the runtime. CacheScope
and the controls run in Diffusers (Section~\ref{sec:fluxbase}). Superscripts are
warnings as in Table~\ref{tab:confirm}. \emph{Uncertain (above)}: the interval lies above $+0.2$.}
\label{tab:transfer}
\scriptsize
\setlength{\tabcolsep}{2.6pt}
\begin{tabular}{@{}lrlrrlrl@{}}
\toprule
 & \multicolumn{3}{c}{\model{}} & \multicolumn{3}{c}{\flux{}} & Same \\
\cmidrule(lr){2-4}\cmidrule(lr){5-7}
Setting & Speedup & Outcome & $\Delta$PSNR & Speedup & Outcome & $\Delta$PSNR & outcome \\
\midrule
\emph{Steps} &&&&&&& \\
\quad Step reduction, half of the default steps & \x{2.00} & equivalent & -- & \x{2.00} & equivalent & -- & yes \\
\quad Step reduction, a quarter (10 of 40, 12 of 50) & \x{3.97} & equivalent\textsuperscript{PQ,PVC} & -- & \x{4.12} & equivalent\textsuperscript{PQ} & -- & yes \\
\quad Step reduction, a fifth (8 of 40, 10 of 50) & \x{4.85} & worse\textsuperscript{PF,PQ,PVC} & -- & \x{4.92} & worse\textsuperscript{PQ} & -- & yes \\
\quad ReAL, re-calibrated, fastest & \x{3.91} & equivalent\textsuperscript{PQ,PVC} & $+6.1$ & \x{4.31} & equivalent & $0.0$ & yes \\
\emph{Caching} &&&&&&& \\
\quad TeaCache & \x{1.81} & equivalent & $+0.5$ & \x{2.04} & equivalent & $+2.6$ & yes \\
\quad cache-dit & \x{2.26} & equivalent & $+2.6$ & \x{2.24} & equivalent & $+0.9$ & yes \\
\quad TaylorSeer & \x{2.23} & equivalent & $+3.9$ & \x{1.93} & equivalent & $+2.4$ & yes \\
\quad MagCache, one state per branch & \x{2.09}$^\dagger$ & equivalent\textsuperscript{PQ} & -- & \x{2.46} & equivalent & $+2.7$ & yes \\
\quad CacheScope, a third of the passes & \x{2.90} & equivalent & $+6.3$ & \x{2.77} & equivalent\textsuperscript{PVC} & $-3.5$ & yes \\
\quad CacheScope, a quarter of the passes & \x{3.72} & equivalent\textsuperscript{PQ,PVC} & $+5.6$ & \x{3.44} & worse\textsuperscript{PF,PQ,PVC} & $-3.3$ & no \\
\emph{Guidance branches} &&&&&&& \\
\quad Guidance in the first half of the steps & \x{1.33} & equivalent\textsuperscript{PQ} & $+3.0$ & \x{1.33} & equivalent & $-8.5$ & yes \\
\quad Guidance in the first 10 steps & \x{1.60} & equivalent & $-0.3$ & \x{1.67} & equivalent & $-10.1$ & yes \\
\quad Adaptive guidance, threshold 0.99 & \x{1.83} & uncertain & $-2.6$ & \x{1.70} & uncertain & $-9.7$ & yes \\
\emph{Tokens} &&&&&&& \\
\quad RegionE, published threshold & \x{2.80} & equivalent & $+4.9$ & \x{2.27} & equivalent & $-3.2$ & yes \\
\quad RegionE, 6-step warm-up, pruning active & \x{3.38} & equivalent & $+4.6$ & \x{4.69} & worse\textsuperscript{PQ} & $-0.5$ & no \\
\emph{Execution and precision} &&&&&&& \\
\quad Compilation & \x{1.23} & equivalent & $+1.1$ & \x{1.20} & equivalent & $+3.8$ & yes \\
\quad INT8 & \x{1.29}$^\dagger$ & equivalent & -- & \x{1.55} & equivalent & $-1.1$ & yes \\
\quad One GPU per guidance branch & \x{2.08} & equivalent & $+6.3$ & \x{2.24} & equivalent & $+11.9$ & yes \\
\quad FP8 & \x{0.89}$^\dagger$ & equivalent, slower & -- & \x{0.89}$^\dagger$ & equivalent, slower & -- & yes \\
\emph{Different weights} &&&&&&& \\
\quad 4-step distilled model & \x{18.43} & equivalent & -- & \x{22.48} & uncertain (above) & -- & no \\
\bottomrule
\end{tabular}
\end{table*}

\begin{table*}[tp]
\centering
\caption{Results on the confirmation set of \flux{} (220 images), sorted by speed. Columns,
superscripts and held-out images are as in Table~\ref{tab:confirm}, and all differences are relative
to the original 50-step model. ``corr.'' marks a runtime cache with corrected state handling
(Section~\ref{sec:fluxdev}). The PSNR of adaptive guidance at threshold 0.995 is the mean over the 160 outputs that are not
byte-identical to the original output; the other 60 are excluded (Section~\ref{sec:axes}).}
\label{tab:fluxbconfirm}
\scriptsize
\setlength{\tabcolsep}{3.5pt}
\begin{tabular}{@{}lrrlrl@{\hspace{3pt}}ll@{}}
\toprule
 & & & \multicolumn{3}{c}{All 220 images} & \multicolumn{2}{c}{Held-out (132 images)} \\
Configuration & Speedup & PSNR (dB) & $\dO$ [90\% CI] & PVC & Outcome & $\dO$ [90\% CI] & Outcome \\
\midrule
4-step distilled model & \x{22.48} & 18.7 & $+0.46$ [$+0.24$, $+0.71$] & $+0.05$ & uncertain & $+0.40$ [$+0.09$, $+0.73$] & uncertain \\
Step reduction, 8 steps & \x{6.10} & 24.5 & $-0.25$ [$-0.38$, $-0.13$] & $-0.06$ & worse\textsuperscript{PQ,PVC} & $-0.19$ [$-0.33$, $-0.06$] & worse\textsuperscript{PQ,PVC} \\
Step reduction, 10 steps & \x{4.92} & 25.7 & $-0.15$ [$-0.24$, $-0.06$] & $-0.03$ & worse\textsuperscript{PQ} & $-0.12$ [$-0.23$, $-0.02$] & worse\textsuperscript{PQ} \\
RegionE, 28 steps, thr. 0.60 & \x{4.69} & 25.8 & $-0.20$ [$-0.37$, $-0.07$] & $-0.04$ & worse\textsuperscript{PQ} & $-0.19$ [$-0.39$, $-0.02$] & worse\textsuperscript{PQ} \\
ReAL, 22 passes & \x{4.31} & 26.7 & $-0.05$ [$-0.17$, $+0.08$] & $+0.07$ & equivalent & $-0.01$ [$-0.18$, $+0.17$] & equivalent \\
Step reduction, 12 steps & \x{4.12} & 26.7 & $-0.07$ [$-0.15$, $+0.01$] & $-0.01$ & equivalent\textsuperscript{PQ} & $-0.07$ [$-0.18$, $+0.04$] & equivalent\textsuperscript{PQ} \\
CacheScope, 25 passes & \x{3.44} & 25.1 & $-0.27$ [$-0.39$, $-0.15$] & $-0.16$ & worse\textsuperscript{PF,PQ,PVC} & $-0.29$ [$-0.46$, $-0.14$] & worse\textsuperscript{PQ,PVC} \\
ReAL, 28 passes & \x{3.34} & 29.2 & $-0.04$ [$-0.11$, $+0.04$] & $+0.05$ & equivalent & $-0.03$ [$-0.13$, $+0.08$] & equivalent \\
Step reduction, 15 steps & \x{3.31} & 28.3 & $-0.10$ [$-0.17$, $-0.04$] & $-0.02$ & equivalent\textsuperscript{PQ} & $-0.12$ [$-0.23$, $-0.03$] & worse\textsuperscript{PQ} \\
MagCache, corr., 36 passes & \x{3.12} & 31.2 & $+0.06$ [$0.00$, $+0.12$] & $+0.03$ & equivalent & $+0.05$ [$-0.03$, $+0.13$] & equivalent \\
Step reduction, 16 steps & \x{3.08} & 29.0 & $-0.05$ [$-0.14$, $+0.04$] & $-0.04$ & equivalent\textsuperscript{PQ} & $-0.04$ [$-0.18$, $+0.10$] & equivalent\textsuperscript{PQ} \\
ReAL, 35 passes & \x{2.79} & 30.7 & $+0.01$ [$-0.05$, $+0.08$] & $+0.03$ & equivalent & $+0.04$ [$-0.05$, $+0.14$] & equivalent \\
RegionE, threshold 0.60 & \x{2.77} & 25.7 & $-0.28$ [$-0.47$, $-0.13$] & $-0.05$ & worse\textsuperscript{PF,PQ} & $-0.21$ [$-0.43$, $-0.02$] & worse\textsuperscript{PQ} \\
CacheScope, 33 passes & \x{2.77} & 26.5 & $+0.01$ [$-0.06$, $+0.08$] & $-0.06$ & equivalent\textsuperscript{PVC} & $+0.03$ [$-0.05$, $+0.11$] & equivalent\textsuperscript{PVC} \\
Step reduction, 18 steps & \x{2.75} & 30.0 & $-0.08$ [$-0.16$, $-0.01$] & $-0.02$ & equivalent\textsuperscript{PQ} & $-0.09$ [$-0.18$, $+0.01$] & equivalent\textsuperscript{PQ} \\
cache-dit as released & \x{2.49} & 24.2 & $-0.04$ [$-0.23$, $+0.15$] & $+0.28$ & uncertain\textsuperscript{PF} & $+0.06$ [$-0.17$, $+0.27$] & uncertain \\
MagCache, corr., 46 passes & \x{2.46} & 32.8 & $0.00$ [$-0.05$, $+0.06$] & $+0.03$ & equivalent & $-0.02$ [$-0.10$, $+0.05$] & equivalent \\
Step reduction, 20 steps & \x{2.45} & 30.1 & $-0.05$ [$-0.11$, $+0.01$] & $-0.01$ & equivalent & $-0.06$ [$-0.15$, $+0.03$] & equivalent \\
RegionE, published & \x{2.27} & 27.9 & $-0.10$ [$-0.18$, $-0.02$] & $+0.03$ & equivalent & $-0.08$ [$-0.19$, $+0.03$] & equivalent\textsuperscript{PQ} \\
cache-dit, corrected & \x{2.24} & 32.0 & $+0.04$ [$-0.04$, $+0.13$] & $+0.02$ & equivalent & $+0.01$ [$-0.10$, $+0.14$] & equivalent \\
Branches on two GPUs & \x{2.24} & 43.0 & $-0.01$ [$-0.06$, $+0.04$] & $+0.02$ & equivalent & $0.00$ [$-0.07$, $+0.07$] & equivalent \\
TeaCache, corrected & \x{2.04} & 34.7 & $+0.05$ [$-0.02$, $+0.13$] & $+0.03$ & equivalent & $+0.06$ [$-0.05$, $+0.20$] & uncertain \\
Step reduction, 25 steps & \x{2.00} & 32.0 & $-0.02$ [$-0.07$, $+0.04$] & $-0.03$ & equivalent & $+0.01$ [$-0.06$, $+0.09$] & equivalent \\
TaylorSeer, corrected & \x{1.93} & 35.1 & $+0.02$ [$-0.04$, $+0.09$] & $+0.01$ & equivalent & $+0.02$ [$-0.06$, $+0.10$] & equivalent \\
CacheScope, 50 passes & \x{1.89} & 31.5 & $+0.02$ [$-0.04$, $+0.08$] & $+0.01$ & equivalent & $+0.03$ [$-0.05$, $+0.10$] & equivalent \\
Adaptive guidance, 0.99 & \x{1.70} & 24.1 & $-0.10$ [$-0.24$, $+0.04$] & $+0.12$ & uncertain & $-0.05$ [$-0.20$, $+0.09$] & equivalent \\
Guidance, first 10 & \x{1.67} & 24.3 & $-0.03$ [$-0.15$, $+0.09$] & $+0.11$ & equivalent & $0.00$ [$-0.12$, $+0.13$] & equivalent \\
Step reduction, 30 steps & \x{1.64} & 34.4 & $+0.02$ [$-0.06$, $+0.10$] & $-0.02$ & equivalent & $+0.05$ [$-0.06$, $+0.18$] & equivalent \\
INT8 & \x{1.55} & 34.3 & $+0.03$ [$-0.02$, $+0.09$] & $+0.03$ & equivalent & $0.00$ [$-0.06$, $+0.07$] & equivalent \\
Adaptive guidance, 0.995 & \x{1.36} & 27.0 & $0.00$ [$-0.06$, $+0.07$] & $0.00$ & equivalent & $-0.02$ [$-0.09$, $+0.06$] & equivalent \\
Guidance, first 25 & \x{1.33} & 27.6 & $+0.01$ [$-0.06$, $+0.09$] & $+0.01$ & equivalent & $+0.02$ [$-0.07$, $+0.11$] & equivalent \\
Step reduction, 40 steps & \x{1.25} & 37.5 & $+0.04$ [$-0.01$, $+0.09$] & $+0.02$ & equivalent & $+0.04$ [$-0.03$, $+0.13$] & equivalent \\
Compilation & \x{1.20} & 42.9 & $-0.02$ [$-0.07$, $+0.04$] & $+0.04$ & equivalent & $-0.01$ [$-0.10$, $+0.08$] & equivalent \\
\bottomrule

\end{tabular}
\end{table*}

\begin{table*}[tp]
\centering
\caption{Runtime methods compared with step reduction on the same backend (confirmation set). For
each method, the left block repeats the control in Diffusers that is used in the main comparison,
and the right block gives the control in the runtime, where reduced step counts were run at 18 and
22 steps on \model{} and at 16, 20 and 25 steps on \flux{}. $\Delta$PSNR is the PSNR of the method
minus that of the control (dB), and $\dO$ is the method minus the control with 90\% photo-level
intervals. Bold intervals exclude zero before rounding. A dash indicates that no runtime step count lies within the speed window of
Section~\ref{sec:control}.}
\label{tab:rtcontrol}
\scriptsize
\setlength{\tabcolsep}{3pt}
\resizebox{\linewidth}{!}{%
\begin{tabular}{@{}lrrrrrlrrrll@{}}
\toprule
 & & & \multicolumn{4}{c}{Control in Diffusers} & \multicolumn{5}{c}{Control in the runtime} \\
\cmidrule(lr){4-7}\cmidrule(l){8-12}
Method & Speedup & PSNR & Steps & Speedup & $\Delta$PSNR & $\dO$, all 220 & Steps & Speedup & $\Delta$PSNR & $\dO$, all 220 & $\dO$, held-out 132 \\
\midrule
\emph{\model{}} &&&&&&&&&&& \\
\quad TeaCache & \x{1.81} & 32.3 & 22 & \x{1.83} & $+0.5$ & $0.00$ [$-0.04$, $+0.05$] & 22 & \x{1.90} & $+0.7$ & $-0.03$ [$-0.07$, $+0.02$] & $0.00$ [$-0.05$, $+0.05$] \\
\quad TaylorSeer & \x{2.23} & 33.9 & 18 & \x{2.22} & $+3.9$ & $+0.02$ [$-0.03$, $+0.07$] & 18 & \x{2.32} & $+4.2$ & $0.00$ [$-0.06$, $+0.06$] & $+0.05$ [$-0.03$, $+0.14$] \\
\quad cache-dit & \x{2.26} & 32.7 & 18 & \x{2.22} & $+2.6$ & {\bfseries\boldmath $+0.07$ [$+0.01$, $+0.13$]} & 18 & \x{2.32} & $+2.9$ & $+0.05$ [$-0.01$, $+0.12$] & $+0.07$ [$-0.02$, $+0.16$] \\
\quad SpotEdit & \x{2.74} & 28.3 & 15 & \x{2.67} & $0.0$ & $-0.05$ [$-0.12$, $+0.02$] & 18 & \x{2.32} & $-1.4$ & $-0.04$ [$-0.11$, $+0.04$] & $-0.06$ [$-0.16$, $+0.06$] \\
\quad Compilation & \x{1.23} & 37.1 & 33 & \x{1.21} & $+1.1$ & $0.00$ [$-0.05$, $+0.07$] & -- & -- & -- & -- & -- \\
\midrule
\emph{\flux{}} &&&&&&&&&&& \\
\quad TaylorSeer, corrected & \x{1.93} & 35.1 & 26 & \x{1.89} & $+2.4$ & $+0.03$ [$-0.04$, $+0.11$] & 25 & \x{2.26} & $+3.0$ & $+0.06$ [$-0.01$, $+0.13$] & $+0.03$ [$-0.08$, $+0.12$] \\
\quad TeaCache, corrected & \x{2.04} & 34.7 & 25 & \x{2.00} & $+2.6$ & $+0.07$ [$-0.01$, $+0.16$] & 25 & \x{2.26} & $+2.6$ & {\bfseries\boldmath $+0.08$ [$0.00$, $+0.17$]} & $+0.07$ [$-0.05$, $+0.21$] \\
\quad cache-dit, corrected & \x{2.24} & 32.0 & 22 & \x{2.25} & $+0.9$ & {\bfseries\boldmath $+0.06$ [$0.00$, $+0.12$]} & 25 & \x{2.26} & $-0.1$ & {\bfseries\boldmath $+0.07$ [$+0.01$, $+0.14$]} & $+0.01$ [$-0.08$, $+0.12$] \\
\quad MagCache, corr., 46 passes & \x{2.46} & 32.8 & 20 & \x{2.45} & $+2.7$ & {\bfseries\boldmath $+0.05$ [$+0.01$, $+0.10$]} & 25 & \x{2.26} & $+0.8$ & $+0.04$ [$-0.02$, $+0.10$] & $-0.02$ [$-0.09$, $+0.05$] \\
\quad MagCache, corr., 36 passes & \x{3.12} & 31.2 & 16 & \x{3.08} & $+2.3$ & {\bfseries\boldmath $+0.11$ [$+0.03$, $+0.19$]} & 16 & \x{3.48} & $+2.4$ & {\bfseries\boldmath $+0.12$ [$+0.07$, $+0.18$]} & {\bfseries\boldmath $+0.10$ [$+0.02$, $+0.18$]} \\
\quad Branches on two GPUs & \x{2.24} & 43.0 & 22 & \x{2.25} & $+11.9$ & $+0.01$ [$-0.05$, $+0.06$] & 25 & \x{2.26} & $+11.0$ & $+0.02$ [$-0.03$, $+0.07$] & $0.00$ [$-0.06$, $+0.06$] \\
\quad INT8 & \x{1.55} & 34.3 & 32 & \x{1.57} & $-1.1$ & $+0.04$ [$-0.02$, $+0.09$] & -- & -- & -- & -- & -- \\
\quad Compilation & \x{1.20} & 42.9 & 42 & \x{1.17} & $+3.8$ & $-0.02$ [$-0.07$, $+0.03$] & -- & -- & -- & -- & -- \\
\bottomrule

\end{tabular}}
\end{table*}

\paragraph{Steps.} The limit of step reduction transfers. On 220 images, the original sampler is
equivalent from 40 down to \FluxPlainEqSteps{} steps (up to \x{\FluxPlainEqSpeed}), with a
perceptual-quality warning on both sets from 18 steps downward, and it is worse at 11, 10 and 8 steps
(Tables~\ref{tab:fluxbconfirm} and~\ref{tab:controlsteps}). On both models, the original sampler
therefore remains equivalent down to about a quarter of the default step count and becomes worse at a
fifth. Near the margin, the outcome is not monotonic in the step count: on the held-out images, 15
steps is worse while 16 and 12 steps are equivalent. The development set had ranked the two models
in the opposite order, with 10 steps equivalent on \flux{} and worse on \model{}
(Tables~\ref{tab:steps} and~\ref{tab:fluxbase}).

After re-calibration, ReAL transfers in judged quality. It is equivalent on all images and on the
held-out images at all three settings, up to \x{4.31}, without warnings. Leaving out the photos of its
calibration images changes none of these outcomes. The slowest setting is
above its control on all images and on the held-out images, and the other two are indistinguishable
from theirs (Table~\ref{tab:fluxbconfirmplain}); on \model{}, it was the fastest setting that was
above its control on all images. The fidelity advantage of ReAL does not transfer: it is 5 to 6\,dB
on \model{}, but below 1\,dB on \flux{}.

The 4-step distilled model of the same family (\x{\FluxDistilledSpeed}) scores above the original
50-step model, by $\FluxDistilledDelta$ [$+0.24$, $+0.71$], and is classified as uncertain because
its interval lies above the margin. The difference comes from prompt following, whereas the pairwise
judge shows no preference (Section~\ref{app:findingsdistilled}). The distilled adapter of \model{}
is equivalent. Both distilled models return different images (Tables~\ref{tab:confirm}
and~\ref{tab:fluxbconfirm}).

\begin{table*}[tp]
\centering
\caption{The same-speed comparison on the confirmation set of \flux{}, with columns as in
Table~\ref{tab:confirmplain}. Cache-dit as released and the two-GPU setting are listed but not
counted (Section~\ref{sec:control}). The PSNR of adaptive guidance at threshold 0.995 is the mean over the 160 outputs that are not
byte-identical to the original output; the other 60 are excluded (Section~\ref{sec:axes}).}
\label{tab:fluxbconfirmplain}
\scriptsize
\setlength{\tabcolsep}{2.5pt}
\begin{tabular}{@{}lrrlrrll@{}}
\toprule
 & & & \multicolumn{3}{c}{Control (step reduction)} & \multicolumn{2}{c}{Method minus control, $\dO$ [90\% CI]} \\
\cmidrule(lr){4-6}\cmidrule(l){7-8}
Method & Speedup & PSNR & Steps & Speedup & PSNR & All 220 & Held-out 132 \\
\midrule
RegionE, 28 steps, thr. 0.60 & \x{4.69} & 25.8 & 11 steps & \x{4.48} & 26.3 & $-0.06$ [$-0.23$, $+0.10$] & $-0.11$ [$-0.30$, $+0.05$] \\
ReAL, 22 passes & \x{4.31} & 26.7 & 12 steps & \x{4.12} & 26.7 & $+0.03$ [$-0.08$, $+0.13$] & $+0.06$ [$-0.07$, $+0.20$] \\
CacheScope, 25 passes & \x{3.44} & 25.1 & 15 steps & \x{3.31} & 28.3 & {\bfseries\boldmath $-0.17$ [$-0.30$, $-0.05$]} & {\bfseries\boldmath $-0.17$ [$-0.35$, $-0.02$]} \\
ReAL, 28 passes & \x{3.34} & 29.2 & 15 steps & \x{3.31} & 28.3 & $+0.06$ [$0.00$, $+0.13$] & $+0.09$ [$-0.01$, $+0.19$] \\
MagCache, corr., 36 passes & \x{3.12} & 31.2 & 16 steps & \x{3.08} & 29.0 & {\bfseries\boldmath $+0.11$ [$+0.03$, $+0.19$]} & $+0.09$ [$-0.03$, $+0.21$] \\
ReAL, 35 passes & \x{2.79} & 30.7 & 18 steps & \x{2.75} & 30.0 & {\bfseries\boldmath $+0.10$ [$+0.02$, $+0.18$]} & {\bfseries\boldmath $+0.12$ [$+0.01$, $+0.25$]} \\
RegionE, threshold 0.60 & \x{2.77} & 25.7 & 18 steps & \x{2.75} & 30.0 & {\bfseries\boldmath $-0.20$ [$-0.38$, $-0.05$]} & $-0.12$ [$-0.32$, $+0.05$] \\
CacheScope, 33 passes & \x{2.77} & 26.5 & 18 steps & \x{2.75} & 30.0 & {\bfseries\boldmath $+0.09$ [$+0.02$, $+0.17$]} & {\bfseries\boldmath $+0.11$ [$+0.01$, $+0.22$]} \\
cache-dit as released & \x{2.49} & 24.2 & 20 steps & \x{2.45} & 30.1 & $+0.01$ [$-0.17$, $+0.19$] & $+0.12$ [$-0.09$, $+0.32$] \\
MagCache, corr., 46 passes & \x{2.46} & 32.8 & 20 steps & \x{2.45} & 30.1 & {\bfseries\boldmath $+0.05$ [$+0.01$, $+0.10$]} & $+0.04$ [$-0.03$, $+0.11$] \\
RegionE, published & \x{2.27} & 27.9 & 22 steps & \x{2.25} & 31.1 & $-0.07$ [$-0.15$, $0.00$] & $-0.09$ [$-0.21$, $+0.03$] \\
cache-dit, corrected & \x{2.24} & 32.0 & 22 steps & \x{2.25} & 31.1 & {\bfseries\boldmath $+0.06$ [$0.00$, $+0.12$]} & $+0.01$ [$-0.07$, $+0.08$] \\
Branches on two GPUs & \x{2.24} & 43.0 & 22 steps & \x{2.25} & 31.1 & $+0.01$ [$-0.05$, $+0.06$] & $-0.01$ [$-0.09$, $+0.07$] \\
TeaCache, corrected & \x{2.04} & 34.7 & 25 steps & \x{2.00} & 32.0 & $+0.07$ [$-0.01$, $+0.16$] & $+0.05$ [$-0.07$, $+0.20$] \\
TaylorSeer, corrected & \x{1.93} & 35.1 & 26 steps & \x{1.89} & 32.6 & $+0.03$ [$-0.04$, $+0.11$] & $-0.02$ [$-0.13$, $+0.08$] \\
CacheScope, 50 passes & \x{1.89} & 31.5 & 26 steps & \x{1.89} & 32.6 & $+0.03$ [$-0.06$, $+0.11$] & $-0.02$ [$-0.14$, $+0.08$] \\
Adaptive guidance, 0.99 & \x{1.70} & 24.1 & 29 steps & \x{1.71} & 33.8 & $-0.08$ [$-0.23$, $+0.06$] & $-0.06$ [$-0.24$, $+0.12$] \\
Guidance, first 10 & \x{1.67} & 24.3 & 30 steps & \x{1.64} & 34.4 & $-0.05$ [$-0.17$, $+0.07$] & $-0.05$ [$-0.22$, $+0.10$] \\
INT8 & \x{1.55} & 34.3 & 32 steps & \x{1.57} & 35.4 & $+0.04$ [$-0.02$, $+0.09$] & $0.00$ [$-0.07$, $+0.08$] \\
Adaptive guidance, 0.995 & \x{1.36} & 27.0 & 37 steps & \x{1.36} & 36.3 & $-0.01$ [$-0.07$, $+0.06$] & $-0.03$ [$-0.13$, $+0.07$] \\
Guidance, first 25 & \x{1.33} & 27.6 & 38 steps & \x{1.31} & 36.1 & $-0.03$ [$-0.11$, $+0.05$] & $-0.02$ [$-0.14$, $+0.10$] \\
Compilation & \x{1.20} & 42.9 & 42 steps & \x{1.17} & 39.0 & $-0.02$ [$-0.07$, $+0.03$] & $-0.06$ [$-0.15$, $+0.01$] \\
\bottomrule

\end{tabular}
\end{table*}

\paragraph{Caching.} With one state per guidance branch, the caches of the runtime transfer. All five
corrected settings (TaylorSeer, TeaCache, cache-dit and MagCache at two thresholds) are equivalent on
all images without warnings, as TeaCache, cache-dit and TaylorSeer are on \model{}, and all except
TeaCache also on the held-out images, where the interval of TeaCache ends just above the margin.
They keep a fidelity advantage over step reduction of 0.9 to 2.7\,dB, compared with 0.5 to 3.9\,dB
for TeaCache, cache-dit and TaylorSeer on \model{};
apart from the settings at the noise floor, only ReAL is also closer to the original output than its
control on \flux{}, by less than 1\,dB. In judged quality, \FluxDiffusersCachesAboveAll{} of the five
caches (cache-dit and both MagCache settings) are above their control on all images, two of them only
barely, and none on the held-out images.

Both comparisons favor the caches, because they run in the inference runtime while their controls
run in Diffusers, and the runtime alone is \x{\FluxRuntimeGainConfirm} faster on this model. We
therefore repeated the comparison with reduced step counts that also run in the runtime
(Table~\ref{tab:rtcontrol}). With these controls, the fidelity advantage ranges from
$\FluxRtCacheGapMin$ to \FluxRtCacheGapMax\,dB and disappears for the corrected cache-dit; for
TaylorSeer and TeaCache, the nearest runtime control is faster than the method, which favors the
method. In judged quality,
\FluxRtCachesAboveAll{} caches are above their runtime control on all images (cache-dit, the faster
MagCache setting and, barely, TeaCache), and only the faster MagCache setting also on the held-out
images. The
released cache-dit is uncertain, with a prompt-following warning, and much further from the
original output than its control: the gap between the two cache-dit rows of
Table~\ref{tab:fluxbconfirm} is caused by an implementation defect and not by the method.

CacheScope does not transfer at its fastest setting. It is equivalent with 50 and with 33 of the 100
forward passes, but worse with 25, also on the held-out images, and below its control; on \model{},
both settings of Table~\ref{tab:transfer} are equivalent. Its fidelity advantage is reversed: it is several
decibels above the control on \model{} and below it on \flux{} (Table~\ref{tab:fluxbconfirmplain}).
With 33 forward passes, it is above its control on all images and on the held-out images, which on
this model is otherwise the case only for the slowest setting of ReAL. At the same time, it is
3.5\,dB further from the original output than its control, and the pairwise judge prefers the
original model. We therefore regard it as a different image that EditScore rates slightly higher,
and not as a gain (Section~\ref{app:fluxconfirm}).

\paragraph{Guidance branches.} The outcomes transfer, including the uncertainty about adaptive
guidance. Guidance in the first 25 of 50 steps and in the first 10 steps is equivalent on all images
and on the held-out images, and adaptive guidance is equivalent at threshold 0.995 and, as on \model{},
uncertain at 0.99; all four settings are indistinguishable from their controls. The fidelity,
however, does not transfer. On \model{}, guidance in the first half leaves the image at the runtime
noise floor, whereas on \flux{} the four guidance settings are 8.5 to 10.1\,dB below their controls.
On this model, guidance in the late steps still shapes the image, and removing it returns a
different image that the judges score equally.

\paragraph{Tokens.} RegionE transfers in outcome only where it prunes almost nothing. With its published
threshold, it is equivalent on both models but prunes less than 1\% of the target tokens on this model
(Section~\ref{sec:fluxdev}), and it is further from the original output than its control. With a
threshold that prunes more (0.60), it is worse on all images both at 50 and at 28 steps, and it then
transfers on neither quality measure. At 50 steps it is below its control and further from the
original output; at 28 steps it is indistinguishable from step reduction to 11 steps, which is
itself worse than the original model. On \model{}, RegionE is equivalent at both settings,
indistinguishable from its control and several decibels closer to the original output.

\paragraph{Execution and precision.} These settings transfer without exception. Compilation,
INT8 and one GPU per guidance branch are equivalent on all images and on the held-out images, as on
\model{} (where INT8 was measured on the development set only), and compilation and the two-GPU setting remain at the runtime noise floor of this model.
INT8 is indistinguishable from its control in judged quality and slightly further from the original
output, so on its own it offers nothing that a reduced step count does not, but the two can be
combined. FP8 is slower than the original model on both models (development sets).

\paragraph{Comparison with the control.} The main result of Section~\ref{sec:analysis} transfers. Of
the \FluxVsPlainAllN{} configurations with a control (Table~\ref{tab:fluxbconfirmplain}; top right panel of
Figure~\ref{fig:vsplain} in Section~\ref{sec:newermethods}), \FluxVsPlainAllZero{} are
indistinguishable from it on all 220
images, \FluxVsPlainAllPos{} are above it and \FluxVsPlainAllNeg{} are below it; on the held-out
images the counts are \FluxVsPlainFreshZero, \FluxVsPlainFreshPos{} and \FluxVsPlainFreshNeg. With the
margin of $\pm0.2$ applied to the difference, an analysis chosen after the results were known, 11 of the
13 indistinguishable configurations are equivalent to their control; the exceptions are adaptive guidance at
0.99 and RegionE with 28 steps. On
\model{} the counts were \QwenVsPlainAllZero, \QwenVsPlainAllPos{} and \QwenVsPlainAllNeg{} of
\QwenVsPlainAllN{}, and \QwenVsPlainFreshZero, \QwenVsPlainFreshPos{} and \QwenVsPlainFreshNeg{} on
the held-out images. The configurations above their control on \flux{} are the corrected MagCache at both
settings, the corrected cache-dit, CacheScope with 33 forward passes and ReAL at \x{2.79}; those
below are CacheScope with 25 forward passes and RegionE at threshold 0.60.

These counts call for two cautions. Two of the intervals above zero start below $+0.01$
(Section~\ref{app:fluxconfirm}), and with a control in the runtime one of these two methods,
MagCache at \x{2.46}, is no longer above its control (Table~\ref{tab:rtcontrol}). Moreover, if no method differed from its control,
about two of the \FluxVsPlainAllN{} intervals would still exclude zero at the 90\% level.
Compilation illustrates this: it returns the original image up to runtime noise and is
indistinguishable from its control of 42 steps, whereas it is below step reduction to 40 steps.

\paragraph{Fidelity.} The first two panels of Figure~\ref{fig:psnr} (Section~\ref{sec:newerfidelity}) show
the quality measure on which the two models differ most. On \flux{}, the corrected caches remain closer to the original output than their controls, by up to
2.7\,dB, ReAL by less than 1\,dB, and INT8, CacheScope, RegionE and the guidance settings are
further, the guidance settings by up to 10\,dB. Part of the difference between the models is due
to the control. At the same speed, step reduction stays closer to the original output on \flux{}
than on \model{}, whereas cache-dit and TaylorSeer reach a similar PSNR on both models, so their
smaller advantage on \flux{} is mostly due to the stronger control. CacheScope and RegionE themselves are further from the
original output on \flux{} (Tables~\ref{tab:confirm} and~\ref{tab:fluxbconfirm}).

\paragraph{Takeaway.} \textbf{In judged quality, the outcomes transfer for step reduction,
re-calibrated ReAL, the corrected caches, guidance truncation and all runtime settings, but not for
the fastest setting of CacheScope or for RegionE at a threshold that prunes; the corrected caches
keep a fidelity advantage, whereas CacheScope and RegionE lose theirs and guidance truncation moves
much further from the original output.}

\subsection{Additional results on the development set}
\label{sec:fluxdev}

Four further results are based on the 44 development images and one seed.
Section~\ref{app:fluxdev} gives the tables (Tables~\ref{tab:fluxbase}
and~\ref{tab:fluxbaseruntime}) and the diagnostics.

\paragraph{Published thresholds have almost no effect on this model.} ReAL with the thresholds of its paper
computes all 100 forward passes and returns the images of the original model, whereas on \model{}
the same thresholds give \x{1.53}. The published threshold of RegionE marks 99.9\% of the target
tokens as edited, so that almost nothing is pruned, and TeaCache at 0.05 and 0.10 skips no step.
Re-calibration solves the problem for ReAL but not for RegionE.

\paragraph{Guidance is needed in the early steps on both models.} On \flux{} this is also visible in
judged quality: at 75 forward passes, guidance in the last 25 steps is worse, by more than one point,
whereas guidance in the first 25 steps is not (Table~\ref{tab:fluxbase}). On \model{} the same
contrast appeared in fidelity only.

\begin{figure*}[p]
\centering
\includegraphics[width=0.96\linewidth]{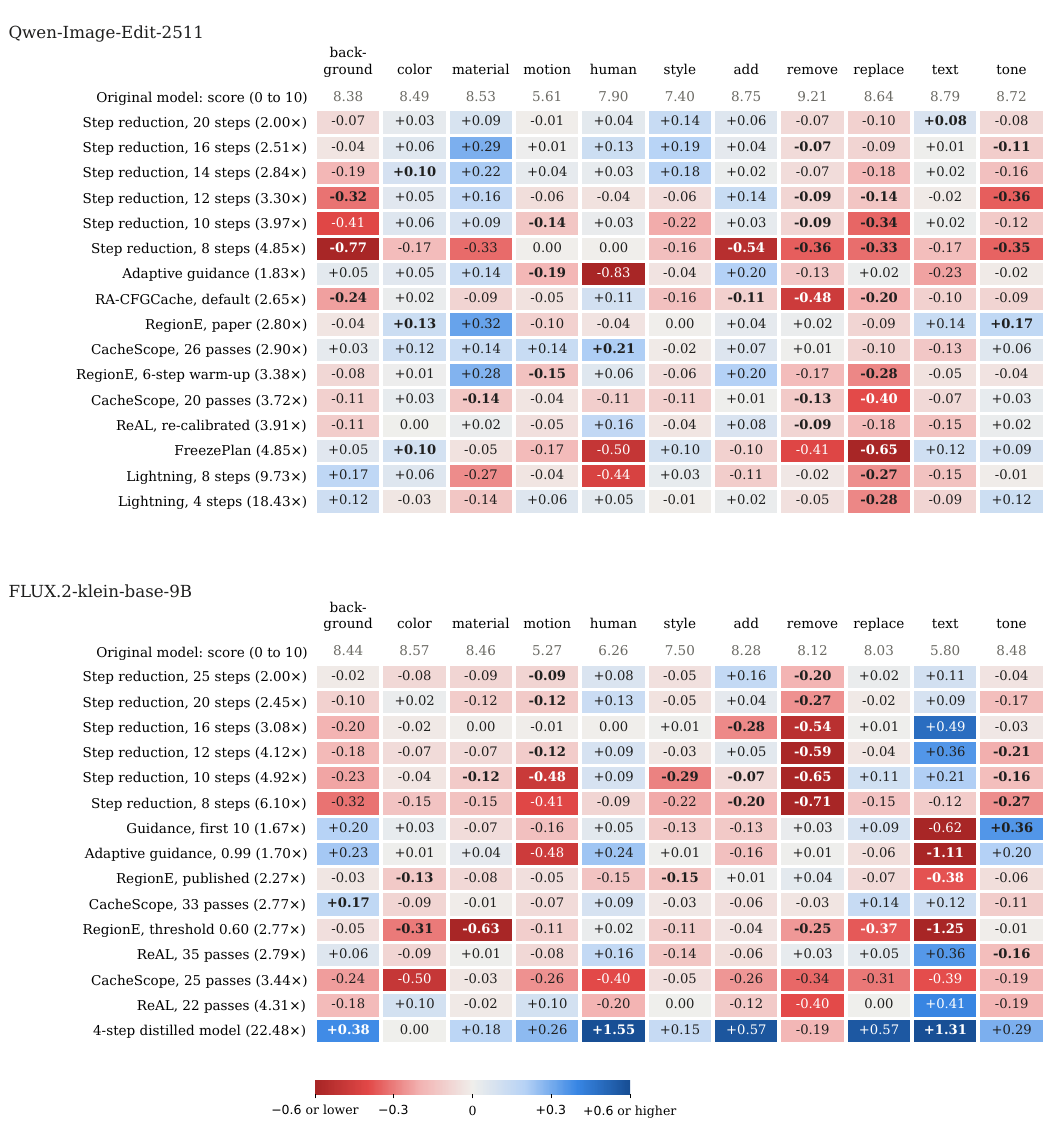}
\caption{Difference in judge score to the original model by edit type on the 220-image confirmation
set, for \model{} (top) and \flux{} (bottom). Each cell is the mean $\dO$ over the 20 samples (10
photos) of one edit type, and the first row of each panel gives the mean score of the original model
itself. A bold cell has a 90\% photo-level interval that excludes zero; of the 341 cells, 67 are
bold, and about 34 would be expected by chance. Colors are clipped at $\pm0.6$. The rows are step
reduction and the main methods, with their speedups.}
\label{fig:types}
\end{figure*}

\begin{figure*}[tp]
\centering
\includegraphics[width=\linewidth,height=0.86\textheight,keepaspectratio]{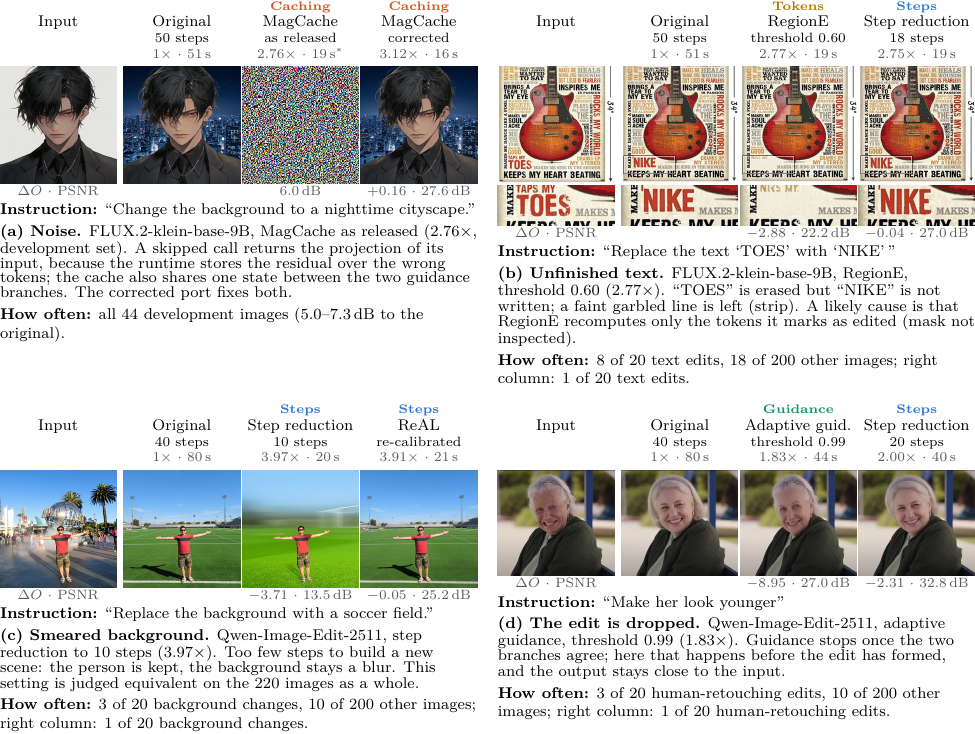}
\caption{Four failure cases. They were selected as failures and are not typical outputs. Each
block shows the input, the output of the original model, the failing configuration, and a
configuration of similar or higher speed for comparison, with $\dO$ and the PSNR to the original
output below each output. The text describes the failure and how often it occurs ($\dO\le-1$ among
the 220 confirmation images, both instruction languages). The released MagCache in (a) was run on
the development set only (Table~\ref{tab:fluxbaseruntime}); its speed, marked with $^{*}$, is from
that set, and its $\dO$ is not shown. The
selection rule is given in Section~\ref{app:qual}. All panels are square crops with the same
window in every column ((d) is cropped to the face), and the strip in (b) magnifies the outlined
region.}
\label{fig:failures}
\end{figure*}

\paragraph{The released caches of the runtime do not work on this model.} None of the four caches
keeps one state per guidance branch. In addition, MagCache computes its residual between blocks that
see different sets of tokens, so that it returns noise on all 44 images
(Figure~\ref{fig:failures}(a)). After a correction that does not modify the runtime, TeaCache at its
fastest threshold changes from a loss of more than two points to equivalence
(Table~\ref{tab:fluxbaseruntime}). The defect changes the result more than the choice among correct
caches does, and the identity check cannot detect it, because it appears only when steps are
skipped (Section~\ref{app:fluxdev}).

\paragraph{The distilled model leaves little to accelerate.} On the 4-step distilled model, TeaCache
and cache-dit skip no step on the 8 images that we tested, and no setting that we measured gives more than \x{1.42}
(Table~\ref{tab:flux}).

\paragraph{Takeaway.} \textbf{Thresholds are specific to the model on which they were tuned, and a
released implementation to the model on which it was tested: on \flux{}, both had to be corrected
before the methods could be compared.}

\subsection{Results by edit type}
\label{sec:types}

An overall outcome could hide losses that are concentrated in one type of edit. We therefore examine
the results by edit type and compare the two models.

\paragraph{Setup.} GEdit-Bench assigns each sample to one of 11 edit types, and the confirmation set
contains 20 samples (10 photos) per type. Figure~\ref{fig:types} gives the mean score difference for
each type. This analysis is post hoc, and a bold cell is weak evidence: settings that return the
original image up to runtime noise have 2 to 5 bold cells out of 11, which shows that intervals over
ten photos are too narrow (Section~\ref{app:types}). We therefore report only patterns that occur
consistently along a family of rows or along a column, and that we verified in the per-sample
scores.

\paragraph{Step reduction.} Step reduction loses quality on different edit types on the two models.
On \model{}, background changes degrade first, whereas object removal stays close to zero down to
10 steps. On \flux{}, object removal degrades at every step count from 25 to 8, with a bold cell at
each of them. In both cases, a few samples account for much of the loss, and the same photos recur
across step counts (Section~\ref{app:types}). The rows are therefore not independent
confirmations. These results point to a few failures that should be inspected
(Figure~\ref{fig:failures}(c)), and not to an outcome for each edit type.

\paragraph{Text edits on \flux{}.} RegionE and the settings that weaken guidance lose quality on text
edits, and the loss is spread over many samples. Guidance in the first 10 steps, adaptive
guidance and RegionE with either threshold have their largest loss on this type, and for each of
them five to eight of the 20 text samples lose more than one point (Figure~\ref{fig:failures}(b)).
In contrast, step reduction from 25 to 10 steps is positive in this column, and ReAL does not lose.
On \model{}, no setting shows this pattern. Text edits change small regions with sharp structure,
which a weaker unconditional branch or the approximations of RegionE may plausibly lose first. Our data show
the pattern but do not establish this cause.

\paragraph{The gain of the distilled model.} The gain of the 4-step FLUX.2-klein-9B comes largely from human-retouching
and text edits, on which the original 50-step model scores low. The original model fails to carry out the instruction (overall score
below 1) on 14 of the 220 samples. Every configuration that uses its weights fails on most of them,
whereas the distilled model fails on half, and these samples account for about half of its mean
difference (Section~\ref{app:types}). This explains the gain in prompt following, which the
pairwise judge does not register. Columns in which nearly every row has the same sign reflect
properties of the shared original model.

\paragraph{Takeaway.} \textbf{An overall outcome of \emph{equivalent} averages over edit types that behave
differently: on \flux{}, RegionE and the settings that weaken guidance lose quality on text edits across
many samples, whereas the losses of step reduction are caused by a few photos.}

\medskip
The second model thus confirms the role of the control rather than a ranking of methods. On both
models, step reduction reaches about \x{4} at equivalent judged quality, and most methods are
indistinguishable from it in judged quality. Of the methods that had a fidelity advantage on
\model{}, the runtime caches keep an advantage on \flux{}, but only after their implementation
had been corrected; ReAL keeps less than 1\,dB, and CacheScope, RegionE and guidance truncation keep
none.

The next section details the combinations and the setup and results for \flux{}. Section~\ref{sec:newer} then tests two newer models, and Section~\ref{sec:findings} brings the four models together.
\section{Detailed Results on Combinations and the Second Model}
\label{app:flux}

This section contains the details for Sections~\ref{sec:combination} and~\ref{sec:flux}: the limits
of the product rule, the two-GPU stack on 220 images, the adaptation of the methods to \flux{}, the development-set tables and
diagnostics of that model, the 4-step distilled model as a reference of its own, and the per-sample
checks for the analysis by edit type. As in the preceding sections, we state for every result the set on
which it was obtained.

\subsection{Combinations}
\label{app:combo}

\begin{table*}[tp]
\centering
\caption{Combinations on \model{}, development set (44 images). \emph{Fwd.} is the number of forward
passes per image, and \emph{Product} is the product of the speedups of the single factors. The last
two columns give the control (its step count and PSNR) and $\dO$ of the combination minus that of
its control. The 12-step control is worse than the original model on this set, although it is
equivalent on 220 images. Superscripts are warnings as in Table~\ref{tab:confirm}.}
\label{tab:combo}
\scriptsize
\setlength{\tabcolsep}{4pt}
\begin{tabular}{@{}lrrrrllrl@{}}
\toprule
 & & & & \multicolumn{3}{c}{Combination} & \multicolumn{2}{c}{Against the control} \\
\cmidrule(lr){5-7}\cmidrule(l){8-9}
Combination & Fwd. & Speedup & Product & PSNR & $\dO$ [90\% CI] & Outcome & Steps, PSNR & $\dO$ [90\% CI] \\
\midrule
24 steps, guidance in 12 & 36 & \x{2.22} & \x{2.22} & 32.1 & $-0.08$ [$-0.17$, $0.00$] & equivalent\textsuperscript{PF} & 16, 30.0 & $-0.04$ [$-0.16$, $+0.07$] \\
20 steps, guidance in 10 & 30 & \x{2.66} & \x{2.65} & 30.8 & $-0.03$ [$-0.11$, $+0.04$] & equivalent & 15, 29.6 & $+0.01$ [$-0.07$, $+0.09$] \\
16 steps, guidance in 8 & 24 & \x{3.29} & \x{3.28} & 29.6 & $-0.04$ [$-0.14$, $+0.06$] & equivalent\textsuperscript{PF} & 12, 27.4 & $+0.08$ [$-0.03$, $+0.21$] \\
Compilation, 20 steps & 40 & \x{2.41} & \x{2.46} & 31.1 & $-0.04$ [$-0.11$, $+0.02$] & equivalent\textsuperscript{PQ} & 16, 30.0 & $0.00$ [$-0.07$, $+0.08$] \\
Branches $\times$ seq., 4 GPUs & 80 & \x{3.30} & \x{3.33} & 36.9 & $+0.01$ [$-0.02$, $+0.06$] & equivalent & 12, 27.4 & $+0.14$ [$+0.04$, $+0.28$] \\
\bottomrule
\end{tabular}
\end{table*}

\begin{table*}[tp]
\centering
\caption{Combinations on \flux{}, development set (44 images); columns as in Table~\ref{tab:combo}.}
\label{tab:fluxbcombo}
\scriptsize
\setlength{\tabcolsep}{4pt}
\begin{tabular}{@{}lrrrrllrl@{}}
\toprule
 & & & & \multicolumn{3}{c}{Combination} & \multicolumn{2}{c}{Against the control} \\
\cmidrule(lr){5-7}\cmidrule(l){8-9}
Combination & Fwd. & Speedup & Product & PSNR & $\dO$ [90\% CI] & Outcome & Steps, PSNR & $\dO$ [90\% CI] \\
\midrule
25 steps, guidance in 12 & 37 & \x{2.67} & \x{2.65} & 26.0 & $+0.09$ [$-0.04$, $+0.23$] & uncertain & 18, 29.9 & $+0.09$ [$-0.06$, $+0.21$] \\
20 steps, guidance in 10 & 30 & \x{3.28} & \x{3.28} & 26.0 & $+0.11$ [$+0.01$, $+0.23$] & uncertain & 15, 28.2 & $+0.17$ [$+0.04$, $+0.31$] \\
16 steps, guidance in 8 & 24 & \x{4.08} & \x{4.09} & 25.7 & $+0.11$ [$-0.03$, $+0.26$] & uncertain & 12, 26.6 & $+0.17$ [$+0.03$, $+0.34$] \\
Compilation, 20 steps & 40 & \x{2.98} & \x{3.00} & 30.5 & $-0.05$ [$-0.13$, $+0.03$] & equivalent & 16, 28.8 & $-0.03$ [$-0.17$, $+0.08$] \\
\bottomrule
\end{tabular}
\end{table*}

\paragraph{Computation of the product.} For every combination in Tables~\ref{tab:combo}
and~\ref{tab:fluxbcombo}, the product is the product of the speedups of its parts, each measured
separately on the same 44 development images. Where both parts include the speed gain of the
inference runtime, the gain is counted once. For the combinations of steps and guidance, the
control, that is, the reduced step count of closest speed, is also the reduced step count with the
closest number of forward passes (for 24 steps with guidance in the first 12 steps, the step counts 16 and 20 are
equally close).

\paragraph{Limits of the rule.} The rule no longer holds when two parts act on the same factor or
when one of them has a fixed cost. RegionE on \flux{} with 28 instead of 50 steps, at
the threshold that prunes, is faster by a factor of 1.70 for a step ratio of 1.79
(Table~\ref{tab:fluxbase}), because the steps in which every token is computed fall only from 14 to 9. RefAdapt-DiT gives \x{1.41} on the 40-step \model{}
and a further \x{1.36} on top of the 8-step distilled adapter (\x{9.67} to \x{13.14}). This slightly
smaller factor is expected when the fixed cost $T_{\text{other}}$ of Eq.~\eqref{eq:cost} is a larger
share of a time that the step count has already reduced. Over the nine combinations in
Tables~\ref{tab:combo} and~\ref{tab:fluxbcombo}, the largest shortfall is that of compilation with 20 steps on \model{} (\x{2.41} compared with
\x{2.46}, or 2.0\%).

\paragraph{Judged quality.} On \model{}, two of the three combinations of steps and guidance have a
prompt-following warning. On \flux{}, the two combinations above their controls ($+0.17$
each) gain $+0.12$ and $+0.17$ in the perceptual-quality sub-score relative to them. Guidance in the
first 10 steps alone showed the same tendency relative to step reduction to 30 steps on the 44
development images ($+0.15$ [$+0.04$, $+0.27$]) and lost it on 220 images ($-0.05$ [$-0.17$,
$+0.07$], Table~\ref{tab:fluxbconfirmplain}). The four-GPU setting on \model{} is $+0.14$ [$+0.04$,
$+0.28$] above step reduction to 12 steps, which is worse on the development set and equivalent on
220 images.

\paragraph{Fidelity.} On \model{}, the combinations of steps and guidance reach 32.1, 30.8 and
29.6\,dB, compared with 30.0, 29.6 and 27.4\,dB for their controls. On \flux{}, they reach 26.0,
26.0 and 25.7\,dB, compared with 29.9, 28.2 and 26.6\,dB. Compilation increases the speed without
changing the image beyond runtime noise: with 20 steps it reaches 31.1 and 30.5\,dB, compared with 31.0 and 30.3\,dB for
20 steps in the same runtime without compilation, and it is therefore 1.1 and 1.7\,dB above its
control. The four-GPU setting remains at the runtime noise floor (36.9 compared with 37.3\,dB).

\begin{table*}[tp]
\centering
\caption{The two-GPU stack on the confirmation set (220 images, one sampling seed): a
reduced step count, compilation, and one GPU per guidance branch. \emph{Product} is the product of the three
single-factor speedups, with the speed gain of the runtime counted once. Outcomes and superscripts
are as in Table~\ref{tab:confirm}. The last column gives $\dO$ of the stack minus that of the same
step count on one GPU without compilation.}
\label{tab:stack}
\scriptsize
\setlength{\tabcolsep}{3.5pt}
\resizebox{\linewidth}{!}{%
\begin{tabular}{@{}lrrrrlllll@{}}
\toprule
 & & & & & \multicolumn{2}{c}{All 220 images} & \multicolumn{2}{c}{Held-out 132 images} & Minus same steps \\
\cmidrule(lr){6-7}\cmidrule(lr){8-9}\cmidrule(l){10-10}
Model & Steps & Speedup & Product & PSNR (dB) & $\dO$ [90\% CI] & Outcome & $\dO$ [90\% CI] & Outcome & $\dO$ [90\% CI] \\
\midrule
\model{} & 20 & \x{4.77} & \x{4.88} & 30.8 & $+0.03$ [$-0.02$, $+0.10$] & equivalent & $+0.04$ [$-0.03$, $+0.12$] & equivalent & $+0.02$ [$-0.02$, $+0.07$] \\
\model{} & 12 & \x{7.80} & \x{8.07} & 26.2 & $-0.07$ [$-0.15$, $+0.02$] & equivalent & $-0.08$ [$-0.19$, $+0.02$] & equivalent & $0.00$ [$-0.04$, $+0.05$] \\
\flux{} & 20 & \x{5.83} & \x{5.83} & 30.0 & $-0.03$ [$-0.10$, $+0.05$] & equivalent & $-0.02$ [$-0.13$, $+0.09$] & equivalent & $+0.02$ [$-0.03$, $+0.07$] \\
\flux{} & 16 & \x{7.15} & \x{7.34} & 28.9 & $-0.05$ [$-0.12$, $+0.02$] & equivalent\textsuperscript{PQ} & $-0.02$ [$-0.12$, $+0.09$] & equivalent\textsuperscript{PQ} & $0.00$ [$-0.06$, $+0.07$] \\
\bottomrule

\end{tabular}}
\end{table*}

\paragraph{The two-GPU stack on 220 images.} With a second GPU, we evaluated the
combination that requires no controller: a reduced step count, compilation, and one GPU per
guidance branch (Table~\ref{tab:stack}). With \QwenStackFastSteps{} steps on \model{} and
\FluxStackFastSteps{} steps on \flux{}, this two-GPU stack reaches \x{\QwenStackFastSpeed} and
\x{\FluxStackFastSpeed}. It is equivalent to the original model on all images and on the held-out
images of both models, with a perceptual-quality warning on both sets for \flux{}. With
20 steps, it reaches \x{\QwenStackSlowSpeed} and \x{\FluxStackSlowSpeed} without warnings. The
measured speedups are at or slightly below the product of the single factors. In quality, the stack
behaves like its step count: it is indistinguishable from the same step count on one GPU and within
0.3\,dB of its PSNR. The stack thus makes a given
step count about 2.3 to 2.4 times faster at the cost of a second GPU.

\paragraph{Sampling seeds and the step limit of the two-GPU stack.} The settings of Table~\ref{tab:stack} were run with one
sampling seed. On \model{}, 12 steps are equivalent on one GPU with each of three seeds ($-0.07$,
$-0.06$ and $-0.05$; Table~\ref{tab:seeds}), and the stack is indistinguishable from that step
count, so there is no sign that the \x{\QwenStackFastSpeed} depends on the choice of seed. On \flux{}, 16 steps
were not repeated with other seeds. With the second seed, 18 and 12 steps on one GPU are worse
($-0.14$ and $-0.17$), whereas with the three seeds pooled 12 steps are equivalent ($-0.09$
[$-0.16$, $-0.01$]). The \x{\FluxStackFastSpeed} of \flux{} is therefore a result for one seed, and
its limit depends on whether the rule is applied to each seed or to the pooled seeds. With
fewer steps, the two-GPU stack is worse on \model{} (10 steps, \x{\QwenStackLimitSpeed}) and,
on \flux{} (12 steps), equivalent at \x{\FluxStackLimitSpeed} with the first seed and worse at
\x{\FluxStackLimitSeedTwoSpeed} with the second (Table~\ref{tab:stacklimit},
Section~\ref{sec:newerstack}).

\subsection{The second model: methods, implementations and calibration}
\label{app:fluxsetup}

\paragraph{Methods.} From each family and level, we selected the methods that are applicable to
\flux{}: the adaptive sampler ReAL (steps); CacheScope and the four caches included in the inference
runtime, namely TeaCache, cache-dit, TaylorSeer (run through cache-dit) and MagCache (caching);
guidance truncation, guidance intervals and adaptive guidance (branches); RegionE and a limit on the
text length (tokens); compilation, an attention kernel, FP8, INT8 and one GPU per guidance branch
(execution and precision); and the 4-step distilled model of the same model family (distillation). SpecKCast, RA-CFGCache
and the other region-aware methods of Table~\ref{tab:taxonomy} were not run on this model.

\paragraph{Implementations and identity checks.} ReAL, CacheScope and RegionE were adapted from our
implementations for \model{}; RegionE includes the reuse of keys and values in the single-stream
blocks, as in its official FLUX code. With their acceleration disabled, all three reproduce the
images of the original model byte for byte on the 44 development images. Guidance truncation and
the guidance schedules use the step-end callback of the pipeline; with guidance kept in all 50
steps, and with an adaptive threshold that never triggers, they also reproduce the original model on
all 44 images (Table~\ref{tab:passthrough}). The caches, compilation and quantization are those of the runtime, and
the caches were measured as released and after a correction (Section~\ref{app:fluxdev}).

\paragraph{Calibration.} Thresholds were fitted on forward-pass counts and PSNR, never on judge
scores, and on images outside the development set: 16 images outside the confirmation set for
CacheScope and for RegionE, eight images for ReAL (six of them held-out images), and four for
MagCache (two of them held-out images).

\subsection{Further results on 220 images}
\label{app:fluxconfirm}

\paragraph{Steps and ReAL.} Without the six photos (12 held-out samples, both languages) that
contain the held-out calibration images of ReAL, all three settings remain equivalent on the
remaining held-out images (the fastest at $-0.02$ [$-0.20$, $+0.19$]), and the slowest setting
remains above its control ($+0.13$ [$+0.01$, $+0.26$]). On all images, the interval of the middle
setting relative to its control includes zero only marginally ($+0.06$ [$-0.001$, $+0.13$]). In fidelity, ReAL matches step reduction
to 12 steps at its fastest setting (26.7\,dB for both) and is 0.8 and 0.9\,dB above step reduction
to 18 and 15 steps at the other two settings. The 4-step distilled model scores $+0.40$ [$+0.09$,
$+0.73$] on the held-out images, and $+0.15$ [$+0.01$, $+0.28$] in perceptual quality on all images.

\paragraph{The speed gain of the runtime and the corrected caches.} The effect of the runtime controls can also
be estimated from other measurements. The estimate assigns the gain of the runtime at 20
steps (\x{2.81} compared with \x{2.47} on the development set) to the control at every step count
and interpolates the PSNR along the step-reduction curve of the confirmation set on a logarithmic
speed axis. The resulting differences to a runtime control are $-0.3$\,dB for cache-dit, $+1.4$ and
$+1.3$\,dB for MagCache at \x{2.46} and \x{3.12}, $+1.1$\,dB for TaylorSeer and $+1.4$\,dB for
TeaCache, compared with $+0.9$, $+2.7$, $+2.3$, $+2.4$ and $+2.6$\,dB relative to the Diffusers
controls (Table~\ref{tab:runtimectrl}). The measured values with step reduction in the runtime (Table~\ref{tab:rtcontrol}) are
$-0.1$\,dB for cache-dit, $+0.8$ and $+2.4$\,dB for MagCache, $+3.0$\,dB for TaylorSeer and
$+2.6$\,dB for TeaCache. The differences between the estimates and the measurements are mainly due
to the fact that the nearest measured runtime step count does not have exactly the speed of the
method.

\paragraph{CacheScope with 33 forward passes.} This setting has a pairwise-preference warning. The
pairwise judge prefers the original model ($-0.06$ [$-0.11$, $-0.005$]). In prompt following, however,
the setting scores above the original model ($+0.07$ [$+0.02$, $+0.13$]). Its
EditScore is above that of step reduction to 18 steps on all images and on the held-out images. The
two judges and the two quality measures thus point in different directions, and we regard the output
as a different image that EditScore rates slightly higher.

\paragraph{Guidance.} The pairwise judge, which compares consistency with the input, prefers the
image with guidance in the first 10 steps on both models ($+0.07$ [$+0.02$, $+0.11$] on \model{} and
$+0.11$ [$+0.04$, $+0.18$] on \flux{}), and also adaptive guidance at 0.99 ($+0.12$ on each model).
Guidance in the first 10 steps gives 24.3\,dB on \flux{} and 32.9\,dB on \model{}. Adaptive guidance
at 0.99 is uncertain on all images of \flux{} and equivalent on its held-out images; on \model{} it
is uncertain on both.

\paragraph{Comparison with the control.} The differences to the control on \flux{} have means
between $-0.20$ and $+0.11$. Two of the intervals above zero start below $+0.01$: those of the corrected cache-dit
($+0.06$ [$+0.004$, $+0.12$]) and of MagCache at \x{2.46} ($+0.05$ [$+0.006$, $+0.10$]). RegionE
with its published threshold is equivalent relative to the original model ($-0.10$ [$-0.18$,
$-0.02$]); with the threshold of 0.60, it is worse on the held-out images at both step counts. Compilation and the
two-GPU setting are at the runtime noise floor of this model, 42.2\,dB on the development set, where
the images of the two-GPU setting are byte-identical to those of the runtime on one GPU.

\subsection{Development set of the second model}
\label{app:fluxdev}

Tables~\ref{tab:fluxbase} and~\ref{tab:fluxbaseruntime} give the \NFluxDev{} configurations
evaluated on the 44 development images. They include the published and the re-calibrated thresholds,
the placements of the guided steps, and the caches of the runtime as released and corrected. All
results in this subsection are based on 44 images and one seed; where a configuration was also run
on 220 images, Section~\ref{sec:fluxbase} gives its outcome. On this set, step reduction to 10 steps
is equivalent on \flux{} and worse on \model{} (Table~\ref{tab:steps}), whereas on 220 images the
order is reversed.

\begin{table*}[tp]
\centering
\caption{\flux{} on the A800, development set (44 images): steps, guidance, CacheScope and RegionE.
P50 is the median time per image in seconds, PSNR is measured against the output of the original
model in Diffusers, and PVC is the net preference of the pairwise judge. Superscripts are warnings
as in Table~\ref{tab:confirm}.}
\label{tab:fluxbase}
\footnotesize
\setlength{\tabcolsep}{3.5pt}
\begin{tabular}{@{}lrrrlrl@{}}
\toprule
Configuration & P50 (s) & Speedup & PSNR & $\dO$ [90\% CI] & PVC & Outcome \\
\midrule
\emph{Step reduction} &&&&&& \\
\quad 40 of 50 steps & 42.3 & \x{1.24} & 38.2 & $+0.01$ [$-0.05$, $+0.07$] & $+0.01$ & equivalent\textsuperscript{PF} \\
\quad 30 of 50 steps & 31.5 & \x{1.67} & 34.3 & $-0.02$ [$-0.11$, $+0.08$] & $-0.02$ & equivalent \\
\quad 25 of 50 steps & 26.3 & \x{2.00} & 32.6 & $-0.01$ [$-0.08$, $+0.08$] & $+0.02$ & equivalent \\
\quad 20 of 50 steps & 21.3 & \x{2.47} & 30.4 & $-0.05$ [$-0.18$, $+0.07$] & $0.00$ & equivalent \\
\quad 16 of 50 steps & 17.1 & \x{3.08} & 28.8 & $-0.02$ [$-0.12$, $+0.11$] & $-0.02$ & equivalent\textsuperscript{PQ} \\
\quad 12 of 50 steps & 12.9 & \x{4.09} & 26.6 & $-0.06$ [$-0.15$, $+0.02$] & $+0.09$ & equivalent \\
\quad 10 of 50 steps & 10.7 & \x{4.92} & 25.7 & $-0.05$ [$-0.13$, $+0.03$] & $+0.09$ & equivalent \\
\quad 8 of 50 steps & 8.7 & \x{6.05} & 24.5 & $-0.10$ [$-0.22$, $+0.03$] & $+0.09$ & uncertain\textsuperscript{PQ} \\
\emph{Adaptive sampler (ReAL)} &&&&&& \\
\quad published thresholds (100 forwards) & 52.6 & \x{1.00} & identical & $0.00$ [$-0.03$, $+0.02$] & $-0.01$ & equivalent\textsuperscript{PF} \\
\quad re-calibrated, 35 forwards & 18.6 & \x{2.83} & 30.8 & $+0.01$ [$-0.06$, $+0.08$] & $+0.05$ & equivalent \\
\quad re-calibrated, 28 forwards & 15.1 & \x{3.49} & 29.1 & $-0.05$ [$-0.18$, $+0.08$] & $+0.01$ & equivalent\textsuperscript{PF} \\
\quad re-calibrated, 22 forwards & 11.5 & \x{4.56} & 26.9 & $+0.05$ [$-0.05$, $+0.18$] & $+0.08$ & equivalent \\
\emph{Guidance truncation} &&&&&& \\
\quad guidance in the first 25 steps & 39.7 & \x{1.33} & 27.1 & $+0.05$ [$-0.14$, $+0.24$] & $+0.16$ & uncertain \\
\quad guidance in the first 10 steps & 31.7 & \x{1.66} & 23.9 & $+0.13$ [$-0.02$, $+0.30$] & $+0.30$ & uncertain \\
\quad guidance in the first 5 steps & 28.9 & \x{1.82} & 22.2 & $-0.08$ [$-0.51$, $+0.26$] & $+0.38$ & uncertain \\
\emph{Adaptive guidance} &&&&&& \\
\quad threshold 0.995 (71.5 forwards) & 35.3 & \x{1.49} & 26.2 & $+0.04$ [$-0.15$, $+0.24$] & $+0.15$ & uncertain \\
\quad threshold 0.99 (59.4 forwards) & 30.0 & \x{1.76} & 23.7 & $+0.08$ [$-0.08$, $+0.25$] & $+0.26$ & uncertain \\
\quad threshold 0.98 (53.5 forwards) & 28.1 & \x{1.87} & 21.7 & $-0.71$ [$-1.63$, $+0.10$] & $+0.35$ & uncertain\textsuperscript{PF} \\
\emph{Guidance interval and placement} &&&&&& \\
\quad first 25, then every second step & 46.6 & \x{1.13} & 33.5 & $+0.04$ [$-0.05$, $+0.13$] & $+0.05$ & equivalent \\
\quad steps 3 to 25 & 38.6 & \x{1.37} & 25.7 & $+0.14$ [$+0.01$, $+0.30$] & $+0.15$ & uncertain \\
\quad steps 6 to 30 & 40.0 & \x{1.32} & 23.9 & $+0.08$ [$-0.09$, $+0.30$] & $+0.05$ & uncertain\textsuperscript{PF} \\
\quad last 25 steps & 39.8 & \x{1.32} & 21.0 & $-1.13$ [$-2.03$, $-0.35$] & $+0.38$ & worse\textsuperscript{PF} \\
\emph{CacheScope} &&&&&& \\
\quad 50 of 100 forwards & 27.7 & \x{1.90} & 31.1 & $+0.06$ [$-0.07$, $+0.19$] & $+0.03$ & equivalent \\
\quad 33 of 100 forwards & 18.5 & \x{2.85} & 26.4 & $+0.02$ [$-0.10$, $+0.13$] & $0.00$ & equivalent \\
\quad 25 of 100 forwards & 14.7 & \x{3.59} & 25.0 & $-0.36$ [$-0.71$, $-0.04$] & $-0.11$ & worse\textsuperscript{PF} \\
\emph{Region-aware computation (RegionE)} &&&&&& \\
\quad published threshold 0.93 & 22.9 & \x{2.30} & 27.5 & $-0.04$ [$-0.13$, $+0.05$] & $+0.10$ & equivalent \\
\quad threshold re-set to 0.60 & 19.1 & \x{2.76} & 25.3 & $-0.45$ [$-0.99$, $+0.02$] & $0.00$ & uncertain\textsuperscript{PF} \\
\quad 28 steps, threshold 0.60 & 11.2 & \x{4.70} & 25.5 & $-0.22$ [$-0.66$, $+0.10$] & $0.00$ & uncertain \\
\bottomrule

\end{tabular}
\end{table*}

\begin{table*}[tp]
\centering
\caption{\flux{}, continued: the caches of the runtime as released and corrected, tokens, runtime,
precision and two GPUs. Columns are as in Table~\ref{tab:fluxbase}.}
\label{tab:fluxbaseruntime}
\footnotesize
\setlength{\tabcolsep}{3.5pt}
\begin{tabular}{@{}lrrrlrl@{}}
\toprule
Configuration & P50 (s) & Speedup & PSNR & $\dO$ [90\% CI] & PVC & Outcome \\
\midrule
\emph{Runtime caches, as released} &&&&&& \\
\quad TeaCache, threshold 0.05 & 46.6 & \x{1.13} & 42.2 & $+0.04$ [$-0.02$, $+0.12$] & $+0.05$ & equivalent \\
\quad TeaCache, threshold 0.10 & 46.0 & \x{1.14} & 42.2 & $+0.03$ [$-0.03$, $+0.11$] & $+0.05$ & equivalent \\
\quad TeaCache, threshold 0.20 & 27.1 & \x{1.95} & 19.4 & $-2.43$ [$-3.75$, $-1.22$] & $+0.38$ & worse\textsuperscript{PF} \\
\quad cache-dit, conservative & 20.1 & \x{2.62} & 24.1 & $-0.02$ [$-0.45$, $+0.34$] & $+0.41$ & uncertain\textsuperscript{PF} \\
\quad cache-dit with TaylorSeer & 37.3 & \x{1.41} & 19.1 & $-1.67$ [$-2.64$, $-0.74$] & $-0.26$ & worse\textsuperscript{PF,PQ,PVC} \\
\quad MagCache, at most 1 skipped call & 26.1 & \x{2.02} & 6.5 & $-8.36$ [$-8.85$, $-7.78$] & $-1.00$ & worse\textsuperscript{PF,PQ,PVC} \\
\quad MagCache, runtime defaults & 19.1 & \x{2.76} & 6.4 & $-8.36$ [$-8.85$, $-7.78$] & $-1.00$ & worse\textsuperscript{PF,PQ,PVC} \\
\emph{Runtime caches, corrected} &&&&&& \\
\quad TeaCache, threshold 0.10 & 46.1 & \x{1.14} & 42.2 & $0.00$ [$-0.06$, $+0.09$] & $+0.05$ & equivalent \\
\quad TeaCache, threshold 0.20 & 25.2 & \x{2.09} & 34.5 & $+0.02$ [$-0.04$, $+0.09$] & $+0.07$ & equivalent \\
\quad cache-dit, conservative & 23.2 & \x{2.27} & 32.6 & $+0.10$ [$-0.02$, $+0.25$] & $+0.03$ & uncertain \\
\quad cache-dit with TaylorSeer & 26.8 & \x{1.96} & 34.4 & $+0.03$ [$-0.09$, $+0.15$] & $-0.01$ & equivalent \\
\quad MagCache, 56 forwards & 26.0 & \x{2.02} & 36.3 & $-0.04$ [$-0.12$, $+0.05$] & $+0.05$ & equivalent \\
\quad MagCache, 46 forwards & 21.5 & \x{2.45} & 32.8 & $+0.02$ [$-0.06$, $+0.10$] & $+0.02$ & equivalent \\
\quad MagCache, 36 forwards & 16.9 & \x{3.11} & 31.1 & $+0.06$ [$-0.08$, $+0.22$] & $+0.05$ & uncertain \\
\emph{Tokens} &&&&&& \\
\quad text length limit 256 & 44.3 & \x{1.19} & 28.1 & $-0.05$ [$-0.18$, $+0.06$] & $-0.07$ & equivalent\textsuperscript{PF} \\
\quad text length limit 128 & 43.6 & \x{1.21} & 22.4 & $+0.03$ [$-0.19$, $+0.26$] & $+0.16$ & uncertain \\
\emph{Runtime and precision} &&&&&& \\
\quad vLLM-Omni runtime reference & 46.5 & \x{1.13} & 42.2 & $-0.01$ [$-0.07$, $+0.05$] & $+0.05$ & equivalent \\
\quad compilation, dynamic shapes & 43.6 & \x{1.21} & 42.5 & $-0.07$ [$-0.19$, $+0.02$] & $+0.09$ & equivalent \\
\quad compilation, per shape & 43.6 & \x{1.21} & 42.5 & $-0.01$ [$-0.11$, $+0.08$] & $+0.09$ & equivalent \\
\quad cuDNN attention kernel & 47.6 & \x{1.11} & 42.7 & $-0.05$ [$-0.11$, $0.00$] & $+0.01$ & equivalent \\
\quad FP8 & 59.3 & \x{0.89} & 33.5 & $+0.02$ [$-0.04$, $+0.08$] & $+0.05$ & equivalent \\
\quad INT8 & 33.6 & \x{1.57} & 34.3 & $+0.04$ [$-0.07$, $+0.18$] & $+0.06$ & equivalent \\
\emph{Two GPUs} &&&&&& \\
\quad one GPU per guidance branch & 23.8 & \x{2.21} & 42.2 & $+0.01$ [$-0.05$, $+0.09$] & $+0.05$ & equivalent \\
\bottomrule

\end{tabular}
\end{table*}

\paragraph{Settings taken from another model have almost no effect.} ReAL with the thresholds published for
the model of its paper never accepts a longer step: all 100 forward passes are computed, and the 44
images are identical to those of the original model. On \model{}, the same thresholds gave \x{1.53}
(Section~\ref{sec:steps}). After re-calibration, ReAL computes 35, 28 and 22 forward passes per
image on average and is equivalent at all three settings. RegionE with its published edit threshold
(0.93) marks 99.9\% of the target tokens as edited on average, and at least 99.1\% on every image,
so almost no token is skipped. Its speedup of \x{2.30} comes mainly from reusing the keys and values of the
reference tokens and from its step cache. TeaCache at the thresholds 0.05 and 0.10 skips no step,
both as released and after the correction, and returns the images of the runtime reference; on
\model{}, the threshold 0.10 gives \x{1.80}. Re-calibration solves the problem for ReAL but not for
RegionE. We re-set the threshold of RegionE to 0.60, chosen so that the marked fraction matches the
fraction of the image that the original model changes on the calibration images. RegionE then marks
43.5\% of the target tokens on average (between 2\% and 100\%), and it is uncertain with a negative
mean on this set ($-0.45$ [$-0.99$, $+0.02$], with a prompt-following warning) and worse on 220
images. None of the three published values was informative for this model.

\paragraph{Guidance is needed in the early steps on both models.} Table~\ref{tab:fluxbase} varies
the placement of the guided steps, as Table~\ref{tab:placement} does for \model{}. With 75 forward
passes in each case, guidance in the first 25 steps gives 27.1\,dB and a mean
difference near zero ($+0.05$ [$-0.14$, $+0.24$]). The outcome is uncertain on this set and equivalent on 220 images. By contrast,
guidance in steps 6 to 30 is at 23.9\,dB with a prompt-following warning, and guidance in the last
25 steps is worse ($-1.13$ [$-2.03$, $-0.35$], 21.0\,dB, with a prompt-following warning). On
\model{}, the same contrast was 37.9 compared with 24.9\,dB, with the late placement uncertain
($-0.08$). In this comparison, the evidence on \model{} that guidance is needed in the early steps is therefore in
fidelity only, whereas on \flux{} it is also in judged quality. The direction of the effect
transfers, but its size does not. Adaptive guidance, which drops the unconditional branch once the
two predictions agree to within a threshold, stops at a median of step 18, 7 and 3 for the
thresholds 0.995, 0.99 and 0.98, and at 0.98 a prompt-following warning appears. Keeping guidance in
the first 25 steps and in every second step afterwards (88 forward passes, \x{1.13}) remains at
33.5\,dB and is equivalent. On this model, thinning the late guidance thus preserves more of the
image than removing it.

\paragraph{The caches of the runtime as released and corrected.} As released, none of the four
caches of the runtime works on this model (Table~\ref{tab:fluxbaseruntime}, ``as released'').
TeaCache at threshold 0.20 is \x{1.95} faster, but prompt following collapses ($\dO=-2.43$).
Cache-dit is \x{2.62} faster at 24.1\,dB, with a wide interval and a prompt-following warning.
Cache-dit with TaylorSeer is worse ($-1.67$), and MagCache returns noise on all 44 images (6.4\,dB).
The cause is the implementation and not the methods. None of the four caches keeps one state per
guidance branch. The TeaCache hook separates the branches only when the pipeline sets a flag on the
transformer, which this pipeline does not do; on one traced image at threshold 0.20, the conditional
branch computed 9 of its 50 calls and otherwise reused the residual of the preceding unconditional
call. The log of cache-dit reports separate guidance states as disabled (they are enabled on
\model{}). MagCache also keeps one state and one step counter for both branches, but its noise has a
second cause. The hook at the first block sees the image tokens only, whereas the hook at the last
block sees text and image tokens. When the two shapes differ, the residual functions of the runtime
store the whole output and leave the hidden states unchanged, so that a skipped call returns the
projection of its embedded input. On the four calibration images, the PSNR of the released version to
the runtime reference is 7.0\,dB. Correcting only the residual gives 23.2\,dB, correcting only the
state gives 7.1\,dB, and both corrections together give 25.4\,dB at the default thresholds of
the runtime. The residual defect alone therefore explains the noise, and the shared state costs a
further 2.2\,dB.

We corrected the caches in an extension that is loaded by the worker of the runtime, without
modifying the runtime: each branch has its own state and, for MagCache, the residual is computed
over the image tokens with one ratio curve per branch. With a threshold that never triggers, each
corrected cache reproduces the runtime reference byte for byte on all 44 development images
(Table~\ref{tab:passthrough}). We did not refit the rescaling coefficients of TeaCache, which the runtime copies
from another model of the family. With one state per branch, TeaCache at 0.20 improves from $-2.43$
at 19.4\,dB to $+0.02$ [$-0.04$, $+0.09$] at 34.5\,dB, cache-dit with TaylorSeer from $-1.67$ to
$+0.03$ [$-0.09$, $+0.15$], and cache-dit from 24.1 to 32.6\,dB. MagCache changes from noise to
equivalent at 56 and 46 forward passes, and it is uncertain on this set at 36 forward passes
(Table~\ref{tab:fluxbaseruntime}, ``corrected''). On 220 images, the five corrected settings are all
equivalent, with $\dO$ between $0.00$ and $+0.06$ (Table~\ref{tab:fluxbconfirm}), and cache-dit,
which was run in both versions there, changes from uncertain at 24.2\,dB to equivalent at 32.0\,dB.
The same kind of defect is present on \model{}, where the released MagCache shares its state between
the branches (Table~\ref{tab:magcache}). On \flux{}, the effect of the defect is larger than any
difference between correctly implemented caches, which differ by at most 0.14 in $\dO$ on the
development images.

\subsection{The 4-step distilled model as the reference}
\label{app:flux4}

\begin{table*}[tp]
\centering
\caption{The 4-step distilled FLUX.2-klein-9B on the A800, development set (44 images). Speedup and
differences are relative to this model in Diffusers (4 steps, no guidance branch, 2.36\,s per
image in this run; the timing run of Table~\ref{tab:models} gives 2.35\,s). Superscripts are
warnings as in Table~\ref{tab:confirm}.}
\label{tab:flux}
\small
\begin{tabular}{@{}lrrll@{}}
\toprule
Configuration & Speedup & PSNR & $\dO$ [90\% CI] & Outcome \\
\midrule
3 steps instead of 4 & \x{1.42} & 27.4 & $-0.02$ [$-0.11$, $+0.09$] & equivalent \\
Text length limit 128 & \x{1.21} & 24.8 & $-0.14$ [$-0.26$, $-0.04$] & worse\textsuperscript{PQ,PVC} \\
Text length limit 256 & \x{1.18} & 28.2 & $-0.08$ [$-0.22$, $+0.04$] & uncertain \\
Compilation & \x{1.18} & 40.7 & $0.00$ [$-0.12$, $+0.12$] & equivalent \\
FlashAttention kernel & \x{1.11} & 41.0 & $-0.05$ [$-0.15$, $+0.06$] & equivalent \\
Inference runtime, no acceleration & \x{1.10} & 41.0 & $-0.04$ [$-0.14$, $+0.05$] & equivalent\textsuperscript{PQ} \\
FP8 & \x{0.90} & 35.4 & $+0.04$ [$-0.06$, $+0.15$] & equivalent, slower \\
\midrule
TeaCache (three thresholds), cache-dit & \multicolumn{4}{l}{enabled; no step was skipped on 8 development images} \\
\bottomrule
\end{tabular}
\end{table*}

The 4-step model that Section~\ref{sec:fluxbase} compares with the original 50-step model can also
serve as a reference of its own (2.36\,s per image), and Table~\ref{tab:flux} shows what remains to
be accelerated. This model has only four steps and no guidance branch. TeaCache at three thresholds and cache-dit
skip no step on 8 development images. The remaining options are one step fewer (\x{1.42}, equivalent), a shorter text sequence
(\x{1.18}, uncertain, and \x{1.21}, worse) and runtime settings (compilation, \x{1.18}); FP8 is slower on
this model as well (\x{0.90}). The families differ in speed by an order of magnitude. On the
undistilled model, the single training-free settings that remain equivalent on 220 images on one
GPU reach at most \x{4.31}, the two-GPU stack \x{\FluxStackFastSpeed}, distillation reaches \x{\FluxDistilledSpeed}, and on the distilled model no setting that
we measured gives more than \x{1.42}. The gain of a method thus depends on how much of its factor is
still available in the model.

\subsection{Edit types: further detail}
\label{app:types}

\paragraph{Expected number of bold cells.} Figure~\ref{fig:types} has 341 cells, of which 67 are
bold, and about 34 would be bold by chance at the 90\% level. This number is a lower bound.
Compilation and the two-GPU setting, which return the original image up to runtime noise and are not
shown in the figure, have 5 bold cells out of 11 (compilation on \model{}) and 2 out of 11
(compilation and the two-GPU setting on \flux{}). A percentile interval that is resampled over only
ten photos is therefore too narrow.

\paragraph{Step reduction.} On \model{}, tone change is bold at three of the six step counts. Three
samples account for most of the loss of a column: at 10 steps on \model{}, they give $-7.6$ of the
total of $-8.2$ points in the background column, and at 12 steps on \flux{}, $-8.0$ of the $-11.8$
points in the removal column. On \flux{}, the removal column is also negative for settings that stay
close to the original image, namely the two-GPU setting at 43.0\,dB ($-0.21$) and three of the five
corrected caches ($-0.16$ to $-0.37$). Step reduction to 18 or fewer steps loses up to three times
as much ($-0.50$ to $-0.71$), whereas ReAL at \x{2.79} does not lose on this type ($+0.03$).

\paragraph{Text edits.} RegionE at 28 steps with the re-set threshold, which is not shown in the
figure, loses 1.22 points on text edits. CacheScope with 25 forward passes is also negative on this type
($-0.39$), because of two samples. The positive values in the text column for the settings that stay
close to the original image come mainly from two samples. On one of them, the original model scores
very low (1.3 of 10). It fails completely on two other text samples, which contribute little because
most of these settings fail on them too.

\paragraph{Failures of the original model.} On \flux{}, the original 50-step model returns an output
with an overall score below 1 on 14 of the 220 samples. In all of them, prompt following is at or
near zero and consistency is 8 to 10, which corresponds to an image in which the instruction was not
carried out. Seven of these samples are motion edits, five are human-retouching edits and two are text edits.
Human-retouching and text edits are two of the three types on which the original model scores lowest (6.26 and
5.80). Motion, the lowest at 5.27, gains $+0.26$ with the distilled model, with an interval that
includes zero. The distilled model fails on 7 of the 14 samples and on one other sample, whereas every
configuration that uses the weights of the original model fails on at least 12 of the 14; these 14
samples account for 49\% of the mean difference of the distilled model. On
\model{}, the original model fails on 8 samples, 7 of which are among the 14 of \flux{}, the 4-step
adapter fails on 7 samples, 6 of them among these 8, and no type shows a gain. A score difference near zero therefore means that the
output is like that of the original model, which includes failing in the same way.

\paragraph{Columns with a common sign.} A column in which nearly every row has the same sign
indicates an effect of the shared original model. On \model{}, object replacement is negative in
15 of the 16 rows, and material changes are positive in 10 rows. Every row is a difference to the same
image of the original model, so the noise of the judge on that image, and its particular successes
and failures, enter all rows of a column at once. For example, compilation, whose output is the
original image up to runtime noise, scores $-0.20$ in object replacement, with an interval that
excludes zero. Such a column is therefore weak evidence about any single method.

These checks show why averages must be read alongside per-image failures and the behavior of the reference model. We next examine two newer editors, where changes in the inference pipeline can alter both the available savings and the appropriate controls.
\section{Results on Two Newer Models}
\label{sec:newer}
\begin{figure*}[tp]
\centering
\includegraphics[width=\linewidth]{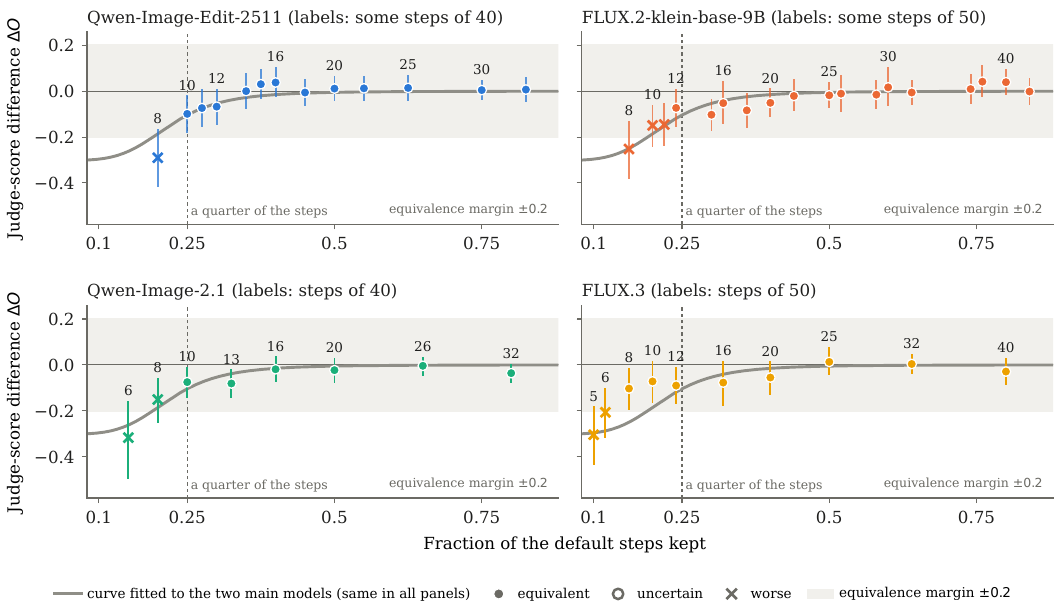}
\caption{Step reduction as a function of the fraction of the default steps that is kept, on the 220
confirmation images, with 90\% photo-level intervals, one panel per model. Top: the two main models;
bottom: \qtwo{} and \fthree{}. Each model is relative to its own default, and on the main models
only some step counts are labeled. The shaded band is the equivalence margin, the marker gives the
outcome, and the dashed line marks a quarter of the default steps. The gray curve is fitted to the
two main models only and is the same in all four panels (Section~\ref{app:newerstepcounts}): the
measurements of \qtwo{} follow it, and those of \fthree{} lie above it between a quarter and an
eighth of the steps and reach it at a tenth. The 6 and 5 steps of \fthree{} were run as controls
of its adapted methods. The numbers are given in Tables~\ref{tab:controlsteps}, \ref{tab:confirm},
\ref{tab:fluxbconfirm}, \ref{tab:newmodels}, \ref{tab:qwen21} and~\ref{tab:flux3steps}.}
\label{fig:steps3}
\end{figure*}

\begin{table*}[tp]
\centering
\caption{Step reduction, built-in settings and, on \fthree{}, the adapted methods on the newer models
(220 confirmation images). For each model, the speedup, the PSNR (dB) and $\dO$ with its 90\%
photo-level interval are relative to its own default (\qtwo{}: 40 steps, 17.24\,s per edit;
\fthree{}: 50 steps, \FthreeSeconds\,s without the expansion of the instruction). For a method,
\emph{Control} is the measured step count nearest in speed and \emph{Difference} the paired
difference in $O$ to it, in bold when the interval excludes zero. The 5 and 6 steps of \fthree{}
were run as controls. The methods adapted to \qtwo{} are listed in Table~\ref{tab:q21same}, and all
step counts of both models in Tables~\ref{tab:qwen21} and~\ref{tab:flux3steps}. For these models,
only Table~\ref{tab:stacklimit} shows warnings.}
\label{tab:newmodels}
\footnotesize
\setlength{\tabcolsep}{3.5pt}
\resizebox{\linewidth}{!}{%
\begin{tabular}{@{}lrrllrl@{}}
\toprule
Configuration & Speedup & PSNR & $\dO$ [90\% CI] & Outcome & Control & Difference [90\% CI] \\
\midrule
\multicolumn{7}{@{}l}{\emph{\qtwo{} (default: 40 steps)}} \\
\quad Step reduction, 20 steps (half) & \x{1.92} & 33.3 & $-0.02$ [$-0.08$, $+0.03$] & equivalent & & \\
\quad Step reduction, 13 steps (a third) & \x{2.78} & 29.2 & $-0.08$ [$-0.14$, $-0.02$] & equivalent & & \\
\quad Step reduction, 10 steps (a quarter) & \x{3.44} & 27.0 & $-0.07$ [$-0.14$, $-0.01$] & equivalent & & \\
\quad Step reduction, 8 steps (a fifth) & \x{4.15} & 25.4 & $-0.15$ [$-0.25$, $-0.06$] & worse & & \\
\quad Step reduction, 6 steps & \x{5.19} & 23.6 & $-0.32$ [$-0.49$, $-0.16$] & worse & & \\
\quad Turbo weights (distilled), 8 steps & \x{4.17} & 27.9 & $-0.02$ [$-0.10$, $+0.06$] & equivalent & & \\
\quad Key-value cache disabled, 40 steps & \x{1.79} slower & 50.9 & $-0.02$ [$-0.06$, $+0.01$] & equivalent & & \\
\quad Guidance at scale 4 enabled, 40 steps & \x{1.99} slower & 24.7 & $-0.05$ [$-0.17$, $+0.08$] & equivalent & & \\
\midrule
\multicolumn{7}{@{}l}{\emph{\fthree{} (default: 50 steps)}} \\
\quad Step reduction, 25 steps (half) & \x{1.99} & 31.1 & $+0.01$ [$-0.04$, $+0.07$] & equivalent & & \\
\quad Step reduction, 12 steps (a quarter) & \x{4.01} & 25.2 & $-0.09$ [$-0.17$, $-0.01$] & equivalent & & \\
\quad Step reduction, 10 steps (a fifth) & \x{4.83} & 24.3 & $-0.07$ [$-0.16$, $+0.01$] & equivalent & & \\
\quad Step reduction, 8 steps & \x{5.91} & 23.1 & $-0.10$ [$-0.19$, $-0.02$] & equivalent & & \\
\quad Step reduction, 6 steps & \x{7.71} & 21.7 & $-0.21$ [$-0.31$, $-0.10$] & worse & & \\
\quad Step reduction, 5 steps & \x{9.05} & 21.1 & $-0.30$ [$-0.43$, $-0.19$] & worse & & \\
 
\addlinespace[2pt]
\multicolumn{7}{@{}l}{\emph{\fthree{}, adapted methods}} \\
\quad Guidance in the first 25 steps & \x{1.31} & 33.5 & $-0.02$ [$-0.09$, $+0.05$] & equivalent & 40 & $+0.007$ [$-0.058$, $+0.077$] \\
\quad Guidance in the first 10 steps & \x{1.64} & 27.3 & $-0.12$ [$-0.21$, $-0.04$] & worse & 32 & {\bfseries\boldmath $-0.128$ [$-0.224$, $-0.041$]} \\
\quad FirstBlockCache, threshold 0.20 & \x{2.16} & 28.4 & $0.00$ [$-0.09$, $+0.10$] & equivalent & 25 & $-0.009$ [$-0.093$, $+0.069$] \\
\quad FirstBlockCache, threshold 0.30 & \x{2.62} & 25.7 & $-0.08$ [$-0.20$, $+0.02$] & equivalent & 20 & $-0.030$ [$-0.113$, $+0.044$] \\
\quad FirstBlockCache, threshold 0.40 & \x{2.91} & 24.0 & $-0.14$ [$-0.27$, $-0.02$] & worse & 16 & $-0.061$ [$-0.161$, $+0.034$] \\
\quad UniPC, 12 evaluations & \x{4.01} & 26.1 & $-0.12$ [$-0.21$, $-0.04$] & worse & 12 & $-0.033$ [$-0.105$, $+0.034$] \\
\quad UniPC, 10 evaluations & \x{4.81} & 24.9 & $-0.12$ [$-0.20$, $-0.03$] & worse & 10 & $-0.044$ [$-0.091$, $+0.003$] \\
\quad UniPC, 8 evaluations & \x{5.85} & 23.5 & $-0.15$ [$-0.25$, $-0.06$] & worse & 8 & {\bfseries\boldmath $-0.049$ [$-0.099$, $-0.003$]} \\
\quad UniPC, 6 evaluations & \x{7.70} & 22.1 & $-0.19$ [$-0.29$, $-0.09$] & worse & 6 & $+0.017$ [$-0.036$, $+0.071$] \\
 
\bottomrule
\end{tabular}}
\end{table*}

Sections~\ref{sec:analysis} to~\ref{sec:flux} rest on two models with the same cost structure.
The newer designs change the cost structure: \qtwo{} samples without a guidance branch, whereas \fthree{} expands the instruction first. This section repeats the central measurements on two newer models, \qtwo{} and \fthree{}
(Table~\ref{tab:fourmodels}): the limit of step reduction, the same-speed comparison of the
methods adapted to them, the fidelity of these methods, and the fastest configurations, first on
one GPU and then with a second one. Every difference is relative to the default of the model
itself on the 220 confirmation images, with the judges, intervals and decision rule of
Section~\ref{sec:protocol}.

\subsection{Step reduction}
\label{sec:newersteps}\label{sec:qwen21}

This subsection measures how far the steps of the newer models can be reduced, and compares the
limit with that of the two main models.

\paragraph{Setup.} We ran \qtwo{} at eight step counts from 32 to 6 of its 40 steps, and
\fthree{} at eight step counts from 40 to 8 of its 50 steps and later at 6 and 5 steps as controls
of its adapted methods (Figure~\ref{fig:steps3}, Table~\ref{tab:newmodels}).

\paragraph{The curve of the main models.} As a function of the
fraction of the default steps that is kept, $f=n/N$, step reduction follows one curve on the two
main models: $\dO$ stays near zero down to about $f=0.25$ and falls steeply below it. A curve
fitted jointly to both has a root-mean-square error below 0.04 on each
(Section~\ref{app:newerstepcounts}).

\paragraph{\qtwo{}.} On \qtwo{}, step reduction is
equivalent from 32 down to 10 of 40 steps (\x{\QnewStepsTenSpeed}) and worse at 8 and 6 steps
(Table~\ref{tab:qwen21} in Section~\ref{app:newerstepcounts}). On this model, too, the limit thus
lies between a quarter and a fifth of the default steps, and the
measurements follow the curve that was fitted to the two main models. At 10 steps the
interval excludes zero, as at 13 steps.

\begin{table*}[tp]
\centering
\caption{The same-speed comparison on the 220 confirmation images of \qtwo{}. Each setting is listed
below its control, the measured step count nearest in speed (up to \QtwoCtrlMaxPct\% faster or
slower). Speedup, $\dO$ and outcome are relative to the 40-step default. \emph{Minus control} is
the paired difference in $O$ to the control, in bold when its 90\% interval excludes zero, that
is, when the method is above or below its control. \emph{Minus curve} is $\dO$ minus step
reduction interpolated linearly at the speed of the method. $^{\dagger}$Published setting. The PSNR
of every setting is given in Table~\ref{tab:q21fidelity}. Warnings are not shown.}
\label{tab:q21same}
\footnotesize
\setlength{\tabcolsep}{4pt}
\begin{tabular}{@{}lrlllr@{}}
\toprule
 & & \multicolumn{2}{c}{Against the original model} & \multicolumn{2}{c}{Against step reduction} \\
\cmidrule(lr){3-4}\cmidrule(l){5-6}
Configuration & Speedup & $\dO$ [90\% CI] & Outcome & Minus control [90\% CI] & Minus curve \\
\midrule
\emph{Step reduction, 10 steps (control)} & \x{3.44} & $-0.075$ [$-0.138$, $-0.013$] & equivalent & -- & -- \\
\quad UniPC, 10 evaluations & \x{3.45} & $-0.092$ [$-0.160$, $-0.029$] & equivalent & $-0.017$ [$-0.074$, $+0.036$] & $-0.016$ \\
\quad TaylorSeer, interval 6 & \x{3.63} & $-0.067$ [$-0.116$, $-0.023$] & equivalent & $+0.008$ [$-0.051$, $+0.066$] & $+0.028$ \\
\quad FirstBlockCache, threshold 0.20 & \x{3.65} & $-0.036$ [$-0.091$, $+0.018$] & equivalent & $+0.039$ [$-0.018$, $+0.095$] & $+0.061$ \\
\quad Heun, 9 evaluations & \x{3.77} & $-0.671$ [$-0.868$, $-0.482$] & worse & {\bfseries\boldmath $-0.596$ [$-0.760$, $-0.439$]} & $-0.561$ \\
\addlinespace[2pt]
\emph{Step reduction, 8 steps (control)} & \x{4.15} & $-0.151$ [$-0.247$, $-0.061$] & worse & -- & -- \\
\quad ReAL, threshold 0.25 & \x{3.80} & $-0.064$ [$-0.133$, $-0.002$] & equivalent & {\bfseries\boldmath $+0.087$ [$+0.027$, $+0.153$]} & $+0.050$ \\
\quad TaylorSeer, interval 8 & \x{3.99} & $-0.122$ [$-0.206$, $-0.056$] & worse & $+0.029$ [$-0.074$, $+0.129$] & $+0.012$ \\
\quad FreezePlan, threshold 0.12 & \x{4.01} & $-0.079$ [$-0.142$, $-0.018$] & equivalent & {\bfseries\boldmath $+0.072$ [$+0.014$, $+0.132$]} & $+0.057$ \\
\quad UniPC, 8 evaluations & \x{4.10} & $-0.097$ [$-0.179$, $-0.022$] & equivalent & {\bfseries\boldmath $+0.053$ [$+0.006$, $+0.102$]} & $+0.049$ \\
\quad ReAL, threshold 0.35 & \x{4.12} & $-0.074$ [$-0.141$, $-0.008$] & equivalent & {\bfseries\boldmath $+0.076$ [$+0.024$, $+0.131$]} & $+0.074$ \\
\quad DPM-Solver++(2M), 8 evaluations & \x{4.17} & $-0.105$ [$-0.191$, $-0.029$] & equivalent & $+0.045$ [$-0.006$, $+0.100$] & $+0.049$ \\
\addlinespace[2pt]
\emph{Step reduction, 6 steps (control)} & \x{5.19} & $-0.317$ [$-0.493$, $-0.161$] & worse & -- & -- \\
\quad FirstBlockCache, threshold 0.30 & \x{4.81} & $-0.129$ [$-0.249$, $-0.021$] & worse & {\bfseries\boldmath $+0.189$ [$+0.070$, $+0.317$]} & $+0.127$ \\
\quad TaylorSeer, interval 12 & \x{4.84} & $-0.326$ [$-0.453$, $-0.212$] & worse & $-0.008$ [$-0.189$, $+0.187$] & $-0.065$ \\
\quad ReAL, threshold 0.50 & \x{4.94} & $-0.117$ [$-0.204$, $-0.035$] & worse & {\bfseries\boldmath $+0.201$ [$+0.081$, $+0.339$]} & $+0.160$ \\
\quad FreezePlan, threshold 0.30$^{\dagger}$ & \x{5.03} & $-0.184$ [$-0.310$, $-0.062$] & worse & $+0.133$ [$-0.046$, $+0.336$] & $+0.107$ \\
\quad UniPC, 6 evaluations & \x{5.15} & $-0.131$ [$-0.227$, $-0.051$] & worse & {\bfseries\boldmath $+0.186$ [$+0.050$, $+0.331$]} & $+0.180$ \\
 
\bottomrule
\end{tabular}
\end{table*}

\paragraph{\fthree{}.} On \fthree{}, step reduction is equivalent at all eight step counts from 40
down to 8 (\x{\FthreeStepsEightSpeed}, Table~\ref{tab:flux3steps}). At 8 steps the interval reaches
$\FthreeStepsEightLow$, close to the margin. At 6 steps (\x{\FthreeStepsSixSpeed})
step reduction is worse ($\dO=\FthreeStepsSixDelta$; 5 steps: $\FthreeStepsFiveDelta$). The limit
of this model thus lies between 8 and 6 of 50 steps, below a fifth of the default, and its
measurements lie above the curve between a quarter and an eighth of the steps.

\paragraph{Speed.} The speedups in this section are measured and not derived from the step count.
On \qtwo{}, the part of an edit that does not scale with the step count is about 5\% of the
default time, compared with 0.6\% and 0.5\% on the two main models by the same estimate
(Section~\ref{app:newerstepcounts}), so that 10 of 40 steps give \x{\QnewStepsTenSpeed} instead of
\x{4}. The rule $\operatorname{round}(N/s)$ of Section~\ref{sec:control} would therefore choose
too many steps for a same-speed comparison on this model, and its controls are matched on measured
speed. In the sampling pipeline of \fthree{}, this part is about 1\%.

\paragraph{Takeaway.} \textbf{About a quarter of the default steps meets the equivalence criterion on
both newer models. \qtwo{} becomes worse at a fifth, as the two main models do;
\fthree{} is still equivalent at 8 of 50 steps (\x{\FthreeStepsEightSpeed}) and
worse at 6.}

\subsection{Built-in factors and end-to-end time}
\label{sec:newerbuiltin}

Two properties of the newer models change what a speedup means. \qtwo{} already contains two
factors that our study treats as methods, and \fthree{} spends part of every edit outside the
sampling steps.

\paragraph{Factors built into \qtwo{}.} \qtwo{} caches the keys and values of the text and
reference tokens and samples without a guidance branch. On the confirmation edits, turning the
cache off makes an edit \x{1.79} slower, and adding a guidance branch at scale 4 makes it \x{1.99}
slower, in both cases at equivalent judged quality (Table~\ref{tab:newmodels}). Together, the two
factors account for about \x{3.6} of the \x{4.6} difference in time per edit to \model{}; their
interaction was not measured. Methods that drop or approximate the guidance branch therefore have
nothing to remove on this model, whereas the step count and the forward pass remain to be
accelerated. We do not compare the quality of the two Qwen models, because each is scored relative
to its own default.

\paragraph{End-to-end time of \fthree{}.} On \fthree{}, the expansion of the instruction takes
about \FthreeExpansionSeconds\,s of the \FthreeSecondsTotal\,s of one edit, about a quarter, and no
setting of the sampler shortens it. Step reduction to 12 and 8 steps is \x{\FthreeStepsTwelveSpeed}
and \x{\FthreeStepsEightSpeed} faster in the sampling pipeline, but only
\x{\FthreeStepsTwelveTotal} and \x{\FthreeStepsEightTotal} faster end to end, and with the
expansion included no reduction of the steps can exceed about \x{4}. A speedup reported for such a
model therefore has to state which part of the edit is timed, and the control of a same-speed
comparison has to be matched on the measured time of the same part.

\paragraph{Takeaway.} \textbf{The default of \qtwo{} already removes two cost factors, worth
\x{1.79} and \x{1.99}, so only the step count and the forward pass remain to be accelerated; on
\fthree{}, the expansion of the instruction, which no sampling setting shortens, reduces a speedup
of \x{\FthreeStepsEightSpeed} to \x{\FthreeStepsEightTotal} end to end.}

\begin{figure*}[tp]
\centering
\includegraphics[width=\linewidth]{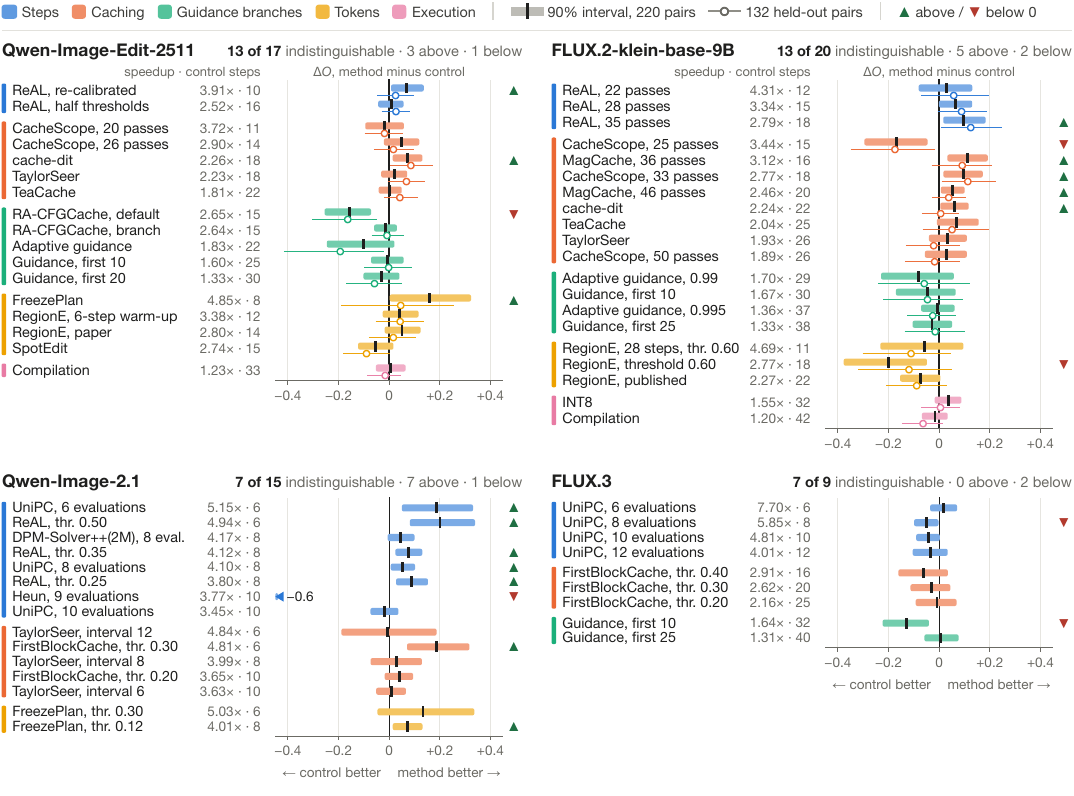}
\caption{Each method compared with its control, step reduction at the same speed, on four models:
paired difference in overall judge score with 90\% photo-level intervals. Top: \model{}
(Table~\ref{tab:confirmplain}) and \flux{} (Table~\ref{tab:fluxbconfirmplain}). Bottom: \qtwo{}
(Table~\ref{tab:q21same}) and \fthree{} (Table~\ref{tab:newmodels}). All panels share the same
axis. Each row is one configuration, grouped by family and ordered by speed within a family; the two
columns after its name give the speedup of the method and the step count of its control, which on the
two newer models is the measured step count nearest in speed. Bars: all 220 images, with a mark at the
mean; lines with an open circle: the 132 held-out images (main models only). A method is above its
control when its interval lies to the right of zero; $\blacktriangle$ and $\blacktriangledown$ mark
intervals entirely above or below zero, and the arrow marks a difference beyond the axis.}
\label{fig:vsplain}
\end{figure*}

\subsection{Methods compared with step reduction}
\label{sec:newermethods}

We repeat the same-speed comparison for the methods adapted to the newer models and then read the
comparisons of all four models together.

\paragraph{Setup.} Each of the 15 settings on \qtwo{} and of the \FthreeMethodsN{} settings on
\fthree{} is paired with the measured step count nearest in speed, on the same images and seeds
(Tables~\ref{tab:q21same} and~\ref{tab:newmodels}; Figure~\ref{fig:vsplain}, bottom). Together with
the \QwenVsPlainAllN{} and \FluxVsPlainAllN{} comparisons of the main models, this gives
\SameAllN{} comparisons. We divide them by what the control itself has lost: in \SameFlatN{}, the
control has lost nothing ($\dO$ above $-0.03$), and in \SameLossN{} it has lost quality ($\dO$ of
$-0.05$ or below). No control lies between these two values. This division was chosen after the
results were known and serves only to describe them.

\paragraph{Controls without a loss.} In the first group, which extends to
\x{\SameFlatQwenMaxSpeed} on \model{} and to \x{\SameFlatFluxMaxSpeed} on \flux{},
\SameFlatZero{} of the \SameFlatN{} configurations are indistinguishable from their control. Two are
above it, cache-dit on both main models by $\SameFlatPosMin$ and $\SameFlatPosMax$, and two are
below it, RA-CFGCache in its default setting on \model{} and guidance in the first 10 steps on
\fthree{} ($\FthreeGuidanceTenDiff$). At these speeds, a method has nothing to recover.
Most comparisons on the two main models belong to this group, which is why \QwenVsPlainAllZero{}
of \QwenVsPlainAllN{} and \FluxVsPlainAllZero{} of \FluxVsPlainAllN{} configurations are
indistinguishable from their control there. No setting of \qtwo{} belongs to it, because the
settings for the confirmation set were selected between \x{3.4} and \x{5.2}.

\begin{figure*}[tp]
\centering
\includegraphics[width=\linewidth]{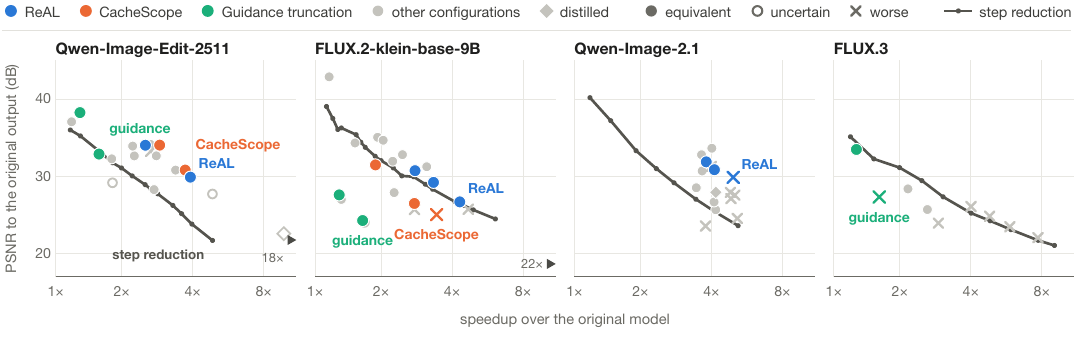}
\caption{Speedup and PSNR to the output of the original model on the 220 confirmation images (mean
over the images), one panel per model on the same axes. From left to right: \model{}
(Table~\ref{tab:confirm}), \flux{} (Table~\ref{tab:fluxbconfirm}), \qtwo{} (Table~\ref{tab:q21fidelity})
and \fthree{} (Table~\ref{tab:newmodels}). The dark line is step reduction, and a method above this
line is closer to the original output than step reduction at the same speed. ReAL, CacheScope and
guidance truncation have the color of their family, and all other configurations are gray. Marker
shape gives the outcome against the original model; diamonds are distilled models, and arrows at the
right edge mark the two beyond the axis (\x{18} and \x{22}). On \flux{}, cache-dit as released and the two-GPU setting (43.0\,dB) are not shown, and the
PSNR of adaptive guidance at 0.995 is averaged over the 160 outputs that are not byte-identical to
the original output.}
\label{fig:psnr}
\end{figure*}

\paragraph{Controls with a loss.} In the second group, \SameLossPos{} of the \SameLossN{} configurations
are above their control, \SameLossZero{} are indistinguishable from it and \SameLossNeg{} are below
it. Methods above their control occur on three of the four models: \SameLossQwenPos{} of
\SameLossQwenN{} on \model{}, \SameLossFluxPos{} of \SameLossFluxN{} on \flux{} and
\SameLossQnewPos{} of \SameLossQnewN{} on \qtwo{}. They are the adaptive sampler ReAL on all
three, caches (MagCache and CacheScope on \flux{}, FirstBlockCache on \qtwo{}), FreezePlan on
\model{} and \qtwo{}, and the second-order sampler UniPC on \qtwo{}. On \fthree{}, none of the
\SameLossFthreeN{} configurations is above its control: UniPC at four step counts and FirstBlockCache at
two thresholds are indistinguishable from step reduction, except UniPC with 8 evaluations, which
is below it ($\FthreeUnipcEightDiff$).

\paragraph{\qtwo{} near its limit.} On \qtwo{}, the methods above their control lie at two speeds
(Table~\ref{tab:q21same}). At about \x{4}, where 8 steps are worse than the default
($\dO=\QnewStepsEightDelta$), ReAL at two thresholds, FreezePlan and UniPC with 8 evaluations are
above 8 steps by $+0.053$ to $+0.087$ and are equivalent to the default. DPM-Solver++(2M) with 8
evaluations is equivalent as well, although the interval of its difference to 8 steps includes zero
($+0.045$ [$-0.006$, $+0.100$]). Near \x{5}, FirstBlockCache, ReAL and UniPC are above 6 steps by
$\QnewFiveDiffMin$ to $\QnewFiveDiffMax$. TaylorSeer is indistinguishable from step reduction at
all three speeds, and Heun's method, which evaluates the model twice per step, is far below it.

The pairwise judge agrees with this order. It prefers the original output in both presentation
orders for 38\% of the judgments at 6 steps and 28\% at 8 steps, but for 20 to 27\% with the
methods above their control near \x{5} and 12 to 20\% near \x{4}
(Table~\ref{tab:q21fidelity}).

\paragraph{Size of the gain.} The gain moves the limit only slightly. On \qtwo{}, step reduction is
equivalent at 10 steps (\x{\QnewStepsTenSpeed}) and worse at 8 steps (\x{\QnewStepsEightSpeed};
step counts in between were not run), whereas UniPC, DPM-Solver++(2M), ReAL and FreezePlan are
equivalent between \x{\QnewFourSpeedMin} and \x{\QnewFourSpeedMax}. Near \x{5}, none of the five settings is
equivalent: ReAL, FirstBlockCache and UniPC have a $\dO$ of $\QnewFiveDeltaBest$ to
$\QnewFiveDeltaWorst$, compared with $\QnewStepsSixDelta$ at 6 steps. FreezePlan, whose paper
reports a loss of 0.06 judge points at \x{5.05} on this model~\cite{freezeplan}, is worse at
\x{\QnewFreezePubSpeed} ($\dO=\QnewFreezePubDelta$) and indistinguishable from 6 steps.

On the other models, the gain is smaller or absent. On
\model{}, no compared method is equivalent beyond the \x{\QwenPlainEqSpeed} of step reduction, and
on \flux{}, ReAL is equivalent at \x{4.31}, compared with \x{\FluxPlainEqSpeed}. On \fthree{}, no
method moves the limit: UniPC is worse with 12 to 6 evaluations, and with 6 evaluations it is
indistinguishable from 6 steps ($\FthreeUnipcSixDiff$).

\paragraph{Takeaway.} \textbf{Over four models, a method is indistinguishable from step reduction
in judged quality at speeds at which step reduction has lost nothing (\SameFlatZero{} of
\SameFlatN{}). Where step reduction has begun to lose quality, \SameLossPos{} of \SameLossN{}
configurations lose less, on three of the four models, which raises the fastest equivalent speed on
\qtwo{} from \x{\QnewStepsTenSpeed} to about \x{4.2}; on \fthree{}, no method is above its
control.}

\subsection{Fidelity}
\label{sec:newerfidelity}

On \model{}, the advantage of most methods over step reduction is fidelity to the
original output; on \flux{}, this advantage shrinks or reverses. We examine whether the methods
adapted to the newer models have this advantage.

\paragraph{Setup.} Figure~\ref{fig:psnr} plots the PSNR to the original output against the speedup
for all four models. For the newer models, we compare the PSNR of each setting with that of its
control, the step count nearest in speed (Tables~\ref{tab:q21fidelity} and~\ref{tab:newmodels}).
As everywhere in this report, the reference of this measure is the output of the original model and
not the input photo.

\paragraph{\qtwo{}.} On \qtwo{}, the two quality measures separate. ReAL, FirstBlockCache and
FreezePlan are 3.7 to 8.2\,dB closer to the original output than their controls. TaylorSeer is
3.5 to 5.9\,dB closer, while its judged quality is indistinguishable from that of step reduction
at all three speeds. UniPC and DPM-Solver++(2M) are only 0.3 to 1.5\,dB closer (24.6 against
23.6\,dB at about \x{5}), although UniPC is above its control in judged quality at two speeds, and
Heun's method is 3.5\,dB further. On this model, a higher fidelity therefore does not indicate a
higher judge score, and a higher judge score does not require a higher fidelity.

\paragraph{\fthree{}.} On \fthree{}, the direction is reversed for the cache and for guidance.
FirstBlockCache is \FthreePsnrCacheMin{} to \FthreePsnrCacheMax\,dB further from the original
output than step reduction at the nearest speed, and guidance in the first 10 steps is
\FthreePsnrGuidanceTen\,dB further. UniPC is \FthreePsnrSolverMin{} to \FthreePsnrSolverMax\,dB
closer. On the 44 development images, the same order had appeared before any output of these
methods was judged. The same cache of the Diffusers library is thus 3.7 to 4.3\,dB closer to the
original output than its control on \qtwo{} and further from it on \fthree{}, as CacheScope and
RegionE are closer on \model{} and further on \flux{} (Section~\ref{sec:fluxbase}).

\paragraph{Takeaway.} \textbf{The fidelity advantage of a method need not carry over to another
model: on \qtwo{}, ReAL, the caches and FreezePlan are 3.5 to 8.2\,dB closer to the original
output than step reduction at the same speed, whereas on \fthree{} FirstBlockCache is
\FthreePsnrCacheMin{} to \FthreePsnrCacheMax\,dB and guidance in the first 10 steps
\FthreePsnrGuidanceTen\,dB further from it.}

\subsection{The fastest configurations}
\label{sec:newerstack}

Settings that execute the same computation faster multiply with a sampling setting
(Section~\ref{sec:combination}). We add them to the fastest sampling settings of each model, first
on one GPU and then with a second GPU, and test whether the result still meets the equivalence
criterion.

\begin{table*}[tp]
\centering
\caption{Settings that execute the same computation faster, added to a sampling setting at or near
its limit (220 confirmation images). \emph{GPUs}: number of GPUs of one edit. \emph{End to end}:
speedup of \fthree{} with the expansion of the instruction included. $\dO$ has three decimals,
because the intervals end near the margin; superscripts are warnings as in
Table~\ref{tab:confirm}, and the pairwise judge was not run for 8 steps of \fthree{} without
compilation. \emph{Second GPU}: one GPU per guidance branch. \emph{Minus same setting} is the
paired difference in $O$ to the same sampling setting on one GPU without compilation, that is, to
the first row of the pair or, for \fthree{}, to 8 steps; no interval excludes zero. $^{\dagger}$Timed separately; judged quality and PSNR are those of the neighboring row with
pixel-identical outputs (Section~\ref{app:newerchecks}). The rows of \model{} use the reference
time of Section~\ref{sec:models}.}
\label{tab:stacklimit}
\footnotesize
\setlength{\tabcolsep}{3.5pt}
\resizebox{\linewidth}{!}{%
\begin{tabular}{@{}lcrrrllr@{}}
\toprule
Configuration & GPUs & Speedup & End to end & PSNR & $\dO$ [90\% CI] & Outcome & Minus same setting [90\% CI] \\
\midrule
\multicolumn{8}{@{}l}{\emph{\model{}}} \\
\quad 12 steps & 1 & \x{3.30} & -- & 26.2 & $-0.067$ [$-0.143$, $+0.005$] & equivalent & -- \\
\quad 12 steps, compilation, second GPU & 2 & \x{7.80} & -- & 26.2 & $-0.066$ [$-0.152$, $+0.023$] & equivalent & $+0.002$ [$-0.045$, $+0.052$] \\
\quad 10 steps & 1 & \x{3.97} & -- & 23.8 & $-0.099$ [$-0.178$, $-0.023$] & equivalent\textsuperscript{PQ,PVC} & -- \\
\quad 10 steps, compilation, second GPU & 2 & \x{9.14} & -- & 23.8 & $-0.126$ [$-0.215$, $-0.045$] & worse\textsuperscript{PQ,PVC} & $-0.027$ [$-0.084$, $+0.030$] \\
\addlinespace[2pt]
\multicolumn{8}{@{}l}{\emph{\flux{}, first sampling seed}} \\
\quad 16 steps & 1 & \x{3.08} & -- & 29.0 & $-0.052$ [$-0.139$, $+0.041$] & equivalent\textsuperscript{PQ} & -- \\
\quad 16 steps, compilation, second GPU & 2 & \x{7.15} & -- & 28.9 & $-0.049$ [$-0.121$, $+0.022$] & equivalent\textsuperscript{PQ} & $+0.003$ [$-0.063$, $+0.071$] \\
\quad 12 steps & 1 & \x{4.12} & -- & 26.7 & $-0.073$ [$-0.153$, $+0.007$] & equivalent\textsuperscript{PQ} & -- \\
\quad 12 steps, compilation, second GPU & 2 & \x{9.48} & -- & 26.7 & $-0.129$ [$-0.193$, $-0.065$] & equivalent\textsuperscript{PQ} & $-0.056$ [$-0.117$, $+0.008$] \\
\multicolumn{8}{@{}l}{\emph{\flux{}, second sampling seed}} \\
\quad 12 steps & 1 & \x{4.08} & -- & 26.4 & $-0.165$ [$-0.289$, $-0.053$] & worse\textsuperscript{PQ,PVC} & -- \\
\quad 12 steps, compilation, second GPU & 2 & \x{9.36} & -- & 26.3 & $-0.176$ [$-0.293$, $-0.073$] & worse\textsuperscript{PQ,PVC} & $-0.011$ [$-0.069$, $+0.051$] \\
\addlinespace[2pt]
\multicolumn{8}{@{}l}{\emph{\fthree{}}} \\
\quad 8 steps & 1 & \x{5.91} & \x{2.67} & 23.1 & $-0.103$ [$-0.191$, $-0.018$] & equivalent\textsuperscript{PQ} & -- \\
\quad 8 steps, compilation & 1 & \x{7.22} & \x{2.85} & 23.1 & $-0.098$ [$-0.182$, $-0.015$] & equivalent\textsuperscript{PQ,PVC} & $+0.005$ [$-0.020$, $+0.031$] \\
\quad 8 steps, compilation, block cache$^{\dagger}$ & 1 & \x{7.32} & \x{2.86} & 23.1 & $-0.098$ [$-0.182$, $-0.015$] & equivalent\textsuperscript{PQ,PVC} & $+0.005$ [$-0.020$, $+0.031$] \\
\quad 8 steps, compilation, second GPU$^{\dagger}$ & 2 & \x{13.13} & \x{3.29} & 23.1 & $-0.135$ [$-0.236$, $-0.041$] & worse\textsuperscript{PQ,PVC} & $-0.031$ [$-0.080$, $+0.005$] \\
\quad 8 steps, compilation, block cache, second GPU & 2 & \x{13.46} & \x{3.30} & 23.1 & $-0.135$ [$-0.236$, $-0.041$] & worse\textsuperscript{PQ,PVC} & $-0.031$ [$-0.080$, $+0.005$] \\
\addlinespace[2pt]
\multicolumn{8}{@{}l}{\emph{\qtwo{}}} \\
\quad 10 steps & 1 & \x{3.44} & -- & 27.0 & $-0.075$ [$-0.138$, $-0.013$] & equivalent\textsuperscript{PF,PVC} & -- \\
\quad 10 steps, compilation & 1 & \x{3.93} & -- & 27.1 & $-0.125$ [$-0.261$, $-0.016$] & worse\textsuperscript{PF,PQ,PVC} & $-0.051$ [$-0.145$, $+0.021$] \\
\quad UniPC, 8 evaluations & 1 & \x{4.10} & -- & 26.7 & $-0.097$ [$-0.179$, $-0.022$] & equivalent\textsuperscript{PQ} & -- \\
\quad UniPC, 8 evaluations, compilation & 1 & \x{4.69} & -- & 26.7 & $-0.116$ [$-0.203$, $-0.036$] & worse\textsuperscript{PQ,PVC} & $-0.018$ [$-0.045$, $+0.008$] \\
\quad Turbo weights (distilled), 8 steps & 1 & \x{4.17} & -- & 27.9 & $-0.017$ [$-0.097$, $+0.060$] & equivalent\textsuperscript{PF} & -- \\
\quad Turbo weights, 8 steps, compilation & 1 & \x{4.65} & -- & 27.9 & $-0.024$ [$-0.103$, $+0.058$] & equivalent & $-0.007$ [$-0.041$, $+0.027$] \\
 
\bottomrule
\end{tabular}}
\end{table*}

\paragraph{Setup.} On each newer model, we combined a sampling setting at its limit with
compilation of the repeated transformer blocks. On \fthree{}, we further added a cache for the
blocks that see only text or only reference tokens, whose output is the same at every step, and
one GPU per guidance branch. \qtwo{} has
no guidance branch, so each of its configurations runs on one GPU. Table~\ref{tab:stacklimit}
lists these configurations with their number of GPUs, together with the two-GPU stack of the main
models at the step count of Table~\ref{tab:stack} and at a lower one. The last column
gives the paired difference to the same sampling setting on one GPU without compilation.
Section~\ref{app:newerchecks} reports the checks that these settings leave the computation
unchanged.

\paragraph{One GPU.} On one GPU, the fastest configuration of \fthree{} that meets the equivalence
criterion is 8 steps with compilation and the block cache. It is \x{\FthreeStackOneSpeed} faster in
the sampling pipeline and \x{\FthreeStackOneTotal} faster end to end, with a $\dO$ of
\FthreeStackOneCI. The cache returns the images of compilation alone (\x{\FthreeCompileSpeed}),
which is indistinguishable from 8 steps without compilation. On \qtwo{}, the fastest equivalent
configuration uses the distilled Turbo weights with compilation: \x{\QnewTurboCompileSpeed}, or
\QnewTurboCompileSeconds\,s per edit, with a $\dO$ of \QnewTurboCompileCI{} and no warning. With
the original weights, the fastest equivalent settings of \qtwo{} are UniPC and DPM-Solver++(2M)
with 8 evaluations, ReAL and FreezePlan, at \x{\QnewFourSpeedMin} to \x{\QnewFourSpeedMax}
(Section~\ref{sec:newermethods}). Compilation added
to 10 steps (\x{\QnewTenCompileSpeed}) or to UniPC with 8 evaluations (\x{\QnewUnipcCompileSpeed})
is worse by the rule, although each run is indistinguishable from the same setting without
compilation.

\paragraph{Two GPUs.} A second GPU that computes the other guidance branch is an addition for the
models that have such a branch. On \fthree{}, it raises the stack to \x{\FthreeStackTwoSpeed}
(\x{\FthreeStackTwoTotal} end to end), with a $\dO$ of \FthreeStackTwoCI, which is worse by the
rule. This run is nevertheless indistinguishable from the one-GPU run with compilation ($-0.036$ [$-0.081$,
$+0.001$]), from which its images differ at the level of rounding (median PSNR 38.8\,dB). On the
main models, the two-GPU stack is equivalent at \QwenStackFastSteps{} steps on \model{}
(\x{\QwenStackFastSpeed}) and at \FluxStackFastSteps{} steps on \flux{} (\x{\FluxStackFastSpeed},
one sampling seed). With 10 steps on \model{}, it is worse (\x{\QwenStackLimitSpeed}) and
indistinguishable from 10 steps on one GPU. On \flux{}, 12 steps on two GPUs are equivalent at
\x{\FluxStackLimitSpeed} with the first sampling seed and worse at \x{\FluxStackLimitSeedTwoSpeed}
with the second, with which 12 steps on one GPU are worse as well.

\paragraph{Outcomes near the margin.} Compilation, the cache and the second GPU have no measurable
effect on judged quality. The interval of every paired difference to the same sampling
setting includes zero, and the PSNR to the original output changes by at most about 0.1\,dB
(Table~\ref{tab:stacklimit}). What changes is the outcome of settings whose interval already ends
near the margin, such as 8 steps on \fthree{} (lower end $\FthreeStepsEightLow$) and UniPC with 8
evaluations on \qtwo{} ($-0.179$). There, a change of the images at the level of rounding alters a
few judge scores and moves the interval across the margin, as a second sampling seed does for 12
steps on \flux{}. For 10 steps with compilation on \qtwo{}, the change comes mainly from one
photo, and for the two-GPU run on \fthree{} partly from one edit on which the judge errs
(Section~\ref{sec:discussion}).

\paragraph{Takeaway.} \textbf{On one GPU, the fastest configurations that meet the equivalence
criterion are 8 steps with compilation and a block cache on \fthree{} (\x{\FthreeStackOneSpeed};
\x{\FthreeStackOneTotal} end to end) and, on \qtwo{}, methods at about \x{4.2} with the original
weights or the distilled Turbo weights with compilation (\x{\QnewTurboCompileSpeed}). A second GPU
raises \fthree{} to \x{\FthreeStackTwoSpeed}, which is worse by the rule. No change of judged quality by compilation, caching or
the second GPU is shown, but near the step limit they move an
outcome across the margin.}

\medskip
The two newer models thus confirm the role of the control and qualify two statements drawn from
the main models. About a quarter of the default steps meets the criterion on all four models, but the
limit is not the same fraction everywhere, and methods are not always indistinguishable from step
reduction: near the limit, some lose less. The next section gives the detailed checks for these models, followed by the development-set account and reproduction details. Section~\ref{sec:findings} then synthesizes the results across all four models.

\section{Detailed Results on the Two Newer Models}
\label{app:newer}

This section provides details for Section~\ref{sec:newer}: step reduction at every step
count, the fidelity and the pairwise preference of every setting of \qtwo{}, and
the checks of the adapted methods and of the fastest configurations.

\subsection{Step reduction at every step count}
\label{app:newerstepcounts}

Tables~\ref{tab:qwen21} and~\ref{tab:flux3steps} give the results of Section~\ref{sec:newersteps}
at every step count.

\begin{table*}[tp]
\centering
\caption{Step reduction on \qtwo{} at eight step counts (220 confirmation images,
110 photos). Speedups are relative to the 40-step default of this model
(17.24\,s per edit, median), and $\dO$ has its 90\% photo-level interval. Warnings are not shown.}
\label{tab:qwen21}
\footnotesize
\setlength{\tabcolsep}{4pt}
\begin{tabular}{@{}rrrll@{}}
\toprule
Steps & $f$ & Speedup & $\dO$ [90\% CI] & Outcome \\
\midrule
32 & 0.80 & \x{1.22} & $-0.04$ [$-0.08$, $0.00$] & equivalent \\
26 & 0.65 & \x{1.50} & $0.00$ [$-0.04$, $+0.03$] & equivalent \\
20 & 0.50 & \x{1.92} & $-0.02$ [$-0.08$, $+0.03$] & equivalent \\
16 & 0.40 & \x{2.34} & $-0.02$ [$-0.07$, $+0.03$] & equivalent \\
13 & 0.33 & \x{2.78} & $-0.08$ [$-0.14$, $-0.02$] & equivalent \\
10 & 0.25 & \x{3.44} & $-0.07$ [$-0.14$, $-0.01$] & equivalent \\
8 & 0.20 & \x{4.15} & $-0.15$ [$-0.25$, $-0.06$] & worse \\
6 & 0.15 & \x{5.19} & $-0.32$ [$-0.49$, $-0.16$] & worse \\
\bottomrule
\end{tabular}
\end{table*}

\paragraph{The shared curve.} The curve of Section~\ref{sec:newersteps} is
\[
\dO(f) \;=\; -\,\frac{A}{1+(f/f_{50})^{k}},
\]
with $f=n/N$, $A=0.302$, $f_{50}=0.220$ and $k=4.94$. It was fitted by weighted least squares to the mean $\dO$ of step reduction on all 220
confirmation images, each point weighted by the inverse of the standard error implied by its 90\%
interval: 13 step counts of \model{} (8 to 33 of 40) and 18 of \flux{} (8 to 42 of 50), including
the step counts run only as controls (Table~\ref{tab:controlsteps}). Its root-mean-square error is
0.037 on \model{} and 0.029 on \flux{}, compared with 0.091 and 0.088 for $\dO=0$. Fitted to
\model{} alone, the curve has an error of 0.058 on \flux{}; fitted to \flux{} alone, it has an
error of 0.049 on \model{}.

\paragraph{The fixed cost of an edit.} The part of an edit that does not scale with the step count
is the intercept of a linear fit of the median time on the step count. It is about 5\% of the
default time on \qtwo{}, 0.6\% and 0.5\% on \model{} and \flux{}, and about 1\% on \fthree{} without
the expansion of the instruction.

\begin{table*}[tp]
\centering
\caption{Step reduction on \fthree{} at eight step counts (220 confirmation images, 110
photos). Speedups are relative to its 50-step default (\FthreeSeconds\,s per edit without the
expansion of the instruction, median); \emph{End to end} includes the expansion. PSNR (dB) is
measured against the output of the default, and $\dO$ has its 90\% photo-level interval. The 6 and
5 steps are given in Table~\ref{tab:newmodels}. Warnings are not shown.}
\label{tab:flux3steps}
\footnotesize
\setlength{\tabcolsep}{4pt}
\begin{tabular}{@{}rrrrrll@{}}
\toprule
 & & \multicolumn{2}{c}{Speedup} & & & \\
\cmidrule(lr){3-4}
Steps & $f$ & Sampling & End to end & PSNR & $\dO$ [90\% CI] & Outcome \\
\midrule
40 & 0.80 & \x{1.24} & \x{1.17} & 35.12 & $-0.029$ [$-0.084$, $+0.027$] & equivalent \\
32 & 0.64 & \x{1.55} & \x{1.36} & 32.26 & $+0.004$ [$-0.035$, $+0.045$] & equivalent \\
25 & 0.50 & \x{1.99} & \x{1.60} & 31.13 & $+0.013$ [$-0.041$, $+0.073$] & equivalent \\
20 & 0.40 & \x{2.48} & \x{1.81} & 29.45 & $-0.055$ [$-0.126$, $+0.011$] & equivalent \\
16 & 0.32 & \x{3.05} & \x{2.02} & 27.36 & $-0.077$ [$-0.176$, $+0.014$] & equivalent \\
12 & 0.24 & \x{4.01} & \x{2.30} & 25.25 & $-0.090$ [$-0.166$, $-0.014$] & equivalent \\
10 & 0.20 & \x{4.83} & \x{2.48} & 24.26 & $-0.072$ [$-0.164$, $+0.014$] & equivalent \\
8 & 0.16 & \x{5.91} & \x{2.67} & 23.12 & $-0.103$ [$-0.191$, $-0.018$] & equivalent \\
 
\bottomrule
\end{tabular}
\end{table*}

\paragraph{The instruction of \fthree{}.} At every step count, \fthree{} receives the expanded
instruction of 157 to 286 tokens (median 233 on the 220 images), whereas the two main models receive
the instruction as written.

\subsection{Fidelity and pairwise preference on \qtwo{}}
\label{app:newertables}

Table~\ref{tab:q21fidelity} gives, for every setting of \qtwo{} on the confirmation set, the PSNR
to the output of the 40-step default, the PSNR of its control and the share of judgments in which
the pairwise judge decides the same way in both presentation orders. It contains the numbers
behind Section~\ref{sec:newerfidelity} and the third panel of Figure~\ref{fig:psnr}.

\begin{table*}[tp]
\centering
\caption{Fidelity and pairwise preference of every setting of \qtwo{} (220 confirmation images).
PSNR (dB, mean over the images) is measured against the output of the 40-step default.
\emph{Control} is the step count nearest in speed (Table~\ref{tab:q21same}), and $\Delta$PSNR is
the PSNR of the setting minus that of its control, computed before rounding; positive values are
closer to the original output. \emph{Pairwise} is the share of the 440 judgments (220 edits, two
judge seeds) that the pairwise judge decides the same way in both presentation orders, for the
default and for the setting.}
\label{tab:q21fidelity}
\footnotesize
\setlength{\tabcolsep}{6pt}
\begin{tabular}{@{}lrrrrrc@{}}
\toprule
 & & & \multicolumn{3}{c}{Control (step reduction)} & Pairwise: default \\
\cmidrule(lr){4-6}
Configuration & Speedup & PSNR & Steps & PSNR & $\Delta$PSNR & / setting preferred \\
\midrule
\multicolumn{7}{@{}l}{\emph{Step reduction}} \\
\quad 32 steps & \x{1.22} & 40.2 & -- & -- & -- & 0.05 / 0.08 \\
\quad 26 steps & \x{1.50} & 37.2 & -- & -- & -- & 0.08 / 0.07 \\
\quad 20 steps & \x{1.92} & 33.3 & -- & -- & -- & 0.13 / 0.07 \\
\quad 16 steps & \x{2.34} & 31.0 & -- & -- & -- & 0.15 / 0.08 \\
\quad 13 steps & \x{2.78} & 29.2 & -- & -- & -- & 0.16 / 0.08 \\
\quad 10 steps & \x{3.44} & 27.0 & -- & -- & -- & 0.21 / 0.09 \\
\quad 8 steps & \x{4.15} & 25.4 & -- & -- & -- & 0.28 / 0.10 \\
\quad 6 steps & \x{5.19} & 23.6 & -- & -- & -- & 0.38 / 0.08 \\
\addlinespace[2pt]
\multicolumn{7}{@{}l}{\emph{Adapted methods, by speed}} \\
\quad UniPC, 10 evaluations & \x{3.45} & 28.5 & 10 & 27.0 & $+1.5$ & 0.13 / 0.10 \\
\quad TaylorSeer, interval 6 & \x{3.63} & 32.8 & 10 & 27.0 & $+5.8$ & 0.17 / 0.04 \\
\quad FirstBlockCache, threshold 0.20 & \x{3.65} & 30.7 & 10 & 27.0 & $+3.7$ & 0.12 / 0.09 \\
\quad Heun, 9 evaluations & \x{3.77} & 23.6 & 10 & 27.0 & $-3.5$ & 0.53 / 0.05 \\
\quad ReAL, threshold 0.25 & \x{3.80} & 31.9 & 8 & 25.4 & $+6.5$ & 0.17 / 0.05 \\
\quad TaylorSeer, interval 8 & \x{3.99} & 31.3 & 8 & 25.4 & $+5.9$ & 0.17 / 0.05 \\
\quad FreezePlan, threshold 0.12 & \x{4.01} & 33.6 & 8 & 25.4 & $+8.2$ & 0.12 / 0.08 \\
\quad UniPC, 8 evaluations & \x{4.10} & 26.7 & 8 & 25.4 & $+1.3$ & 0.16 / 0.12 \\
\quad ReAL, threshold 0.35 & \x{4.12} & 30.9 & 8 & 25.4 & $+5.4$ & 0.20 / 0.05 \\
\quad DPM-Solver++(2M), 8 evaluations & \x{4.17} & 25.7 & 8 & 25.4 & $+0.3$ & 0.19 / 0.12 \\
\quad FirstBlockCache, threshold 0.30 & \x{4.81} & 27.9 & 6 & 23.6 & $+4.3$ & 0.20 / 0.10 \\
\quad TaylorSeer, interval 12 & \x{4.84} & 27.1 & 6 & 23.6 & $+3.5$ & 0.30 / 0.06 \\
\quad ReAL, threshold 0.50 & \x{4.94} & 29.9 & 6 & 23.6 & $+6.3$ & 0.27 / 0.06 \\
\quad FreezePlan, threshold 0.30 & \x{5.03} & 27.6 & 6 & 23.6 & $+4.0$ & 0.24 / 0.07 \\
\quad UniPC, 6 evaluations & \x{5.15} & 24.6 & 6 & 23.6 & $+0.9$ & 0.21 / 0.10 \\
\addlinespace[2pt]
\quad Turbo weights (distilled), 8 steps & \x{4.17} & 27.9 & -- & -- & -- & -- \\
 
\bottomrule
\end{tabular}
\end{table*}

\subsection{Checks of the adapted methods and of the fastest configurations}
\label{app:newerchecks}

\paragraph{Identity settings.} Each method adapted to a newer model has a setting in which its
acceleration is disabled while its code path stays active (Section~\ref{sec:passthrough}). On the
44 development images, the \QnewIdentityN{} identity settings of \qtwo{} (ReAL, FirstBlockCache,
TaylorSeer and two of FreezePlan) and two of \fthree{} (FirstBlockCache with a threshold of zero
and the guidance schedule over all steps) reproduce the output of the default byte for byte. On
both models, the update rule of the original sampler, run on the code path of the second-order
samplers with 10 steps, reproduces step reduction to 10 steps. Judged independently, the
\QnewIdentityN{} byte-identical runs of \qtwo{} receive a $\dO$ of $\QnewIdentityWorst$ to
$\QnewIdentityBest$, which shows the noise of the judges for a whole configuration on 44 images.

\paragraph{Pixel identity of the fastest configurations.} On all 220 confirmation images of
\fthree{}, the outputs of 8 steps with compilation and the block cache are identical, pixel by
pixel, to those with compilation alone, and the outputs with compilation, the cache and two GPUs
are identical to those with compilation and two GPUs. The cache therefore changes no image, and
each of these pairs shares one set of judge scores (Table~\ref{tab:stacklimit}). The two-GPU
outputs, in contrast, are identical to the one-GPU outputs for none of the 220 images, although
they had been identical on all eight images of a preliminary run. We did not establish the cause.
The median PSNR between the two is 38.8\,dB and the lowest is 19.2\,dB, which is of the order of the
difference between runs with and without compilation.

\paragraph{Compilation and timing.} Compilation uses dynamic shapes: the graphs are compiled on a
warm-up image, and every run records for each image how many graphs were compiled during it. In
all seven runs with compilation, this number is zero for each of the 220 timed images, so no
reported time includes compilation. The evaluation script of these runs reproduces the speedup and
$\dO$ of the four reference runs without compilation (8 steps on \fthree{}; 10 steps, the Turbo
weights and UniPC with 8 evaluations on \qtwo{}) as they are reported in
Section~\ref{sec:newer}.

\paragraph{The edits behind two changed outcomes.} Several outcomes of Table~\ref{tab:stacklimit}
change although the interval of the paired difference (last column) includes zero. We examined two of them. For 10 steps
with compilation on \qtwo{}, most of the difference comes from one photo, whose two instructions
ask for a hidden text to be replaced by another. The overall score of the two samples falls from
6.9 and 4.7 without compilation to 0 with it. Yet the two outputs of each sample are almost the same (PSNR 46 to
47\,dB). On inspection, neither contains the requested text, which the 40-step default
does write. Without this photo, a post hoc exclusion that changes no reported outcome, the
difference between the runs with and without compilation is $+0.002$ [$-0.027$, $+0.032$].

For
the two-GPU run on \fthree{}, the largest single difference comes from an edit that adds a face
mask: the PSNR between the one-GPU and the two-GPU output is 40.3\,dB, and both show the mask over mouth and
nose, but the judge gives zero prompt following in one of four seeds for the first, writing that the
mask was ``added to the chef's ear and neck area instead'', and in three of four for the second,
writing that no mask was added.
Without the photo of this edit, the two-GPU run differs from the one-GPU run by $-0.020$
[$-0.051$, $+0.009$] and from the default by $-0.110$ [$-0.204$, $-0.018$], still 0.004 beyond the
margin.

\onecolumn
\makeatletter\global\@colht\textheight \global\@colroom\textheight \global\vsize\textheight\makeatother
\section{All Development-Set Configurations}
\label{app:all}

The preceding sections compared selected operating points across models. For \model{}, the following ledger and reproduction details make the underlying configurations and adaptations explicit before we synthesize the findings. Table~\ref{tab:all} lists every configuration with its judge scores on the development set. The
method and variant names are the identifiers used in the released toolkit.

{\scriptsize
\setlength{\tabcolsep}{1.8pt}
\begin{longtable}{@{}llrrrrrlrll@{}}
\caption{The \NQwenDev{} configurations of \model{} on the development set (44 images), and two runs of the
original model (\texttt{d0} and \texttt{all\_diag}). \texttt{v0} is the runtime reference, and \texttt{steps28} is RegionE at 40 steps with the 6-step warm-up of its 28-step code. Time is the median in
seconds; PVC and the warnings are as in Table~\ref{tab:confirm}.}\label{tab:all}\\
\toprule
Method & Variant & Speedup & Time & PSNR & LPIPS & $\dO$ & 90\% CI & PVC & Outcome & Warn. \\
\midrule
\endfirsthead
\multicolumn{11}{l}{Table~\thetable\ (continued)}\\
\toprule
Method & Variant & Speedup & Time & PSNR & LPIPS & $\dO$ & 90\% CI & PVC & Outcome & Warn. \\
\midrule
\endhead
\bottomrule
\endfoot
\texttt{d0} & \texttt{default} & 1.00 & 80.2 & -- & -- & 0.00 & [0.00, 0.00] & $-$0.01 & equiv. & -- \\
\texttt{v0} & \texttt{default} & 1.03 & 77.7 & 37.3 & 0.022 & $-$0.04 & [$-$0.12, +0.03] & 0.00 & equiv. & pq \\
\texttt{cache\_dit} & \texttt{conservative} & 2.27 & 35.4 & 32.9 & 0.039 & +0.02 & [$-$0.07, +0.11] & +0.11 & equiv. & -- \\
\texttt{cachescope} & \texttt{dy\_f20} & 3.72 & 21.6 & 29.3 & 0.072 & $-$0.17 & [$-$0.39, $-$0.04] & +0.08 & worse & pq \\
\texttt{cachescope} & \texttt{ratio\_f20} & 3.72 & 21.6 & 30.9 & 0.057 & $-$0.14 & [$-$0.28, $-$0.02] & $-$0.09 & worse & pq \\
\texttt{cachescope} & \texttt{replay\_branch26} & 2.95 & 27.2 & 33.2 & 0.038 & +0.04 & [$-$0.06, +0.14] & +0.08 & equiv. & -- \\
\texttt{cachescope} & \texttt{replay\_branch26\_g1} & 2.95 & 27.2 & 32.6 & 0.055 & $-$0.07 & [$-$0.18, +0.03] & 0.00 & equiv. & -- \\
\texttt{cachescope} & \texttt{ratio\_f26\_g1} & 2.94 & 27.2 & 33.2 & 0.050 & $-$0.04 & [$-$0.13, +0.07] & $-$0.02 & equiv. & pf \\
\texttt{cachescope} & \texttt{dm\_f26} & 2.94 & 27.2 & 33.0 & 0.047 & $-$0.08 & [$-$0.21, +0.02] & $-$0.02 & uncertain & pq \\
\texttt{cachescope} & \texttt{dy\_f26} & 2.94 & 27.3 & 33.2 & 0.040 & +0.03 & [$-$0.04, +0.11] & +0.06 & equiv. & -- \\
\texttt{cachescope} & \texttt{ratio\_f26} & 2.92 & 27.5 & 33.9 & 0.035 & +0.02 & [$-$0.06, +0.13] & +0.01 & equiv. & -- \\
\texttt{cachescope} & \texttt{ratio\_f30} & 2.57 & 31.2 & 35.4 & 0.026 & $-$0.01 & [$-$0.09, +0.07] & +0.12 & equiv. & -- \\
\texttt{cfg\_adaptive} & \texttt{g099} & 1.81 & 44.3 & 30.1 & 0.048 & $-$0.06 & [$-$0.17, +0.04] & +0.15 & equiv. & pf \\
\texttt{cfg\_interval} & \texttt{i2\_30} & 1.18 & 67.8 & 30.2 & 0.082 & $-$0.10 & [$-$0.20, 0.00] & +0.07 & worse & pq \\
\texttt{cfg\_truncation} & \texttt{first10} & 1.60 & 50.0 & 33.1 & 0.034 & $-$0.06 & [$-$0.15, +0.04] & +0.15 & equiv. & pq \\
\texttt{cfg\_truncation} & \texttt{first20} & 1.33 & 60.4 & 37.9 & 0.014 & +0.02 & [$-$0.09, +0.17] & +0.05 & equiv. & pq \\
\texttt{cfg\_truncation} & \texttt{first30} & 1.13 & 71.0 & 43.5 & 0.005 & +0.02 & [$-$0.03, +0.09] & +0.03 & equiv. & -- \\
\texttt{cfg\_truncation} & \texttt{all\_diag} & 1.00 & 80.3 & $\infty$ & 0.000 & +0.01 & [$-$0.02, +0.05] & $-$0.01 & equiv. & -- \\
\texttt{fp8} & \texttt{dynamic} & 0.89 & 89.8 & 34.9 & 0.030 & 0.00 & [$-$0.06, +0.06] & +0.07 & equiv. & -- \\
\texttt{int8} & \texttt{default} & 1.29 & 62.4 & 34.6 & 0.027 & +0.04 & [$-$0.03, +0.12] & +0.09 & equiv. & -- \\
\texttt{lightning} & \texttt{4step} & 18.47 & 4.3 & 22.8 & 0.149 & +0.01 & [$-$0.11, +0.15] & $-$0.02 & equiv. & -- \\
\texttt{lightning} & \texttt{8step} & 9.67 & 8.3 & 24.0 & 0.143 & $-$0.09 & [$-$0.21, +0.02] & $-$0.03 & uncertain & pf \\
\texttt{magcache} & \texttt{v8\_traced} & 3.42 & 23.4 & 25.5 & 0.129 & $-$0.20 & [$-$0.43, +0.02] & +0.15 & uncertain & pf, pq \\
\texttt{magcache} & \texttt{shared\_d006} & 2.31 & 34.7 & 30.5 & 0.060 & $-$0.11 & [$-$0.21, $-$0.01] & +0.23 & worse & pf, pq \\
\texttt{magcache\_branch} & \texttt{d024} & 2.76 & 29.1 & 33.2 & 0.045 & $-$0.02 & [$-$0.08, +0.03] & +0.06 & equiv. & pf \\
\texttt{magcache\_branch} & \texttt{d012} & 2.09 & 38.5 & 35.2 & 0.032 & 0.00 & [$-$0.06, +0.07] & $-$0.05 & equiv. & pq \\
\texttt{magcache\_branch} & \texttt{d006} & 1.67 & 48.1 & 36.1 & 0.025 & +0.03 & [$-$0.04, +0.12] & +0.01 & equiv. & -- \\
\texttt{mrflow} & \texttt{m10} & 10.58 & 7.6 & 19.7 & 0.277 & $-$0.93 & [$-$1.36, $-$0.52] & $-$0.65 & worse & pf, pq, pvc \\
\texttt{mrflow} & \texttt{p12} & 9.42 & 8.5 & 19.6 & 0.278 & $-$0.93 & [$-$1.37, $-$0.52] & $-$0.67 & worse & pf, pq, pvc \\
\texttt{mrflow} & \texttt{p12\_s020} & 9.35 & 8.6 & 19.7 & 0.280 & $-$0.86 & [$-$1.25, $-$0.50] & $-$0.61 & worse & pf, pq, pvc \\
\texttt{mrflow} & \texttt{p20} & 6.52 & 12.3 & 19.5 & 0.279 & $-$0.93 & [$-$1.37, $-$0.52] & $-$0.66 & worse & pf, pq, pvc \\
\texttt{mrflow} & \texttt{p12\_reffull} & 4.67 & 17.2 & 10.4 & 0.645 & $-$1.32 & [$-$1.81, $-$0.81] & $-$0.84 & worse & pf, pq, pvc \\
\texttt{noedit\_flow} & \texttt{first10} & 1.16 & 69.4 & 9.4 & 0.787 & $-$5.07 & [$-$5.94, $-$4.18] & $-$0.91 & worse & pf, pq, pvc \\
\texttt{noedit\_flow} & \texttt{first5} & 1.07 & 74.9 & 13.8 & 0.576 & $-$1.95 & [$-$2.77, $-$1.18] & $-$0.74 & worse & pf, pq, pvc \\
\texttt{racfgcache} & \texttt{branch\_t030} & 3.06 & 26.2 & 32.7 & 0.055 & $-$0.13 & [$-$0.23, $-$0.03] & $-$0.07 & worse & pq \\
\texttt{racfgcache} & \texttt{t030} & 3.05 & 26.3 & 31.4 & 0.070 & $-$0.12 & [$-$0.28, +0.03] & $-$0.08 & uncertain & pq \\
\texttt{racfgcache} & \texttt{tail2\_t027} & 2.66 & 30.2 & 33.6 & 0.052 & $-$0.12 & [$-$0.25, 0.00] & $-$0.12 & uncertain & pq, pvc \\
\texttt{racfgcache} & \texttt{noprop\_m018} & 2.65 & 30.2 & 33.5 & 0.048 & $-$0.06 & [$-$0.12, +0.01] & 0.00 & equiv. & -- \\
\texttt{racfgcache} & \texttt{nocross\_m018} & 2.63 & 30.5 & 33.4 & 0.046 & $-$0.12 & [$-$0.21, $-$0.03] & $-$0.02 & worse & pf, pq \\
\texttt{racfgcache} & \texttt{t018} & 2.63 & 30.5 & 33.4 & 0.050 & $-$0.16 & [$-$0.27, $-$0.06] & $-$0.14 & worse & pf, pq, pvc \\
\texttt{racfgcache} & \texttt{branch\_t018} & 2.63 & 30.5 & 34.4 & 0.040 & $-$0.01 & [$-$0.07, +0.08] & $-$0.08 & equiv. & pq \\
\texttt{racfgcache} & \texttt{tail2\_m018} & 2.49 & 32.2 & 34.0 & 0.047 & $-$0.07 & [$-$0.16, +0.03] & $-$0.06 & equiv. & pq \\
\texttt{real} & \texttt{k12\_l025\_s050} & 3.90 & 20.6 & 31.3 & 0.059 & 0.00 & [$-$0.07, +0.08] & $-$0.03 & equiv. & pq \\
\texttt{real} & \texttt{k12\_l0125\_s025} & 2.48 & 32.3 & 34.4 & 0.033 & +0.01 & [$-$0.05, +0.07] & +0.02 & equiv. & -- \\
\texttt{real} & \texttt{k12\_l005\_s010} & 1.53 & 52.3 & 41.2 & 0.007 & $-$0.01 & [$-$0.05, +0.04] & 0.00 & equiv. & pf \\
\texttt{refadapt} & \texttt{fixed3} & 13.14 & 6.1 & 23.3 & 0.153 & $-$0.02 & [$-$0.16, +0.10] & $-$0.20 & equiv. & -- \\
\texttt{refadapt} & \texttt{ra\_d4\_t019} & 12.70 & 6.3 & 23.2 & 0.158 & +0.15 & [$-$0.02, +0.36] & $-$0.16 & uncertain & -- \\
\texttt{refadapt} & \texttt{ra\_d2\_t020} & 11.73 & 6.8 & 23.8 & 0.144 & +0.01 & [$-$0.13, +0.14] & $-$0.12 & equiv. & -- \\
\texttt{refadapt} & \texttt{d0\_fixed3} & 1.41 & 56.9 & 33.3 & 0.042 & $-$0.05 & [$-$0.10, 0.00] & $-$0.08 & equiv. & pf \\
\texttt{refadapt} & \texttt{d0\_ra\_d5\_t0075} & 1.33 & 60.2 & 32.4 & 0.046 & $-$0.06 & [$-$0.14, +0.01] & +0.01 & equiv. & -- \\
\texttt{regione} & \texttt{steps28} & 3.48 & 23.0 & 30.9 & 0.047 & $-$0.06 & [$-$0.14, +0.02] & +0.11 & equiv. & -- \\
\texttt{regione} & \texttt{eta070} & 2.86 & 28.1 & 32.2 & 0.038 & $-$0.01 & [$-$0.08, +0.06] & +0.14 & equiv. & -- \\
\texttt{regione} & \texttt{d006} & 2.83 & 28.4 & 32.5 & 0.036 & +0.06 & [0.00, +0.13] & +0.09 & equiv. & -- \\
\texttt{regione} & \texttt{paper} & 2.82 & 28.4 & 32.5 & 0.034 & +0.05 & [$-$0.03, +0.15] & +0.11 & equiv. & -- \\
\texttt{regione} & \texttt{eta090} & 2.63 & 30.5 & 33.0 & 0.030 & +0.03 & [$-$0.06, +0.12] & +0.15 & equiv. & -- \\
\texttt{regione} & \texttt{noavd} & 2.35 & 34.2 & 32.7 & 0.031 & +0.05 & [$-$0.04, +0.15] & +0.15 & equiv. & pq \\
\texttt{specedit} & \texttt{default} & 1.22 & 65.9 & 18.0 & 0.277 & $-$0.37 & [$-$0.81, 0.00] & $-$0.78 & uncertain & pf, pvc \\
\texttt{speckcast} & \texttt{n10} & 3.98 & 20.2 & 28.3 & 0.093 & $-$0.01 & [$-$0.11, +0.10] & $-$0.10 & equiv. & pq \\
\texttt{speckcast} & \texttt{n14} & 3.05 & 26.3 & 32.4 & 0.054 & 0.00 & [$-$0.10, +0.08] & +0.06 & equiv. & -- \\
\texttt{speckcast} & \texttt{ls\_n14} & 2.94 & 27.3 & 33.7 & 0.042 & 0.00 & [$-$0.05, +0.06] & +0.06 & equiv. & -- \\
\texttt{speckcast} & \texttt{n18} & 2.24 & 35.9 & 33.8 & 0.034 & +0.03 & [$-$0.06, +0.14] & $-$0.03 & equiv. & pq \\
\texttt{spotedit} & \texttt{kmeans} & 2.80 & 28.7 & 28.6 & 0.068 & 0.00 & [$-$0.11, +0.14] & +0.22 & equiv. & pq \\
\texttt{taylorseer} & \texttt{default} & 2.24 & 35.8 & 34.2 & 0.035 & +0.04 & [$-$0.02, +0.10] & +0.10 & equiv. & -- \\
\texttt{teacache} & \texttt{t010} & 1.80 & 44.6 & 32.8 & 0.049 & $-$0.05 & [$-$0.12, +0.01] & +0.05 & equiv. & pq \\
\texttt{uniform\_steps} & \texttt{s6} & 6.42 & 12.5 & 20.5 & 0.181 & $-$0.46 & [$-$0.82, $-$0.15] & $-$0.36 & worse & pf, pq, pvc \\
\texttt{uniform\_steps} & \texttt{s10} & 3.92 & 20.4 & 24.9 & 0.131 & $-$0.26 & [$-$0.51, $-$0.08] & $-$0.12 & worse & pq \\
\texttt{uniform\_steps} & \texttt{s16} & 2.47 & 32.5 & 30.0 & 0.075 & $-$0.04 & [$-$0.14, +0.06] & +0.02 & equiv. & pf \\
\texttt{uniform\_steps} & \texttt{s27} & 1.47 & 54.4 & 34.9 & 0.042 & +0.05 & [$-$0.04, +0.15] & +0.02 & equiv. & -- \\
\texttt{attention} & \texttt{cudnn} & 1.01 & 79.1 & 37.6 & 0.022 & $-$0.02 & [$-$0.07, +0.03] & $-$0.05 & equiv. & pq \\
\texttt{cfg\_parallel} & \texttt{default} & 2.05 & 39.1 & 37.3 & 0.022 & $-$0.03 & [$-$0.10, +0.03] & +0.01 & equiv. & pq \\
\texttt{cfg\_parallel\_ulysses} & \texttt{c2u2} & 3.30 & 24.3 & 36.9 & 0.023 & +0.01 & [$-$0.02, +0.06] & 0.00 & equiv. & -- \\
\texttt{compile} & \texttt{regional\_dynamic} & 1.21 & 66.0 & 37.0 & 0.023 & +0.02 & [$-$0.02, +0.07] & +0.05 & equiv. & -- \\
\texttt{ulysses} & \texttt{u4} & 2.97 & 27.0 & 36.6 & 0.024 & +0.01 & [$-$0.07, +0.09] & $-$0.02 & equiv. & -- \\
\texttt{ulysses} & \texttt{u2} & 1.67 & 47.9 & 36.9 & 0.023 & +0.02 & [$-$0.02, +0.07] & $-$0.01 & equiv. & -- \\
\texttt{uniform\_steps} & \texttt{s15} & 2.62 & 30.6 & 29.6 & 0.081 & $-$0.04 & [$-$0.12, +0.03] & +0.01 & equiv. & -- \\
\texttt{cfg\_truncation} & \texttt{first5} & 1.77 & 45.4 & 30.1 & 0.064 & $-$0.01 & [$-$0.12, +0.12] & +0.14 & equiv. & -- \\
\texttt{cfg\_truncation} & \texttt{first10\_last1} & 1.55 & 51.8 & 33.1 & 0.034 & $-$0.01 & [$-$0.10, +0.08] & +0.14 & equiv. & pq \\
\texttt{cfg\_truncation} & \texttt{last20} & 1.33 & 60.4 & 24.9 & 0.138 & $-$0.08 & [$-$0.23, +0.06] & +0.26 & uncertain & -- \\
\texttt{combo\_steps\_cfg} & \texttt{s24\_first12} & 2.22 & 36.1 & 32.1 & 0.054 & $-$0.08 & [$-$0.17, 0.00] & +0.03 & equiv. & pf \\
\texttt{combo\_steps\_cfg} & \texttt{s20\_first10} & 2.66 & 30.2 & 30.8 & 0.063 & $-$0.03 & [$-$0.11, +0.04] & +0.05 & equiv. & -- \\
\texttt{combo\_steps\_cfg} & \texttt{s16\_first8} & 3.29 & 24.4 & 29.6 & 0.079 & $-$0.04 & [$-$0.14, +0.06] & +0.02 & equiv. & pf \\
\texttt{freezeplan} & \texttt{cached\_d012} & 4.91 & 16.3 & -- & -- & $-$0.07 & [$-$0.21, +0.04] & +0.17 & uncertain & pf \\
\texttt{freezeplan} & \texttt{cached\_d030} & 5.92 & 13.6 & -- & -- & $-$0.63 & [$-$0.92, $-$0.35] & $-$0.27 & worse & pf, pq, pvc \\
\texttt{freezeplan} & \texttt{cached\_d050} & 6.50 & 12.3 & -- & -- & $-$2.60 & [$-$3.20, $-$1.99] & $-$0.67 & worse & pf, pq, pvc \\
\texttt{steps} & \texttt{s20} & 2.09 & 38.4 & 31.0 & 0.061 & 0.00 & [$-$0.08, +0.11] & +0.03 & equiv. & -- \\
\texttt{combo\_compile\_steps} & \texttt{s20} & 2.41 & 33.3 & 31.1 & 0.061 & $-$0.04 & [$-$0.11, +0.02] & $-$0.01 & equiv. & pq \\
\texttt{uniform\_steps} & \texttt{s24} & 1.67 & 48.1 & 33.5 & 0.049 & +0.03 & [$-$0.02, +0.08] & +0.05 & equiv. & -- \\
\texttt{uniform\_steps} & \texttt{s20} & 1.99 & 40.2 & 31.7 & 0.058 & +0.04 & [$-$0.05, +0.16] & +0.08 & equiv. & pf \\
\texttt{uniform\_steps} & \texttt{s14} & 2.84 & 28.2 & 29.4 & 0.089 & $-$0.14 & [$-$0.37, +0.03] & +0.03 & uncertain & pq \\
\texttt{uniform\_steps} & \texttt{s12} & 3.32 & 24.2 & 27.4 & 0.103 & $-$0.12 & [$-$0.27, $-$0.01] & $-$0.05 & worse & pf, pq \\
\texttt{uniform\_steps} & \texttt{s8} & 4.93 & 16.3 & 22.4 & 0.154 & $-$0.38 & [$-$0.73, $-$0.11] & $-$0.28 & worse & pf, pq, pvc \\

\end{longtable}
}
\twocolumn

\section{Reproduction Details}
\label{app:repro}
For each method that we implemented or adapted on \model{}, this section gives the code we started
from, what had to change, the data used for calibration, and how our result relates to the claim of
its paper. The results are those of Tables~\ref{tab:dev}, \ref{tab:test} and~\ref{tab:confirm};
where no set is named, an outcome is that of the 220-image confirmation set. The
identity checks are listed in Table~\ref{tab:passthrough}, and the calibration images in
Section~\ref{app:tuning}. The options of the runtime and the guidance schedules are described in
Section~\ref{app:methods}. The toolkit contains a longer report for each method below (directory
\texttt{docs}, one file per method).

\paragraph{ReAL.} No code is public. We implemented the sampler from its paper as a wrapper around
the scheduler step and the forward pass of the transformer, so that encoding, guidance and decoding
remain those of Diffusers. The thresholds that the paper gives for an editing model accept few
segments on \model{} and give \x{1.53} on the development set. We therefore chose the segment
threshold again on eight samples, which gives \x{2.52} and \x{3.91}; both settings are equivalent.

\paragraph{MagCache.} We use the implementation of the runtime. Our correction is loaded as an
extension of its worker and does not modify the installed runtime: it keeps one cache state and one
ratio curve per guidance branch, and the curves were calibrated again on four samples. On the
development set, the cache is worse at \x{2.31} with one shared state and equivalent from \x{1.67}
to \x{2.76} with one state per branch (Table~\ref{tab:magcache}).

\paragraph{SpecKCast.} No code is public. We implemented the forecast of the guided velocity from the
paper and its appendices inside the Diffusers pipeline. The setting of the paper gives \x{2.24},
\x{3.05} and \x{3.98} with 18, 14 and 10 computed steps. The paper presents its warped time
coordinate as a component that improves the forecast; on \model{}, the unwarped coordinate is
1.3\,dB closer to the original output at the same number of computed steps, and this variant is the
row of Table~\ref{tab:dev} (\x{2.94}, 33.7\,dB).

\paragraph{CacheScope.} No official code is public. We implemented the method from its paper on top
of the official code of DiCache~\cite{dicache}, with one probe state and one cache per guidance
branch, and calibrated its threshold for a given number of forward passes. The paper reports, for
text-to-image and text-to-video models, that normalizing the probe signal by the movement of the
input lowers LPIPS at the same budget (from 0.135 to 0.082 at about \x{2.95} on FLUX.1-dev). On our test
set this claim holds for an editing model: at 26 forward passes, the normalized signal is 1.72\,dB
[0.89, 2.53] closer to the original output than the raw signal.

\paragraph{RA-CFGCache.} We adapted the official code as a controller of the forward pass and
calibrated its proxies, branch angle and propagation gains on 16 images outside the confirmation
set. The paper claims that a joint refresh decision for both branches is better than a decision for
each branch. On our test set the opposite holds: at the same number of forward passes, RA-CFGCache
is 1.40\,dB [0.63, 2.16] further from the original output than its per-branch variant.

\paragraph{RegionE.} The official code supports earlier versions of the model with 28 steps. We
adapted it line by line to \model{} with 40 steps, moved the stage boundaries to the same noise
levels, and fitted the decay factors of its velocity cache again on 11 images outside the
confirmation set. The warm-up then has 8 steps. A second, faster setting keeps the step numbers of the official code. Its warm-up has 6 steps, and 9 instead of 12 of the 40 steps are computed in full. Its paper reports \x{2.06} on Qwen-Image-Edit with 28 steps. Our adaptation gives
\x{2.80} and is equivalent. The model version and the step count differ
from those of the paper. As in the paper, the tokens of the reference image are not computed
during the region stage.

\paragraph{SpotEdit and SpecEdit.} Both are plugins of the runtime in separate packages and need no
calibration. SpotEdit follows the behavior of the authors' reference code; it gives \x{2.74} and is
equivalent, at 28.3\,dB. SpecEdit gives \x{1.22} at 18.0\,dB and is
uncertain with two warnings on the development set, and we did not evaluate it further.

\paragraph{FreezePlan.} We implemented the method from its paper, which targets a model that has no
negative branch and encodes and caches the instruction and the reference image once. \model{} has no such cache, so
freezing a region saves about one third of the cost of a step; the faster variant also freezes the
keys and values of the reference image and of the text. The paper reports \x{5.05} at 29.8\,dB,
against 23.5\,dB for TaylorSeer at the same speed. On our test set, the primary setting gives
\x{5.89} at 25.5\,dB and is worse in judged quality, and the second setting gives \x{4.88} at
28.7\,dB and is uncertain; both are much closer to the original output than TaylorSeer at the same
speed (by 7.51 and 8.78\,dB).

\paragraph{RefAdapt-DiT.} We implemented the reuse of reference keys and values from the paper, on
top of the 8-step Lightning model and on the 40-step model. The paper reports
\x{2.58} for inputs with three to eight reference images. Our benchmark has one reference image per
sample, and the gain over the 8-step model is \x{1.21} to \x{1.36}.

\paragraph{MrFlow.} The official code is written for text-to-image models. We adapted it to editing:
the edit runs at half resolution with the reference image encoded at the same size, the result is
upscaled in pixel space, and one step at full resolution refines it. The speedup is \x{9.42}, but
the method is worse than the original model on the development set and on the test set, and worse
than the 8-step distilled model at the same speed.

\section{Analysis Plans of the Test Set}
\label{app:contracts}
Each of the five methods on the test set (Table~\ref{tab:test}) has one analysis plan, which was
written before the first test image of its method was generated. It lists the 44 test samples, every
configuration to be run, the configurations with which the
method is compared at the same speed or budget, the judges and their seeds, the interval level
and the criteria for the planned tests. It also states that configurations, code and
criteria are not changed after the first test output, and that any analysis that it does not list is
reported as post hoc.

The test samples were chosen once, in the plan of FreezePlan. Within each of the 11 edit types, the
photos of the confirmation set outside the development set were ordered by the SHA-1 hash of their
key, and the first two were taken with both instruction languages. The other four plans reuse these
44 samples and the outputs of the original model that were generated under the first plan. FreezePlan uses 95\% intervals with a normal approximation for $\dO$ and a bootstrap for fidelity.
The other four methods use 90\% bootstrap intervals over samples. The configurations used only for comparison (TaylorSeer within Diffusers, SpecKCast, the
per-branch variant of RA-CFGCache, the raw change signal of CacheScope, step reduction to 6 steps
and the 8-step distilled model) were run on the test set for these comparisons and are not rows of
Table~\ref{tab:test}. Two test samples were used to calibrate SpecKCast and a third to check its thresholds; the plan of RegionE
names two of the three. Any advantage from this would go to SpecKCast and not to RegionE.

\section{Further Qualitative Comparisons}
\label{app:qual}
Figures~\ref{fig:qualqwenmore} and~\ref{fig:qualfluxmore} show the seven edit types that are not shown
in Figures~\ref{fig:qualqwen} and~\ref{fig:qualflux}.

\paragraph{Selection of the examples.}
The examples in the qualitative figures were selected by fixed rules on the score tables, without
inspecting the images. The examples of Figures~\ref{fig:teaser}(b) and~\ref{fig:giraffe} were selected
during inspection, and those of Figure~\ref{fig:judgeerrors} were chosen among known judge errors. For Figures~\ref{fig:qualqwen},
\ref{fig:qualflux}, \ref{fig:qualqwenmore} and~\ref{fig:qualfluxmore}, we took for each edit type
the English-instruction sample whose $\dO$, averaged over the accelerated columns, is closest to the
median of the type (about ten candidates per type). On \model{}, four samples were set aside
before this selection: the first English-instruction samples of four edit types (background change,
object replacement, text edit and human retouching). Before selection, two samples were removed from the candidates because their inputs are not suitable for display (one object-addition and one object-replacement sample). In Figure~\ref{fig:qualqwenmore}, the closest samples for motion change and human
retouching show a bare upper body or, for human retouching, a child; we show the next sample without them. For Figure~\ref{fig:failures}, case
(a) is the first English-instruction image of the development set. Cases (b) to (d) are taken from
the English-instruction samples of the named edit type on which the failing configuration has
$\dO\le-1$, and we show the one with the median $\dO$ (for (b), the worse of the two middle ones of 6; for (c) and (d) there is only one such sample).

\begin{figure*}[p]
\centering
\includegraphics[width=\linewidth,height=0.86\textheight,keepaspectratio]{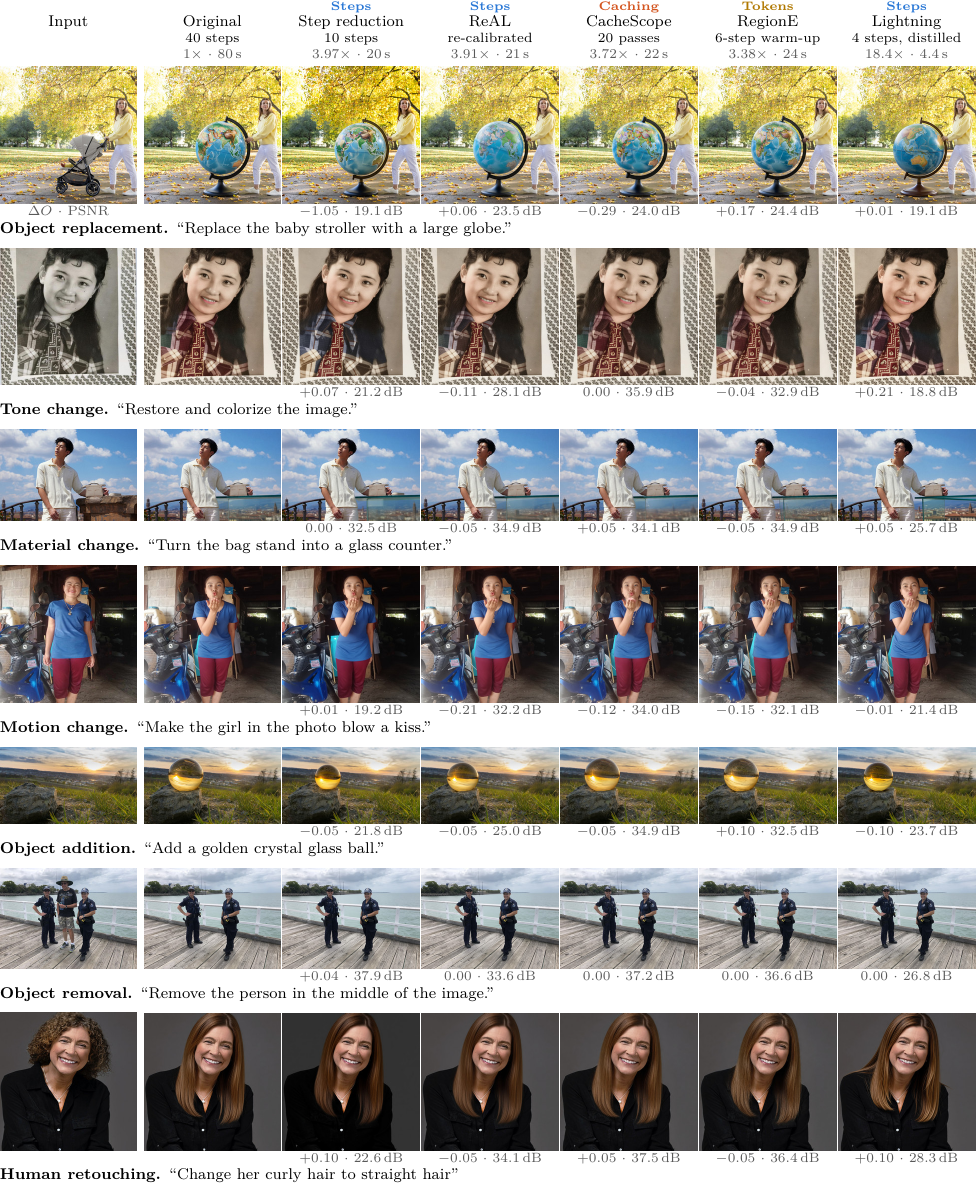}
\caption{Continuation of Figure~\ref{fig:qualqwen} for the remaining edit types on
\model{} (object replacement, tone change, material change, motion change, object addition, object removal and human retouching), with the same columns, annotations and selection rule
(Section~\ref{app:qual}).}
\label{fig:qualqwenmore}
\end{figure*}

\begin{figure*}[p]
\centering
\includegraphics[width=\linewidth,height=0.86\textheight,keepaspectratio]{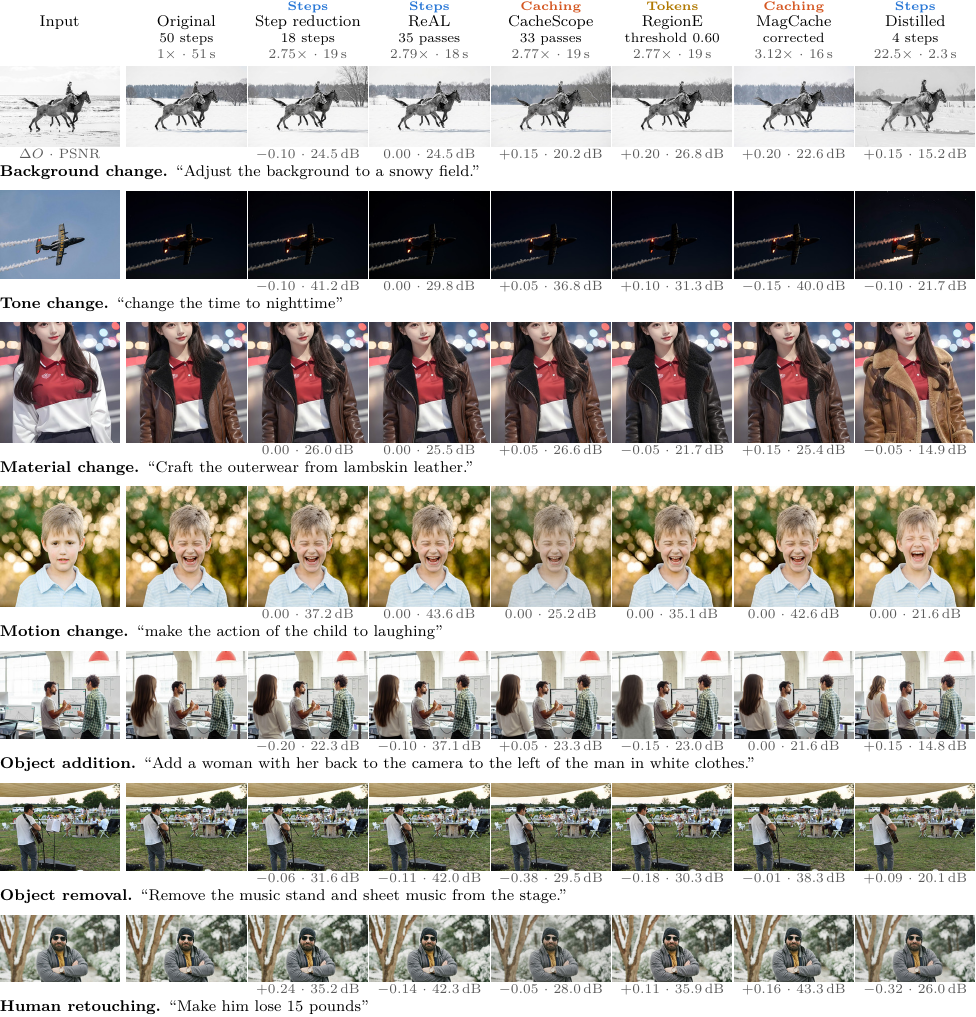}
\caption{Continuation of Figure~\ref{fig:qualflux} for the remaining edit types on
\flux{} (background change, tone change, material change, motion change, object addition, object removal and human retouching), with the same columns, annotations and selection rule
(Section~\ref{app:qual}).}
\label{fig:qualfluxmore}
\end{figure*}

\section{Details on the Findings and Limitations}
\label{app:findings}

This section contains the details for Sections~\ref{sec:findings} and~\ref{sec:discussion}. All
intervals are 90\% photo-level intervals on the 220 confirmation images unless stated otherwise.

\subsection{Details of the same-speed comparison}
\label{app:findingscontrol}

\paragraph{Methods above and below their control.} On \model{}, three methods are above their
control: cache-dit (\x{2.26}, compared with 18 steps) by $+0.07$ [$+0.01$, $+0.13$], the
re-calibrated ReAL (\x{3.91}, compared with 10 steps) by $+0.07$ [$+0.01$, $+0.14$], and FreezePlan
(\x{4.85}, compared with 8 steps, which is itself worse than the original model) by $+0.16$
[$+0.002$, $+0.32$]. One method is below its control: RA-CFGCache in its default setting (\x{2.65},
compared with 15 steps), by $-0.16$ [$-0.26$, $-0.07$]. On the held-out images, cache-dit is above
its control ($+0.09$ [$+0.003$, $+0.17$]) and two methods are below, namely RA-CFGCache in its
default setting ($-0.16$ [$-0.30$, $-0.05$]) and adaptive guidance ($-0.19$ [$-0.42$, $-0.02$]). On
\flux{}, five configurations are above their control: the corrected MagCache with 36 forward passes
($+0.11$ [$+0.03$, $+0.19$]) and with 46 ($+0.05$, lower end $+0.006$), the corrected cache-dit
($+0.06$, lower end $+0.004$), CacheScope with 33 passes ($+0.09$ [$+0.02$, $+0.17$]) and ReAL with
35 passes (\x{2.79}; $+0.10$ [$+0.02$, $+0.18$]). Two are below: CacheScope with 25 passes ($-0.17$
[$-0.30$, $-0.05$]) and RegionE with threshold 0.60 at 50 steps ($-0.20$ [$-0.38$, $-0.05$]).
Compilation is indistinguishable from its control of 42 steps ($-0.02$ [$-0.07$, $+0.03$]). It is
below step reduction to 40 steps ($-0.06$ [$-0.11$, $-0.004$]), a
difference at the level of the judge noise between two settings that are both equivalent to the
original model ($-0.02$ and $+0.04$). On the held-out images of \flux{}, two configurations are above their
control, CacheScope with 33 passes ($+0.11$ [$+0.01$, $+0.22$]; 26.5\,dB from the original output
compared with 30.0\,dB for step reduction to 18 steps) and ReAL with 35 passes ($+0.12$ [$+0.01$,
$+0.25$]), and one is below, CacheScope with 25 passes ($-0.17$ [$-0.35$, $-0.02$]). Of the eight
configurations above their control on all images, four have a lower interval end below $+0.01$: ReAL at
\x{3.91} and FreezePlan on \model{}, and the corrected MagCache with 46 passes and the corrected cache-dit on \flux{}. With
controls in the runtime (Table~\ref{tab:rtcontrol}), cache-dit on \model{} and MagCache with 46
passes are indistinguishable from their control, whereas the corrected cache-dit, TeaCache and
MagCache with 36 passes on \flux{} are above it on all images. The held-out images were not used to
tune any threshold in these tables except those of ReAL and of the corrected MagCache on \flux{}.

\paragraph{Width of the intervals.} The interval of the difference to the control lies within
$\pm0.1$ for 7 of the \QwenVsPlainAllN{} comparisons on \model{} (TeaCache, TaylorSeer, CacheScope
with 20 passes, ReAL with half thresholds, RA-CFGCache per branch, guidance in the first 10 steps,
and compilation) and for 3 of the \FluxVsPlainAllN{} on \flux{} (adaptive guidance at 0.995, INT8 and
compilation). The widest intervals are those of FreezePlan (0.32) and adaptive guidance
(0.27) on \model{}, and of RegionE with threshold 0.60 at 28 and at 50 steps (0.33 each) on
\flux{}.

\paragraph{Quality at the limit.} At the limit of Finding~1, the difference in perceptual quality is
$-0.12$ [$-0.23$, $-0.01$] on \model{} at 10 steps and $-0.15$ [$-0.23$, $-0.07$] on \flux{} at 12
steps. With the first sampling seed, the fastest step count without any warning is 12 steps on \model{}
(\x{3.30}; 11 steps, run as a control, has a perceptual-quality warning) and 20 steps on \flux{}
(\x{2.45}).

\subsection{The distilled FLUX.2-klein-9B}
\label{app:findingsdistilled}

FLUX.2-klein-9B, the distilled counterpart of \flux{}, is a separately released model. Its $\dO$ of $\FluxDistilledDelta$ comes
from prompt following ($+0.42$ [$+0.20$, $+0.68$]), which the pairwise judge does not register
($+0.05$ [$-0.03$, $+0.12$]). More than half of the difference comes from human-retouching and
text edits, two of the three edit types on which the original 50-step model scores lowest, and about half
comes from 14 samples on which the original model did not carry out the instruction
(Section~\ref{sec:types}, Figure~\ref{fig:types}). The result shows that this model family has a
released few-step model that the judges do not score below the 50-step model, although it returns a
different image. Deciding which of the two produces the better edit would require a comparison of
the edits themselves, which our protocol does not provide, because it uses the original output as
the reference. The outcomes of the distilled models are also among the least stable that we measured: on
the held-out images, the 4-step adapter of \model{} is uncertain and the 8-step adapter is worse.

\subsection{The checklist with its evidence}
\label{app:checklist}

\begin{enumerate}
\item \textbf{Step reduction at the same speed as a control.} On 220 images, the original sampler
alone is equivalent to the original model up to \x{\QwenPlainEqSpeed} on \model{} and
\x{\FluxPlainEqSpeed} on \flux{}. A method that is equivalent at such a speed has therefore not yet
shown a contribution. The control for a speedup of $s$ is the original model with about $N/s$ of its
$N$ default steps; the measured speed of step reduction is within 3\% of this estimate on both
models (Section~\ref{sec:control}). Compared with the control, \QwenVsPlainAllZero{} of \QwenVsPlainAllN{} and
\FluxVsPlainAllZero{} of \FluxVsPlainAllN{} configurations are indistinguishable from it. On the newer
models, the control showed in addition where a method helps: \SameLossQnewPos{} of the
\SameLossQnewN{} settings on \qtwo{} are above it and none on \fthree{}
(Section~\ref{sec:newermethods}).
\item \textbf{Two quality measures.} On \model{}, the 4-step distilled model and step reduction to 8
steps are equally far from the original output (\QwenDistilledPsnr{} and 21.7\,dB) and receive
opposite outcomes. Methods that are indistinguishable from step reduction in $\dO$ are up to
6.3\,dB above it in PSNR on \model{} and up to 10.1\,dB below it on \flux{}.
\item \textbf{Correctness.} State which checks were run and on how many images: the identity check,
and a check of the active method, such as the number of forward passes per guidance branch or a
comparison with a per-branch reference. Some caches of the runtime share one state between
the branches (Section~\ref{sec:taxonomy}). The identity check cannot reveal this, because the defect appears only when the cache
is active, and correcting it changes outcomes from worse or uncertain to equivalent. On one traced
image of \flux{}, the conditional branch of a shared-state cache computed 9 of its 50 calls.
\item \textbf{Calibration.} Report the thresholds, the calibration images and the number of forward
passes executed. Through re-calibration alone, ReAL goes from \x{1.53} to \x{3.91} on \model{} and
from \x{1.00} to \x{4.31} on \flux{}. Six of its calibration images are among our held-out images,
so we recomputed its held-out outcomes on both models without them (Sections~\ref{app:qwensteps}
and~\ref{app:fluxconfirm}); they do not change.
\item \textbf{Images counted as photos.} The development and test images of the confirmation runs,
with 22 photos each, disagree on 13 of the \NQwenConfirm{} outcomes on \model{} and on 17 of the
\NFluxConfirm{} on \flux{}. Treating the two instructions of a photo as independent changes
\PhotoVerdictChanged{} of \PhotoVerdictTotal{} outcomes on \model{}. Judging byte-identical images
of one configuration a second time changed its outcome from uncertain to equivalent
(Section~\ref{sec:judges}).
\item \textbf{Margin, rule and secondary scores.} Between margins of $\pm0.15$ and $\pm0.25$, the
fastest equivalent step count moves from 12 to 10 steps on \model{} and from 16 to 10 steps on \flux{}
(Section~\ref{app:margin}). Step reduction to 10 steps on \model{} is equivalent although its
interval lies below zero ($-0.10$ [$-0.18$, $-0.02$]). It also has warnings for perceptual quality and net preference. A two-sided
margin classifies the distilled FLUX.2-klein-9B, which scores higher than the original model, as
uncertain.
\item \textbf{GPU and timed part.} One GPU per guidance branch halves the latency at unchanged GPU-seconds.
On \fthree{}, 8 steps are \x{\FthreeStepsEightSpeed} faster in the sampling pipeline and
\x{\FthreeStepsEightTotal} faster end to end, because the expansion of the instruction is not
shortened (Section~\ref{sec:newerbuiltin}).
\end{enumerate}

\subsection{Sensitivity to the equivalence margin}
\label{app:margin}

On the development set of \model{}, the outcomes depend strongly on the margin
(Table~\ref{tab:margin}). At $\pm0.15$, 9 of the \NQwenDev{} outcomes change, and at $\pm0.10$, 41
change, because few intervals from 22 photos are that narrow. Widening the margin to $\pm0.25$
changes four outcomes from worse to equivalent, because the rule tests equivalence first. On the
confirmation set, at most four outcomes of \model{} and five of \flux{} change for any margin from
$\pm0.15$ to $\pm0.30$. At $\pm0.10$, 10 of the \NQwenConfirm{} outcomes of \model{} and 13 of the
\NFluxConfirm{} outcomes of \flux{} change, four of each because the interval extends above
$+0.10$. A two-sided margin also rejects improvement, which is why the distilled FLUX.2-klein-9B is
uncertain. Step reduction to 10 steps is equivalent on \model{} at $\pm0.20$ and uncertain at
$\pm0.15$, where the limit is 12 steps (\x{3.30}). On \flux{}, 10 steps is worse at $\pm0.20$ and
equivalent at $\pm0.25$, where the limit is 10 steps (\x{4.92}). At $\pm0.15$, the fastest equivalent
step count on \flux{} is 16 (\x{3.08}), although 18 steps is uncertain at that margin, 15 steps is
worse and 12 steps uncertain. Apart from step reduction to 11 and 10 steps and CacheScope with 20 forward
passes, the equivalent outcomes of \model{} up to \x{3.9} hold for every margin from $\pm0.15$ to
$\pm0.30$. The 8-step distilled model, FreezePlan and adaptive guidance, which are uncertain at
$\pm0.20$, and RA-CFGCache in its default setting, which is worse, become equivalent at $\pm0.25$
or $\pm0.30$. The rule can classify a configuration as equivalent although
its interval excludes zero, as for step reduction to 10 steps on \model{}. The warnings on the
secondary scores do not always mark such cases.

\subsection{Sensitivity to the resampling unit}
\label{app:unit}

Resampling samples instead of photos treats the 220 samples as independent. On the confirmation set
of \model{}, the photo-level intervals are wider by a median of \PhotoWiden\% (at most 30\%), and
the outcome differs in \PhotoVerdictChanged{} of \PhotoVerdictTotal{} cases. With sample-level
intervals, on all images the 8-step distilled model would be equivalent instead of uncertain,
FreezePlan worse instead of uncertain, and RA-CFGCache in its default setting equivalent instead of
worse; on the held-out images, the 4-step distilled model would be equivalent instead of uncertain
and adaptive guidance worse instead of uncertain. On \flux{}, the intervals are wider by a median of
about 9\% (at most 34\%), and one of 66 outcomes differs: TeaCache would be equivalent instead of
uncertain on the held-out images. The unit also changes one comparison with the control on
\model{}: on the held-out images, SpotEdit would be below instead of indistinguishable. On \flux{}
it changes four: the corrected MagCache with 46 passes and the corrected cache-dit, whose
photo-level intervals start below $+0.01$, would be indistinguishable instead of above, and ReAL
with 28 passes would be above instead of indistinguishable on all images and on the held-out
images. On
the development set of \model{}, the two units differ less in interval width (median 9\%), and the
outcome differs for seven of the \NQwenDev{} configurations. The outcomes of the reduced step counts
of \model{} are the same with both units on both sets. The analyses on the test set
(Table~\ref{tab:test}) use the sample as the unit, as specified in their analysis plans, and those of
FreezePlan use 95\% intervals. The sample-level tables are
distributed with the toolkit.
\section{Findings and Recommendations}
\label{sec:findings}

This section summarizes Sections~\ref{sec:analysis} to~\ref{sec:newer} in the five findings of
the introduction, each with its limitations, adds what the evaluation setup changed, and derives
recommendations for users and for authors of acceleration papers. The first three findings rest on
the two main models in reference execution and are qualified by the two newer ones; the fourth
comes from deployment-grade execution of \model{}; the fifth concerns the judges.
Details are given in Section~\ref{app:findings}.

\subsection{Findings}
\label{sec:fourfindings}

\paragraph{Finding 1.} \textbf{Step reduction is a strong baseline.}
On 220 images, about a quarter of the default steps meets the equivalence criterion on all four models:
\QwenPlainEqSteps{} of 40 steps on \model{} (\x{\QwenPlainEqSpeed}) and on \qtwo{}
(\x{\QnewStepsTenSpeed}), and \FluxPlainEqSteps{} of 50 on \flux{} (\x{\FluxPlainEqSpeed}) and on
\fthree{} (\x{\FthreeStepsTwelveSpeed}). A fifth of the steps is worse on three of them, whereas
\fthree{} is still equivalent at 8 of 50 steps (\x{\FthreeStepsEightSpeed}), with a lower interval
end of $\FthreeStepsEightLow$ close to the margin, and worse at 6 (Figures~\ref{fig:pareto},
\ref{fig:fluxbpareto} and~\ref{fig:steps3}). The limit is therefore not the same fraction of the
steps on every model.

At the same speed, the \SameAllN{} comparisons of the four models divide by what the control has
lost (Section~\ref{sec:newermethods}, Figure~\ref{fig:vsplain}). Where the control has lost
nothing, \SameFlatZero{} of \SameFlatN{} configurations are indistinguishable from it. Where it has lost
quality, \SameLossPos{} of \SameLossN{} are above it, \SameLossZero{} are indistinguishable and
\SameLossNeg{} are below. On the main models, \QwenVsPlainAllZero{} of \QwenVsPlainAllN{} and
\FluxVsPlainAllZero{} of \FluxVsPlainAllN{} configurations are indistinguishable from step reduction
overall, and the few above it differ by at most $+0.16$ on average, inside the margin. On \qtwo{},
UniPC, ReAL and FreezePlan at about \x{4} are above 8 steps, and together with DPM-Solver++(2M)
they are equivalent between \x{\QnewFourSpeedMin} and \x{\QnewFourSpeedMax}, where step reduction
is worse. On \fthree{}, no method is above its control. Beyond the limit of step reduction, the
fastest single training-free methods that are equivalent on one GPU in reference execution are thus ReAL on
\flux{} and these four methods on \qtwo{}; in deployment-grade execution, the one-GPU stack is above step reduction at its speed (Finding~4).

\emph{Limitations.} Indistinguishable does not mean equal. With three seeds pooled, four of six
method settings on the main models differ from their control, by up to 0.14 (Table~\ref{tab:seeds}).
For many comparisons, our intervals are too
wide to resolve smaller differences (Section~\ref{app:findingscontrol}). The gain of a single method near
the limit is small: it raises the fastest equivalent speed of \qtwo{} from \x{\QnewStepsTenSpeed} to
about \x{4.2}, step counts between 10 and 8 were not run there, and near \x{5} no setting is
equivalent. At the limit of \model{}, 10 steps carry warnings for perceptual quality and pairwise
preference. With 12 steps, only the first of three seeds is free of warnings (\x{\QwenStepsTwelveSpeed};
Section~\ref{sec:steps}). The limit itself depends on the margin and on the seed
(Section~\ref{sec:discussion}).

\paragraph{Finding 2.} \textbf{Edit quality and fidelity to the original output are different
objectives.} On \model{}, most caching, region-aware and adaptive-sampler methods are 2.6 to 6.3\,dB closer to the original output than step reduction at the same speed (Table~\ref{tab:confirmplain}). In judged quality, most are indistinguishable from step reduction. Their value is
acceleration that preserves the image the model returns, not a better edit. Distilled few-step
models show the other side: they are an order of magnitude faster on the main models but return a
different image; on \model{}, the 4-step model is as far from the original output as step reduction
to 8 steps, yet one is equivalent and the other worse (Section~\ref{sec:steps}).

\emph{Limitations.} PSNR shows whether a user receives the image of the unmodified model, not
whether the edit is good, and we did not test whether a few decibels are visible to people. A post
hoc analysis of the regions that an edit should leave unchanged points the same way: at 10 steps
on \model{}, their color shifts on many more edits than with a method at the same speed, and the
judge score hardly registers it (Section~\ref{sec:discussion}). The
outcomes of the distilled models are among the least stable that we measured, and the higher score of the
distilled FLUX.2-klein-9B comes largely from edits on which the original model fails and is therefore
not evidence that it edits better (Section~\ref{app:findingsdistilled}).

\paragraph{Finding 3.} \textbf{The gain depends on the model, and the fidelity advantage does not
always transfer.} On \flux{}, the corrected runtime caches keep an advantage of 0.9 to 2.7\,dB. The
advantage of ReAL shrinks from 5--6\,dB on \model{} to less than 1\,dB. CacheScope, RegionE and the guidance schedules
are further from the original output than step reduction (Figure~\ref{fig:psnr}). The newer models
repeat this contrast. On \qtwo{}, ReAL, FirstBlockCache, TaylorSeer and FreezePlan are 3.5 to
8.2\,dB closer than their controls, whereas on \fthree{} FirstBlockCache is \FthreePsnrCacheMin{} to
\FthreePsnrCacheMax\,dB and guidance in the first 10 steps \FthreePsnrGuidanceTen\,dB further from the
original output than step reduction at the same speed (Section~\ref{sec:newerfidelity}).

Outcomes in judged quality transfer only in part. Most settings receive the same outcome on both
main models (Table~\ref{tab:transfer}). Settings whose effect depends on a threshold or on the image
content do not always transfer. With the published thresholds, ReAL skips no forward pass on
\flux{}, and RegionE prunes almost no tokens. RegionE with stronger pruning is worse there, and so is the fastest setting of CacheScope. The
newer models add three observations (Section~\ref{sec:newer}). The limit of step reduction carried
over to \qtwo{}, whereas \fthree{} tolerates fewer steps. A gain over the
control did not carry over: UniPC is above step reduction near \x{4} and \x{5} on \qtwo{} and never
on \fthree{}. And the cost structure itself differs: \qtwo{} has two factors built in, so that
methods acting on the guidance branch have nothing to remove, and on \fthree{} a quarter of each
edit lies outside the sampling steps.

\emph{Limitations.} Four models show whether a setting carried over between them, not whether it
transfers in general, and a failure to transfer may also come from our implementation or
calibration. Only some of the methods were adapted to the newer models.

\begin{table*}[tp]
\centering
\caption{Decision guide for the two main models, with the options ordered by the effort they need.
Every option runs on one GPU except those with one GPU per guidance branch, which need two. Speedup and PSNR to the
original output are measured on the 220 confirmation images (\textsuperscript{d}: on the 44
development images). In judged quality, every option is equivalent to the original model except the
distilled FLUX.2-klein-9B, which scores above it and is therefore uncertain. The ranges of group~3 cover the equivalent settings only. Sources:
Tables~\ref{tab:confirm}, \ref{tab:stackbuild}, \ref{tab:confirmplain}, \ref{tab:fluxbconfirm},
\ref{tab:fluxbconfirmplain}, \ref{tab:stack}, \ref{tab:dev} and~\ref{tab:fluxbaseruntime}.}
\label{tab:guide}
\footnotesize
\setlength{\tabcolsep}{4pt}
\begin{tabular}{@{}p{4.4cm}rrrrp{6.1cm}@{}}
\toprule
 & \multicolumn{2}{c}{\model{}} & \multicolumn{2}{c}{\flux{}} & \\
\cmidrule(lr){2-3}\cmidrule(lr){4-5}
Option & Speedup & PSNR & Speedup & PSNR & What it costs, what to watch \\
\midrule
\multicolumn{6}{@{}l}{\emph{1.\ The same computation, executed faster (no change to the method)}} \\
Compilation & \x{1.23} & 37.1 & \x{1.20} & 42.9 & nothing; the image stays at the runtime noise floor \\
One GPU per guidance branch & \x{\QwenBranchParallelConfirm} & \QwenBranchParallelConfirmPsnr & \x{2.24} & 43.0 & a second GPU; halves the latency, not the GPU-seconds \\
INT8 & \x{1.29}\textsuperscript{d} & 34.6\textsuperscript{d} & \x{1.55} & 34.3 & a small loss in fidelity; gains from lower precision depend on the GPU (FP8 is \x{0.89}\textsuperscript{d} on the A800) \\
\midrule
\multicolumn{6}{@{}l}{\emph{2.\ One setting of the original model (no code)}} \\
Two fifths of the steps (16 of 40; 20 of 50) & \x{2.51} & 28.9 & \x{2.45} & 30.1 & no warning \\
A quarter of the steps (\QwenPlainEqSteps{} of 40; \FluxPlainEqSteps{} of 50) & \x{\QwenPlainEqSpeed} & 23.8 & \x{\FluxPlainEqSpeed} & 26.7 & perceptual quality slightly lower; a fifth of the steps is worse \\
Guidance in the first half of the steps & \x{1.33} & 38.2 & \x{1.33} & 27.6 & multiplies with the step count; changes the image on \flux{} \\
\midrule
\multicolumn{6}{@{}l}{\emph{1 and 2 together, with two GPUs (no code)}} \\
20 steps, compilation, one GPU per branch & \x{\QwenStackSlowSpeed} & \QwenStackSlowPsnr & \x{\FluxStackSlowSpeed} & \FluxStackSlowPsnr & a second GPU; PSNR close to that of the same step count on one GPU \\
\QwenStackFastSteps{} / \FluxStackFastSteps{} steps, compilation, one GPU per branch & \x{\QwenStackFastSpeed} & \QwenStackFastPsnr & \x{\FluxStackFastSpeed} & \FluxStackFastPsnr & as above, with one sampling seed; perceptual quality slightly lower on \flux{} \\
\midrule
\multicolumn{6}{@{}l}{\emph{3.\ A method that replaces the forward pass (code, calibration and checks)}} \\
Step cache, adaptive sampler or region-aware method & \x{1.81}--\x{3.91} & & \x{1.89}--\x{4.31} & & thresholds fitted to the model, correctness checks, one such method at a time; PSNR relative to step reduction at the same speed: up to $+6.3$\,dB on \model{}, $-3.5$ to $+2.7$\,dB on \flux{} \\
\midrule
\multicolumn{6}{@{}l}{\emph{1, 2 and 3 together: the four families stacked, with compilation and INT8 (one GPU)}} \\
16 steps, guidance in the first 8, TaylorSeer, reference reuse, RegionE & \x{\OmniStackSpeedLo}--\x{\OmniStackSpeedHi} & \OmniStackPsnrB--\OmniStackPsnrA & -- & -- & four methods to integrate; per-seed rule on two seeds; measured on \model{} only; small preference costs of some parts \\
\midrule
\multicolumn{6}{@{}l}{\emph{4.\ Different weights}} \\
Distilled few-step model & \x{\QwenDistilledSpeed} & \QwenDistilledPsnr & \x{\FluxDistilledSpeed} & \FluxDistilledPsnr & a separately trained model that returns a different image; uncertain on the held-out images of \model{} \\
\bottomrule
\end{tabular}
\end{table*}

\paragraph{Finding 4.} \textbf{Stacking reduces latency on one GPU.} On \model{} in deployment-grade execution, 16 steps with guidance in the
first 8, TaylorSeer, reference reuse and RegionE are \x{\OmniStackSpeedA} and \x{\OmniStackSpeedB}
faster than the original model on the two sampling seeds, about \OmniStackSeconds\,s per edit, and
pass the per-seed rule (Section~\ref{sec:onegpustack}). Of this, \x{\OmniFourCatA} and
\x{\OmniFourCatB} come from the four families and \x{\OmniExecSpeed} from compilation and INT8
quantization, measured as the time of the original 40 steps in the same execution
(\OmniFortySeconds\,s). Step reduction alone in the same execution draws a warning at 12 steps on the
second seed (\x{\OmniStepsTwelveSpeedB}) and at 10 steps (\x{\OmniStepsTenSpeed}). At the speed of the stack, step reduction has \OmniControlSteps{} steps and is worse than the original model. The stack is above this control on both seeds, by \OmniCtrlDiffA{} and \OmniCtrlDiffB{} (Table~\ref{tab:stackcontrol}). Of the
\OmniTwoSeedN{} configurations of the study run on both seeds, \OmniPassBothN{} pass on both, and a variant with the
region chosen one step earlier, at \OmniStackFastLo--\x{\OmniStackFastHi}, is indistinguishable from
the stack when the seeds are pooled. The speedups of guidance truncation and a cache multiply
to within 4\%. The two token methods overlap and gain
less together than the product predicts (Section~\ref{sec:stackcompose}).

\emph{Limitations.} The stack was built and measured on \model{} only, on one A800 with one
runtime, and its settings were chosen on the 44 development images. The per-seed rule uses two
sampling seeds, and the outcomes of configurations near the margin changed between them. Some parts
carry a small cost in pairwise preference that the outcome against the original model does not show
(Section~\ref{sec:stackprice}). Where the stack fails, it fails like the other configurations: the
headless animal of Figure~\ref{fig:giraffe} is one of its outputs.

\paragraph{Finding 5.} \textbf{The automatic judges do not recognize some failures that matter.}
EditScore gave failed edits \JudgeFailPFLo{} to \JudgeFailPFHi{} of 10 for prompt following, both for
the original model and for accelerated configurations. It found no obvious artifacts in an output
with a headless animal, which the pairwise judge preferred to the original output in four of four
judgments; EditScore also wrote that only the style had changed where the content had changed as well; and
between two outputs that fail alike, the pairwise judge mostly followed their left or right position
(Section~\ref{sec:judges}). A larger judge does not remove these
errors by its size (Section~\ref{sec:discussion}). Equivalent therefore means that the difference in EditScore lies
within the margin, not that the edit is correct, and we interpret only intervals of paired
differences over many photos, never single scores.

\emph{Limitations.} The examples were found while inspecting outputs and not sampled by a rule, so
their frequency is unknown. Paired differences cancel errors that the judges make on both outputs,
but not errors that only accelerated outputs trigger, and the agreement of the judges with people
on such pairs is untested.

\paragraph{What the evaluation setup changes.} Two choices that papers seldom report changed
outcomes in our data. With 44 images instead of 220,
step reduction to 10 steps receives the opposite outcome on both main models, and two disjoint subsets of
44 images disagree on 13 of the \NQwenConfirm{} outcomes of \model{}. Resampling samples instead of
photos changes \PhotoVerdictChanged{} of the \PhotoVerdictTotal{} outcomes of \model{}
(Sections~\ref{sec:test}, \ref{sec:fluxbase} and~\ref{sec:discussion}). The
implementation matters as much: some caches of the runtime share one state between the two guidance
branches; on \model{} this makes MagCache worse, and on \flux{} all four released caches fail,
whereas the corrected versions are equivalent (Sections~\ref{sec:caching} and~\ref{sec:fluxdev}).
The newer models add two cases. A small set overstates the best of many settings: among the
\QnewDevSettings{} settings screened on the 44 development images of \qtwo{}, ReAL at
\x{\QnewRealFiveDevSpeed} was equivalent ($\dO=\QnewRealFiveDevDelta$), and on 220 images it is
worse ($\QnewRealFiveDelta$). And the part of the edit that is timed changes a speedup of
\x{\FthreeStepsEightSpeed} on \fthree{} to \x{\FthreeStepsEightTotal}.
Even 220 images do not settle every outcome near the margin: the held-out images
alone disagree with all 220 images for three configurations of each main model, and a second
sampling seed, compilation or a second GPU changed the outcome of settings whose interval ends
near the margin (Sections~\ref{sec:newerstack} and~\ref{sec:onegpustack}). Apart from cache-dit on
\flux{}, the effect of the implementation defects was measured on the development images only.

\subsection{Recommendations for practitioners}
\label{sec:guide}

Equation~\eqref{eq:cost} gives four ways to obtain a speedup: fewer steps, fewer guidance branches, a
cheaper forward pass and more hardware. Options that act on different factors can combine, but their joint speed and quality must be measured, and
Table~\ref{tab:guide} orders them by integration cost and by risk to the output.

\paragraph{First choices.} Compilation and multi-GPU execution cost neither judged quality nor
fidelity, and INT8 costs some fidelity. The next
step is a lower step count, which gives the largest gain at no integration cost: down to two fifths
of the default, no step count has a warning on the held-out images of either main model; down to a quarter,
perceptual quality is slightly lower on all images; and at a fifth both main models are worse. Guidance in the first half of the steps gives a further
\x{1.33}, but it changes the image on \flux{}.

\paragraph{Methods that need integration.} A controller requires an implementation, thresholds
fitted to the model and, to be combined with another controller, a joint design. At speeds at
which step reduction loses nothing, only one controller was above it in judged quality: cache-dit, by at most $\SameFlatPosMax$ (Section~\ref{sec:newermethods}). A single
controller is worth its cost in two cases. The first is an accelerated model that must
return nearly the original image, if the controller is closer to it than step reduction on the
target model, which holds for most controllers on \model{} and \qtwo{}, on \flux{} only for the corrected caches and,
marginally, ReAL, and on \fthree{} for none of the adapted methods by as much as 1\,dB. The
second is a target speed just beyond the limit of step reduction, where a second-order sampler,
ReAL or FreezePlan was equivalent on \qtwo{} while step reduction was worse, a gain that did not
appear on \fthree{}. A stack of the four families provides a separate operating point: on \model{}
it reaches \x{\OmniStackSpeedLo} to \x{\OmniStackSpeedHi} within the per-seed rule on one GPU
(Finding~4), at the cost of integrating four methods. At this speed, step reduction alone is worse than the original model. If the same image is not required, distilled weights are an order of magnitude faster
on the main models, and
their outcome should be checked on the user's own images.

\paragraph{Checks after enabling a method.} We recommend four checks: the method should reproduce
the original output byte for byte when it is attached but disabled; the forward passes of each
guidance branch should be counted; prompt following and the pairwise judge should be read together;
and the paired difference to step reduction at the measured speed should be computed on the user's
own images, on both quality measures and by edit type (Figures~\ref{fig:types}
and~\ref{fig:failures}).

\paragraph{Transfer to another model.} The thresholds of a method, its fidelity advantage, its gain
over step reduction near the limit, region
pruning, the fastest setting of a cache and, on another GPU, a gain from lower precision should not
be expected to carry over. In outcome, groups~1 and~2 of Table~\ref{tab:guide} and the product rule
carried over between our two main models, and about a quarter of the default steps met the criterion on
all four. The exact limit should be measured on the target model, with the part of the edit that
is timed stated.

\paragraph{The fastest configurations on one GPU.} The first question in practice is what one GPU
can deliver. With the original weights, the fastest configurations that meet the equivalence
criterion on 220 images are about a quarter of the steps or ReAL on the main models in reference
execution (about \x{4}, or
\x{\QwenStepsTwelveSpeed} with the safer 12 steps on \model{}), a second-order
sampler, ReAL or FreezePlan on \qtwo{} (\x{\QnewFourSpeedMin} to \x{\QnewFourSpeedMax}), and 8
steps with compilation and a block cache on \fthree{} (\x{\FthreeStackOneSpeed};
\x{\FthreeStackOneTotal} end to end). On \model{}, the stack of the four families in
deployment-grade execution reaches \OmniStackSpeedLo--\x{\OmniStackSpeedHi} without
warnings on two seeds and is above step reduction at the same speed (Section~\ref{sec:onegpustack}); on \flux{}, a reduced step count together
with compilation on one GPU was not measured at the limit (Section~\ref{sec:combination}). Distilled
weights also run on one GPU and return a different image: \x{\QwenDistilledSpeed} on \model{},
equivalent, \x{\FluxDistilledSpeed} on \flux{}, not equivalent because it scores above the
original model, and \x{\QnewTurboCompileSpeed} with compilation on \qtwo{}, equivalent without a
warning.

\paragraph{An addition: a second GPU.} Where a model has a guidance branch, a second GPU that
computes it lowers the latency further but not the GPU-seconds. With compilation, such a two-GPU
stack reaches \x{\QwenStackFastSpeed} with 12 steps on \model{}, a step count that is equivalent
with each of three sampling seeds, and \x{\FluxStackFastSpeed} with 16 steps on \flux{}, measured
with one seed (Table~\ref{tab:stack}). Its PSNR is close to that of the same step count on one GPU. On
\fthree{}, the two-GPU stack reaches \x{\FthreeStackTwoSpeed} but is worse by the rule
(Table~\ref{tab:stacklimit}). A stack should therefore stay at some distance from the step limit, since
near it the outcome changes with the seed and with rounding-level changes of the image
(Section~\ref{sec:newerstack}).

\subsection{Recommendations for authors and reviewers of acceleration papers}
\label{sec:checklist}

Each of the following items changed a conclusion in our data; Section~\ref{app:checklist} gives
the evidence.

\begin{enumerate}
\item \textbf{Compare with step reduction at the same speed}, that is, the original model with about
$N/s$ of its $N$ steps for a method that is $s$ times faster (Section~\ref{sec:control}), and report
the paired difference.
\item \textbf{Report judged quality and fidelity to the original output separately.}
\item \textbf{Show that the implementation is correct}, with the identity check and a count of the
forward passes per guidance branch.
\item \textbf{Calibrate thresholds on the target model}, state the calibration images, and keep them
out of the evaluation.
\item \textbf{Use enough images, resample photos, and average several judge passes.}
\item \textbf{Fix the margin and the decision rule before the runs}, and report the secondary scores
next to each outcome.
\item \textbf{State the GPU and the part of the edit that is timed}, measure the original model
on it, and report the number of GPUs and the GPU-seconds for multi-GPU settings.
\end{enumerate}
\begin{table*}[tp]
\centering\small
\setlength{\tabcolsep}{3.2pt}
\resizebox{\linewidth}{!}{\begin{tabular}{@{}lrcccccc@{}}
\toprule
 & & \multicolumn{4}{c}{$\dO$ against the original} & \multicolumn{2}{c}{$\dO$ against step reduction, seeds pooled} \\
\cmidrule(lr){3-6}\cmidrule(l){7-8}
Configuration & Speed & seed 1 & seed 2 & seed 3 & seeds pooled & all 220 images & 132 held-out images \\
\midrule
\multicolumn{8}{@{}l}{\emph{\model{}}} \\
\quad Step reduction, 12 steps & \x{3.3} & $-0.07$\,\textbullet & $-0.06$\,\textbullet & $-0.05$\,\textbullet & $-0.06$ [$-0.11$, $-0.01$]\,\textbullet & -- & -- \\
\quad Step reduction, 10 steps & \x{3.9} & $-0.10$\,\textbullet & $-0.08$\,\textbullet & $-0.12$\,$\times$ & $-0.10$ [$-0.17$, $-0.03$]\,\textbullet & -- & -- \\
\quad CacheScope, 26 passes & \x{2.9} & $+0.05$\,\textbullet & $-0.04$\,\textbullet & $-0.02$\,\textbullet & $0.00$ [$-0.03$, $+0.02$]\,\textbullet & {\boldmath\textbf{$+0.05$ [$0.00$, $+0.11$]}} & $0.00$ [$-0.06$, $+0.07$] \\
\quad RegionE, 6-step warm-up & \x{3.3} & $-0.03$\,\textbullet & $-0.09$\,\textbullet & $-0.07$\,\textbullet & $-0.06$ [$-0.12$, $-0.01$]\,\textbullet & $-0.01$ [$-0.08$, $+0.06$] & $-0.05$ [$-0.15$, $+0.04$] \\
\quad ReAL, re-calibrated & \x{3.9} & $-0.03$\,\textbullet & $-0.06$\,\textbullet & $-0.04$\,\textbullet & $-0.04$ [$-0.08$, $0.00$]\,\textbullet & $+0.06$ [$0.00$, $+0.13$] & $-0.01$ [$-0.07$, $+0.05$] \\
\midrule
\multicolumn{8}{@{}l}{\emph{\flux{}}} \\
\quad Step reduction, 18 steps & \x{2.8} & $-0.08$\,\textbullet & $-0.14$\,$\times$ & $-0.05$\,\textbullet & $-0.09$ [$-0.15$, $-0.04$]\,\textbullet & -- & -- \\
\quad Step reduction, 12 steps & \x{4.1} & $-0.07$\,\textbullet & $-0.17$\,$\times$ & $-0.02$\,\textbullet & $-0.09$ [$-0.16$, $-0.01$]\,\textbullet & -- & -- \\
\quad Step reduction, 10 steps & \x{4.9} & $-0.15$\,$\times$ & $-0.21$\,$\times$ & $-0.05$\,\textbullet & $-0.14$ [$-0.21$, $-0.06$]\,$\times$ & -- & -- \\
\quad CacheScope, 33 passes & \x{2.8} & $+0.01$\,\textbullet & $-0.01$\,\textbullet & $-0.01$\,\textbullet & $0.00$ [$-0.06$, $+0.05$]\,\textbullet & {\boldmath\textbf{$+0.09$ [$+0.04$, $+0.15$]}} & $+0.06$ [$-0.01$, $+0.13$] \\
\quad RegionE, threshold 0.60 & \x{2.8} & $-0.28$\,$\times$ & $-0.24$\,$\times$ & $-0.16$\,$\times$ & $-0.23$ [$-0.32$, $-0.14$]\,$\times$ & {\boldmath\textbf{$-0.14$ [$-0.22$, $-0.06$]}} & {\boldmath\textbf{$-0.14$ [$-0.25$, $-0.03$]}} \\
\quad ReAL, 22 passes & \x{4.3} & $-0.05$\,\textbullet & $-0.02$\,\textbullet & $+0.04$\,\textbullet & $-0.01$ [$-0.08$, $+0.07$]\,\textbullet & {\boldmath\textbf{$+0.07$ [$+0.01$, $+0.14$]}} & $+0.06$ [$-0.03$, $+0.14$] \\
\bottomrule
\end{tabular}
}
\caption{Three sampling seeds on the 220 confirmation images. Rows are named as in
Tables~\ref{tab:confirm} and~\ref{tab:fluxbconfirm}, and \emph{Speed} is the mean speedup over the
three seeds. The symbols give the outcome under the
rule of Section~\ref{sec:protocol} (\textbullet{} equivalent, $\times$ worse). Warnings are not shown. Intervals are
90\% photo-level intervals. \emph{Seeds pooled} averages the three seeds of each image before photos
are resampled. The right-hand columns compare a method with its control (12 steps for CacheScope and
RegionE and 10 steps for ReAL on \model{}; 18, 18 and 12 steps on \flux{}); an interval that
excludes zero is printed in bold. On \model{}, the control of CacheScope is 12\% faster than the
method, because 14 steps were not repeated with the additional seeds.}
\label{tab:seeds}
\end{table*}

\section{Discussion and Limitations}
\label{sec:discussion}

The results suggest a decision sequence rather than a universal ranking of accelerators. First compare an accelerated setting with the unmodified sampler at similar measured latency: step reduction is a strong baseline for judged edit quality, whereas other settings can retain greater fidelity to the full-step output, an advantage that need not transfer across models. Next assess combinations under the execution mode and quality objective of interest; we compared our one-GPU stack with step reduction at one speed only (Table~\ref{tab:stackcontrol}). These conclusions rest on two main models and two newer ones, one benchmark, automatic judges, one margin and, for most configurations, one seed per image. We first offer a possible interpretation of the step-reduction baseline, not a measured mechanism, and then discuss how these choices limit the conclusions. Sensitivity analyses are in Sections~\ref{app:margin} and~\ref{app:unit}.

\paragraph{Interpretation.} Judged quality saturates far below the default step count, and most
training-free methods remove computation within that range, so judges that score the edit itself
mostly cannot separate a method from step reduction at the same speed. What the methods change is which
image is produced. Step reduction changes the discretization of the whole trajectory, whereas a
method that keeps the step grid and approximates the skipped evaluations stays closer to the
original output when its approximation is accurate. We did not measure why CacheScope and RegionE
lose this advantage on \flux{}: a skipping signal that suits this model less, a calibration on few
images, or an implementation error that the identity check cannot detect are possible, and recording
the per-step change of the transformer output on both models would test the first.

\paragraph{Scope of models, data and hardware.} Both main models are undistilled flow-matching
transformers with classifier-free guidance. The two newer models differ from them:
\qtwo{} samples without a guidance branch, and \fthree{} expands the instruction
first. A result has therefore been shown to hold on at most these four models. Only the two main ones
were tested with every family of methods. We do not explain why the limit of step
reduction lies near a quarter of the steps on three models and lower on \fthree{}, nor why some
methods lose less than step reduction near it. All images come from GEdit-Bench, and with ten photos per edit type, the analysis by
type cannot support an outcome. All timings are from A800 GPUs and should not be assumed to hold on
another GPU generation.

\begin{table*}[tp]
\centering
\caption{Sensitivity of the outcomes on \model{} to the equivalence margin. The table gives the
number of configurations with each outcome; ``changed'' is the number of outcomes that differ from
those at the prespecified margin of $\pm0.20$. Intervals are photo-level intervals.}
\label{tab:margin}
\footnotesize
\setlength{\tabcolsep}{4pt}
\begin{tabular}{@{}lrrrrrrrr@{}}
\toprule
 & \multicolumn{4}{c}{Development set (44 images)} & \multicolumn{4}{c}{Confirmation set (220 images)} \\
\cmidrule(lr){2-5}\cmidrule(l){6-9}
Margin & equivalent & uncertain & worse & changed & equivalent & uncertain & worse & changed \\
\midrule
$\pm0.10$ & 18 & 51 & 20 & 41 & 15 & 13 & 2 & 10 \\
$\pm0.15$ & 50 & 19 & 20 & 9 & 23 & 5 & 2 & 2 \\
$\pm0.20$ & 59 & 10 & 20 & 0 & 25 & 3 & 2 & 0 \\
$\pm0.25$ & 68 & 5 & 16 & 9 & 27 & 2 & 1 & 2 \\
$\pm0.30$ & 72 & 4 & 13 & 13 & 29 & 0 & 1 & 4 \\
\bottomrule

\end{tabular}
\end{table*}

\paragraph{Sampling seeds.} Each image was generated once, with a seed shared by the original model
and all configurations. To measure the variance that this leaves, we generated the 220 images again
with two further seeds for the original model, \SeedPlainWord{} reduced step counts and
\SeedMethodsWord{} method settings (Table~\ref{tab:seeds}). Three observations follow. First, an
outcome near the margin cannot be determined from one seed: \SeedPlainChangedWord{} of the
\SeedPlainWord{} reduced step counts change their outcome in one of the seeds, whereas none of the
method settings does on all images. The methods lie either close to zero or far beyond a boundary of
the rule, whereas these step counts lie close to a boundary. Second, with the seeds pooled, the limit of Finding~1 is the same as with the
first seed on both models. Third, the difference to the control is small but not zero: pooled over
seeds, \SeedVsPlainPooledAboveWord{} of the five equivalent settings are above their control on all
images (one of them against a control that is 12\% faster), by at most $\SeedVsPlainPooledMaxAbove$, none is above it on the held-out images, and RegionE
at the pruning threshold on \flux{} is below it in every seed.

The seeds also bound the stacks of Section~\ref{sec:combination}. On \flux{}, step reduction with
the second seed is worse at 18 and at 12 steps, so the two-GPU stack at 16 steps is a result for
one seed, and the stack at 12 steps is equivalent with the first seed and worse with the second
(Table~\ref{tab:stacklimit}). On \model{}, 12 steps are equivalent with each of the three seeds.
The two newer models were run with one seed.

\paragraph{Automatic judges and no human study.} We did not conduct a study with
independent human raters, so equivalent means only that the difference in EditScore lies within the margin. The two judges
agree with expert labels on 0.64 to 0.82 of the pairs (Table~\ref{tab:judges}), but they are noisy at the scale of the margin: judging
byte-identical images a second time changed 3 of 26 outcomes on 44 images (Section~\ref{sec:judges}),
and differences to the same original output are correlated across configurations. The pairwise judge
also tends to prefer outputs that edit less, so we never count a positive preference as a gain.

\begin{figure*}[tp]
\centering
\includegraphics[width=\linewidth]{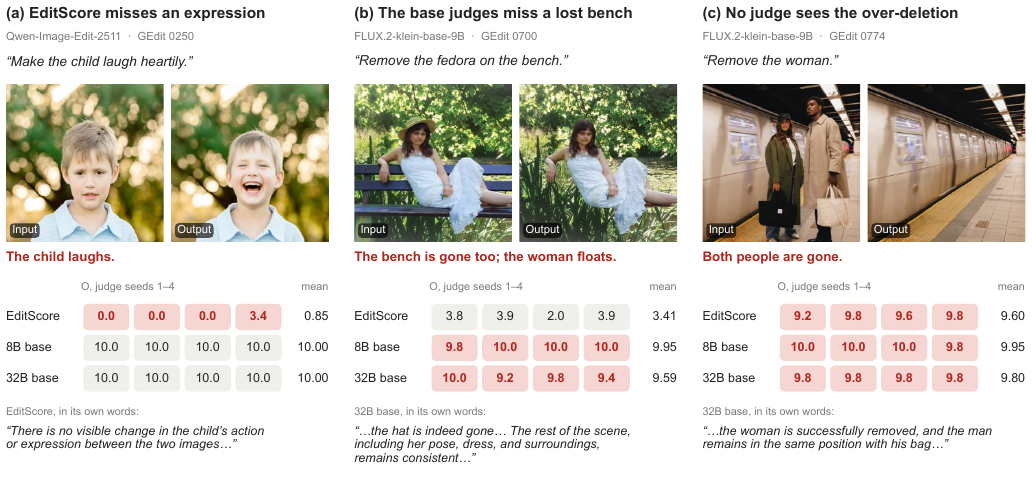}
\caption{Three edits of the original models on which a judge contradicts the image. Each output is
scored by EditScore, the fine-tuned judge of this report, and by the 8B and 32B base models without
the adapter, with four judge seeds. A chip gives the overall score $O$ of one judge seed, in light
red when it contradicts the image, followed by the mean; below are the judge's own words. (a)
EditScore reports a laugh as no change. (b) The two base judges do not notice that the bench was
removed together with the hat. (c) No judge objects when both people are removed instead of one.
The examples were chosen among known judge errors: they show that such errors exist, not how
often they occur. The instructions of (a) and (b) are Chinese in the benchmark and are shown in
translation.}
\label{fig:judgeerrors}
\end{figure*}

\paragraph{Judge errors that cancel.} Section~\ref{sec:judges} reports the agreement and the noise
of the judges, and Figure~\ref{fig:judgeerrors} shows that they also err on single images. On our
outputs, EditScore makes two systematic errors: results that the instruction asks to be
non-photorealistic are rated as unnatural, and facial-expression edits that were carried out are
reported as unchanged. These two classes cover 17.3\% of the images but account for 77\% of the
low scores on \model{} and 46\% on \flux{}. They hardly affect our comparisons, because the
original and the accelerated output of a sample are scored by the same judge, so an error that
both share cancels in the paired $\dO$. Correcting either class changes $\dO$ of any
configuration by at most 0.046, and only outcomes whose interval ends within 0.02 of a boundary
of the rule change. Byte-identical runs are scored within about $\pm0.05$ of the original model,
and the margin is $\pm0.2$.

\paragraph{Judge errors that do not cancel.} Three cases remain. First, two nearly identical
images can receive opposite judgments, which decides an outcome near the margin. With two GPUs on
\fthree{}, one edit shows the requested face mask in both runs, yet prompt following is zero in
three of four judge seeds for one run and in one of four for the other. With 10 steps on \qtwo{},
the judge credits the requested text in part of its seeds for one run
and in none for the other, although neither output contains it (Section~\ref{app:newerchecks}). Second, the judge can overlook damage
that only the accelerated output has, as with the color shift described below. Third, a judge
that sees only the accelerated output does not find the damage: at 10 steps on \model{}, the 9
outputs with an overall score below 4 belong to the same 9 samples on which the original model
scores below 4. The comparison with the original output, image by image, is therefore necessary.

\paragraph{A larger judge.} A larger judge does not remove these errors by its size. On subsets of
two public sets of expert-labeled pairs, EditReward-Bench (released with EditScore)~\cite{editscore} and
MMRB2~\cite{mmrb2}, Qwen3-VL-32B without the adapter agrees with the experts on 0.68 and 0.57 of
the pairs. This is 0.03 and 0.04 more than the 8B base model without the adapter, with 95\%
intervals that include zero, and less than the fine-tuned 8B judge (0.74 and 0.62), at 5.2 to 5.4
times the judging time. The blind spot for facial expressions comes from the adapter and not from
the size: on 19 edits that were selected because EditScore reports a completed change as absent,
both base models recognize the change, as in Figure~\ref{fig:judgeerrors}(a). The base models in
turn overlook removals that go too far (Figure~\ref{fig:judgeerrors}(b) and~(c)). We did not
score the color-shifted outputs with the larger judge.

\paragraph{A post hoc observation at the step limit.} Fidelity is measured against the original
output and not against the input. After the main analysis, we also compared the region that an
edit should leave unchanged with the input photo. The mask and the threshold of this analysis
were fixed before any regional number was computed, but the following observation was not among
its hypotheses and is post hoc. Among the 143 local edits of \model{} (0.5 to 60\% of the image changed), this region is more than
3\,dB further from the input than in the original output on 61 edits at 10 steps (43\%) and on 30
at 12 steps, but on only 13 for ReAL at the same speed (\x{3.91}), 7 for CacheScope with 20
forward passes (\x{3.72}) and 5 for RegionE with a 6-step warm-up (\x{3.38}). The change is mostly a shift of
the overall color. EditScore hardly registers it: on 50 of the 61 edits, the
score falls by no more than 0.25. The observation concerns \model{}: at their limits, \qtwo{} and \flux{} show such a shift on 14 of 158 and on 3 of 122 local edits.
It supports Finding~2: at similar measured speed and without a resolved judged-quality difference, a method can leave the rest of the photo closer to the input than step reduction does.

\paragraph{Scores are relative to the original model.} A configuration that reproduces a failure of
the original model has a $\dO$ of about zero. On one held-out text edit of \flux{}, for example, the original
model carries out the instruction only partly (prompt following 3.5 of 10), and none of the
accelerated configurations scores higher in prompt following. Our protocol
therefore measures whether acceleration preserves the behavior of the original model, including its
failures, and not whether the edit is correct.

\paragraph{The equivalence margin.} The margin of $\pm0.2$ was fixed before the runs and was not
derived from a perceptual threshold. On the two main models, at most five outcomes per model change on all 220 images for margins from $\pm0.15$ to $\pm0.30$ (Table~\ref{tab:margin}, Section~\ref{app:margin}). A narrower
margin makes step counts near the limit of Finding~1 uncertain, so that the fastest equivalent step
count lies between 10 and 16 steps, and a wider one makes several uncertain or worse settings
equivalent. The comparisons with the control use no margin.

\paragraph{Dependence between samples.} The two instructions of a photo are not independent, so all
intervals except those of the test-set analyses resample photos, a unit that we adopted after the runs (Section~\ref{sec:rule}).
Resampling samples instead changes few outcomes and none of the reduced step counts of \model{}
(Section~\ref{app:unit}).

\paragraph{Thresholds tuned on the development set.} Thresholds were selected on the 44 development
images, which are part of the 220 images. Step reduction has nothing to tune, so this favors the
methods and makes Finding~1 conservative; still, the mean $\dO$ of all other configurations differs
by at most 0.03 between the development and the held-out images. Six held-out images were used to
calibrate ReAL on each model and two to calibrate the corrected MagCache on \flux{}, using speed and
PSNR only (Section~\ref{sec:data}); excluding the photos used for ReAL calibration leaves its held-out outcomes unchanged. For corrected MagCache on \flux{}, removing both samples of the held-out calibration photos leaves both tested settings equivalent (Section~\ref{app:tuning}).

\paragraph{Choice and backend of the control.} On the two main models, each method is paired with step reduction at
$\operatorname{round}(N/s)$ steps, whose speed is within 5\% of that of the method
(Section~\ref{sec:control}); with the nearest step count of the main evaluation instead, one
comparison was classified differently. The controls of single methods run in Diffusers, whereas the runtime methods
run in vLLM-Omni, which alone is faster at the same step count, noticeably on \flux{}. With controls
that also run in the runtime (Table~\ref{tab:rtcontrol}), the caches keep most of their fidelity
advantage, none of the caches on \model{} and \FluxRtCachesAboveAll{} on \flux{} are above their
control in judged quality, and compilation and INT8 have no runtime control within the speed window.

\paragraph{Coverage of the identity check.} The identity check (Section~\ref{sec:passthrough})
passes on all 44 development images for every method that we implemented or adapted
(Table~\ref{tab:passthrough}), but it covers one disabled setting per method, was completed after the
main experiments for several methods, and would not have revealed the shared cache state of
Section~\ref{sec:caching}.

\paragraph{Methods and settings that were not run.} Several methods were evaluated on the development
set only, several were not adapted to \flux{}, and controllers were combined only in the stacking
study. Section~\ref{app:notrun} lists what was not run, together with the runtime configurations that failed
on the A800.

In summary, the margin, the resampling unit and the seed change individual outcomes, and the reuse
of calibration images changes none. The additional
seeds sharpen Finding~1: on the main models, most
methods are within 0.1 of step reduction. Outcomes at the step limit are the least stable part of
our results, since a second seed, compilation or a second GPU can change them. The agreement with
human judgment on our outputs remains untested, so our
statements about judged quality apply to two judges at one margin, and our statements about transfer
apply to four models, two of them measured with only some of the methods.

\section{Conclusion}
\label{sec:conclusion}

We compared individual acceleration methods with the original sampler at fewer steps and similar latency on two main editors and repeated a subset of the comparisons on two newer models. Keeping about one quarter of the default steps met the prespecified equivalence criterion for overall EditScore on all four editors in the main evaluation. At this setting, both main editors had a perceptual-quality warning. For 13 of 17 settings on \model{} and 13 of 20 on \flux{}, the paired 90\% interval for the score difference from the latency-matched control included zero. Several methods nevertheless reproduced the full-step output more closely, and this fidelity gain depended on the editor.

On one A800, the stack of all four families ran \OmniStackSpeedLo--\x{\OmniStackSpeedHi} faster than the uncompiled full-step \model{} and met the same criterion without warnings on each of two seeds. Relative to the full-step model with the same compilation and INT8 quantization, timed on the development images, the speedup was about \x{\OmniFourCat}. At the stack's latency, step reduction kept \OmniControlSteps{} of the 40 steps and scored lower on both seeds. Both judges missed visible failures on individual edits. Reporting the paired score difference and fidelity to the full-step output makes clear which objective an acceleration method serves.

Taken together, these findings argue for comparisons tailored to the objective rather than a single speedup ranking. For judged edit quality, establish a step-reduction baseline at similar measured latency; for reproducing a particular output, examine fidelity to the full-step image separately, along with preservation outside the intended edit. These conclusions are conditional on the models, image set, execution settings, seeds and automatic judges studied here. Broader data and human evaluation would help test whether the observed trade-offs hold beyond this protocol.

\bibliographystyle{plainnat}
\bibliography{refs}
\end{document}